\documentclass[10pt,twocolumn,letterpaper]{article}
\PassOptionsToPackage{table}{xcolor}
\usepackage[pagenumbers]{cvpr}
\usepackage[utf8]{inputenc}
\usepackage[T1]{fontenc}
\usepackage{mathtools,array,multirow,algorithm,algorithmic,tikz,microtype}
\usepackage{titletoc}
\usetikzlibrary{shapes,positioning,fit,arrows.meta,backgrounds}
\usepackage[hidelinks]{hyperref}
\hypersetup{
  pdftitle={A Probabilistic Framework for Multimodal Open-Set Test-Time Adaptation},
  pdfauthor={Dhanajit Brahma, Hongye Liu, Ricardo Henao}
}
\title{A Probabilistic Framework for Multimodal Open-Set Test-Time Adaptation}
\author{
  Dhanajit Brahma \qquad Hongye Liu \qquad Ricardo Henao\\[3pt]
  \normalsize Duke University\\[2pt]
  \small\texttt{\{dhanajit.brahma, hongye.liu, ricardo.henao\}@duke.edu}
}
\date{}

\begin{document}
\maketitle
\begin{abstract}
Multimodal open-set test-time adaptation must adapt to distribution shifts while detecting unknown classes. We propose \textbf{PANDA} (\textbf{P}robabilistic multimod\textbf{A}l ope\textbf{N}-set test-time a\textbf{D}apt\textbf{A}tion), a generalized-Bayes method that constrains adaptation through an approximation to the source posterior. PANDA estimates a diagonal Laplace approximation during a source-side warm-up phase and retains its coordinate-wise precision at the source-data scale. We assume that these statistics are available alongside the pretrained model, enabling source-free test-time adaptation (TTA). The resulting source-posterior anchor complements the multimodal adaptation objective and extends to other test-time adaptation methods. When source precision estimates are unavailable, an isotropic variant enables adaptation with a source anchor using only the pretrained checkpoint. Experiments on multimodal action recognition show that the source posterior is particularly useful over extended adaptation. Across four modality configurations on the Human-Animal-Cartoon (HAC) benchmark, PANDA improves the round-ten H-score over the matched unanchored control in three and performs comparably in the fourth. With video+flow, its mean is $51.88$, compared with $50.23$ without anchoring and $49.09$ for the isotropic variant, with rankings that vary across seeds. On Kinetics-100-C, adding the source-posterior anchor to Tent improves the round-ten H-score from $11.52$ to $14.24$, while isotropic anchoring gives $5.57$. Comparisons with established TTA methods and analyses of the posterior approximation show improvements over several long-term and continual streams, with rankings that depend on the objective and adaptation horizon.
\end{abstract}
\section{Introduction}
Deep neural networks achieve remarkable performance when evaluated on data from the same distribution as the training data. However, their performance degrades drastically when the test inputs exhibit distribution shifts from the source domain~\citep{Hendrycks2019Corruption,Koh2021WILDS}. Test-time adaptation (TTA)~\citep{Wang2021Tent,Sun2020TTT} addresses this challenge by adapting source-pretrained models online using unlabeled target data, allowing deployment scenarios where retraining is infeasible and source data unavailable due to privacy or storage constraints.

Although substantial progress has been made in the context of unimodal closed-set TTA, where the source and target domains share an identical set of classes, modern perception systems increasingly require multimodal inputs ({\em e.g.}, vision and language, audio, images and depth maps)~\citep{Radford2021CLIP,yang2024testtime}.
Furthermore, real-world deployments frequently encounter open-set conditions, where the model encounters novel objects or actions in the target domain that were not present during source domain training.
The convergence of these issues characterizes the problem of \emph{multimodal open-set test-time adaptation} (MM-OSTTA).
This setting presents unique difficulties, most notably cross-modal misalignment exacerbated by distribution shifts~\citep{Liang2022Multimodal}, and the inherent ambiguity in distinguishing domain-shifted known samples from truly unknown semantic classes~\citep{Saito2018OSDA,Bendale2016OpenSet}.

\begin{figure}[t]
\centering
\includegraphics[width=\linewidth]{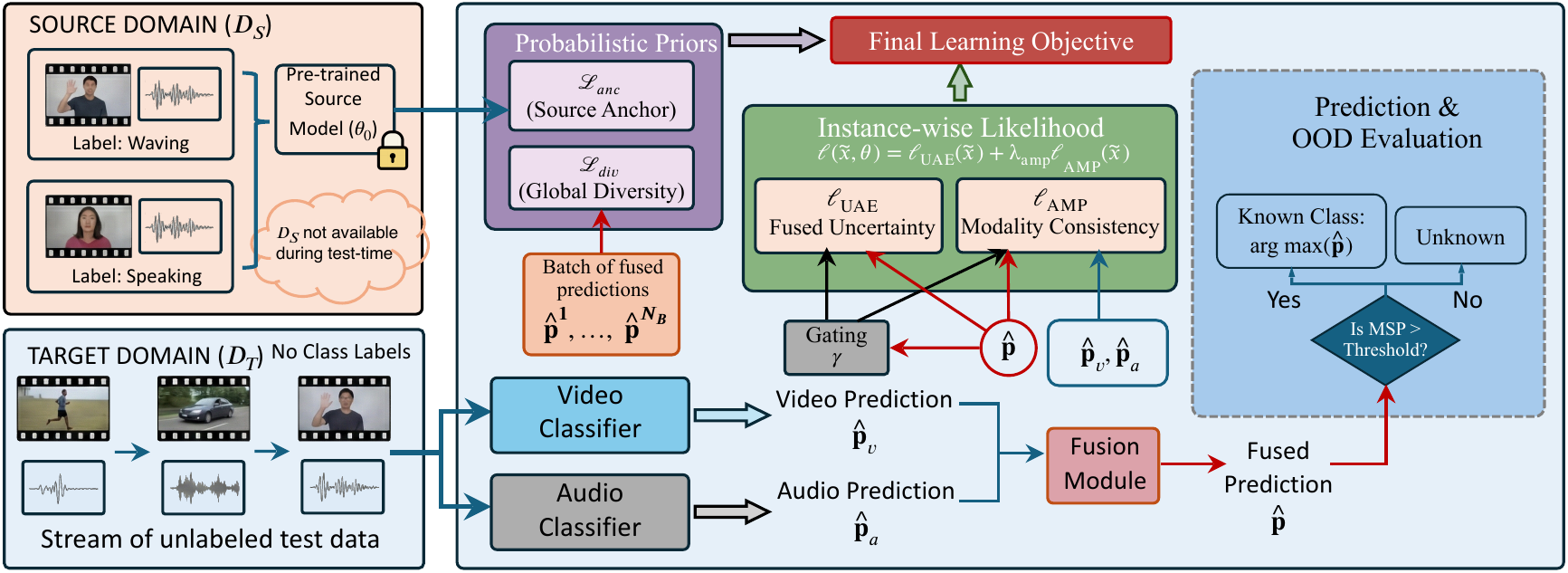}
\caption{Overview of the proposed \textbf{PANDA} framework. The method begins with a pre-trained source model $\theta_0$ and adapts to an unlabeled target data stream that can contain examples from unknown classes. The maximum \emph{a posteriori} (MAP) objective combines ($i$) probabilistic priors, consisting of a source anchor ($\mathcal{L}_{\mathrm{anc}}$) and a global diversity prior ($\mathcal{L}_{\mathrm{div}}$); and ($ii$) instance-wise likelihood, combining unknown-aware entropy ($\ell_{\mathrm{UAE}}$) and adaptive modality prediction discrepancy ($\ell_{\mathrm{AMP}}$) through entropy-based gating. The source anchor uses the diagonal precision estimated before deployment. During inference, the fused prediction and maximum softmax probability (MSP) score provide known-class prediction and unknown-class detection, respectively.}
\label{fig:panda}
\end{figure}

\paragraph{The state of the art and its limitations.} While recent approaches like READ~\citep{yang2024testtime} have advanced multimodal adaptation through reliability-aware fusion, they primarily address closed-set scenarios. For the specific challenge of MM-OSTTA, Adaptive Entropy-aware Optimization (AEO)~\citep{Dong2025AEO} amplifies entropy differences between known and unknown samples.
These objectives specify how the model should respond to an unlabeled target batch, but do not by themselves summarize which parameter changes are compatible with the source solution. This distinction becomes especially relevant when the model adapts for many rounds or encounters a sequence of distribution shifts.

\vspace{-1em}
\paragraph{Our approach.} We address these shortcomings by reformulating MM-OSTTA as \emph{Generalized Bayesian Inference} (GBI)~\citep{Bissiri2016GeneralBayes}, which treats adaptation as constrained inference rather than unconstrained optimization.
The formulation separates the target adaptation objective from a source-posterior anchor. We make the latter explicit through a diagonal Laplace approximation estimated in a source-side warm-up before deployment. Here, warm-up denotes a one-time estimation step on source training data with the pretrained model held fixed. It estimates how small changes in each adapted parameter affect predictions on source data, yielding precision estimates that determine how strongly each parameter is anchored to its pretrained value. We assume that these estimates are available alongside the pretrained model and keep them fixed during target adaptation, which uses only unlabeled target data.

We propose \textbf{PANDA} (\textbf{P}robabilistic multimod\textbf{A}l ope\textbf{N}-set test-time a\textbf{D}apt\textbf{A}tion), a practical algorithm based on maximum {\em a posteriori} (MAP) estimation (see Figure~\ref{fig:panda}).
PANDA combines the source-scaled diagonal Laplace anchor with a generalized likelihood that retains the effective multimodal terms of AEO. This separation also allows the anchor to be attached to other TTA objectives. When source precision estimates are unavailable, \ensuremath{\text{PANDA}_{\mathit{iso}}} uses an isotropic anchor centered at the released checkpoint. Both variants follow the same generalized-Bayes formulation, with the source approximation determined by the available information.

Our experiments compare PANDA with established TTA methods across single-pass, long-term, and continual adaptation. Across six long-term benchmark/modality settings, PANDA achieves higher round-ten H-score than the same adaptation objective without anchoring in five and comparable performance in the sixth. In continual adaptation, it improves average H-score on EPIC-Kitchens and Kinetics-100-C while achieving comparable performance to the unanchored control on the Human-Animal-Cartoon (HAC) benchmark. With video+flow, PANDA also achieves a higher average H-score than its isotropic variant. The source-posterior anchor extends to other TTA objectives, including improved Tent performance on Kinetics where isotropic anchoring reduces H-score.

\noindent\textbf{Contributions:}
\begin{enumerate}[itemsep=0pt,topsep=2pt,leftmargin=12pt]
\item \textbf{Generalized Bayesian Formulation for MM-OSTTA:}
We establish a probabilistic framework for multimodal open-set test-time adaptation using GBI~\citep{Bissiri2016GeneralBayes}. The formulation separates a source-posterior anchor from generalized likelihood terms for unknown-aware entropy and modality consistency.
\item \textbf{Source-Informed Adaptation Algorithm:} PANDA instantiates the source posterior with a diagonal Laplace approximation estimated before deployment, retaining its source-scaled coordinate-wise precision. The released statistics permit source-free adaptation and can work with several TTA objectives. \ensuremath{\text{PANDA}_{\mathit{iso}}} supports deployment when source precision estimates are unavailable.
\item \textbf{Comprehensive Experimental Evaluation:}
We evaluate three multimodal action-recognition benchmarks, including all four HAC modality combinations. Experiments compare single-pass, long-term, and continual adaptation and assess predictive probability quality and source retention. We further examine how the choice of posterior approximation affects adaptation.
\end{enumerate}
\section{Methodology}\label{sec:method}
In this section, we define the Multi-Modal Open-Set Test-Time Adaptation (MM-OSTTA) problem and formulate it within a probabilistic framework.
PANDA constructs a source-scaled diagonal Laplace approximation during a source-side warm-up phase and uses it to constrain generalized Bayesian updating on the target stream. When source precision estimates are neither supplied nor obtainable through source-side warm-up, the checkpoint-only variant \ensuremath{\text{PANDA}_{\mathit{iso}}} uses an isotropic precision to constrain departures from the source checkpoint.

\subsection{Problem Setup and Notation}
Let $D_S=\{(x_i,y_i)\}_{i=1}^{N_S}$ be a labeled source dataset over class set $C_S$, and let the target stream provide unlabeled mini-batches $D_T=\{\tilde{x}_j\}_{j=1}^{N_T}$ drawn from distribution $P_T$ and class set $C_T$.
In the open-set setting, $C_T\supset C_S$, meaning the target stream contains unknown classes not present in the source.
The model receives multimodal inputs $x=(x^{(1)},\dots,x^{(M)})$ and uses a multimodal classifier $f_\theta(\cdot)$ producing a fused prediction $\hat{\mathbf{p}}$ and per-modality predictions $\hat{\mathbf{p}}_m$, $m=1,\dots,M$.
We denote the adapted parameters by $\theta$ and their pre-adaptation values by $\theta_0$. In our action-recognition experiments, $\theta$ comprises each modality's final encoder stage and classification head, together with the fusion classifier; parameters in earlier encoder stages remain fixed. When warm-up is available, the model provider estimates source precision using $D_S$ before deployment. Test-time adaptation uses the source checkpoint, the unlabeled target stream, and source precision estimates if they are supplied. Both variants operate without source data at test time.
We use Maximum Softmax Probability (MSP) as the confidence score for unknown-class detection~\cite{Hendrycks2017MSP,Dong2025AEO}.

\subsection{Generalized Posterior}
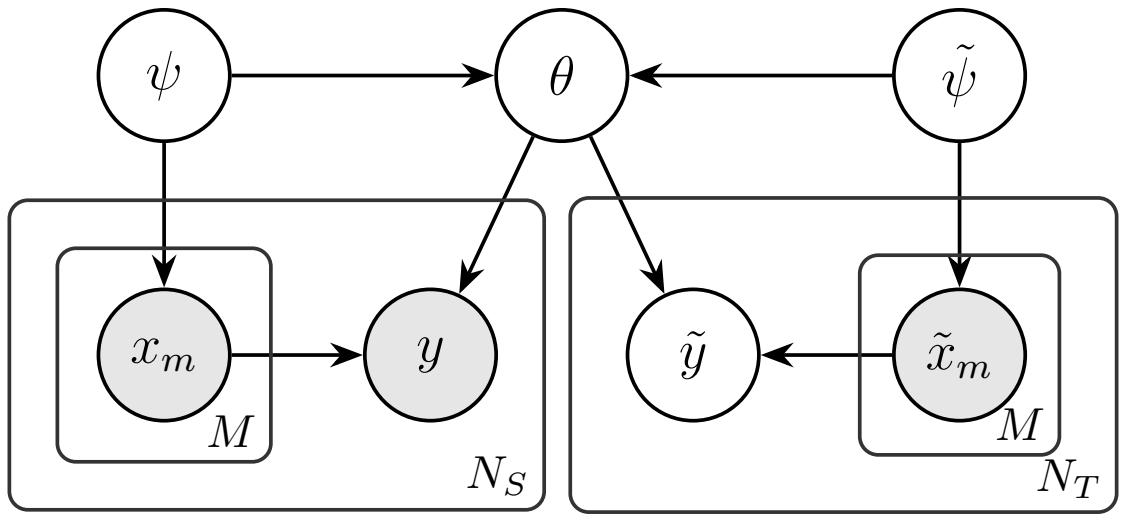
\begin{figure}[t]

\centering
\resizebox{0.90\linewidth}{!}{
\begin{tikzpicture}[
    node distance=1.5cm,
    latent/.style={circle, draw, thick, minimum size=1.0cm, inner sep=0pt, font=\large},
    obs/.style={circle, draw, thick, fill=gray!20, minimum size=1.0cm, inner sep=0pt, font=\large},
    const/.style={rectangle, inner sep=3pt, font=\normalsize},
    plate/.style={draw, rectangle, rounded corners, inner sep=10pt, thick, draw=black!80},
    >={Stealth[length=2.5mm]}
]

    \node[latent] (psi) {$\psi$};
    \node[latent, right=2.0cm of psi] (theta) {$\theta$};
    \node[latent, right=2.0cm of theta] (psi_tilde) {$\tilde{\psi}$};

    \node[obs, below=1.1cm of psi] (x) {$x_m$};
    \node[obs, right=1.0cm of x] (y) {$y$};

    \node[obs, below=1.1cm of psi_tilde] (x_tilde) {$\tilde{x}_m$};
    \node[latent, left=1.0cm of x_tilde] (y_tilde) {$\tilde{y}$};

    \draw[->, thick] (psi) -- (theta);
    \draw[->, thick] (psi_tilde) -- (theta);

    \draw[->, thick] (psi) -- (x);
    \draw[->, thick] (psi_tilde) -- (x_tilde);

    \draw[->, thick] (x) -- (y);
    \draw[->, thick] (theta) -- (y);

    \draw[->, thick] (x_tilde) -- (y_tilde);
    \draw[->, thick] (theta) -- (y_tilde);

    \node[plate, fit=(x), inner sep=8.5pt, label={[anchor=south east]south east:$M$}] (plate_mod_source) {};

    \node[plate, fit=(y)(plate_mod_source), label={[anchor=south east]south east:$N_S$}] (plate_source) {};

    \node[plate, fit=(x_tilde), inner sep=7pt, label={[anchor=south east]south east:$M$}] (plate_mod) {};

    \node[plate, fit=(y_tilde)(plate_mod), inner sep=12pt, label={[anchor=south east]south east:$N_T$}] (plate_target) {};

\end{tikzpicture}
}
\caption{Probabilistic graphical model for MM-OSTTA. Source and target input distributions, parameterized by $\psi$ and $\tilde\psi$, are linked to the classifier parameters $\theta$. Shaded nodes are observed; plates index samples and modalities. Appendix~\ref{app:gpost_deriv} gives the conditional-prior construction and derivation.}
\label{fig:pgm}

\end{figure}
Figure~\ref{fig:pgm} links the classifier parameters $\theta$ to the source and target input distributions through $\psi$ and $\tilde\psi$, respectively. Source labels are observed, while target labels remain unavailable. This dependence allows unlabeled target inputs to inform adaptation through a conditional prior; Appendix~\ref{app:gpost_deriv} gives the full derivation.
Under the usual discriminative model, the input distribution is independent of $\theta$. Unlabeled target inputs therefore provide no direct likelihood term for updating the classifier. We instead express the desired relationship between inputs and predictions through the compatibility loss $\ell(x,\theta)$ defined in \eqref{eq:likelihood}, and incorporate it into a conditional prior on $\theta$. This allows the observed target inputs to inform adaptation without requiring their labels.
To make this dependence explicit, we adopt the Generalized Bayesian Inference (GBI) perspective~\cite{Bissiri2016GeneralBayes}.
We postulate that a valid classifier must satisfy two compatibility conditions: instance-wise predictions must account for uncertainty and consistency across modalities, measured by a local loss $\ell(x,\theta)$; and the aggregate distribution of predicted labels should not collapse to a single class, measured by a global diversity constraint.
Replacing population expectations by empirical averages gives the generalized posterior
\begin{equation}
\begin{aligned}[b]
&\log p(\theta\mid D_S,D_T)
=\log p(\theta\mid D_S)\\
&{}-\frac{\tilde\eta}{N_T}\sum_{j=1}^{N_T}\ell(\tilde{x}_j,\theta)
-\lambda_{\mathrm{div}}\mathcal{L}_{\mathrm{div}}(D_T;\theta)
+\mathrm{const.},
\end{aligned}
\label{eq:posterior_reduced}
\end{equation}
where $\tilde\eta$ controls the target loss scale and $\lambda_{\mathrm{div}}$ weights the diversity constraint. The source posterior summarizes the labeled source evidence, while the two target terms favor parameters whose predictions satisfy the local and global compatibility conditions. Exponentiating \eqref{eq:posterior_reduced} shows that adaptation reweights the source posterior by these target-dependent factors: lower incompatibility increases a parameter setting's relative posterior weight. The local term acts on individual multimodal examples, whereas the diversity term couples predictions across the target batch. At deployment, we retain an approximation to the source posterior and evaluate the target terms on each incoming batch; maximizing this generalized posterior yields the MAP objective below. The conditional-prior construction and complete derivation are given in Appendix~\ref{app:gpost_deriv}.

\subsection{Source Warm-Up and Laplace Anchoring}
\label{ssec:source_posterior}
The remaining question is how $p(\theta\mid D_S)$ is represented. We use a diagonal Laplace approximation around the pre-trained parameters $\theta_0$~\cite{Daxberger2021LaplaceRedux}. A second-order approximation of the source negative log posterior gives a Gaussian; we approximate its likelihood curvature using the positive semidefinite Fisher diagonal. For adapted coordinate $k$, we define
$
F_k=\mathbb{E}_{x\sim D_S}\mathbb{E}_{y\sim p(y\mid x,\theta_0)}
\left[\left(\left.\frac{\partial\log p(y\mid x,\theta)}{\partial\theta_k}
\right|_{\theta_0}\right)^2\right].
$
A Monte Carlo estimate of $F_k$ averages squared per-sample gradients with labels sampled from the model predictive distribution. This estimate applies to any modality configuration; further details are in Appendix~\ref{app:precision_floor}. With $\mathbf F$ denoting the estimated Fisher diagonal, we obtain the source precision estimate $\Lambda_S$ by scaling this statistic by the source training-set size and adding the prior precision:
\begin{equation}
\Lambda_S=N_S\operatorname{diag}(\mathbf F)+\tau_0 I,
\label{eq:laplace_diag}
\end{equation}
where $N_S$ is the source training-set size and $\tau_0\geq0$ is an isotropic prior precision. Multiplication by $N_S$ retains the source-size scaling of the averaged statistic, rather than normalizing precision to unit mean. No target labels enter this estimate.

The full coordinate-wise diagonal is retained during adaptation: parameters with large source precision are penalized more strongly than those with small precision. The diagonal captures differences in local sensitivity across parameters, while omitting their correlations. The warm-up statistics are fitted once and shipped with the checkpoint, requiring $O(|\theta|)$ storage. Test-time adaptation never accesses $D_S$.

We use $\Lambda$ to denote the matrix weighting the quadratic adaptation anchor, including its strength and any added precision floor. For PANDA, we retain the scale of $\Lambda_S$; Appendix~\ref{app:precision_floor} specifies the floor used in the experiments.

We write the deployed source approximation as
\begin{equation}
\begin{aligned}
q_S(\theta)&\propto\exp\{-\mathcal{L}_{\mathrm{anc}}(\theta)\},\\
\mathcal{L}_{\mathrm{anc}}(\theta)
&=(\theta-\theta_0)^\top\Lambda(\theta-\theta_0).
\end{aligned}
\label{eq:anchor_dist}
\end{equation}
Under this convention, the corresponding Gaussian has precision $2\Lambda$. PANDA keeps this source-scaled quadratic anchor fixed throughout target adaptation.

\subsection{Likelihood and MAP Objective}
We adopt a local loss that weights entropy and cross-modal discrepancy according to the estimated known/unknown status of each sample~\cite{Dong2025AEO}.
We first define the normalized entropy $\bar H(\mathbf p)=-\sum_c p_c\log p_c/\log C$ and an adaptive gating factor $\gamma_j=\tanh(\beta(\bar H(\hat{\mathbf p}_j)-\alpha))$, where $C=|C_S|$, $\alpha$ is an entropy threshold, and $\beta$ is a scaling factor.
$\gamma_j$ acts as a switch: $\gamma_j>0$ for low-confidence (likely unknown) samples and $\gamma_j<0$ for high-confidence samples.
We decompose the incompatibility loss into unknown-aware entropy and adaptive modality prediction discrepancy terms:
\begin{equation}
\begin{aligned}
\ell(\tilde{x}_j,\theta)&=\ell_{\mathrm{UAE}}(\tilde{x}_j)
+\lambda_{\mathrm{amp}}\ell_{\mathrm{AMP}}(\tilde{x}_j),\\
\ell_{\mathrm{UAE}}(\tilde{x}_j)&=-\gamma_j\bar H(\hat{\mathbf p}_j),\\
\ell_{\mathrm{AMP}}(\tilde{x}_j)&=-\gamma_j\left[\frac1M\sum_m\bar H(\hat{\mathbf p}_{jm})
+\mathrm{Dis}_j\right],
\end{aligned}
\label{eq:likelihood}
\end{equation}
where $\mathrm{Dis}_j=\frac{2}{M(M-1)}\sum_{m<n}\|\hat{\mathbf p}_{jm}-\hat{\mathbf p}_{jn}\|_1$ and $\lambda_{\mathrm{amp}}$ balances the UAE and AMP terms.
For a target mini-batch $B_t$, we use the batch-mean convention ($\tilde\eta=1$) and obtain the MAP objective
\begin{equation}
\begin{aligned}[b]
&\mathcal{L}_{\mathrm{MAP}}(\theta;B_t)
=\frac1{|B_t|}\sum_{x\in B_t}\ell(x,\theta)\\
&\quad+\lambda_{\mathrm{div}}\mathcal{L}_{\mathrm{div}}(B_t;\theta)
+\mathcal{L}_{\mathrm{anc}}(\theta).
\end{aligned}
\label{eq:map_objective}
\end{equation}
Here $\mathcal{L}_{\mathrm{div}}=-H(\bar{\mathbf p}_t)$, with $\bar{\mathbf p}_t=|B_t|^{-1}\sum_{x\in B_t}\hat{\mathbf p}(x)$.

The source anchor is a term on the parameters and is independent of the choice of target adaptation loss. The same construction therefore also applies as a plug-in to other objectives; we evaluate it with Tent~\citep{Wang2021Tent} and UniEnt~\citep{Gao2024UniEnt} in addition to the multimodal objective above. We initialize at $\theta_0$ and update the adapted parameters online, keeping the source anchor fixed throughout the stream. Algorithm~\ref{alg:mm_ostta} in Appendix~\ref{app:pseudocode} gives the procedure. The source precision controls parameter updates; predictions use the adapted model.

\begin{table*}[t]
\centering
\caption{Long-term MM-OSTTA: round-ten accuracy, FPR95, AUROC, and H-score ($\%$), averaged over all six shifts and two random seeds. H-score includes sample standard deviation across seed means; per-shift results and deviations for all metrics appear in Appendix~\ref{app:longterm_shifts}, Tables~\ref{tab:longterm_shifts_epic}--\ref{tab:longterm_shifts_hac_vaf}. Within each setting, only the anchoring changes. Columns are grouped by metric; within each group, None is the unanchored target objective ($\Lambda=0$), PANDA uses the source-scaled diagonal Laplace precision in \eqref{eq:laplace_diag} ($\tau_0=0$, fixed precision floor in Appendix~\ref{app:precision_floor}), and \ensuremath{\text{PANDA}_{\mathit{iso}}} uses the isotropic anchor in \eqref{eq:isotropic} with $\lambda_{\mathrm{anc}}=0.1$. Bold and underlining mark the best and second-best of the three anchoring choices for each metric, respectively. V, A, and F denote video, audio, and flow. Source-precision estimation details are in Appendix~\ref{app:current_modality_pairs}. The median-floor ablation appears in Table~\ref{tab:median_floor} in Appendix~\ref{app:precision_floor}.}
\label{tab:longterm}
\footnotesize
\setlength{\tabcolsep}{2pt}

\begin{tabular}{llcccccccccccc}
\toprule
& & \multicolumn{3}{c}{Acc$\uparrow$} & \multicolumn{3}{c}{FPR95$\downarrow$} & \multicolumn{3}{c}{AUROC$\uparrow$} & \multicolumn{3}{c}{H-score$\uparrow$} \\
\cmidrule(lr){3-5}\cmidrule(lr){6-8}\cmidrule(lr){9-11}\cmidrule(lr){12-14}
Benchmark & Modalities & None & PANDA & \ensuremath{\text{PANDA}_{\mathit{iso}}} & None & PANDA & \ensuremath{\text{PANDA}_{\mathit{iso}}} & None & PANDA & \ensuremath{\text{PANDA}_{\mathit{iso}}} & None & PANDA & \ensuremath{\text{PANDA}_{\mathit{iso}}} \\
\midrule
EPIC-Kitchens & V+A & 16.42 & \underline{23.08} & \textbf{30.19} & 89.69 & \underline{85.35} & \textbf{80.87} & 55.73 & \underline{56.53} & \textbf{63.72} & 16.54\,{\scriptsize$\pm$1.21} & \underline{22.98}\,{\scriptsize$\pm$0.10} & \textbf{28.93}\,{\scriptsize$\pm$0.07} \\
Kinetics-100-C & V+A & 15.94 & \underline{25.87} & \textbf{27.34} & 92.14 & \underline{83.34} & \textbf{78.68} & 52.38 & \underline{61.62} & \textbf{64.50} & 14.19\,{\scriptsize$\pm$0.23} & \underline{25.89}\,{\scriptsize$\pm$0.13} & \textbf{29.87}\,{\scriptsize$\pm$0.14} \\
\midrule
HAC & V+A & 30.59 & \underline{33.67} & \textbf{43.59} & \underline{68.51} & \textbf{68.06} & 68.78 & \underline{72.70} & \textbf{73.12} & 70.43 & 35.15\,{\scriptsize$\pm$1.21} & \underline{36.98}\,{\scriptsize$\pm$0.05} & \textbf{40.09}\,{\scriptsize$\pm$0.16} \\
HAC & V+F & 48.71 & \underline{49.51} & \textbf{56.24} & \underline{51.06} & \textbf{48.60} & 57.14 & \underline{81.80} & \textbf{82.49} & 81.38 & \underline{50.23}\,{\scriptsize$\pm$7.66} & \textbf{51.88}\,{\scriptsize$\pm$8.28} & 49.09\,{\scriptsize$\pm$2.21} \\
HAC & F+A & 19.98 & \underline{23.94} & \textbf{29.11} & 74.84 & \underline{71.70} & \textbf{68.42} & 69.59 & \underline{72.18} & \textbf{74.37} & 27.38\,{\scriptsize$\pm$0.57} & \underline{31.72}\,{\scriptsize$\pm$0.37} & \textbf{36.21}\,{\scriptsize$\pm$0.07} \\
HAC & V+A+F & 31.34 & \underline{32.46} & \textbf{42.60} & \textbf{68.43} & \underline{69.10} & 69.34 & \underline{72.22} & \textbf{72.24} & 70.80 & \underline{36.54}\,{\scriptsize$\pm$2.35} & 36.51\,{\scriptsize$\pm$1.27} & \textbf{40.97}\,{\scriptsize$\pm$0.67} \\
\bottomrule
\end{tabular}
\end{table*}
\subsection{Adaptation without Source Precision Estimates}
When source precision estimates are neither supplied nor obtainable through source-side warm-up, the checkpoint identifies the source solution $\theta_0$ but supplies no source curvature estimate. Setting $\Lambda=\lambda_{\mathrm{anc}}I$ in \eqref{eq:anchor_dist} gives
\begin{equation}
\mathcal{L}_{\mathrm{anc}}^{\mathrm{iso}}(\theta)
=\lambda_{\mathrm{anc}}\|\theta-\theta_0\|_2^2.
\label{eq:isotropic}
\end{equation}
We denote this checkpoint-only variant by \ensuremath{\text{PANDA}_{\mathit{iso}}}. It enables adaptation using the released checkpoint and unlabeled target stream, retaining the same source center and assigning every coordinate the same precision. The scalar $\lambda_{\mathrm{anc}}\geq0$ specifies the isotropic anchor strength. We examine the effects of precision shape and anchor strength in the ablations in Appendix~\ref{app:strongapprox}.

We also study SWAG diagonal and low-rank source covariances~\cite{Maddox2019SWAG} in Appendix~\ref{app:strongapprox}. These posterior-shape ablations normalize the diagonal precision to unit mean and vary its overall scale within $\Lambda$, whereas PANDA retains the source-scaled precision. The target-gradient Fisher included in the ablations estimates target-loss sensitivity rather than source-posterior curvature.
\section{Related Work}
\noindent\textbf{Test-Time Adaptation (TTA).}
Test-time adaptation enables online model updates using unlabeled target data without source access~\citep{Wang2021Tent,Sun2020TTT}. Standard entropy minimization approaches~\citep{Wang2021Tent} can produce overconfident errors under continual shift~\citep{Wang2022CoTTA}. Robust variants such as EATA~\citep{Niu2022EATA} and SAR~\citep{Niu2023StableTTA} filter unreliable samples. Fisher-based source regularization is also central to EATA and related continual-learning methods; our focus is its integration with multimodal open-set objectives.
Open-set/open-world TTA methods such as ODS~\citep{zhou2023ods}, OWTTT~\citep{li2023robustness}, OSTTA~\citep{Lee2023OSTTA}, and UniEnt~\citep{Gao2024UniEnt} address unknown-class exposure in unimodal settings through sample selection, prototype expansion, and entropy-based objectives.

\begin{table*}[t]
\centering
\caption{Continual MM-OSTTA ($\%$). Acc, FPR95, and AUROC report sequence means; H-score also reports the first and last target stages. Each stage is one pass through a target domain or corruption pair without resetting. Last is stage~2 for HAC/EPIC and stage~6 for Kinetics. Sequence means average all stages and, for HAC/EPIC, three cyclic chains. HAC/EPIC use three random seeds. Kinetics uses three for Tent, No anchor, and both PANDA variants; two for SAR/OSTTA/READ; and one for Source. AEO$^\dagger$ is the same as ``No anchor'': PANDA's target objective with $\Lambda=0$. Best and second-best values among the displayed methods are bold and underlined, respectively. Source-anchor plug-in comparisons for Tent and UniEnt appear in Table~\ref{tab:plugin}. PANDA uses $\tau_0=0$ and the precision floor in Appendix~\ref{app:precision_floor}. Exact stages, per-stage metrics, and standard deviations appear in Appendix~\ref{app:ltcontfull}, Tables~\ref{tab:continual_full_hac}--\ref{tab:continual_full_kinetics}.}
\label{tab:continual}
\footnotesize
\setlength{\tabcolsep}{1.3pt}
\begin{tabular}{lccc@{\hspace{4pt}}ccc@{\hspace{5.5pt}}ccc@{\hspace{4pt}}ccc@{\hspace{5.5pt}}ccc@{\hspace{4pt}}ccc}
\toprule
& \multicolumn{6}{c}{HAC} & \multicolumn{6}{c}{EPIC-Kitchens} & \multicolumn{6}{c}{Kinetics-100-C} \\
\cmidrule(lr){2-7}\cmidrule(lr){8-13}\cmidrule(lr){14-19}
& \multicolumn{3}{c}{Sequence mean} & \multicolumn{3}{c}{H-score$\uparrow$} & \multicolumn{3}{c}{Sequence mean} & \multicolumn{3}{c}{H-score$\uparrow$} & \multicolumn{3}{c}{Sequence mean} & \multicolumn{3}{c}{H-score$\uparrow$} \\
\cmidrule(lr){2-4}\cmidrule(lr){5-7}\cmidrule(lr){8-10}\cmidrule(lr){11-13}\cmidrule(lr){14-16}\cmidrule(lr){17-19}
Method & Acc$\uparrow$ & FPR95$\downarrow$ & AUROC$\uparrow$ & First & Last & Mean & Acc$\uparrow$ & FPR95$\downarrow$ & AUROC$\uparrow$ & First & Last & Mean & Acc$\uparrow$ & FPR95$\downarrow$ & AUROC$\uparrow$ & First & Last & Mean \\
\midrule
Source & 56.38 & 78.23 & 56.68 & 31.69 & 37.54 & 34.62 & \textbf{50.02} & 79.13 & 65.93 & 32.41 & 35.81 & 34.11 & 53.07 & 77.75 & 63.86 & 42.82 & 4.05 & 36.50 \\
Tent & 56.10 & 89.15 & 54.33 & 30.65 & 13.95 & 22.30 & 40.24 & 91.29 & 53.73 & 16.59 & 19.47 & 18.03 & 45.25 & 94.59 & 41.10 & 26.30 & 7.73 & 12.54 \\
SAR & \textbf{59.36} & 84.44 & 61.52 & 34.68 & 23.87 & 29.27 & 48.01 & 90.77 & 61.81 & 24.11 & 15.10 & 19.61 & \underline{53.38} & 94.19 & 42.02 & 28.38 & 7.02 & 13.51 \\
OSTTA & 51.03 & 90.81 & 53.13 & 26.99 & 11.72 & 19.36 & 41.52 & 91.30 & 49.36 & 18.47 & 17.90 & 18.18 & 37.26 & 95.47 & 40.46 & 30.74 & 1.54 & 10.21 \\
READ & 57.94 & 86.76 & 58.73 & 34.07 & 17.21 & 25.64 & \underline{49.78} & 86.40 & 64.01 & 34.14 & 17.80 & 25.97 & \textbf{65.62} & 80.18 & 67.29 & 41.38 & \textbf{17.39} & \underline{36.63} \\
AEO$^{\dagger}$ & 57.55 & \textbf{64.08} & \textbf{76.77} & \textbf{48.99} & \underline{48.25} & \textbf{48.62} & 42.67 & 46.57 & 85.12 & 58.34 & 50.15 & 54.24 & 27.65 & 82.43 & 61.54 & 52.33 & 5.94 & 26.54 \\
\midrule
\textbf{PANDA} & 57.66 & \underline{64.23} & \underline{76.74} & \underline{48.89} & 48.08 & 48.48 & 46.43 & \textbf{43.05} & \underline{86.34} & \textbf{58.48} & \underline{57.13} & \underline{57.81} & 35.80 & \underline{77.26} & \underline{67.30} & \underline{52.80} & 12.17 & 33.99 \\
\textbf{\boldmath\ensuremath{\text{PANDA}_{\mathit{iso}}}} & \underline{58.28} & 64.75 & 76.06 & 48.65 & \textbf{48.35} & \underline{48.50} & 48.50 & \underline{43.85} & \textbf{86.76} & \underline{58.45} & \textbf{59.29} & \textbf{58.87} & 39.76 & \textbf{73.66} & \textbf{69.89} & \textbf{53.70} & \underline{15.36} & \textbf{38.12} \\
\bottomrule
\end{tabular}
\end{table*}
\noindent\textbf{Multimodal and Open-Set Adaptation.}
Multimodal TTA exploits complementary modalities under distribution shift, for example, using audio cues to disambiguate visual noise
~\citep{yang2024testtime,Shin2022MMTTA}. MM-TTA~\citep{Shin2022MMTTA} applies joint entropy minimization; READ~\citep{yang2024testtime} uses reliability-aware pseudo-labels; CoMAC~\citep{Cao2023CoMAC} proposes adaptive cross-modal clustering. Recently, AEO~\citep{Dong2025AEO} combines adaptive entropy minimization with cross-modal discrepancy for MM-OSTTA, achieving state-of-the-art unknown detection.
PANDA combines these multimodal likelihood terms with a source-posterior approximation estimated before deployment, constraining adaptation through generalized Bayesian updating.

\noindent\textbf{Bayesian Domain Adaptation and Uncertainty.}
Bayesian approaches model parameter uncertainty for robust inference under distribution shift~\citep{Blundell2015WeightUncertainty,Maddox2019SWAG,Kendall2017Uncertainties,Lakshminarayanan2017DeepEnsembles,Daxberger2021LaplaceRedux}. BACS~\citep{Zhou2021BACS} formulates TTA as Bayesian inference with entropy priors; PETAL~\citep{Brahma2023PETAL} extends this to continual TTA with Fisher-based restoration to prevent catastrophic forgetting~\citep{Kirkpatrick2017EWC}; VCoTTA~\citep{VCoTTA2024} applies variational inference for uncertainty in continual TTA. These methods focus on unimodal closed-set or lifelong learning settings. \textit{Our contribution unifies Bayesian regularization with multimodal open-set detection}, explicitly encoding cross-modal consistency and open-set likelihoods.

\noindent\textbf{Calibration and Robustness Under Shift.}
Neural networks exhibit poor calibration~\citep{Guo2017Calibration}, which degrades with distribution shift~\citep{Ovadia2019Uncertainty}. ECE quantifies confidence calibration, while Brier score~\citep{Brier1950} assesses predictive probability quality. Post-hoc methods such as temperature scaling fail under severe shift~\citep{Krishnan2020Improving}. Training-time approaches (Focal Loss~\citep{Lin2017Focal}, Label Smoothing~\citep{Szegedy2016Rethinking}) remain sensitive to extreme distribution changes. In multimodal settings, cross-modal reliability bias exacerbates miscalibration~\citep{Zhang2023QMF,Dong2025AEO}. \textit{We study source-posterior anchoring in probabilistic MM-OSTTA} and assess its effects on predictive probability quality and calibration empirically.

\noindent\textbf{Generalized Bayesian Inference.}
Standard Bayesian inference assumes accurate likelihoods; Generalized Bayesian Inference (GBI)~\citep{Bissiri2016GeneralBayes} relaxes this through generalized loss functions~\citep{Grunwald2017SafeBayes}, enabling robust inference under model misspecification. GBI applications include robust regression~\citep{Knoblauch2019Robust}, simulator inference~\citep{gao2023generalized}, and PAC-Bayes learning~\citep{Guedj2019PAC}. \textit{Our key insight is to treat test-time adaptation objectives as generalized likelihoods}, unifying cross-modal consistency, open-set gating, and adaptive entropy within a principled probabilistic framework.

\section{Experiments}\label{sec:experiments}
We evaluate PANDA on three challenging benchmarks for multimodal open-set test-time adaptation: EPIC-Kitchens~\citep{Damen2018EPICKITCHENS}, HAC~\citep{Dong2023HAC}, and Kinetics-100-C~\citep{Dong2025AEO} (a corrupted subset of Kinetics).
Our experiments assess adaptation performance and source retention, with predictive probability quality as a complementary diagnostic.
We evaluate PANDA under long-term, continual, and single-pass adaptation. Throughout, PANDA denotes the source-posterior method of Section~\ref{ssec:source_posterior}; \ensuremath{\text{PANDA}_{\mathit{iso}}} uses the released checkpoint when source precision estimates are neither supplied nor obtainable through source-side warm-up.

\begin{figure*}[t]
\centering
\includegraphics[width=\textwidth]{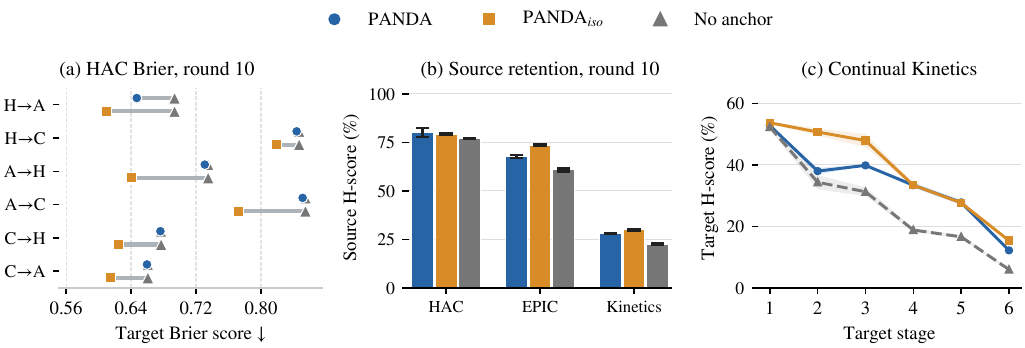}
\caption{Predictive probability quality, source retention, and continual adaptation. (a) Known-class target Brier score on the six HAC video+audio shifts at round ten; lower is better. Dumbbells connect no anchor to PANDA and \ensuremath{\text{PANDA}_{\mathit{iso}}}; points show seed means without error bars. (b) Source-domain H-score after ten adaptation rounds, averaged over six shifts within each seed; bars show seed means with black capped error bars. Panels (a,b) use two random seeds. (c) Continual Kinetics online H-score across six successive target corruption stages, processed once without resetting, over three random seeds. Error bars in (b) and shading in (c) show sample standard deviation. All three arms share the target objective. Additional diagnostics and baseline comparisons appear in Figures~\ref{fig:current_calibration}--\ref{fig:current_hac_continual} in Appendix~\ref{app:current_diagnostics}.}
\label{fig:current_diagnostics}
\end{figure*}
\begin{table*}[t]
\centering
\caption{Single-pass MM-OSTTA on all three benchmarks (video+audio), averaged over six shifts. Results are averaged over multiple random seeds. PANDA is the source-posterior method; \ensuremath{\text{PANDA}_{\mathit{iso}}} is its isotropic variant.
H-score standard deviations and full details are in Table~\ref{tab:singlepass} in Appendix~\ref{ssec:baselines}. Best and second-best values are bold and underlined, respectively.}
\label{tab:singlepass_main}
\footnotesize
\setlength{\tabcolsep}{2.5pt}
\begin{tabular}{lccccccccccccccc}
\toprule
& \multicolumn{5}{c}{HAC} & \multicolumn{5}{c}{EPIC-Kitchens} & \multicolumn{5}{c}{Kinetics-100-C} \\
\cmidrule(lr){2-6}\cmidrule(lr){7-11}\cmidrule(lr){12-16}
Method & Acc$\uparrow$ & FPR95$\downarrow$ & AUROC$\uparrow$ & ECE$\downarrow$ & H$\uparrow$ & Acc$\uparrow$ & FPR95$\downarrow$ & AUROC$\uparrow$ & ECE$\downarrow$ & H$\uparrow$ & Acc$\uparrow$ & FPR95$\downarrow$ & AUROC$\uparrow$ & ECE$\downarrow$ & H$\uparrow$ \\
\midrule
Source & 56.36 & 78.24 & 56.68 & 14.92 & 34.61 & 50.01 & 79.12 & 65.94 & \textbf{22.19} & 34.11 & 53.07 & 77.71 & 63.83 & 16.99 & 36.55 \\
Tent & 59.43 & 85.55 & 59.54 & 21.33 & 28.44 & 46.27 & 92.03 & 52.49 & 38.55 & 17.66 & 61.07 & 92.14 & 54.43 & 14.66 & 18.18 \\
SAR & \textbf{60.90} & 79.95 & 63.94 & 18.65 & 34.73 & 49.32 & 89.06 & 63.65 & 32.54 & 22.50 & 63.07 & 91.89 & 58.73 & 11.47 & 18.89 \\
OSTTA & 57.49 & 88.06 & 58.58 & 22.41 & 24.66 & 44.85 & 91.72 & 53.37 & 36.62 & 17.93 & 60.14 & 88.50 & 59.70 & 14.62 & 23.66 \\
READ & \underline{60.18} & 81.56 & 63.60 & 19.86 & 33.18 & \textbf{51.23} & 81.84 & 70.93 & 30.15 & 32.43 & \textbf{65.42} & 74.83 & 71.39 & 8.68 & 42.88 \\
UniEnt & 60.05 & \textbf{65.96} & \textbf{72.60} & 15.62 & \textbf{48.46} & 48.91 & \textbf{43.51} & \textbf{87.02} & 28.61 & \textbf{58.59} & 62.82 & \underline{61.04} & \textbf{80.49} & 7.38 & \underline{53.94} \\
AEO & 59.19 & 68.00 & 71.50 & 15.03 & \underline{46.92} & 50.65 & 49.40 & 85.06 & 24.21 & 55.52 & 61.77 & \textbf{58.86} & \underline{80.11} & \underline{6.07} & \textbf{56.11} \\
\midrule
\textbf{PANDA} & 60.08 & 68.04 & 71.88 & \underline{13.91} & 46.64 & \underline{50.82} & \underline{47.43} & \underline{85.91} & 23.48 & 57.02 & \underline{63.56} & 63.06 & 78.53 & \textbf{5.95} & 53.31 \\
\textbf{\boldmath\ensuremath{\text{PANDA}_{\mathit{iso}}}} & 60.05 & \underline{67.99} & \underline{71.90} & \textbf{13.89} & 46.68 & 50.52 & 48.05 & 85.61 & \underline{22.78} & \underline{57.05} & 61.59 & 62.65 & 78.96 & 6.23 & 53.43 \\
\bottomrule
\end{tabular}
\end{table*}
\subsection{Experimental Setup and Baselines}\label{ssec:protocols}
\textbf{Datasets and architectures.} HAC and EPIC-Kitchens each contribute six source--target domain pairs; Kinetics-100-C contributes six video+audio corruption pairs. We use video+audio on all three benchmarks and additionally evaluate video+flow, flow+audio, and video+audio+flow on HAC. Following AEO~\citep{Dong2025AEO}, we use SlowFast~\citep{feichtenhofer2019slowfast} for video, ResNet-18~\citep{he2016deep} for audio, and the slow-only pathway for optical flow. Methods start from the same released cross-entropy source checkpoints. Dataset and architecture details are given in Appendices~\ref{app:datasets} and~\ref{app:modelhyp}.

\noindent \textbf{Baselines and compared approaches.} We compare with \textbf{Source}, the pretrained model without adaptation; unimodal TTA methods \textbf{Tent}~\citep{Wang2021Tent} and \textbf{SAR}~\citep{Niu2023StableTTA}; open-set TTA methods \textbf{OSTTA}~\citep{Lee2023OSTTA} and \textbf{UniEnt}~\citep{Gao2024UniEnt}; multimodal TTA method \textbf{READ}~\citep{yang2024testtime}; and multimodal open-set method \textbf{AEO}~\citep{Dong2025AEO}. Tent minimizes prediction entropy, while SAR combines sample filtering with sharpness-aware updates. OSTTA selects samples by comparing confidence with the source model, and UniEnt minimizes entropy for pseudo-known samples while maximizing it for pseudo-unknowns. READ uses reliability-aware multimodal adaptation; AEO combines adaptive entropy and cross-modal discrepancy. We apply the baseline objectives to the shared multimodal model and its fused predictions; the READ objective is likewise adapted to this common architecture.

\noindent \textbf{Adaptation protocol.} For action recognition, we use Adam with learning rate $2\times10^{-5}$ and batches of 32 known and 32 unknown examples. The multimodal objective uses $\alpha=0.8$, $\beta=4$, and $\lambda_{\mathrm{amp}}=\lambda_{\mathrm{div}}=0.1$. PANDA uses the source-scaled precision directly, with $\tau_0=0$ unless stated otherwise. The precision-floor and quadratic conventions, including the median-prior rule, are detailed in Appendix~\ref{app:precision_floor}.

\noindent \textbf{Method comparisons and ablations.} Evaluation objectives are specified in Appendix~\ref{app:objective_protocol}. In the PANDA comparisons, ``No anchor'' uses the AEO-style target objective in \eqref{eq:map_objective} with $\Lambda=0$, denoted AEO$^\dagger$ in Table~\ref{tab:continual}. In Table~\ref{tab:plugin}, it denotes Tent or UniEnt without an anchor. Within each anchor comparison, the adapted parameters, optimizer, seeds, and stream are held fixed. For single-pass adaptation, isotropic strengths $\lambda_{\mathrm{anc}}$ are $10^{-4}$ on HAC/EPIC and $5\times10^{-4}$ on Kinetics. For long-term, continual, and plug-in comparisons, we use $0.1$ as a common empirical setting across datasets and objectives. Appendix~\ref{app:ltcontfull} reports sensitivity to anchor strength. Appendices~\ref{app:modality_settings} and~\ref{app:isotropic_settings} give additional isotropic-variant comparisons with dataset- and shift-specific hyperparameters.

\noindent \textbf{Evaluation metrics.} We report known-class accuracy (Acc), AUROC, FPR95, and H-score, the harmonic mean of accuracy, AUROC, and $1-\mathrm{FPR95}$. Known-class probability quality is assessed by Brier score and NLL, and calibration by ECE~\citep{Guo2017Calibration}. Source retention is evaluated without further adaptation on a shared source collection (Appendix~\ref{app:source_retention_protocol}). Full metric definitions are given in Appendix~\ref{app:evalmet}.

\begin{table*}[t]
\centering
\caption{PANDA as a source-posterior plug-in for Tent and UniEnt. Accuracy, FPR95, AUROC, and H-score ($\%$), averaged over three random seeds; H-score includes sample standard deviation. The highest mean H-score in each row is bold. Long-term averages round-ten scores over six shifts; continual averages target stages and, for HAC/EPIC, three chains (Section~\ref{ssec:continual}). No anchor denotes the base Tent or UniEnt objective. PANDA uses $N_S\operatorname{diag}(F)$; \ensuremath{\text{PANDA}_{\mathit{iso}}} uses $\lambda_{\mathrm{anc}}=0.1$.}
\label{tab:plugin}
\footnotesize
\setlength{\tabcolsep}{2pt}
\begin{tabular}{llcccccccccccc}
\toprule
& & \multicolumn{4}{c}{No anchor} & \multicolumn{4}{c}{+PANDA} & \multicolumn{4}{c}{+\ensuremath{\text{PANDA}_{\mathit{iso}}}} \\
\cmidrule(lr){3-6}\cmidrule(lr){7-10}\cmidrule(lr){11-14}
Benchmark & Objective & Acc$\uparrow$ & FPR95$\downarrow$ & AUROC$\uparrow$ & H$\uparrow$ & Acc$\uparrow$ & FPR95$\downarrow$ & AUROC$\uparrow$ & H$\uparrow$ & Acc$\uparrow$ & FPR95$\downarrow$ & AUROC$\uparrow$ & H$\uparrow$ \\
\midrule
\multicolumn{14}{c}{\textit{Long-term: round ten}}\\
HAC & Tent & 55.92 & 97.17 & 46.44 & 7.26\,{\scriptsize$\pm$0.65} & 55.85 & 96.15 & 48.93 & 9.65\,{\scriptsize$\pm$0.85} & 55.32 & 93.64 & 50.54 & \textbf{15.15\,{\scriptsize$\pm$0.94}} \\
HAC & UniEnt & 48.82 & 49.92 & 84.69 & 53.45\,{\scriptsize$\pm$2.00} & 50.16 & 50.28 & 84.23 & 53.50\,{\scriptsize$\pm$2.08} & 53.94 & 50.75 & 82.45 & \textbf{54.72\,{\scriptsize$\pm$1.98}} \\
EPIC-Kitchens & Tent & 33.49 & 81.89 & 57.89 & \textbf{23.93\,{\scriptsize$\pm$6.35}} & 35.26 & 88.90 & 53.90 & 20.51\,{\scriptsize$\pm$0.80} & 27.86 & 89.12 & 54.82 & 19.26\,{\scriptsize$\pm$0.64} \\
EPIC-Kitchens & UniEnt & 28.86 & 51.11 & 81.76 & 44.27\,{\scriptsize$\pm$0.84} & 33.36 & 44.39 & 81.36 & 49.55\,{\scriptsize$\pm$0.43} & 38.50 & 39.56 & 85.50 & \textbf{55.16\,{\scriptsize$\pm$1.37}} \\
Kinetics-100-C & Tent & 49.19 & 95.01 & 37.35 & 11.52\,{\scriptsize$\pm$0.85} & 52.70 & 93.74 & 36.78 & \textbf{14.24\,{\scriptsize$\pm$0.59}} & 24.50 & 96.94 & 37.92 & 5.57\,{\scriptsize$\pm$0.01} \\
Kinetics-100-C & UniEnt & 21.33 & 92.67 & 60.95 & 14.16\,{\scriptsize$\pm$1.26} & 41.53 & 87.98 & 67.72 & 23.79\,{\scriptsize$\pm$0.19} & 47.30 & 82.11 & 71.38 & \textbf{31.89\,{\scriptsize$\pm$2.95}} \\
\midrule
\multicolumn{14}{c}{\textit{Continual: sequence mean}}\\
HAC & Tent & 56.10 & 89.15 & 54.33 & 22.30\,{\scriptsize$\pm$1.11} & 56.08 & 88.93 & 54.43 & 22.66\,{\scriptsize$\pm$1.22} & 57.10 & 87.52 & 55.52 & \textbf{25.05\,{\scriptsize$\pm$1.02}} \\
HAC & UniEnt & 58.12 & 61.19 & 78.00 & \textbf{52.70\,{\scriptsize$\pm$3.94}} & 58.23 & 61.32 & 78.01 & 52.61\,{\scriptsize$\pm$4.08} & 58.48 & 62.32 & 77.32 & 51.92\,{\scriptsize$\pm$4.27} \\
EPIC-Kitchens & Tent & 40.24 & 91.29 & 53.73 & 18.03\,{\scriptsize$\pm$0.51} & 41.62 & 91.55 & 51.76 & 17.79\,{\scriptsize$\pm$0.71} & 40.51 & 91.45 & 53.87 & \textbf{18.49\,{\scriptsize$\pm$0.71}} \\
EPIC-Kitchens & UniEnt & 44.67 & 38.23 & 88.52 & 58.15\,{\scriptsize$\pm$1.52} & 45.88 & 38.22 & 88.41 & 58.83\,{\scriptsize$\pm$1.34} & 46.26 & 37.17 & 88.68 & \textbf{59.33\,{\scriptsize$\pm$0.76}} \\
Kinetics-100-C & Tent & 45.25 & 94.59 & 41.10 & 12.54\,{\scriptsize$\pm$1.41} & 55.06 & 93.23 & 42.46 & \textbf{15.39\,{\scriptsize$\pm$0.63}} & 49.66 & 93.81 & 43.78 & 14.09\,{\scriptsize$\pm$0.62} \\
Kinetics-100-C & UniEnt & 48.14 & 68.48 & 75.55 & 44.63\,{\scriptsize$\pm$2.26} & 54.74 & 67.31 & 76.86 & 46.81\,{\scriptsize$\pm$1.49} & 56.43 & 63.49 & 80.02 & \textbf{51.17\,{\scriptsize$\pm$0.47}} \\
\bottomrule
\end{tabular}
\end{table*}
\subsection{Long-Term MM-OSTTA}\label{ssec:longterm}
We repeat the target stream for ten rounds without resetting the model, following the long-term setting of AEO~\citep{Dong2025AEO}. Table~\ref{tab:longterm} compares accuracy, FPR95, AUROC, and H-score for PANDA, its isotropic variant, and an unanchored control over six shifts and two random seeds. On EPIC-Kitchens and Kinetics-100-C, PANDA improves round-ten H-score over the unanchored control by $6.44$ and $11.70$ points, respectively, with the target objective and adaptation protocol held fixed. Appendix~\ref{app:longterm_shifts} provides the full per-shift comparison. Figure~\ref{fig:current_diagnostics}(a,b) shows HAC Brier score and source retention after these ten rounds; Table~\ref{tab:longterm_full} in Appendix~\ref{app:ltcontfull} reports the per-round H-scores.

\noindent \textbf{Source-informed adaptation across modality configurations.} PANDA improves round-ten H-score over the matched unanchored control in five settings in Table~\ref{tab:longterm} and is comparable on HAC V+A+F ($36.51$ versus $36.54$). Video+flow HAC favors PANDA over the isotropic variant on mean H-score ($51.88$ versus $49.09$), but their ranking reverses between seeds. Flow+audio favors the isotropic variant ($36.21$ versus $31.72$), while PANDA still improves on no anchor ($27.38$). The isotropic variant also leads the other four settings. These comparisons support source-informed adaptation without establishing uniform superiority of the estimated precision. Additional modality results and source-precision estimation details are in Appendix~\ref{app:current_modality_pairs}.

\noindent \textbf{Source retention and predictive quality.} PANDA improves source H-score over no anchor in five of six settings; three-modality HAC is the exception ($86.37$ versus $92.99$). On EPIC-Kitchens, PANDA retains a source H-score of $67.74$, versus $60.79$ without anchoring. Kinetics-100-C shows the same pattern ($27.88$ versus $22.55$), complementing the target H-score gains in Table~\ref{tab:longterm}. The video+flow and flow+audio gains are $2.44$ and $4.40$ points. Target ECE is higher in all six settings, while Brier and NLL each improve in five (Table~\ref{tab:current_probability_quality} in Appendix~\ref{app:current_modality_pairs}). Thus improved open-set performance does not imply improved calibration. Figure~\ref{fig:current_diagnostics} summarizes these diagnostics; Figures~\ref{fig:current_calibration}--\ref{fig:current_source_retention} in Appendix~\ref{app:current_diagnostics} provide the per-shift comparisons.

\subsection{Continual MM-OSTTA}\label{ssec:continual}
A target stage (sequence position) is one pass through a target domain or video--audio corruption pair. The model and optimizer carry over between stages without resetting. For example, H$\to$A$\to$C starts from a human-trained model, adapts to animal at stage~1, then to cartoon at stage~2. Each stage's H-score aggregates predictions made online during that stage.
We hold hyperparameters fixed throughout each sequence, with $\lambda_{\mathrm{anc}}=0.1$ for \ensuremath{\text{PANDA}_{\mathit{iso}}}. HAC and EPIC-Kitchens average three cyclic chains with two target stages each; Kinetics-100-C uses AEO's fixed six-corruption sequence. In Table~\ref{tab:continual}, First and Last denote the first and final target stages, and Mean averages all stage scores. Figure~\ref{fig:current_diagnostics}(c) shows Kinetics trajectories; Figures~\ref{fig:current_continual} and~\ref{fig:current_hac_continual} in Appendix~\ref{app:current_diagnostics} give the full comparisons.

On EPIC-Kitchens, PANDA maintains H-score from $58.48$ to $57.13$ across the two target stages, whereas the unanchored control decreases from $58.34$ to $50.15$. Its sequence mean improves by $3.57$ points. On Kinetics, PANDA raises the sequence mean from $26.54$ to $33.99$ and the last-stage H-score from $5.94$ to $12.17$. These gains exceed those on the shorter HAC chains, where PANDA and its unanchored control are similar ($48.48$ and $48.62$). The full baseline comparison in Figure~\ref{fig:current_continual} (Appendix~\ref{app:current_diagnostics}) also shows the limits of these gains: UniEnt has the highest sequence mean on HAC and Kinetics, and remains slightly above PANDA on EPIC. READ attains the highest last-stage H-score on Kinetics. Thus retaining the source posterior improves the inherited multimodal objective, while the adaptation loss also determines the achievable performance.

\subsection{Comparison with Existing TTA Methods}\label{subsec:singlepass}
Table~\ref{tab:singlepass_main} compares all methods under single-pass adaptation, reporting classification, open-set detection, and calibration on each benchmark. PANDA improves EPIC-Kitchens H-score over AEO from $55.52$ to $57.02$, with higher AUROC and lower FPR95 and ECE. On HAC, it obtains similar H-score to AEO ($46.64$ versus $46.92$) while reducing ECE from $15.03$ to $13.91$. On Kinetics, PANDA has higher known-class accuracy and lower ECE than AEO, but weaker unknown detection, giving a lower H-score ($53.31$ versus $56.11$). UniEnt has the highest H-score on HAC and EPIC, while AEO leads on Kinetics. These component metrics explain why improved accuracy or calibration alone need not improve open-set performance.

The isotropic variant has similar single-pass H-scores to PANDA. Full results appear in Table~\ref{tab:singlepass} in Appendix~\ref{ssec:baselines}, with objective conventions in Appendix~\ref{app:objective_protocol}.

\subsection{Posterior and Objective Ablations}\label{ssec:plugin}
\textbf{Transfer to other adaptation objectives.} Since the source-posterior penalty acts on the adapted parameters, it can be added without changing the base TTA loss. Table~\ref{tab:plugin} evaluates Tent and UniEnt with this penalty, denoted $+\text{PANDA}$, using three random seeds for both long-term and continual adaptation. These plug-ins use the source precision in~\eqref{eq:laplace_diag}.

In long-term adaptation, the posterior improves UniEnt by $5.28$ H-score on EPIC and $9.63$ on Kinetics. On Kinetics Tent, it improves H-score from $11.52$ to $14.24$, whereas the isotropic penalty gives $5.57$. On EPIC Tent, it reduces H-score from $23.93\pm6.35$ to $20.51\pm0.80$. For continual Kinetics adaptation, it raises sequence means from $12.54$ to $15.39$ for Tent and from $44.63$ to $46.81$ for UniEnt. The last-stage scores nevertheless decrease ($5.77$ versus $7.73$ for Tent; $9.47$ versus $12.51$ for UniEnt). Isotropic anchoring gives larger long-term gains for UniEnt. The benefit of the posterior is therefore objective- and horizon-dependent.

\noindent \textbf{Posterior geometry and strength.} Table~\ref{tab:warmup_posterior} in Appendix~\ref{subsec:warmup_results} isolates diagonal posterior shape using unit-mean precision shapes scaled by the chosen anchor strength. At weak strength, isotropic and estimated posteriors have similar target scores. At strength one on EPIC, the diagonal Laplace estimate improves source retention by $4.94$ H-score and target H-score by $1.06$ over the isotropic penalty, while permitting greater drift. Both arms lose target H-score at that strength. These normalized shape experiments complement the source-scaled PANDA results; SWAG and low-rank alternatives are reported in Appendix~\ref{app:strongapprox}.

\noindent \textbf{Source retention and parameter drift.} In the source-scaled experiments, HAC video+flow attains a source H-score of $76.74$ with PANDA, compared with $74.30$ without an anchor and $73.26$ with \ensuremath{\text{PANDA}_{\mathit{iso}}}. Its relative parameter drift is nevertheless larger: $6.69\%$, versus $4.47\%$ and $1.26\%$, respectively (Table~\ref{tab:current_modality_pairs} in Appendix~\ref{app:current_modality_pairs}). Thus improved retention in this comparison does not require smaller overall parameter displacement. The source-posterior penalty instead weights parameter changes by the estimated source precision.

On nuScenes segmentation, anchoring reduces degradation but does not improve H-score over Source; full results appear in Table~\ref{tab:seg_full} in Appendix~\ref{app:seg_full}.
\section{Conclusion}\label{sec:conclusion}

We presented PANDA, a principled probabilistic framework for multimodal open-set test-time adaptation. By reformulating MM-OSTTA as generalized Bayesian inference, we derive a source-posterior anchor that works together with unknown-aware entropy and cross-modal consistency to constrain adaptation while preserving source knowledge. The framework connects the source information available at deployment to the adaptation objective: a diagonal Laplace approximation uses source precision estimates to weight parameter changes, while \ensuremath{\text{PANDA}_{\mathit{iso}}} provides a checkpoint-only alternative when these estimates are unavailable. Both variants adapt using only unlabeled target data. Across three benchmarks and multiple modality configurations, our experiments demonstrate improved long-term adaptation and source retention in most evaluated settings. The Tent and UniEnt comparisons further show that the same source-posterior construction can complement different adaptation objectives. Our formulation separates the source anchor from the target adaptation loss, allowing both to be developed within a common probabilistic framework.

\noindent \textbf{Limitations.} Source-side Laplace estimation requires source data before deployment and approximates the posterior locally over the adapted parameters. Using PANDA therefore assumes that source precision estimates accompany the pretrained model or can be obtained through a one-time source-side warm-up; otherwise, \ensuremath{\text{PANDA}_{\mathit{iso}}} provides a checkpoint-only alternative. The diagonal approximation does not capture correlations between parameters, and its quality depends on the source precision estimates. Improving the source-posterior approximation while retaining efficient adaptation is an important direction for future work.

\section*{LLM Usage Statement}
\label{sec:llm_usage}
Large language models (LLMs) were used to assist with code development and the drafting and editing of the manuscript. All AI-assisted content and code were reviewed and verified by the authors. The authors take full responsibility for the final content of this work.

{\small
\bibliographystyle{ieeenat_fullname}
\bibliography{panda/references}
}
\clearpage
\appendix
\onecolumn
\section*{Appendix}
We present the source-posterior details, full evaluations, and additional comparisons of posterior shape and isotropic anchoring. Each comparison states its adaptation horizon, precision normalization, and hyperparameters. PANDA denotes the source-scaled Laplace method. When source precision estimates are unavailable, \ensuremath{\text{PANDA}_{\mathit{iso}}} uses only the pretrained checkpoint to construct the anchor.

\startcontents[appendices]
\printcontents[appendices]{l}{1}[2]{
  \section*{Appendix Contents}
  \let\originalcontentsline\contentsline
  \renewcommand{\contentsline}[4]{
    \def\entrytitle{#2}
    \patchcmd{\entrytitle}{\hskip -1em.~}{}{}{}
    \originalcontentsline{#1}{\entrytitle}{#3}{#4}
  }
}
\clearpage
\section{Stronger Approximations for the Source Posterior}\label{app:strongapprox}
We first detail the source-conditioned approximation used in the main experiments, then compare posterior shapes. The main approximation retains the source-data scale. The posterior-shape comparisons instead normalize the diagonal precision shape to unit mean before scaling it by the anchor strength, separating the distribution of precision across parameters from its overall strength.

\subsection{Derived-Scale Source Laplace Approximation}\label{app:precision_floor}
The source provider evaluates a Fisher-diagonal approximation at the released checkpoint on source training inputs, over exactly the parameters adapted at test time. The action-recognition results in Tables~\ref{tab:longterm}--\ref{tab:plugin} use labels sampled from the model predictive distribution. For every HAC modality configuration, source estimation runs in evaluation mode and counts each unique source training clip once; Appendix~\ref{app:current_modality_pairs} gives the source counts. The checkpoint parameters and buffers remain fixed during estimation. For segmentation, we compute the mean supervised cross-entropy over labeled pixels in each source frame, square each component of its gradient, and average these squared gradients across frames. Multiplying the estimated diagonal by $N_S$ gives it the scale of a sum over the source training set. We assume that this diagonal is available together with the checkpoint; adaptation reads the fixed diagonal and does not access source examples.

\noindent\textbf{Fixed relative precision floor.} For PANDA in Tables~\ref{tab:longterm}--\ref{tab:singlepass_main}, we add the same offset to every diagonal entry of the source precision $\Lambda_S$ in \eqref{eq:laplace_diag}. We set the offset to one percent of the mean entry of $N_S\mathbf F$, giving
\begin{equation}
\Lambda = \Lambda_S+\epsilon\,\operatorname{mean}(N_S\mathbf F)\mathbf I,
\qquad \epsilon=0.01.
\label{eq:precision_used}
\end{equation}
To see how this offset enters the anchor in \eqref{eq:anchor_dist}, let $\delta=\theta-\theta_0$ and $c=\epsilon\,\operatorname{mean}(N_S\mathbf F)$. Then
\[
\delta^\top\Lambda\delta
=\delta^\top\Lambda_S\delta+\delta^\top(c\mathbf I)\delta
=\delta^\top\Lambda_S\delta+c\sum_i\delta_i^2.
\]
The last term, $c\|\delta\|_2^2$, gives every parameter a baseline penalty for moving away from the source checkpoint, including parameters with zero estimated Fisher precision. When $c>0$, all diagonal entries are positive and the anchor defines a proper Gaussian.

\noindent\textbf{Precision settings across experiments.} The Tent and UniEnt plug-in experiments and the segmentation experiments use $\Lambda=\Lambda_S$ from \eqref{eq:laplace_diag}. In Tables~\ref{tab:longterm}--\ref{tab:singlepass_main}, setting $\tau_0=0$ leaves the offset $c$ in place. When we choose the additional prior precision from the mean or median of the source diagonal, we first add $c$ to each entry. For the median rule this gives $\tau_0=\operatorname{median}(N_S\mathbf F+c\mathbf 1)$. Table~\ref{tab:median_floor} holds $c$ fixed and compares this source-only choice with $\tau_0=0$.

\noindent\textbf{Median-floor ablation.} Table~\ref{tab:median_floor} varies the additional uniform prior floor within the same source-posterior approximation.

\begin{table}[!htbp]
\centering
\caption{Median-floor ablation on video+audio: round-ten H-score ($\%$, mean $\pm$ sample standard deviation) over six shifts and two random seeds. Both arms retain the same source Fisher estimate, fixed relative floor $\epsilon=0.01$, and source-data scale. The additional uniform floor uses the source median defined above, computed after the fixed relative floor.}
\label{tab:median_floor}
\small
\setlength{\tabcolsep}{9pt}
\begin{tabular}{lcc}
\toprule
Benchmark & PANDA ($\tau_0=0$) & PANDA + median floor \\
\midrule
HAC & 36.98\,{\scriptsize$\pm$0.05} & 37.12\,{\scriptsize$\pm$0.47} \\
EPIC-Kitchens & 22.98\,{\scriptsize$\pm$0.10} & 25.73\,{\scriptsize$\pm$0.33} \\
Kinetics-100-C & 25.89\,{\scriptsize$\pm$0.13} & 26.47\,{\scriptsize$\pm$0.29} \\
\bottomrule
\end{tabular}
\end{table}

The implemented anchor is $q(\theta)=(\theta-\theta_0)^\top\Lambda(\theta-\theta_0)$, added directly to the batch-mean target loss; its full weight is included in $\Lambda$. Here $\Lambda$ weights the quadratic anchor; when it is positive definite, the corresponding Gaussian has precision $2\Lambda$ and negative-log quadratic $q$. The Laplace approximation motivates the source precision and its $N_S$ scaling; the penalty's weight relative to the target loss is a fixed modeling choice.

\subsection{Posterior Approximations and Shape Comparisons}
The source-retention and per-transfer comparisons in Tables~\ref{tab:warmup_posterior_epic}--\ref{tab:warmup_pertransfer_hac} use $\Lambda=\lambda_{\mathrm{anc}}\mathbf P$, where $\mathbf P$ is the precision shape before weighting. The source warm-up variants (diagonal Laplace, SWAG-Diagonal, and SWAG with a low-rank correction) are fitted once on the provider side while source data is available. Their diagonal precision shapes are normalized to unit mean over the adapted parameters, and $\lambda_{\mathrm{anc}}$ is compared at specified values or sweeps. For the low-rank variant, we normalize the diagonal part first and retain that scale when adding the covariance term estimated from the snapshots. The isotropic variant uses $\mathbf P=\mathbf I$. The target-gradient variant estimates its diagonal from the target stream and updates it during adaptation.

\noindent\textbf{Diagonal Laplace approximation (PANDA (Laplace)).} The diagonal warm-up variant takes the Laplace approximation of $p(\theta \mid D_S)$ at $\theta_0$ directly. With $\ell_S(\theta)=-\sum_{(x,y) \in D_S} \log p(y \mid x,\theta)$ the source negative log-likelihood, a second-order expansion at the source optimum gives $p(\theta \mid D_S) \approx \mathcal{N}(\theta \mid \theta_0, (\nabla^2 \ell_S(\theta_0))^{-1})$, and we replace the Hessian by the Fisher diagonal, which is nonnegative by construction:
{
\begin{equation}
\mathbf F_i
=
\mathbb{E}_{x \sim D_S}\,
\mathbb{E}_{y \sim p(y \mid x, \theta_0)}
\left[\left(\frac{\partial \log p(y \mid x,\theta)}{\partial \theta_i}\bigg|_{\theta_0}\right)^{2}\right],
\qquad
\Sigma_S^{-1} = N_S \operatorname{diag}(\mathbf F) + \tau_0 \mathbf I .
\label{eq:laplace_diag_supp}
\end{equation}
}
The displayed precision is the source-scaled form before the unit-mean normalization used to form $\mathbf P$ in these posterior-shape comparisons; $\Lambda=\lambda_{\mathrm{anc}}\mathbf P$ then includes the tested anchor strength. A positive $\tau_0$ supplies an isotropic floor in directions that the source data leaves undetermined; at $\tau_0=0$, zero-precision directions need not define a proper Gaussian. Unlike the target-time variant below, \eqref{eq:laplace_diag} is evaluated on $D_S$ at $\theta_0$, so it measures which parameters the \emph{source} solution depends on.

Another warm-up variant uses a SWAG-Diagonal approximation~\citep{Maddox2019SWAG}, denoted as PANDA (SWAG), which anchors low-variance parameters more tightly. It learns $\mu$ and parameter-wise $\sigma_i$ using source-domain data during the warm-up phase. In the unit-mean comparisons, after the common covariance rescaling, $\mathbf P=\operatorname{diag}(\sigma_1^2,\ldots,\sigma_d^2)^{-1}$ and $\Lambda=\lambda_{\mathrm{anc}}\mathbf P$. These comparisons retain the checkpoint $\theta_0$ as the anchor center, giving
\begin{equation}
p_{\mathrm{SWAG}}(\theta \mid D_S)
=
\mathcal{N}\!\left(
\theta \mid \theta_0,\,
\bigl(2\Lambda\bigr)^{-1}
\right).
\end{equation}
The corrupted-HAC comparison in Table~\ref{tab:diag_posterior_hac} instead centers the SWAG anchor at its fitted mean $\mu$ and uses the unnormalized diagonal covariance.

\noindent\textbf{Low-rank correction (PANDA (SWAG, rank $K$)).} A diagonal covariance still treats the adapted parameters as independent. Collecting $K$ snapshots $\theta_1,\dots,\theta_K$ along the warm-up trajectory and stacking their deviations from the SWAG mean into $D=[\theta_k-\theta_{\mathrm{SWA}}]_{k=1}^{K}$ gives the diagonal-plus-low-rank covariance shape $\Sigma_S = \operatorname{diag}(\sigma^2) + \tfrac{1}{K-1}DD^{\top}$~\citep{Maddox2019SWAG}, which captures the dominant correlations at the cost of $K|\theta|$ stored values. To evaluate the anchor, we apply the Woodbury matrix identity to the diagonal-plus-low-rank covariance. This gives
{
\begin{equation}
\Sigma_S^{-1}
=
\Lambda_d
-
\Lambda_d \tilde D \left(\mathbf I_K + \tilde D^{\top} \Lambda_d \tilde D\right)^{-1} \tilde D^{\top} \Lambda_d ,
\qquad
\Lambda_d = \operatorname{diag}(\sigma^2)^{-1},
\quad
\tilde D = \tfrac{1}{\sqrt{K-1}}D .
\label{eq:woodbury}
\end{equation}
}
For a parameter displacement $\delta$, we compute the quadratic form using the diagonal term and a $K\times K$ linear solve. This avoids forming a dense precision matrix over all adapted parameters. A common covariance scale makes the diagonal-only precision shape unit mean; the low-rank correction retains that scale without another full-precision normalization. With this scale applied, $\mathbf P=\Sigma_S^{-1}$ and $\Lambda=\lambda_{\mathrm{anc}}\mathbf P$. The unit-mean comparisons use $\theta_0$ as the anchor center.

We also evaluated an online Fisher Information Matrix (FIM) approach, denoted as \textbf{PANDA (target-grad.)}, to bound updates using target-domain data. Let \(t\) denote the current target adaptation step, and let \(B_t\) be the target domain mini-batch observed at step \(t\). We define the adaptation loss
\(
\mathcal{L}_t(\theta)
=
\frac{1}{|B_t|}\sum_{x \in B_t} \ell(x;\theta),
\)
with gradient
\(
\mathbf{g}_t
=
\nabla_\theta \mathcal{L}_t(\theta_{t-1}).
\)
Then, we form an online diagonal gradient second-moment estimate using an exponential moving average of squared batch-loss gradients. This statistic is not generally the model Fisher or a per-example empirical Fisher:
\begin{equation}
\bar{\mathbf{F}}_t
=
\beta \bar{\mathbf{F}}_{t-1}
+
(1-\beta)(\mathbf{g}_t \odot \mathbf{g}_t),
\end{equation}
where \(\beta \in [0,1)\) is the EMA coefficient and $\odot$ denotes element-wise multiplication.
Thus, \(D_T^{<t}\) denotes the target data observed before step \(t\), and \(\bar{\mathbf{F}}_{t-1}\) is the diagonal precision estimate available prior to the current update. The deployed matrix is $\Lambda_t=\lambda_{\mathrm{anc}}\operatorname{diag}(\bar{\mathbf F}_{t-1})$. Under the same quadratic-penalty convention, when this matrix is positive definite, the corresponding target-dependent Gaussian anchor is
\begin{equation}
p_{\mathrm{FIM}}(\theta \mid D_S, D_T^{<t})
=
\mathcal{N}\!\left(
\theta \mid \theta_0,\,
\bigl(2\Lambda_t\bigr)^{-1}
\right).
\end{equation}

Empirically, PANDA (SWAG) improves over AEO and performs comparably to \ensuremath{\text{PANDA}_{\mathit{iso}}}, whereas PANDA (target-grad.) performs worse and remains comparable to AEO. The H-scores on the HAC dataset are reported in Table~\ref{tab:diag_posterior_hac}.

\begin{table}[t]
\centering
\caption{Single-pass posterior comparison on HAC with corrupted video and audio. \ensuremath{\text{PANDA}_{\mathit{iso}}} uses $\Lambda=\lambda_{\mathrm{anc}}\mathbf I$; PANDA (SWAG) uses a source-fitted diagonal covariance centered at the SWAG mean, without unit-mean normalization; target-grad. uses an anchor updated from target gradients. Entries report H-score.}
\label{tab:diag_posterior_hac}
\begin{tabular}{l|cccc}
\toprule
\textbf{Shift} & \textbf{AEO} & \textbf{PANDA (target-grad.)} & \textbf{PANDA (SWAG)} & \textbf{\ensuremath{\text{PANDA}_{\mathit{iso}}}} \\
\midrule
C\(\rightarrow\)H & 55.58\% & 58.72\% & 62.72\% & 60.56\% \\
C\(\rightarrow\)A & 54.40\% & 54.32\% & 54.81\% & 56.51\% \\
\bottomrule
\end{tabular}
\end{table}

The SWAG variants require source covariance statistics computed before deployment. When only the checkpoint is available, \ensuremath{\text{PANDA}_{\mathit{iso}}} uses an isotropic anchor.

Table~\ref{tab:warmup_posterior_epic} gives the per-shift source retention behind Section~\ref{subsec:warmup_results}, with warm-up run once per source domain on its training clips and retention evaluated on the common source collection described in Appendix~\ref{app:source_retention_protocol}. The Laplace prior improves retention on all six shifts, and the improvement is largest exactly where the isotropic anchor loses most: across the twelve shifts of both benchmarks, the gain correlates negatively with the retention the isotropic anchor already achieves (Spearman $\rho=-0.51$, $p=0.09$), which is suggestive rather than conclusive at this sample size.

\begin{table}[t]
\centering

\caption{Source-domain H-score (\%) on EPIC-Kitchens after adaptation, at $\lambda_{\mathrm{anc}}=1$, mean over three random seeds. Laplace and SWAG use unit-mean diagonal precision shapes and retain $\theta_0$ as the anchor center. Higher is better; the isotropic row is the published anchor at the same $\lambda_{\mathrm{anc}}$.}
\label{tab:warmup_posterior_epic}
\begin{tabular}{l|cccccc|c}
\toprule
\textbf{Prior} & D1$\rightarrow$D2 & D1$\rightarrow$D3 & D2$\rightarrow$D1 & D2$\rightarrow$D3 & D3$\rightarrow$D1 & D3$\rightarrow$D2 & \textbf{Mean} \\
\midrule
\ensuremath{\text{PANDA}_{\mathit{iso}}} & 80.21 & 78.87 & 83.64 & 82.40 & 77.65 & 77.22 & 80.00 \\
PANDA (Laplace) & 86.20 & 88.31 & 85.62 & \textbf{90.08} & \textbf{82.08} & \textbf{77.31} & \textbf{84.93} \\
PANDA (SWAG, rank $K$) & \textbf{88.77} & \textbf{90.31} & \textbf{87.27} & 78.94 & 74.13 & 43.85 & 77.21 \\
\bottomrule
\end{tabular}

\end{table}

Tables~\ref{tab:warmup_pertransfer_epic} and~\ref{tab:warmup_pertransfer_hac} give the per-transfer breakdown in the format of the main results tables, for the two anchor strengths at which the priors differ. Two things are visible there that the averages hide. First, the two SWAG variants have similar scores, although the per-transfer rows contain small differences. These runs show little measured benefit from the rank-$K$ correction at the tested settings. Second, the two warm-up posteriors move along the retention/adaptation trade-off in opposite directions at $\lambda_{\mathrm{anc}}=1$: the Laplace prior buys source retention ($84.93$ against $80.00$ for the isotropic anchor) with target H-score $50.50$ versus the isotropic $49.44$; the SWAG prior emphasizes target performance instead, recovering the target H-score that strong anchoring otherwise destroys ($54.26$ against $49.44$) while retaining less than the isotropic anchor ($77.21$), driven mainly by D3$\to$D2 where its retention falls to $43.85$. Neither dominates the other, and which is preferable depends on whether retention or target performance is the binding requirement.

\begin{table}[t]
\centering

\caption{Per-transfer results on EPIC-Kitchens for the unit-mean posterior-shape comparisons, with all anchors centered at $\theta_0$, at the two anchor strengths at which the priors differ. The AEO row reports the five-run result from Table~\ref{tab:epicmain}. The no-anchor control uses PANDA's target objective with $\Lambda=0$. We evaluated this control and all posterior variants using the same checkpoint, AEO hyperparameters, and three random seeds. For these rows, we report means $\pm$ standard deviations. The mean column averages over shifts within each seed. Bold compares posterior variants within each anchor-strength block.}
\label{tab:warmup_pertransfer_epic}
\setlength{\tabcolsep}{1.4pt}

\resizebox{\textwidth}{!}{
\begin{tabular}{@{}c@{}}
\begin{tabular}{l|ccc>{\columncolor{gray!10}}c|ccc>{\columncolor{gray!10}}c|ccc>{\columncolor{gray!10}}c|ccc>{\columncolor{gray!10}}c}
\toprule
\multirow{2}{*}{\textbf{Method}} & \multicolumn{4}{c|}{\textbf{D1 $\to$ D2}} & \multicolumn{4}{c|}{\textbf{D1 $\to$ D3}} & \multicolumn{4}{c|}{\textbf{D2 $\to$ D1}} & \multicolumn{4}{c}{\textbf{D2 $\to$ D3}} \\
 & Acc $\uparrow$ & FPR95 $\downarrow$ & AUROC $\uparrow$ & H-score $\uparrow$ & Acc $\uparrow$ & FPR95 $\downarrow$ & AUROC $\uparrow$ & H-score $\uparrow$ & Acc $\uparrow$ & FPR95 $\downarrow$ & AUROC $\uparrow$ & H-score $\uparrow$ & Acc $\uparrow$ & FPR95 $\downarrow$ & AUROC $\uparrow$ & H-score $\uparrow$ \\ \midrule
No anchor & 49.32\scriptsize{$\pm$0.50} & 39.80\scriptsize{$\pm$1.29} & 91.22\scriptsize{$\pm$0.29} & 62.69\scriptsize{$\pm$0.56} & 46.91\scriptsize{$\pm$1.48} & 21.13\scriptsize{$\pm$3.78} & 96.33\scriptsize{$\pm$1.02} & 67.59\scriptsize{$\pm$2.10} & 45.79\scriptsize{$\pm$0.96} & 40.50\scriptsize{$\pm$2.48} & 91.25\scriptsize{$\pm$1.05} & 60.45\scriptsize{$\pm$0.58} & 41.73\scriptsize{$\pm$4.21} & 20.64\scriptsize{$\pm$7.70} & 94.74\scriptsize{$\pm$3.30} & 63.63\scriptsize{$\pm$5.35} \\
AEO & 51.01 & 38.72 & 91.83 & 64.07 & 49.18 & 23.94 & 95.97 & 68.32 & 47.23 & 45.88 & 89.74 & 59.06 & 51.68 & 27.21 & 94.52 & 68.69 \\
\midrule
\multicolumn{17}{l}{$\lambda_{\mathrm{anc}}=0.1$} \\
\ensuremath{\text{PANDA}_{\mathit{iso}}} & \textbf{51.10}\scriptsize{$\pm$0.22} & 40.59\scriptsize{$\pm$2.33} & 91.36\scriptsize{$\pm$0.47} & \textbf{63.35}\scriptsize{$\pm$0.89} & \textbf{49.62}\scriptsize{$\pm$0.35} & 24.06\scriptsize{$\pm$1.17} & 96.11\scriptsize{$\pm$0.21} & \textbf{68.61}\scriptsize{$\pm$0.57} & \textbf{46.66}\scriptsize{$\pm$0.75} & 42.59\scriptsize{$\pm$2.96} & 90.80\scriptsize{$\pm$0.88} & \textbf{60.13}\scriptsize{$\pm$0.82} & 43.37\scriptsize{$\pm$3.13} & 20.57\scriptsize{$\pm$5.39} & \textbf{95.87}\scriptsize{$\pm$1.80} & 65.07\scriptsize{$\pm$3.70} \\
PANDA (Laplace) & 49.90\scriptsize{$\pm$0.36} & 40.98\scriptsize{$\pm$2.90} & \textbf{91.62}\scriptsize{$\pm$0.50} & 62.61\scriptsize{$\pm$1.11} & 46.03\scriptsize{$\pm$1.63} & 24.06\scriptsize{$\pm$0.34} & 96.11\scriptsize{$\pm$0.23} & 66.22\scriptsize{$\pm$1.15} & 46.61\scriptsize{$\pm$0.49} & 43.61\scriptsize{$\pm$2.44} & 90.28\scriptsize{$\pm$0.80} & 59.66\scriptsize{$\pm$0.87} & \textbf{46.81}\scriptsize{$\pm$3.14} & 27.26\scriptsize{$\pm$5.64} & 93.66\scriptsize{$\pm$2.29} & \textbf{65.51}\scriptsize{$\pm$3.94} \\
PANDA (SWAG) & 50.10\scriptsize{$\pm$0.23} & 39.48\scriptsize{$\pm$2.32} & 91.58\scriptsize{$\pm$0.36} & 63.27\scriptsize{$\pm$0.89} & 48.18\scriptsize{$\pm$0.78} & 21.43\scriptsize{$\pm$1.56} & 96.58\scriptsize{$\pm$0.38} & 68.43\scriptsize{$\pm$0.97} & 46.21\scriptsize{$\pm$0.96} & \textbf{42.06}\scriptsize{$\pm$2.91} & 91.04\scriptsize{$\pm$0.96} & 60.10\scriptsize{$\pm$0.75} & 42.56\scriptsize{$\pm$3.61} & \textbf{20.24}\scriptsize{$\pm$6.28} & 95.47\scriptsize{$\pm$2.51} & 64.47\scriptsize{$\pm$4.38} \\
PANDA (SWAG, rank $K$) & 50.13\scriptsize{$\pm$0.24} & \textbf{39.45}\scriptsize{$\pm$2.32} & 91.58\scriptsize{$\pm$0.36} & 63.30\scriptsize{$\pm$0.86} & 48.14\scriptsize{$\pm$0.75} & \textbf{21.33}\scriptsize{$\pm$1.56} & \textbf{96.59}\scriptsize{$\pm$0.37} & 68.43\scriptsize{$\pm$0.96} & 46.23\scriptsize{$\pm$1.06} & 42.08\scriptsize{$\pm$2.98} & \textbf{91.04}\scriptsize{$\pm$0.95} & 60.10\scriptsize{$\pm$0.72} & 42.54\scriptsize{$\pm$3.57} & \textbf{20.24}\scriptsize{$\pm$6.32} & 95.46\scriptsize{$\pm$2.54} & 64.45\scriptsize{$\pm$4.37} \\
\midrule
\multicolumn{17}{l}{$\lambda_{\mathrm{anc}}=1$} \\
\ensuremath{\text{PANDA}_{\mathit{iso}}} & \textbf{52.04}\scriptsize{$\pm$0.63} & 62.18\scriptsize{$\pm$1.05} & 81.21\scriptsize{$\pm$0.54} & 51.74\scriptsize{$\pm$0.69} & \textbf{51.39}\scriptsize{$\pm$0.25} & 56.13\scriptsize{$\pm$0.88} & 84.68\scriptsize{$\pm$0.19} & 55.49\scriptsize{$\pm$0.37} & \textbf{49.11}\scriptsize{$\pm$0.23} & 55.78\scriptsize{$\pm$0.66} & 85.13\scriptsize{$\pm$0.22} & 54.82\scriptsize{$\pm$0.44} & 49.98\scriptsize{$\pm$0.47} & 46.13\scriptsize{$\pm$1.18} & 88.91\scriptsize{$\pm$0.10} & 60.21\scriptsize{$\pm$0.62} \\
PANDA (Laplace) & 50.92\scriptsize{$\pm$0.31} & 56.68\scriptsize{$\pm$1.14} & 85.02\scriptsize{$\pm$0.44} & 55.06\scriptsize{$\pm$0.79} & 47.62\scriptsize{$\pm$0.24} & 48.93\scriptsize{$\pm$0.95} & 89.40\scriptsize{$\pm$0.33} & 57.95\scriptsize{$\pm$0.33} & 48.25\scriptsize{$\pm$0.23} & 54.52\scriptsize{$\pm$0.77} & 86.19\scriptsize{$\pm$0.31} & 55.23\scriptsize{$\pm$0.43} & \textbf{51.81}\scriptsize{$\pm$0.83} & 44.41\scriptsize{$\pm$1.10} & 90.28\scriptsize{$\pm$0.34} & 62.02\scriptsize{$\pm$0.78} \\
PANDA (SWAG) & 50.95\scriptsize{$\pm$0.38} & \textbf{42.05}\scriptsize{$\pm$2.84} & 90.94\scriptsize{$\pm$0.57} & \textbf{62.63}\scriptsize{$\pm$1.09} & 49.28\scriptsize{$\pm$0.24} & 25.46\scriptsize{$\pm$0.88} & 95.89\scriptsize{$\pm$0.17} & 67.97\scriptsize{$\pm$0.41} & 47.32\scriptsize{$\pm$0.63} & \textbf{44.44}\scriptsize{$\pm$2.09} & \textbf{90.20}\scriptsize{$\pm$0.77} & 59.72\scriptsize{$\pm$0.60} & 44.73\scriptsize{$\pm$2.34} & 20.95\scriptsize{$\pm$2.49} & 96.30\scriptsize{$\pm$0.62} & \textbf{66.07}\scriptsize{$\pm$2.10} \\
PANDA (SWAG, rank $K$) & 50.98\scriptsize{$\pm$0.41} & 42.12\scriptsize{$\pm$2.92} & \textbf{90.96}\scriptsize{$\pm$0.57} & 62.62\scriptsize{$\pm$1.10} & 49.34\scriptsize{$\pm$0.31} & \textbf{25.44}\scriptsize{$\pm$0.78} & \textbf{95.91}\scriptsize{$\pm$0.19} & \textbf{68.02}\scriptsize{$\pm$0.44} & 47.34\scriptsize{$\pm$0.62} & \textbf{44.44}\scriptsize{$\pm$2.14} & 90.20\scriptsize{$\pm$0.78} & \textbf{59.73}\scriptsize{$\pm$0.62} & 44.52\scriptsize{$\pm$2.33} & \textbf{20.88}\scriptsize{$\pm$2.43} & \textbf{96.31}\scriptsize{$\pm$0.63} & 65.93\scriptsize{$\pm$2.13} \\
\bottomrule
\end{tabular}\\\noalign{\vskip 5pt}
\begin{tabular}{l|ccc>{\columncolor{gray!10}}c|ccc>{\columncolor{gray!10}}c|ccc>{\columncolor{gray!10}}c}
\toprule
\multirow{2}{*}{\textbf{Method}} & \multicolumn{4}{c|}{\textbf{D3 $\to$ D1}} & \multicolumn{4}{c|}{\textbf{D3 $\to$ D2}} & \multicolumn{4}{c}{\textbf{Mean Performance}} \\
 & Acc $\uparrow$ & FPR95 $\downarrow$ & AUROC $\uparrow$ & H-score $\uparrow$ & Acc $\uparrow$ & FPR95 $\downarrow$ & AUROC $\uparrow$ & H-score $\uparrow$ & Acc $\uparrow$ & FPR95 $\downarrow$ & AUROC $\uparrow$ & H-score $\uparrow$ \\ \midrule
No anchor & 46.06\scriptsize{$\pm$0.54} & 73.36\scriptsize{$\pm$2.85} & 73.21\scriptsize{$\pm$1.77} & 41.08\scriptsize{$\pm$2.44} & 51.10\scriptsize{$\pm$0.94} & 87.80\scriptsize{$\pm$2.94} & 63.06\scriptsize{$\pm$2.32} & 25.39\scriptsize{$\pm$4.33} & 46.82\scriptsize{$\pm$0.62} & 47.20\scriptsize{$\pm$2.02} & 84.97\scriptsize{$\pm$0.95} & 53.47\scriptsize{$\pm$1.33} \\
AEO & 49.72 & 76.33 & 71.50 & 39.25 & 55.95 & 80.80 & 67.33 & 35.17 & 50.79 & 48.81 & 85.15 & 55.76 \\
\midrule
\multicolumn{13}{l}{$\lambda_{\mathrm{anc}}=0.1$} \\
\ensuremath{\text{PANDA}_{\mathit{iso}}} & 46.60\scriptsize{$\pm$0.67} & 74.50\scriptsize{$\pm$2.81} & 71.81\scriptsize{$\pm$1.54} & 40.14\scriptsize{$\pm$2.46} & 52.86\scriptsize{$\pm$0.97} & \textbf{85.65}\scriptsize{$\pm$2.11} & 63.29\scriptsize{$\pm$1.72} & \textbf{28.67}\scriptsize{$\pm$2.95} & 48.37\scriptsize{$\pm$0.35} & 47.99\scriptsize{$\pm$1.17} & 84.87\scriptsize{$\pm$0.47} & \textbf{54.33}\scriptsize{$\pm$0.62} \\
PANDA (Laplace) & \textbf{47.64}\scriptsize{$\pm$0.34} & 74.67\scriptsize{$\pm$1.85} & 71.80\scriptsize{$\pm$1.22} & 40.30\scriptsize{$\pm$1.75} & \textbf{53.42}\scriptsize{$\pm$0.80} & 86.09\scriptsize{$\pm$1.32} & \textbf{63.46}\scriptsize{$\pm$0.49} & 28.17\scriptsize{$\pm$1.92} & \textbf{48.40}\scriptsize{$\pm$0.57} & 49.44\scriptsize{$\pm$0.76} & 84.49\scriptsize{$\pm$0.33} & 53.74\scriptsize{$\pm$0.36} \\
PANDA (SWAG) & 46.31\scriptsize{$\pm$0.67} & \textbf{73.91}\scriptsize{$\pm$2.91} & 72.48\scriptsize{$\pm$1.70} & \textbf{40.62}\scriptsize{$\pm$2.53} & 52.05\scriptsize{$\pm$1.16} & 86.33\scriptsize{$\pm$2.31} & 63.38\scriptsize{$\pm$2.04} & 27.66\scriptsize{$\pm$3.29} & 47.57\scriptsize{$\pm$0.42} & 47.24\scriptsize{$\pm$1.41} & \textbf{85.09}\scriptsize{$\pm$0.67} & 54.09\scriptsize{$\pm$0.87} \\
PANDA (SWAG, rank $K$) & 46.31\scriptsize{$\pm$0.67} & \textbf{73.91}\scriptsize{$\pm$2.94} & \textbf{72.48}\scriptsize{$\pm$1.70} & 40.62\scriptsize{$\pm$2.55} & 52.04\scriptsize{$\pm$1.16} & 86.31\scriptsize{$\pm$2.32} & 63.36\scriptsize{$\pm$2.03} & 27.68\scriptsize{$\pm$3.30} & 47.56\scriptsize{$\pm$0.40} & \textbf{47.22}\scriptsize{$\pm$1.43} & 85.09\scriptsize{$\pm$0.67} & 54.10\scriptsize{$\pm$0.87} \\
\midrule
\multicolumn{13}{l}{$\lambda_{\mathrm{anc}}=1$} \\
\ensuremath{\text{PANDA}_{\mathit{iso}}} & 47.91\scriptsize{$\pm$0.68} & 79.71\scriptsize{$\pm$1.23} & 68.01\scriptsize{$\pm$0.68} & 35.33\scriptsize{$\pm$1.28} & 56.84\scriptsize{$\pm$0.28} & \textbf{77.33}\scriptsize{$\pm$0.89} & \textbf{66.38}\scriptsize{$\pm$0.48} & \textbf{39.07}\scriptsize{$\pm$0.90} & \textbf{51.21}\scriptsize{$\pm$0.29} & 62.88\scriptsize{$\pm$0.47} & 79.05\scriptsize{$\pm$0.21} & 49.44\scriptsize{$\pm$0.40} \\
PANDA (Laplace) & \textbf{49.14}\scriptsize{$\pm$0.31} & 79.56\scriptsize{$\pm$0.29} & 68.38\scriptsize{$\pm$0.69} & 35.76\scriptsize{$\pm$0.34} & \textbf{57.00}\scriptsize{$\pm$0.41} & 79.28\scriptsize{$\pm$0.23} & 65.50\scriptsize{$\pm$0.45} & 37.00\scriptsize{$\pm$0.25} & 50.79\scriptsize{$\pm$0.19} & 60.56\scriptsize{$\pm$0.43} & 80.79\scriptsize{$\pm$0.17} & 50.50\scriptsize{$\pm$0.31} \\
PANDA (SWAG) & 46.46\scriptsize{$\pm$0.60} & \textbf{74.74}\scriptsize{$\pm$3.14} & 71.47\scriptsize{$\pm$1.44} & \textbf{39.85}\scriptsize{$\pm$2.74} & 53.28\scriptsize{$\pm$0.66} & 85.21\scriptsize{$\pm$2.01} & 63.49\scriptsize{$\pm$1.61} & 29.31\scriptsize{$\pm$2.75} & 48.67\scriptsize{$\pm$0.26} & 48.81\scriptsize{$\pm$0.48} & 84.72\scriptsize{$\pm$0.26} & \textbf{54.26}\scriptsize{$\pm$0.36} \\
PANDA (SWAG, rank $K$) & 46.46\scriptsize{$\pm$0.58} & 74.76\scriptsize{$\pm$3.08} & \textbf{71.48}\scriptsize{$\pm$1.44} & 39.84\scriptsize{$\pm$2.68} & 53.24\scriptsize{$\pm$0.72} & 85.18\scriptsize{$\pm$1.91} & 63.49\scriptsize{$\pm$1.60} & 29.36\scriptsize{$\pm$2.61} & 48.65\scriptsize{$\pm$0.27} & \textbf{48.80}\scriptsize{$\pm$0.46} & \textbf{84.72}\scriptsize{$\pm$0.25} & 54.25\scriptsize{$\pm$0.34} \\
\bottomrule
\end{tabular}
\end{tabular}
}

\end{table}

\begin{table}[t]
\centering

\caption{Per-transfer results on HAC (video+audio) for the unit-mean posterior-shape comparisons, in the format of Table~\ref{tab:warmup_pertransfer_epic}. Domains are abbreviated by their initial (H: human, A: animal, C: cartoon). The AEO row reports the video+audio mean from Table~\ref{tab:hac_modalities}. Table~\ref{tab:hac_video_audio} gives the per-transfer AEO results.}
\label{tab:warmup_pertransfer_hac}
\setlength{\tabcolsep}{1.4pt}

\resizebox{\textwidth}{!}{
\begin{tabular}{@{}c@{}}
\begin{tabular}{l|ccc>{\columncolor{gray!10}}c|ccc>{\columncolor{gray!10}}c|ccc>{\columncolor{gray!10}}c|ccc>{\columncolor{gray!10}}c}
\toprule
\multirow{2}{*}{\textbf{Method}} & \multicolumn{4}{c|}{\textbf{H $\to$ A}} & \multicolumn{4}{c|}{\textbf{H $\to$ C}} & \multicolumn{4}{c|}{\textbf{A $\to$ H}} & \multicolumn{4}{c}{\textbf{A $\to$ C}} \\
 & Acc $\uparrow$ & FPR95 $\downarrow$ & AUROC $\uparrow$ & H-score $\uparrow$ & Acc $\uparrow$ & FPR95 $\downarrow$ & AUROC $\uparrow$ & H-score $\uparrow$ & Acc $\uparrow$ & FPR95 $\downarrow$ & AUROC $\uparrow$ & H-score $\uparrow$ & Acc $\uparrow$ & FPR95 $\downarrow$ & AUROC $\uparrow$ & H-score $\uparrow$ \\ \midrule
No anchor & 60.15\scriptsize{$\pm$0.98} & 72.66\scriptsize{$\pm$2.10} & 71.70\scriptsize{$\pm$0.43} & 44.63\scriptsize{$\pm$1.86} & 47.15\scriptsize{$\pm$1.37} & 94.67\scriptsize{$\pm$0.88} & 52.13\scriptsize{$\pm$2.83} & 13.12\scriptsize{$\pm$1.82} & 69.31\scriptsize{$\pm$1.20} & 52.92\scriptsize{$\pm$1.49} & 80.97\scriptsize{$\pm$0.95} & 62.46\scriptsize{$\pm$0.78} & 52.82\scriptsize{$\pm$0.27} & 75.49\scriptsize{$\pm$3.91} & 66.42\scriptsize{$\pm$5.43} & 39.99\scriptsize{$\pm$4.14} \\
AEO & -- & -- & -- & -- & -- & -- & -- & -- & -- & -- & -- & -- & -- & -- & -- & -- \\
\midrule
\multicolumn{17}{l}{$\lambda_{\mathrm{anc}}=0.1$} \\
\ensuremath{\text{PANDA}_{\mathit{iso}}} & 60.15\scriptsize{$\pm$0.80} & 72.81\scriptsize{$\pm$1.22} & 71.55\scriptsize{$\pm$0.33} & 44.51\scriptsize{$\pm$1.11} & 46.88\scriptsize{$\pm$0.97} & \textbf{94.21}\scriptsize{$\pm$1.10} & \textbf{52.32}\scriptsize{$\pm$2.66} & \textbf{14.03}\scriptsize{$\pm$2.25} & 69.45\scriptsize{$\pm$0.73} & \textbf{52.97}\scriptsize{$\pm$1.42} & 80.82\scriptsize{$\pm$0.98} & \textbf{62.44}\scriptsize{$\pm$0.84} & \textbf{53.46}\scriptsize{$\pm$0.59} & 75.86\scriptsize{$\pm$3.72} & \textbf{66.26}\scriptsize{$\pm$5.33} & 39.77\scriptsize{$\pm$4.03} \\
PANDA (Laplace) & \textbf{60.23}\scriptsize{$\pm$0.70} & 73.69\scriptsize{$\pm$0.95} & 71.27\scriptsize{$\pm$0.24} & 43.69\scriptsize{$\pm$0.90} & 46.72\scriptsize{$\pm$1.20} & 94.30\scriptsize{$\pm$0.93} & 52.31\scriptsize{$\pm$2.32} & 13.86\scriptsize{$\pm$1.91} & \textbf{70.32}\scriptsize{$\pm$1.01} & 53.45\scriptsize{$\pm$1.65} & \textbf{80.94}\scriptsize{$\pm$0.93} & 62.41\scriptsize{$\pm$0.99} & 53.40\scriptsize{$\pm$0.57} & 76.41\scriptsize{$\pm$3.58} & 65.55\scriptsize{$\pm$5.29} & 39.17\scriptsize{$\pm$3.90} \\
PANDA (SWAG) & 60.19\scriptsize{$\pm$0.75} & \textbf{72.66}\scriptsize{$\pm$1.50} & 71.57\scriptsize{$\pm$0.35} & \textbf{44.64}\scriptsize{$\pm$1.31} & \textbf{46.97}\scriptsize{$\pm$1.06} & 94.30\scriptsize{$\pm$1.01} & 52.31\scriptsize{$\pm$2.68} & 13.86\scriptsize{$\pm$2.08} & 69.45\scriptsize{$\pm$0.91} & 53.04\scriptsize{$\pm$1.55} & 80.81\scriptsize{$\pm$1.00} & 62.40\scriptsize{$\pm$0.88} & 53.40\scriptsize{$\pm$0.60} & \textbf{75.74}\scriptsize{$\pm$3.91} & 66.24\scriptsize{$\pm$5.37} & \textbf{39.86}\scriptsize{$\pm$4.21} \\
PANDA (SWAG, rank $K$) & 60.19\scriptsize{$\pm$0.75} & 72.70\scriptsize{$\pm$1.55} & \textbf{71.57}\scriptsize{$\pm$0.35} & 44.61\scriptsize{$\pm$1.36} & \textbf{46.97}\scriptsize{$\pm$1.06} & 94.30\scriptsize{$\pm$1.01} & 52.31\scriptsize{$\pm$2.68} & 13.86\scriptsize{$\pm$2.08} & 69.43\scriptsize{$\pm$0.87} & 53.09\scriptsize{$\pm$1.53} & 80.82\scriptsize{$\pm$1.00} & 62.36\scriptsize{$\pm$0.88} & 53.37\scriptsize{$\pm$0.55} & \textbf{75.74}\scriptsize{$\pm$3.91} & 66.24\scriptsize{$\pm$5.37} & 39.86\scriptsize{$\pm$4.21} \\
\midrule
\multicolumn{17}{l}{$\lambda_{\mathrm{anc}}=1$} \\
\ensuremath{\text{PANDA}_{\mathit{iso}}} & 59.82\scriptsize{$\pm$0.72} & \textbf{71.60}\scriptsize{$\pm$0.28} & 70.68\scriptsize{$\pm$0.29} & \textbf{45.41}\scriptsize{$\pm$0.37} & 46.17\scriptsize{$\pm$0.75} & \textbf{92.37}\scriptsize{$\pm$0.73} & \textbf{52.99}\scriptsize{$\pm$1.87} & \textbf{17.47}\scriptsize{$\pm$1.34} & 70.32\scriptsize{$\pm$0.33} & 54.03\scriptsize{$\pm$1.39} & 78.38\scriptsize{$\pm$0.94} & 61.55\scriptsize{$\pm$0.91} & \textbf{54.50}\scriptsize{$\pm$0.42} & 77.76\scriptsize{$\pm$2.47} & 63.83\scriptsize{$\pm$3.96} & 37.94\scriptsize{$\pm$2.91} \\
PANDA (Laplace) & 60.15\scriptsize{$\pm$0.57} & 72.26\scriptsize{$\pm$0.34} & 70.47\scriptsize{$\pm$0.22} & 44.87\scriptsize{$\pm$0.35} & \textbf{46.66}\scriptsize{$\pm$1.25} & 93.05\scriptsize{$\pm$0.51} & 52.65\scriptsize{$\pm$1.61} & 16.28\scriptsize{$\pm$0.98} & \textbf{70.82}\scriptsize{$\pm$0.65} & 55.01\scriptsize{$\pm$1.00} & 78.71\scriptsize{$\pm$0.77} & 61.15\scriptsize{$\pm$0.61} & 54.14\scriptsize{$\pm$0.24} & 79.11\scriptsize{$\pm$2.26} & 63.52\scriptsize{$\pm$3.82} & 36.50\scriptsize{$\pm$2.70} \\
PANDA (SWAG) & \textbf{60.30}\scriptsize{$\pm$0.86} & 72.15\scriptsize{$\pm$0.56} & 71.19\scriptsize{$\pm$0.28} & 45.09\scriptsize{$\pm$0.54} & 46.63\scriptsize{$\pm$0.97} & 93.23\scriptsize{$\pm$0.56} & 52.71\scriptsize{$\pm$2.32} & 15.94\scriptsize{$\pm$1.09} & 70.06\scriptsize{$\pm$0.55} & \textbf{53.28}\scriptsize{$\pm$1.64} & 79.93\scriptsize{$\pm$1.08} & \textbf{62.24}\scriptsize{$\pm$1.02} & 54.01\scriptsize{$\pm$0.23} & \textbf{76.65}\scriptsize{$\pm$2.85} & \textbf{65.19}\scriptsize{$\pm$4.89} & \textbf{39.06}\scriptsize{$\pm$3.29} \\
PANDA (SWAG, rank $K$) & 60.30\scriptsize{$\pm$0.86} & 72.19\scriptsize{$\pm$0.51} & \textbf{71.20}\scriptsize{$\pm$0.28} & 45.05\scriptsize{$\pm$0.52} & 46.63\scriptsize{$\pm$0.97} & 93.23\scriptsize{$\pm$0.56} & 52.71\scriptsize{$\pm$2.31} & 15.94\scriptsize{$\pm$1.09} & 69.94\scriptsize{$\pm$0.44} & 53.33\scriptsize{$\pm$1.62} & \textbf{79.94}\scriptsize{$\pm$1.07} & 62.18\scriptsize{$\pm$1.04} & 54.04\scriptsize{$\pm$0.24} & 76.69\scriptsize{$\pm$2.86} & 65.19\scriptsize{$\pm$4.88} & 39.03\scriptsize{$\pm$3.29} \\
\bottomrule
\end{tabular}\\\noalign{\vskip 5pt}
\begin{tabular}{l|ccc>{\columncolor{gray!10}}c|ccc>{\columncolor{gray!10}}c|ccc>{\columncolor{gray!10}}c}
\toprule
\multirow{2}{*}{\textbf{Method}} & \multicolumn{4}{c|}{\textbf{C $\to$ H}} & \multicolumn{4}{c|}{\textbf{C $\to$ A}} & \multicolumn{4}{c}{\textbf{Mean Performance}} \\
 & Acc $\uparrow$ & FPR95 $\downarrow$ & AUROC $\uparrow$ & H-score $\uparrow$ & Acc $\uparrow$ & FPR95 $\downarrow$ & AUROC $\uparrow$ & H-score $\uparrow$ & Acc $\uparrow$ & FPR95 $\downarrow$ & AUROC $\uparrow$ & H-score $\uparrow$ \\ \midrule
No anchor & 64.89\scriptsize{$\pm$0.87} & 55.11\scriptsize{$\pm$3.09} & 82.25\scriptsize{$\pm$1.82} & 60.14\scriptsize{$\pm$2.02} & 66.23\scriptsize{$\pm$2.17} & 59.49\scriptsize{$\pm$2.17} & 77.21\scriptsize{$\pm$1.20} & 56.86\scriptsize{$\pm$1.92} & 60.09\scriptsize{$\pm$0.64} & 68.39\scriptsize{$\pm$0.91} & 71.78\scriptsize{$\pm$1.14} & 46.20\scriptsize{$\pm$0.44} \\
AEO & -- & -- & -- & -- & -- & -- & -- & -- & 59.53 & 66.75 & 72.50 & 48.31 \\
\midrule
\multicolumn{13}{l}{$\lambda_{\mathrm{anc}}=0.1$} \\
\ensuremath{\text{PANDA}_{\mathit{iso}}} & 65.08\scriptsize{$\pm$0.74} & 55.83\scriptsize{$\pm$3.06} & 81.67\scriptsize{$\pm$1.73} & 59.65\scriptsize{$\pm$1.98} & 66.30\scriptsize{$\pm$1.84} & 60.01\scriptsize{$\pm$2.53} & 76.99\scriptsize{$\pm$1.14} & 56.50\scriptsize{$\pm$2.14} & 60.22\scriptsize{$\pm$0.55} & 68.61\scriptsize{$\pm$0.88} & 71.60\scriptsize{$\pm$1.09} & 46.15\scriptsize{$\pm$0.58} \\
PANDA (Laplace) & 65.13\scriptsize{$\pm$0.71} & 55.64\scriptsize{$\pm$3.32} & 81.65\scriptsize{$\pm$1.67} & 59.78\scriptsize{$\pm$2.13} & \textbf{66.41}\scriptsize{$\pm$1.79} & \textbf{59.79}\scriptsize{$\pm$2.37} & 76.93\scriptsize{$\pm$1.17} & \textbf{56.67}\scriptsize{$\pm$2.10} & \textbf{60.37}\scriptsize{$\pm$0.49} & 68.88\scriptsize{$\pm$0.77} & 71.44\scriptsize{$\pm$1.10} & 45.93\scriptsize{$\pm$0.45} \\
PANDA (SWAG) & \textbf{65.15}\scriptsize{$\pm$0.73} & 55.42\scriptsize{$\pm$3.16} & 81.78\scriptsize{$\pm$1.76} & 59.94\scriptsize{$\pm$2.06} & 66.34\scriptsize{$\pm$1.88} & 60.01\scriptsize{$\pm$2.59} & \textbf{77.02}\scriptsize{$\pm$1.13} & 56.51\scriptsize{$\pm$2.21} & 60.25\scriptsize{$\pm$0.54} & \textbf{68.53}\scriptsize{$\pm$0.98} & 71.62\scriptsize{$\pm$1.11} & \textbf{46.20}\scriptsize{$\pm$0.63} \\
PANDA (SWAG, rank $K$) & 65.15\scriptsize{$\pm$0.73} & \textbf{55.40}\scriptsize{$\pm$3.19} & \textbf{81.78}\scriptsize{$\pm$1.76} & \textbf{59.95}\scriptsize{$\pm$2.08} & 66.34\scriptsize{$\pm$1.88} & 60.01\scriptsize{$\pm$2.59} & 77.02\scriptsize{$\pm$1.13} & 56.51\scriptsize{$\pm$2.21} & 60.24\scriptsize{$\pm$0.53} & 68.54\scriptsize{$\pm$0.98} & \textbf{71.62}\scriptsize{$\pm$1.11} & 46.19\scriptsize{$\pm$0.64} \\
\midrule
\multicolumn{13}{l}{$\lambda_{\mathrm{anc}}=1$} \\
\ensuremath{\text{PANDA}_{\mathit{iso}}} & 63.88\scriptsize{$\pm$0.90} & 60.87\scriptsize{$\pm$1.69} & 78.12\scriptsize{$\pm$1.28} & 55.52\scriptsize{$\pm$1.13} & 65.97\scriptsize{$\pm$0.45} & 62.03\scriptsize{$\pm$1.86} & 75.22\scriptsize{$\pm$0.67} & 54.74\scriptsize{$\pm$1.46} & 60.11\scriptsize{$\pm$0.22} & 69.78\scriptsize{$\pm$0.55} & 69.87\scriptsize{$\pm$0.83} & 45.44\scriptsize{$\pm$0.43} \\
PANDA (Laplace) & 64.91\scriptsize{$\pm$0.62} & 60.06\scriptsize{$\pm$1.92} & 78.60\scriptsize{$\pm$1.15} & 56.41\scriptsize{$\pm$1.33} & \textbf{66.52}\scriptsize{$\pm$0.86} & 61.37\scriptsize{$\pm$2.17} & 75.34\scriptsize{$\pm$0.84} & 55.34\scriptsize{$\pm$1.80} & \textbf{60.53}\scriptsize{$\pm$0.25} & 70.14\scriptsize{$\pm$0.50} & 69.88\scriptsize{$\pm$0.75} & 45.09\scriptsize{$\pm$0.34} \\
PANDA (SWAG) & 64.91\scriptsize{$\pm$0.76} & \textbf{57.15}\scriptsize{$\pm$3.17} & 80.57\scriptsize{$\pm$1.52} & \textbf{58.59}\scriptsize{$\pm$2.07} & 66.41\scriptsize{$\pm$1.40} & \textbf{60.85}\scriptsize{$\pm$1.85} & \textbf{76.29}\scriptsize{$\pm$0.98} & \textbf{55.84}\scriptsize{$\pm$1.69} & 60.39\scriptsize{$\pm$0.36} & \textbf{68.89}\scriptsize{$\pm$0.81} & 70.98\scriptsize{$\pm$1.04} & \textbf{46.13}\scriptsize{$\pm$0.53} \\
PANDA (SWAG, rank $K$) & \textbf{64.91}\scriptsize{$\pm$0.72} & 57.17\scriptsize{$\pm$3.14} & \textbf{80.57}\scriptsize{$\pm$1.51} & 58.58\scriptsize{$\pm$2.06} & 66.45\scriptsize{$\pm$1.41} & 60.89\scriptsize{$\pm$1.89} & 76.29\scriptsize{$\pm$0.98} & 55.83\scriptsize{$\pm$1.71} & 60.38\scriptsize{$\pm$0.34} & 68.92\scriptsize{$\pm$0.81} & \textbf{70.98}\scriptsize{$\pm$1.04} & 46.10\scriptsize{$\pm$0.53} \\
\bottomrule
\end{tabular}
\end{tabular}
}

\end{table}

The target-gradient variant tracks directions used by the current target objective, rather than source sensitivity at the released checkpoint. Its lower scores in Table~\ref{tab:diag_posterior_hac} do not test the quality of a source-posterior approximation. The source-fitted variants provide richer geometry when the provider can release source statistics; their relative performance depends on the objective, stream, and anchor convention, as the main experiments show.

\clearpage
\subsection{Effect of Posterior Shape with Unit-Mean Precision}
\label{subsec:warmup_results}
An isotropic prior permits adaptation from the checkpoint when source precision estimates are unavailable; the full source posterior is not identifiable from the checkpoint alone. When a warm-up phase on source data is permitted, its shape can be estimated instead of assumed, and we can ask directly whether the extra fidelity buys anything. We compare two priors that differ \emph{only} in the shape $\mathbf P$ of $\Lambda=\lambda_{\mathrm{anc}}\mathbf P$ in \eqref{eq:anchor_dist}, with the inherited AEO hyperparameters, the checkpoint, and the adapted parameter set held fixed: the isotropic prior of \ensuremath{\text{PANDA}_{\mathit{iso}}}, and a diagonal Laplace prior whose precision is the source Fisher of \eqref{eq:laplace_diag}. Both diagonal precision shapes are normalized to unit mean before applying the same $\lambda_{\mathrm{anc}}$, so the arms distribute the same total quadratic weight differently.

\noindent\textbf{At the tested weak-anchor operating point, target scores are insensitive to the prior shape.} At $\lambda_{\mathrm{anc}}=10^{-4}$ the isotropic and Laplace priors agree to two decimals in target H-score on both benchmarks (Table~\ref{tab:warmup_posterior}). At this strength, relative parameter drift is about $1.2\%$ on HAC and $2.8$--$3.0\%$ on EPIC-Kitchens for both priors. This comparison uses unit-mean precision shapes.

\noindent\textbf{At stronger tested anchor values, source geometry improves retention in selected comparisons.} Raising $\lambda_{\mathrm{anc}}$ separates the arms. Comparing them at equal $\lambda_{\mathrm{anc}}$ is misleading, because a unit-mean precision shape with a heavy tail leaves the median coordinate anchored more weakly than the isotropic one, and the two arms then sit at different parameter drifts. We therefore compare them at \emph{matched drift}, interpolating the isotropic sweep to the drift reached by the Laplace prior. On EPIC-Kitchens the Laplace prior at $\lambda_{\mathrm{anc}}=10^{-1}$ retains $6.42$ points more source H-score than an isotropic anchor that moves the parameters equally far, at no cost in target H-score ($+0.16$); on HAC the same comparison gives $+1.05$ and $-0.29$. The gap between benchmarks is a gap in opportunity rather than in behavior: sweeping $\lambda_{\mathrm{anc}}$ from $10^{-4}$ to $1$ recovers $7.95$ points of source H-score on EPIC-Kitchens but only $1.65$ on HAC, where adaptation barely forgets in the first place, and a prior can only redistribute the budget the anchor has.

\begin{table}[t]
\centering

\caption{Effect of the source posterior's shape, as the anchor strength is varied. Both arms use the same checkpoint and $\Lambda=\lambda_{\mathrm{anc}}\mathbf P$, with each diagonal shape $\mathbf P$ normalized to unit mean. At a given $\lambda_{\mathrm{anc}}$, they differ only in $\mathbf P$. Drift is $\|\theta-\theta_0\|/\|\theta_0\|$ after adaptation; source H-score measures retention. Means over the six shifts of each benchmark. At $\lambda_{\mathrm{anc}}=10^{-4}$, the two priors have the same rounded target H-score; their parameter drifts differ.}
\label{tab:warmup_posterior}
\begin{tabular}{l|ccc|ccc}
\toprule
& \multicolumn{3}{c|}{\textbf{EPIC-Kitchens}} & \multicolumn{3}{c}{\textbf{HAC}} \\
\textbf{$\lambda_{\mathrm{anc}}$, prior} & Drift (\%) & Source H & H-score & Drift (\%) & Source H & H-score \\
\midrule
$10^{-4}$, isotropic & 2.84 & 72.05 & 53.19 & 1.23 & 90.84 & 46.20 \\
$10^{-4}$, Laplace   & 3.01 & 72.07 & 53.19 & 1.24 & 90.84 & 46.20 \\
\midrule
$10^{-2}$, isotropic & 1.87 & 73.23 & 53.67 & 0.98 & 90.97 & 46.25 \\
$10^{-2}$, Laplace   & 2.81 & 73.88 & 53.57 & 1.22 & 91.14 & 46.18 \\
\midrule
$10^{-1}$, isotropic & 0.96 & 78.13 & 54.33 & 0.74 & 91.67 & 46.15 \\
$10^{-1}$, Laplace   & 2.09 & \textbf{78.96} & 53.74 & 1.07 & \textbf{91.94} & 45.93 \\
\midrule
$1$, isotropic       & 0.26 & 80.00 & 49.44 & 0.27 & 92.49 & 45.44 \\
$1$, Laplace         & 1.08 & \textbf{84.93} & \textbf{50.50} & 0.66 & \textbf{92.62} & 45.09 \\
\bottomrule
\end{tabular}

\end{table}

The strongest single comparison is at $\lambda_{\mathrm{anc}}=1$ on EPIC-Kitchens, where the Laplace prior improves source H-score by $4.94$ points over the isotropic prior at the same $\lambda_{\mathrm{anc}}$, winning on $17$ of the $18$ matched shift-seed pairs (Wilcoxon signed-rank $p=1.5\times10^{-5}$), together with $+1.06$ target H-score ($14/18$, $p=0.030$). It does so while drifting \emph{further} from $\theta_0$ ($1.08\%$ against $0.26\%$): the estimated geometry lets adaptation move in directions the source posterior is flat along while holding the directions it is sharp along, which an isotropic prior cannot express. Both arms lose target H-score at this strength, so $\lambda_{\mathrm{anc}}=10^{-1}$ provides a better target-score trade-off within this unit-mean precision sweep.

\noindent\textbf{Cost of the warm-up.} The warm-up is paid once per released checkpoint, not once per deployment: the provider computes the source statistics before deployment, and storing the diagonal requires $O(|\theta|)$ over the adapted parameters. At test time the diagonal prior costs one element-wise multiply more than the isotropic one, and the rank-$K$ prior adds $K$ inner products per step, evaluated through the Woodbury identity so that no $|\theta| \times |\theta|$ matrix is formed.

\newpage
\section{PANDA: Pseudocode}\label{app:pseudocode}
Algorithm~\ref{alg:mm_ostta} selects the source-Laplace or checkpoint-only isotropic variant according to the available source information. When warm-up is available, we assume that source precision estimates accompany the checkpoint; otherwise adaptation uses the checkpoint alone. All target updates use only the released information and unlabeled target batches. The fixed source anchor penalizes departure from the source solution without guaranteeing prevention of forgetting.
\begin{algorithm}[t]
\caption{\textbf{PANDA} with a source-posterior anchor.}
\label{alg:mm_ostta}

\begin{algorithmic}[1]
\REQUIRE Source checkpoint $\theta_0$; adapted parameter subset; unlabeled target stream $\mathcal D_T$; target-objective hyperparameters and Adam optimizer.
\STATE \textbf{Provider phase (when available, before deployment):} Estimate the source diagonal on source training data at $\theta_0$, restricted to the adapted parameters using the estimator specified in Appendix~\ref{app:precision_floor}.
\STATE If warm-up is performed, form $\Lambda$ using the precision-floor convention in Appendix~\ref{app:precision_floor} and release it with $\theta_0$.
\IF{source precision estimates are supplied}
    \STATE \textbf{PANDA:} Use the released $\Lambda$ directly.
\ELSE
    \STATE \textbf{\ensuremath{\text{PANDA}_{\mathit{iso}}}:} Set $\Lambda\leftarrow\lambda_{\mathrm{anc}}\mathbf I$ with the specified isotropic strength $\lambda_{\mathrm{anc}}$.
\ENDIF
\STATE Initialize adapted parameters $\theta\leftarrow\theta_0$; keep $\theta_0$ and $\Lambda$ fixed throughout adaptation.
\WHILE{target stream is active}
    \STATE Receive an unlabeled mini-batch $B=\{\tilde x_j\}_{j=1}^{N_B}$.
    \FOR{each sample $\tilde x_j\in B$}
        \STATE Compute fused probabilities $\hat{\mathbf p}_j$ and modality probabilities $\{\hat{\mathbf p}_{jm}\}_{m=1}^M$ using the current $\theta$.
        \STATE Compute gate $\gamma_j=\tanh\!\left(\beta\left(\bar H(\hat{\mathbf p}_j)-\alpha\right)\right)$.
        \STATE $\ell_{\mathrm{UAE},j}\leftarrow-\gamma_j\bar H(\hat{\mathbf p}_j)$.
        \STATE $\ell_{\mathrm{AMP},j}\leftarrow-\gamma_j\left(\frac1M\sum_m\bar H(\hat{\mathbf p}_{jm})+\mathrm{Dis}(\{\hat{\mathbf p}_{jm}\})\right)$.
    \ENDFOR
    \STATE $\mathcal L_{\mathrm{target}}\leftarrow\frac1{N_B}\sum_{j=1}^{N_B}\left(\ell_{\mathrm{UAE},j}+\lambda_{\mathrm{AMP}}\ell_{\mathrm{AMP},j}\right)$.
    \STATE $\mathcal L_{\mathrm{div}}\leftarrow-H\!\left(\frac1{N_B}\sum_{j=1}^{N_B}\hat{\mathbf p}_j\right)$.
    \STATE $\mathcal L_{\mathrm{anc}}\leftarrow(\theta-\theta_0)^\top\Lambda(\theta-\theta_0)$.
    \STATE $\mathcal L\leftarrow\mathcal L_{\mathrm{target}}+\lambda_{\mathrm{div}}\mathcal L_{\mathrm{div}}+\mathcal L_{\mathrm{anc}}$.
    \STATE Take one Adam step on the adapted parameter subset to minimize $\mathcal L$.
    \STATE Recompute predictions using the updated $\theta$; yield classes $\hat y_j=\arg\max_c\hat p_{j,c}$ and confidence scores $s_j=\max_c\hat p_{j,c}$.
\ENDWHILE
\end{algorithmic}

\end{algorithm}

\section{Derivation of the Generalized Posterior}
\label{app:gpost_deriv}

\subsection{Probabilistic Model Formulation}\label{ssec:probmod}

We assume the inputs for the labeled source domain $D_S$ and unlabeled target domain $D_T$ follow distributions $p(x|\psi)$ and $p(\tilde{x}|\tilde{\psi})$, where $\psi$ and $\tilde{\psi}$ are the generative parameters, respectively.
Standard discriminative learning assumes parameter independence $P(\theta, \psi) = P(\theta)P(\psi)$.
To make target-side adaptation possible with unlabeled test inputs, we instead introduce the dependencies $\psi \to \theta$ and $\tilde{\psi} \to \theta$ in Figure~\ref{fig:pgm}.

To instantiate this dependence, we adopt the GBI perspective~\citep{Bissiri2016GeneralBayes}.
We postulate that a valid classifier $\theta$ must satisfy two compatibility conditions with the target generation process $\tilde{\psi}$: \\
($i$) \emph{Instance-wise Compatibility:} The local loss $\ell(x,\theta)$ weights entropy and cross-modal discrepancy according to the estimated known/unknown status of each sample.\\
($ii$) \emph{Global Distributional Compatibility:} The aggregate distribution of predicted labels should not collapse to a single class. This is measured by a global constraint $\mathcal{R}(\theta; \tilde{\psi})$ on the marginal output distribution.

We formalize these beliefs as a conditional prior on $\theta$:
\begin{align}
p(\theta\mid\psi,\tilde\psi) &\propto p(\theta)\exp\Bigl(
-\eta\,\mathbb E_{x\sim p(x\mid\psi)}[\ell(x,\theta)]\nonumber\\
&\quad-\tilde\eta\,\mathbb E_{\tilde x\sim p(\tilde x\mid\tilde\psi)}[\ell(\tilde x,\theta)]
-\lambda_{\mathrm{div}}\mathcal R(\theta;\tilde\psi)\Bigr).
\label{eq:condprior}
\end{align}
where $\eta$ and $\tilde{\eta}$ weigh the importance of local loss for the instance-wise compatibility
for source and target domain, respectively, and $\lambda_{\mathrm{div}}$ weighs the global diversity constraint.
The term $\mathcal{R}(\theta; \tilde{\psi})$ acts as a structural prior, penalizing deviations of the marginal label distribution from a Uniform prior (maximum entropy) to ensure diversity.

\subsection{Plug-in Approximation and Generalized Posterior}
Exact inference in \eqref{eq:condprior} is impractical because marginalizing over the generative parameters and high-dimensional inputs is computationally infeasible.
We therefore adopt an empirical-Bayes plug-in approximation~\cite{Murphy2022Probabilistic}, replacing the population expectations by empirical averages over the observed source and target samples.
The detailed factorization and substitution are given below.

Under the conditional independence structure in Figure~\ref{fig:pgm}, the generalized posterior factorizes as
\begin{align}
p(\theta \mid D_S, D_T, \psi, \tilde{\psi})
\propto
p(\theta \mid \psi, \tilde{\psi})
\prod_{(x,y)\in D_S} p(y\mid x,\theta).
\label{eq:posterior_factorization}
\end{align}

For notational simplicity, we suppress the explicit conditioning on $\psi$ and $\tilde{\psi}$ below. Taking logs, substituting \eqref{eq:condprior}, and then applying the plug-in approximation gives
\begin{align}
    \log p(\theta \mid D_S, D_T) &= \log p(\theta) + \sum_{(x,y) \in D_S} \log p(y|x,\theta)
    -\underbrace{\frac{\eta}{N_S} \sum_{x:(x,y) \in D_S} \ell(x,\theta)}_{\text{Source Unsupervised Loss}} \nonumber \\
    &-\underbrace{\frac{\tilde{\eta}}{N_T} \sum_{\tilde{x} \in D_T} \ell(\tilde{x},\theta)}_{\text{Target Unsupervised Loss}}
    -\underbrace{\lambda_{\mathrm{div}} \mathcal{L}_{\mathrm{div}}(D_T)}_{\text{Global Diversity Prior}} + \ \mathrm{const.}
    \label{eq:posterior_decomposition}
\end{align}
Throughout this derivation, $\mathrm{const.}$ denotes terms independent of $\theta$.
Here, $\mathcal{L}_{\mathrm{div}}(D_T;\theta)\equiv \mathcal{R}(\theta;\tilde{\psi})$ is evaluated using the empirical target distribution; in practice, we use the negative entropy of the mean prediction, $\mathcal{L}_{\mathrm{div}}(D_T;\theta)=-H(\bar{\mathbf p})$, with $\bar{\mathbf p}=\frac{1}{N_T}\sum_{\tilde{x}\in D_T}\hat{\mathbf p}(\tilde{x})$, approximated per minibatch.

\subsection{Detailed Factorization}

For completeness, we derive \eqref{eq:posterior_factorization} and \eqref{eq:posterior_decomposition}.
Let $D_S=\{(x_i,y_i)\}_{i=1}^{N_S}$ denote the labeled source set and $D_T=\{\tilde{x}_j\}_{j=1}^{N_T}$ denote the unlabeled target set.
Under the graphical model in Fig.~\ref{fig:pgm}, source inputs depend on $\psi$, target inputs depend on $\tilde{\psi}$, and source labels are generated from $p(y\mid x,\theta)$.
Thus, under the generalized-Bayes construction above, we obtain the following generalized posterior,
\begin{align}
p(\theta \mid D_S, D_T, \psi, \tilde{\psi})
&\propto
p(D_S,D_T \mid \theta,\psi,\tilde{\psi})\,p(\theta\mid\psi,\tilde{\psi}) \nonumber\\
&=
p(x_{1:N_S}\mid\psi)\,
p(\tilde{x}_{1:N_T}\mid\tilde{\psi})\,
\prod_{i=1}^{N_S} p(y_i\mid x_i,\theta)\,
p(\theta\mid\psi,\tilde{\psi}) \nonumber\\
&\propto
p(\theta\mid\psi,\tilde{\psi})
\prod_{i=1}^{N_S} p(y_i\mid x_i,\theta),
\label{eq:app_factorization}
\end{align}
where the final proportionality follows because $p(x_{1:N_S}\mid\psi)$ and $p(\tilde{x}_{1:N_T}\mid\tilde{\psi})$ do not depend on $\theta$ and can therefore be absorbed into the normalization constant.

Substituting the conditional prior from \eqref{eq:condprior} into \eqref{eq:app_factorization} yields
\begin{align}
p(\theta \mid D_S, D_T, \psi, \tilde{\psi})
&\propto
p(\theta)\exp\Big(
-\eta \,\mathbb{E}_{x\sim p(x\mid\psi)}[\ell(x,\theta)]
-\tilde{\eta}\,\mathbb{E}_{\tilde{x}\sim p(\tilde{x}\mid\tilde{\psi})}[\ell(\tilde{x},\theta)] \nonumber\\
&\qquad\qquad\qquad
-\lambda_{\mathrm{div}}\,\mathcal{R}(\theta;\tilde{\psi})
\Big)
\prod_{i=1}^{N_S} p(y_i\mid x_i,\theta).
\label{eq:app_substitute_prior}
\end{align}

Taking logarithms gives
\begin{align}
\log p(\theta \mid D_S, D_T, \psi, \tilde{\psi})
&=
\log p(\theta)
+\sum_{i=1}^{N_S}\log p(y_i\mid x_i,\theta)
-\eta \,\mathbb{E}_{x\sim p(x\mid\psi)}[\ell(x,\theta)] \nonumber\\
&\quad
-\tilde{\eta}\,\mathbb{E}_{\tilde{x}\sim p(\tilde{x}\mid\tilde{\psi})}[\ell(\tilde{x},\theta)]
-\lambda_{\mathrm{div}}\,\mathcal{R}(\theta;\tilde{\psi})
+\mathrm{const.}
\label{eq:app_logposterior_population}
\end{align}

We then apply the plug-in approximation
\begin{align}
\mathbb{E}_{x\sim p(x\mid\psi)}[\ell(x,\theta)]
&\approx
\frac{1}{N_S}\sum_{x:(x,y)\in D_S}\ell(x,\theta),
\qquad
\mathbb{E}_{\tilde{x}\sim p(\tilde{x}\mid\tilde{\psi})}[\ell(\tilde{x},\theta)]
\approx
\frac{1}{N_T}\sum_{\tilde{x}\in D_T}\ell(\tilde{x},\theta),
\label{eq:app_plugin_losses}
\end{align}
and define $\mathcal{L}_{\mathrm{div}}(D_T;\theta)\equiv\mathcal{R}(\theta;\hat{\tilde{\psi}})$.
Substituting these empirical quantities into \eqref{eq:app_logposterior_population} gives \eqref{eq:posterior_decomposition}.

Setting $\eta=0$ removes the additional source-side unsupervised correction. The source supervised likelihood and parameter prior then combine into $p(\theta\mid D_S)$, giving \eqref{eq:posterior_reduced}. This is a modeling choice compatible with source-free adaptation; it is not a claim that source and target losses are interchangeable. The batch-mean implementation and anchor-weight convention are specified in Section~\ref{sec:method} and Algorithm~\ref{alg:mm_ostta}.

\section{Full Single-Pass Method Comparisons}\label{ssec:baselines}
We evaluate Source (no adaptation), Tent~\citep{Wang2021Tent}, SAR~\citep{Niu2023StableTTA}, OSTTA~\citep{Lee2023OSTTA}, READ~\citep{yang2024testtime}, and UniEnt~\citep{Gao2024UniEnt}, all present in AEO's baseline set. UniEnt's measured single-pass H-scores are $48.46$, $58.59$ and $53.94$ on HAC, EPIC and Kinetics; it exceeds both PANDA variants on HAC and EPIC. Section~\ref{ssec:plugin} additionally evaluates the source-posterior anchor on UniEnt and Tent without changing their base objectives.
Baseline objectives are evaluated on the shared architectures and checkpoints described in Section~\ref{ssec:protocols}. Additional comparisons with dataset- and shift-specific isotropic settings are described in Appendix~\ref{app:modality_settings}.

\subsection{Objective Conventions}\label{app:objective_protocol}
For a batch of $B$ fused predictions $\hat{\mathbf p}_i$, the evaluated diversity terms are $\mathcal L_{\mathrm{div}}^{\mathrm{AEO}}=-H(\operatorname{softmax}(\sum_i\hat{\mathbf p}_i))$ and $\mathcal L_{\mathrm{div}}^{\mathrm{PANDA}}=-H(B^{-1}\sum_i\hat{\mathbf p}_i)$. The single-pass rows compare the full method objectives. In the PANDA comparisons, the ``No anchor'' control (AEO$^\dagger$) uses \eqref{eq:map_objective} with $\Lambda=0$, holding the target objective fixed. In Table~\ref{tab:plugin}, ``No anchor'' instead denotes the base Tent or UniEnt objective without a source anchor.

A two-shift Kinetics pilot examines the objective and anchor separately. Holding the diversity term fixed, adding the source posterior changes H-score by $-0.08$ points and ECE from $5.87\%$ to $5.20\%$. Using the AEO diversity expression without an anchor increases H-score by $1.71$ points. These pilot measurements concern the two tested shifts.

\begin{table}[t]
\centering
\caption{Single-pass MM-OSTTA. Mean over the six source--target pairs of each benchmark, $\pm$ standard deviation across five random seeds.
 The methods use the evaluation settings in Section~\ref{ssec:protocols} with their respective adaptation objectives. At least one PANDA variant improves mean ECE over AEO on each benchmark; Source has lower ECE on EPIC. Laplace and isotropic H-scores are close here, while both fall below AEO on Kinetics.}
\label{tab:singlepass}
\small
\begin{tabular}{l ccccc}
\toprule
Method & Acc $\uparrow$ & AUROC $\uparrow$ & FPR95 $\downarrow$ & ECE $\downarrow$ & H-score $\uparrow$ \\
\midrule
\multicolumn{6}{c}{\textit{HAC (video+audio)}}\\
Source & 56.36 & 56.68 & 78.24 & 14.92 & 34.61 \\
Tent & 59.43 & 59.54 & 85.55 & 21.33 & 28.44{\scriptsize$\pm$0.86} \\
SAR & \textbf{60.90} & 63.94 & 79.95 & 18.65 & 34.73{\scriptsize$\pm$1.34} \\
OSTTA & 57.49 & 58.58 & 88.06 & 22.41 & 24.66{\scriptsize$\pm$1.54} \\
READ & 60.18 & 63.60 & 81.56 & 19.86 & 33.18{\scriptsize$\pm$0.77} \\
UniEnt & 60.05 & \textbf{72.60} & \textbf{65.96} & 15.62 & \textbf{48.46}{\scriptsize$\pm$1.14} \\
AEO & 59.19 & 71.50 & 68.00 & 15.03 & 46.92{\scriptsize$\pm$0.76} \\
\ensuremath{\text{PANDA}_{\mathit{iso}}} & 60.05 & 71.90 & 67.99 & \textbf{13.89} & 46.68{\scriptsize$\pm$0.60} \\
PANDA & 60.08 & 71.88 & 68.04 & 13.91 & 46.64{\scriptsize$\pm$0.59} \\
\midrule
\multicolumn{6}{c}{\textit{EPIC-Kitchens (video+audio)}}\\
Source & 50.01 & 65.94 & 79.12 & \textbf{22.19} & 34.11 \\
Tent & 46.27 & 52.49 & 92.03 & 38.55 & 17.66{\scriptsize$\pm$0.29} \\
SAR & 49.32 & 63.65 & 89.06 & 32.54 & 22.50{\scriptsize$\pm$1.37} \\
OSTTA & 44.85 & 53.37 & 91.72 & 36.62 & 17.93{\scriptsize$\pm$0.70} \\
READ & \textbf{51.23} & 70.93 & 81.84 & 30.15 & 32.43{\scriptsize$\pm$2.44} \\
UniEnt & 48.91 & \textbf{87.02} & \textbf{43.51} & 28.61 & \textbf{58.59}{\scriptsize$\pm$1.21} \\
AEO & 50.65 & 85.06 & 49.40 & 24.21 & 55.52{\scriptsize$\pm$1.44} \\
\ensuremath{\text{PANDA}_{\mathit{iso}}} & 50.52 & 85.61 & 48.05 & 22.78 & 57.05{\scriptsize$\pm$0.84} \\
PANDA & 50.82 & 85.91 & 47.43 & 23.48 & 57.02{\scriptsize$\pm$0.43} \\
\midrule
\multicolumn{6}{c}{\textit{Kinetics-100-C (video+audio)}}\\
Source & 53.07 & 63.83 & 77.71 & 16.99 & 36.55 \\
Tent & 61.07 & 54.43 & 92.14 & 14.66 & 18.18{\scriptsize$\pm$0.50} \\
SAR & 63.07 & 58.73 & 91.89 & 11.47 & 18.89{\scriptsize$\pm$0.74} \\
OSTTA & 60.14 & 59.70 & 88.50 & 14.62 & 23.66{\scriptsize$\pm$1.79} \\
READ & \textbf{65.42} & 71.39 & 74.83 & 8.68 & 42.88{\scriptsize$\pm$0.93} \\
UniEnt & 62.82 & \textbf{80.49} & 61.04 & 7.38 & 53.94{\scriptsize$\pm$0.61} \\
AEO & 61.77 & 80.11 & \textbf{58.86} & 6.07 & \textbf{56.11}{\scriptsize$\pm$0.51} \\
\ensuremath{\text{PANDA}_{\mathit{iso}}} & 61.59 & 78.96 & 62.65 & 6.23 & 53.43{\scriptsize$\pm$0.79} \\
PANDA & 63.56 & 78.53 & 63.06 & \textbf{5.95} & 53.31{\scriptsize$\pm$0.56} \\
\bottomrule
\end{tabular}
\end{table}

\section{Full Segmentation Results}\label{app:seg_full}\label{ssec:segmentation}
We additionally evaluate on nuScenes LiDAR+camera 3D semantic segmentation, following
AEO's protocol: a PMF~\citep{Zhuang2021PMF} fusion model with a ResNet-34 camera
stream and a SalsaNext LiDAR stream, all vehicle classes designated unknown and voided
during source training, and TTA at batch size~1 updating BatchNorm parameters.

These results identify a limitation of adaptation in this setting. Source attains the highest H-score ($61.34$), compared with $52.67$ for PANDA at $\tau_0=0$ and $59.13$ at the best tested prior-floor setting ($\tau_0=1$). Anchoring reduces degradation relative to the other tested adaptation objectives, but does not establish an advantage over retaining the source model.

Because the target split contains $2{,}929$ frames adapted one at a time, a single pass is
already $2{,}929$ gradient steps --- two orders of magnitude more adaptation than one pass
over an action-recognition benchmark. This makes segmentation a naturally long-horizon
setting, and the unanchored entropy methods degrade below the source model, with Tent, SAR, and OSTTA reaching $\text{H}=0$. PANDA reduces this harm as anchor strength increases over the tested grid. The sweeps are still improving at $\lambda=1$ or $\tau_0=1$, so the turnover point is unknown.

This task also makes the role of $\tau_0$ concrete. These segmentation runs omit the fixed relative precision floor used in the action-recognition experiments. The adapted parameters here are the
BatchNorm affine weights of both streams, and the source gradient diagonal over them is far sparser
than for the action-recognition backbones: $27.4\%$ of coordinates (USA) and $30.4\%$
(Day) receive exactly zero source gradient precision, against $4$--$5\%$ on HAC and EPIC-Kitchens, and the
median of $N_S\mathbf F$ sits nearly $300\times$ below its mean. At $\tau_0=0$ roughly a
third of the adapted parameters are therefore unconstrained, and the derived anchor still
reaches $52.67$ H-score against AEO's $25.87$; raising $\tau_0$ to $1$ supplies the
missing floor and recovers $59.13$. We report the sweep rather than a single value because
$\tau_0$ is the only varied prior hyperparameter in this Laplace sweep, and its effect is benchmark-dependent.

At $\tau_0=0.1$, PANDA improves mIoU from Source's $59.61$ to $60.21$, but its H-score is $57.37$, below Source's $61.34$. This small segmentation-accuracy gain therefore does not yield an overall improvement in open-set performance.

\begin{table}[t]
\centering
\caption{Open-set 3D semantic segmentation on nuScenes, USA$\to$Singapore,
three random seeds. IoU replaces accuracy in the H-score; drift is the relative parameter change
$\|\theta-\theta_0\|/\|\theta_0\|$. A single pass is $2{,}929$ gradient steps at
batch size~1, so this is already a long-horizon setting: all tested adaptive methods remain below Source in H-score, with Tent, SAR and OSTTA reaching $\text{H}=0$. A comparison supporting a role for anchor geometry is available at similar aggregate drift: at $\tau_0=0$ the Laplace anchor moves essentially as far as
AEO ($0.0831$ vs $0.0882$) yet scores $52.67$ against AEO's $25.87$. This is not an exact matched-drift control. At
$\tau_0=10^{-1}$ it also attains the best mIoU of any method, exceeding the source model.}
\label{tab:seg_full}\label{tab:seg}
\small
\begin{tabular}{l cccc c}
\toprule
Method & mIoU $\uparrow$ & AUROC $\uparrow$ & FPR95 $\downarrow$ & H-score $\uparrow$ & Drift \\
\midrule
Source (no adaptation) & 59.61 & \textbf{86.09} & \textbf{51.27} & \textbf{61.34} & 0.0000 \\
Tent   & 28.57 & 74.25 & 100.00 & 0.00 & 0.0368 \\
SAR    & 28.28 & 73.88 & 100.00 & 0.00 & 0.0371 \\
OSTTA  & 28.77 & 73.52 & 100.00 & 0.00 & 0.0364 \\
READ   & 11.42 & 66.17 & 95.33 & 9.45 & 0.1102 \\
UniEnt & 13.59 & 52.66 & 76.26 & 22.28 & 0.1349 \\
AEO    & 27.61 & 69.40 & 84.69 & 25.87 & 0.0882 \\
\ensuremath{\text{PANDA}_{\mathit{iso}}} $\lambda=10^{-4}$ & 27.95 & 69.52 & 84.10 & 26.53 & 0.0632 \\
\ensuremath{\text{PANDA}_{\mathit{iso}}} $\lambda=10^{-2}$ & 43.73 & 80.73 & 68.41 & 44.84 & 0.0083 \\
\ensuremath{\text{PANDA}_{\mathit{iso}}} $\lambda=10^{-1}$ & 58.71 & 82.99 & 59.69 & 55.67 & 0.0051 \\
\ensuremath{\text{PANDA}_{\mathit{iso}}} $\lambda=1$       & 59.50 & 84.75 & 54.91 & 59.07 & 0.0014 \\
\midrule
PANDA ($\tau_0=0$)      & 57.22 & 81.02 & 63.15 & 52.67 & 0.0831 \\
PANDA ($\tau_0=10^{-2}$) & 58.63 & 82.41 & 60.22 & 55.22 & 0.0084 \\
PANDA ($\tau_0=10^{-1}$) & \textbf{60.21} & 83.44 & 57.80 & 57.37 & 0.0048 \\
PANDA ($\tau_0=1$)       & 59.30 & 84.76 & 54.69 & 59.13 & 0.0012 \\
\bottomrule
\end{tabular}
\end{table}

\section{Detailed Evaluation Metrics}
\label{app:evalmet}
We assess known-class top-1 accuracy; predictive probability quality through Brier score~\citep{Brier1950} and negative log-likelihood (NLL); confidence calibration through expected calibration error (ECE)~\citep{Guo2017Calibration}; and open-set detection through AUROC and FPR95~\citep{Hendrycks2017MSP}. Following AEO~\citep{Dong2025AEO}, H-score combines accuracy, AUROC, and $1-\mathrm{FPR95}$. Source-domain evaluation after adaptation measures retention.

\subsection{Open-Set Metrics}
In Open-Set Test-Time Adaptation, a model must simultaneously classify known classes accurately while rejecting unknown samples. \textbf{AUROC} (Area Under ROC Curve) and \textbf{FPR95} (False Positive Rate at 95\% True Positive Rate) quantify unknown-class detection using negative MSP as the detection score~\citep{Hendrycks2017MSP}. Unknown examples are the positive class. FPR95 is the fraction of known examples classified as unknown at a threshold attaining at least 95\% recall of unknown examples.
The H-score serves as a holistic metric to penalize trade-offs between these objectives. It is calculated as:
\begin{equation}
    \text{H-score} = \frac{3}{\frac{1}{\text{Acc}} + \frac{1}{\text{AUROC}} + \frac{1}{(1 - \text{FPR95})}} ,
\end{equation}
The inputs to this expression are fractions in $[0,1]$; reported table values are percentages. For segmentation, known-class mIoU replaces Acc. Acc represents top-1 accuracy on known classes. A high H-score indicates a balanced performance in both adaptation and open-set detection.

\subsection{Predictive Probability Quality and Calibration}
Brier, NLL, and ECE use only known-class examples. Here $N$ denotes their number, $C$ the number of known classes, and $p_{i,c}$ the fused softmax probability. The probability scores assess prediction quality; they do not isolate calibration or assess the source covariance approximation.
\noindent\textbf{Expected Calibration Error (ECE).} ECE quantifies the calibration gap by partitioning predictions into $M$ equally spaced bins ($M=15$). For each bin $B_m$, we compute the average confidence $\text{conf}(B_m)$ and the actual accuracy $\text{acc}(B_m)$. The ECE is the weighted average of the absolute difference:
\begin{equation}
    \text{ECE} = \sum_{m=1}^{M} \frac{|B_m|}{N} \left| \text{acc}(B_m) - \text{conf}(B_m) \right| ,
\end{equation}
where $N$ is the total number of samples and $|B_m|$ is the number of samples in bin $m$. Lower ECE values indicate that the model's confidence scores better reflect the true probability of correctness.

\noindent\textbf{Brier Score.} The Brier Score~\citep{Brier1950} is a strictly proper scoring rule that measures the mean squared difference between the predicted probability vector $\mathbf{p}$ and the one-hot encoded true label vector $\mathbf{y}$:
\begin{equation}
    \text{BS} = \frac{1}{N} \sum_{i=1}^{N} \sum_{c=1}^{C} (p_{i,c} - y_{i,c})^2 .
\end{equation}
Unlike accuracy, which only considers the argmax, the Brier Score accounts for the entire probability distribution, penalizing overconfidence on incorrect predictions.

\noindent\textbf{Negative log-likelihood (NLL).} With $y_i$ the true known-class index, we compute
\begin{equation}
\mathrm{NLL}=-\frac{1}{N}\sum_{i=1}^{N}\log p_{i,y_i}.
\end{equation}
The implementation clips probabilities to $[10^{-12},1-10^{-12}]$ before taking the natural logarithm. Lower NLL indicates greater probability assigned to the observed labels and penalizes confident mistakes strongly. Brier and NLL are reported on their raw scales; ECE is reported in percent.

\section{Benchmark Datasets} \label{app:datasets}
\noindent\textbf{EPIC-Kitchens.} EPIC-Kitchens~\citep{Damen2018EPICKITCHENS} is a large-scale egocentric video dataset capturing daily kitchen activities across multiple modalities (video, audio, and optical flow).
In our experiments, D1$\to$D2 denotes using D1 as source and D2 as target domains.
We consider all possible source-target domain pairs among D1, D2, and D3, resulting in six distinct adaptation settings.
The dataset comprises eight actions (\texttt{put}, \texttt{take}, \texttt{open}, \texttt{close}, \texttt{wash}, \texttt{cut}, \texttt{mix}, \texttt{pour}) recorded across three distinct kitchens.
For open-set evaluation, we introduce unknown classes from HAC dataset while excluding the `\texttt{open}' action from EPIC-Kitchens to prevent class overlap~\citep{Dong2025AEO}.
\begin{table}[t]
\centering
\caption{Single-pass adaptation with the dataset- and shift-specific settings in Appendix~\ref{app:modality_settings}. Comparison of MM-OSTTA performance with video and audio modalities on Kinetics-100-C, with corrupted video and audio modalities (severity level 5). We report accuracy (Acc), false positive rate at \(95\%\) true positive rate (FPR95), AUROC, and H-score; the best results are highlighted in \textbf{bold}. For AEO and \ensuremath{\text{PANDA}_{\mathit{iso}}}, we report mean \( \pm \) standard deviation over 5 runs, while results for all other methods are taken directly from~\cite{Dong2025AEO}.}
\label{tab:kinetics_main}
\setlength{\tabcolsep}{1.4pt}

\resizebox{\textwidth}{!}{
\begin{tabular}{l|ccc>{\columncolor{gray!10}}c|ccc>{\columncolor{gray!10}}c|ccc>{\columncolor{gray!10}}c|ccc>{\columncolor{gray!10}}c}
\toprule
\multirow{2}{*}{\textbf{Method}} & \multicolumn{4}{c|}{\textbf{Defocus (v) + Wind (a)}} & \multicolumn{4}{c|}{\textbf{Frost (v) + Traffic (a)}} & \multicolumn{4}{c|}{\textbf{Brightness (v) + Thunder (a)}} & \multicolumn{4}{c}{\textbf{Pixelate (v) + Rain (a)}} \\
 & Acc $\uparrow$ & FPR95 $\downarrow$ & AUROC $\uparrow$ & H-score $\uparrow$ & Acc $\uparrow$ & FPR95 $\downarrow$ & AUROC $\uparrow$ & H-score $\uparrow$ & Acc $\uparrow$ & FPR95 $\downarrow$ & AUROC $\uparrow$ & H-score $\uparrow$ & Acc $\uparrow$ & FPR95 $\downarrow$ & AUROC $\uparrow$ & H-score $\uparrow$ \\ \midrule
Source & 60.74 & 72.63 & 71.93 & 44.84 & 33.24 & 87.68 & 55.33 & 23.20 & \textbf{78.97} & 59.50 & 79.13 & 60.01 & 70.63 & 72.11 & 69.38 & 46.56 \\
Tent & 62.24 & 85.87 & 61.09 & 29.07 & 50.21 & 96.26 & 49.48 & 9.76 & 78.05 & 89.63 & 59.13 & 23.78 & 74.66 & 92.18 & 53.82 & 18.77 \\
SAR & 63.32 & 89.45 & 64.89 & 23.81 & 52.13 & 95.71 & 54.57 & 11.09 & 76.76 & 91.42 & 61.84 & 20.58 & 74.82 & 93.37 & 55.33 & 16.46 \\
OSTTA & 62.76 & 81.39 & 65.19 & 35.29 & 51.42 & 86.45 & 61.65 & 27.41 & 76.11 & 87.92 & 67.70 & 27.10 & 75.05 & 79.29 & 72.57 & 39.79 \\
UniEnt & 63.53 & 62.50 & 80.20 & 54.67 & 50.26 & 79.39 & 71.30 & 36.39 & 77.13 & 46.08 & 87.65 & 69.90 & 74.79 & 56.58 & 84.14 & 62.13 \\
READ & 64.24 & 59.08 & 80.19 & 57.17 & 54.95 & 67.47 & 75.62 & 48.26 & 77.74 & 42.21 & 87.82 & 72.19 & 75.63 & 45.32 & 87.03 & 69.77 \\\midrule
AEO & 64.30\scriptsize{$\pm$0.3} & 60.30\scriptsize{$\pm$1.3} & 80.60\scriptsize{$\pm$0.4} & 56.40\scriptsize{$\pm$0.9} & 56.80\scriptsize{$\pm$0.4} & 69.00\scriptsize{$\pm$1.3} & 73.50\scriptsize{$\pm$0.8} & 47.20\scriptsize{$\pm$1.1} & 78.00\scriptsize{$\pm$0.2} & 42.80\scriptsize{$\pm$1.1} & 88.00\scriptsize{$\pm$0.3} & 72.00\scriptsize{$\pm$0.6} & 75.60\scriptsize{$\pm$0.3} & 47.00\scriptsize{$\pm$1.0} & 86.50\scriptsize{$\pm$0.2} & 68.70\scriptsize{$\pm$0.6} \\
\textbf{\ensuremath{\text{PANDA}_{\mathit{iso}}}} & \textbf{64.40}\scriptsize{$\pm$0.3} & \textbf{59.00}\scriptsize{$\pm$0.7} & \textbf{81.70}\scriptsize{$\pm$0.1} & \textbf{57.50}\scriptsize{$\pm$0.5} & \textbf{57.50}\scriptsize{$\pm$0.3} & \textbf{64.70}\scriptsize{$\pm$0.4} & \textbf{76.70}\scriptsize{$\pm$0.4} & \textbf{51.10}\scriptsize{$\pm$0.3} & 77.60\scriptsize{$\pm$0.1} & \textbf{41.70}\scriptsize{$\pm$1.0} & \textbf{89.40}\scriptsize{$\pm$0.1} & \textbf{72.70}\scriptsize{$\pm$0.5} & \textbf{75.70}\scriptsize{$\pm$0.2} & \textbf{44.50}\scriptsize{$\pm$1.1} & \textbf{88.10}\scriptsize{$\pm$0.3} & \textbf{70.40}\scriptsize{$\pm$0.7} \\
\bottomrule
\end{tabular}
}\par
\vspace{0.9mm}
\resizebox{0.78\textwidth}{!}{
\begin{tabular}{l|ccc>{\columncolor{gray!10}}c|ccc>{\columncolor{gray!10}}c|ccc>{\columncolor{gray!20}}c}
\toprule
\multirow{2}{*}{\textbf{Method}} & \multicolumn{4}{c|}{\textbf{JPEG (v) + Crowd (a)}} & \multicolumn{4}{c|}{\textbf{Gaussian (v) + Gaussian (a)}} & \multicolumn{4}{c}{\textbf{Mean}} \\
 & Acc $\uparrow$ & FPR95 $\downarrow$ & AUROC $\uparrow$ & H-score $\uparrow$ & Acc $\uparrow$ & FPR95 $\downarrow$ & AUROC $\uparrow$ & H-score $\uparrow$ & Acc $\uparrow$ & FPR95 $\downarrow$ & AUROC $\uparrow$ & H-score $\uparrow$ \\ \midrule
Source & 61.11 & 70.11 & 69.38 & 46.70 & 13.05 & 98.18 & 43.90 & 4.62 & 52.96 & 76.70 & 64.84 & 37.66 \\
Tent & 70.13 & 93.11 & 53.47 & 16.84 & 35.82 & 97.26 & 49.38 & 7.26 & 61.85 & 92.38 & 54.40 & 17.58 \\
SAR & 70.05 & 93.71 & 58.22 & 15.75 & 39.08 & 97.16 & 54.57 & 7.58 & 62.69 & 93.47 & 58.24 & 15.88 \\
OSTTA & 69.79 & 85.24 & 67.46 & 30.96 & 40.47 & 93.82 & 59.63 & 14.76 & 62.60 & 85.69 & 65.70 & 29.22 \\
UniEnt & 69.53 & 68.18 & 79.67 & 51.40 & 39.18 & 98.61 & 56.02 & 3.93 & 62.40 & 68.56 & 76.50 & 46.40 \\
READ & 71.58 & \textbf{48.42} & 84.76 & 66.44 & \textbf{42.97} & \textbf{74.95} & \textbf{69.41} & \textbf{38.66} & 64.52 & 56.24 & 80.80 & 58.75 \\\midrule
AEO & 71.60\scriptsize{$\pm$0.4} & 51.50\scriptsize{$\pm$0.3} & 84.20\scriptsize{$\pm$0.0} & 64.60\scriptsize{$\pm$0.1} & 42.77\scriptsize{$\pm$0.42} & 78.26\scriptsize{$\pm$0.84} & 66.38\scriptsize{$\pm$0.30} & 35.51\scriptsize{$\pm$0.78} & \textbf{64.85}\scriptsize{$\pm$0.34} & 58.14\scriptsize{$\pm$0.97} & 79.86\scriptsize{$\pm$0.33} & 57.40\scriptsize{$\pm$0.68} \\
\textbf{\ensuremath{\text{PANDA}_{\mathit{iso}}}} & \textbf{71.80}\scriptsize{$\pm$0.4} & 48.90\scriptsize{$\pm$0.5} & \textbf{85.90}\scriptsize{$\pm$0.1} & \textbf{66.50}\scriptsize{$\pm$0.2} & 41.93\scriptsize{$\pm$0.58} & 76.34\scriptsize{$\pm$0.53} & 68.19\scriptsize{$\pm$0.42} & 37.13\scriptsize{$\pm$0.36} & 64.82\scriptsize{$\pm$0.31} & \textbf{55.86}\scriptsize{$\pm$0.71} & \textbf{81.67}\scriptsize{$\pm$0.24} & \textbf{59.22}\scriptsize{$\pm$0.43} \\
\bottomrule
\end{tabular}
}
\vspace{-1em}
\end{table}

\noindent\textbf{HAC (Human-Animal-Cartoon).} HAC~\citep{Dong2023HAC} is a multimodal domain generalization dataset designed to evaluate cross-domain robustness in action recognition. The dataset contains seven actions (\texttt{sleeping}, \texttt{watching tv}, \texttt{eating}, \texttt{drinking}, \texttt{swimming}, \texttt{running}, \texttt{opening door}) performed by humans (H), animals (A), and cartoon figures (C), forming three distinct domains with significant visual appearance gaps. HAC provides 3,381 video clips with approximately 1,000 samples per domain, offering video, audio, and optical flow modalities. We evaluate on six domain adaptation scenarios: H$\to$A, H$\to$C, A$\to$H, A$\to$C, C$\to$H, and C$\to$A. For open-set settings, we use EPIC-Kitchens samples as unknown classes, excluding \texttt{opening door} from HAC to prevent overlap~\citep{Dong2025AEO}.

\noindent\textbf{Kinetics-100-C.} To assess robustness to synthetic corruptions, we adopt the Kinetics-100-C benchmark constructed by applying common corruptions~\cite{Hendrycks2019Corruption,Dong2025AEO} to a 100-class subset of Kinetics-600~\cite{Carreira2018Kinetics600}. The benchmark evaluates 6 corruption types combining video corruptions (Gaussian, Defocus, Frost, Brightness, Pixelate, JPEG) with audio corruptions (Gaussian, Wind, Traffic, Thunder, Rain, Crowd) at severity level 5. For instance, ``Defocus (v) + Wind (a)" indicates defocus blur on video and wind noise on audio. The multimodal setup uses video and audio modalities. For open-set evaluation, HAC samples serve as unknown classes with matching corruption types applied (HAC-C)~\cite{Dong2025AEO}. This benchmark also evaluates continual adaptation as models sequentially encounter different corruption types without domain boundary information. Table~\ref{tab:kinetics_main} reports the single-pass results with the corruption-specific settings in Appendix~\ref{app:modality_settings}. Across the six corruption pairs, mean H-score is $59.22$ for \ensuremath{\text{PANDA}_{\mathit{iso}}} and $57.40$ for AEO. Table~\ref{tab:singlepass} reports the single-pass comparison with fixed target-objective settings.

\section{Model Architectures and Hyperparameter Details}\label{app:modelhyp}

\noindent \textbf{Network Architectures and Pre-training.}
Following the protocol established in~\cite{Dong2025AEO}, our experiments encompass three modalities: video, audio, and optical flow. We utilize the SlowFast network~\citep{feichtenhofer2019slowfast} to encode video data, ResNet-18~\citep{he2016deep} for audio, and the slow-only pathway of SlowFast for optical flow.
The action-recognition comparisons with the dataset-specific settings below start from the same standard cross-entropy source checkpoints as AEO~\citep{Dong2023HAC}.
Pre-training is conducted for 20 epochs using the Adam optimizer~\citep{Kingma2015Adam} ($lr=10^{-4}$, batch size 16), selecting the model with the best validation performance.

\noindent \textbf{Test-Time Adaptation (TTA) Protocol.}
During the open-set TTA phase, we construct mini-batches balanced equally between known and unknown samples. Optimization is performed using Adam optimizer~\citep{Kingma2015Adam} ($lr=2 \times 10^{-5}$) by updating the parameters of the final encoder stage of each modality, the modality-specific classification heads, and the fusion classifier. The earlier encoder parameters remain fixed. The dataset- and shift-specific hyperparameters below apply to these action-recognition comparisons. The main comparisons instead hold the target-objective hyperparameters fixed as specified in Section~\ref{ssec:protocols}; segmentation updates BatchNorm affine parameters.

\noindent \textbf{Dataset- and Shift-Specific Hyperparameters.}\label{app:modality_settings}
For these \ensuremath{\text{PANDA}_{\mathit{iso}}} comparisons, the source-anchor strength is $\lambda_{\mathrm{anc}}$, and we adopt two hyperparameters from the AEO framework~\citep{Dong2025AEO}: $\lambda_{\mathrm{AMP}}$ and $\lambda_{\mathrm{div}}$. Note that $\lambda_{\mathrm{AMP}}$ and $\lambda_{\mathrm{div}}$ correspond to $\gamma_1$ and $\gamma_2$ in the notation of~\cite{Dong2025AEO}, respectively. The configurations below allow hyperparameters to vary by dataset, modality combination, source--target pair, or continual chain. For example, HAC video+audio uses $\alpha=0.8$ or $0.9$ depending on the transfer, and the continual comparison uses $\lambda_{\mathrm{anc}}=10^{-5}$. The main comparisons instead fix $\alpha=0.8$, $\beta=4$, and $\lambda_{\mathrm{AMP}}=\lambda_{\mathrm{div}}=0.1$ across settings (Section~\ref{ssec:protocols}). These choices explain why the additional per-shift results can differ from the main tables.
We select the hyperparameters within a range, with $\lambda_{\mathrm{AMP}}, \lambda_{\mathrm{div}} \in \{0.05, 0.1, 0.2\}$, $\beta \in \{2.0, 4.0\}$, and $\lambda_{\mathrm{anc}} \in \{10^{-5}, 10^{-4}, 5 \times 10^{-4}, 10^{-3}\}$.
Specific configurations for each dataset are detailed below:

\begin{itemize}
    \item \textbf{EPIC-Kitchens:} We set the batch size to 32 following their codebase. The hyperparameters are configured as $\lambda_{\mathrm{anc}} = 10^{-3}$, $\alpha = 0.8$, $\beta = 4.0$, and $\lambda_{\mathrm{AMP}} = \lambda_{\mathrm{div}} = 0.1$.

    \item \textbf{HAC (Standard MOSTTA):} The batch size is set to 32 following their codebase. We set $\lambda_{\mathrm{anc}} = 10^{-4}$ and $\beta = 2.0$ for all source-target pairs across all modality combinations.
    For \textit{Video+Audio}, we follow the codebase to set $\alpha$ to $0.8$ (for H$\to$A, C$\to$A, C$\to$H) or $0.9$ (for H$\to$C, A$\to$H, A$\to$C); we set $\lambda_{\mathrm{AMP}} = \lambda_{\mathrm{div}} = 0.1$, except for H$\to$A and H$\to$C where both are set to $0.2$.
    For \textit{Video+Flow}, we follow the codebase to set $\alpha = 0.5$, $\lambda_{\mathrm{AMP}} = 1.0$, and $\lambda_{\mathrm{div}} = 0.1$.
    For \textit{Flow+Audio}, we follow the codebase to set $\alpha = 0.8$ and $\lambda_{\mathrm{AMP}} = \lambda_{\mathrm{div}} = 0.1$.
    For \textit{Video+Audio+Flow}, we follow the codebase to set $\alpha = 0.7$ (except A$\to$H and C$\to$H where $\alpha=0.8$). We set $\lambda_{\mathrm{AMP}}=0.1$ (except A$\to$H and C$\to$H where $\lambda_{\mathrm{AMP}}=0.05$) and $\lambda_{\mathrm{div}}=0.2$ (except H$\to$A and H$\to$C where $\lambda_{\mathrm{div}}=0.1$).

    \item \textbf{HAC (Continual MOSTTA):} The batch size is set to 32 following their codebase. We set $\lambda_{\mathrm{anc}} = 10^{-5}$ and $\lambda_{\mathrm{div}} = 0.1$ for all source-target pairs. Following the codebase logic, we set $\alpha=0.7$ for H$\to$A$\to$C, $0.9$ for A$\to$C$\to$H, and $0.8$ for C$\to$H$\to$A. Furthermore, we set $\beta=4.0$ for A$\to$C$\to$H and C$\to$H$\to$A, and $\beta=2.0$ for H$\to$A$\to$C. Finally, $\lambda_{\mathrm{AMP}}$ is set to $0.1$ for A$\to$C$\to$H and C$\to$H$\to$A, and $0.2$ for H$\to$A$\to$C.

    \item \textbf{Kinetics-100-C:} We follow their paper and a batch size of 64. We set $\lambda_{\mathrm{anc}} = 5 \times 10^{-4}$ and $\beta = 2.0$ across all source-target pairs. We strictly follow the official codebase settings for the remaining hyperparameters: we set $\lambda_{\mathrm{AMP}} = 0.1$, $\lambda_{\mathrm{div}} = 1.0$, and $\alpha = 0.8$, with the exception of the Gaussian(v)+Gaussian(a) corruption, for which the codebase explicitly sets $\lambda_{\mathrm{AMP}} = 0.0$ and $\alpha = 0.9$.
\end{itemize}

\begin{figure}[tb]
    \centering
    \includegraphics[width=0.8\linewidth]{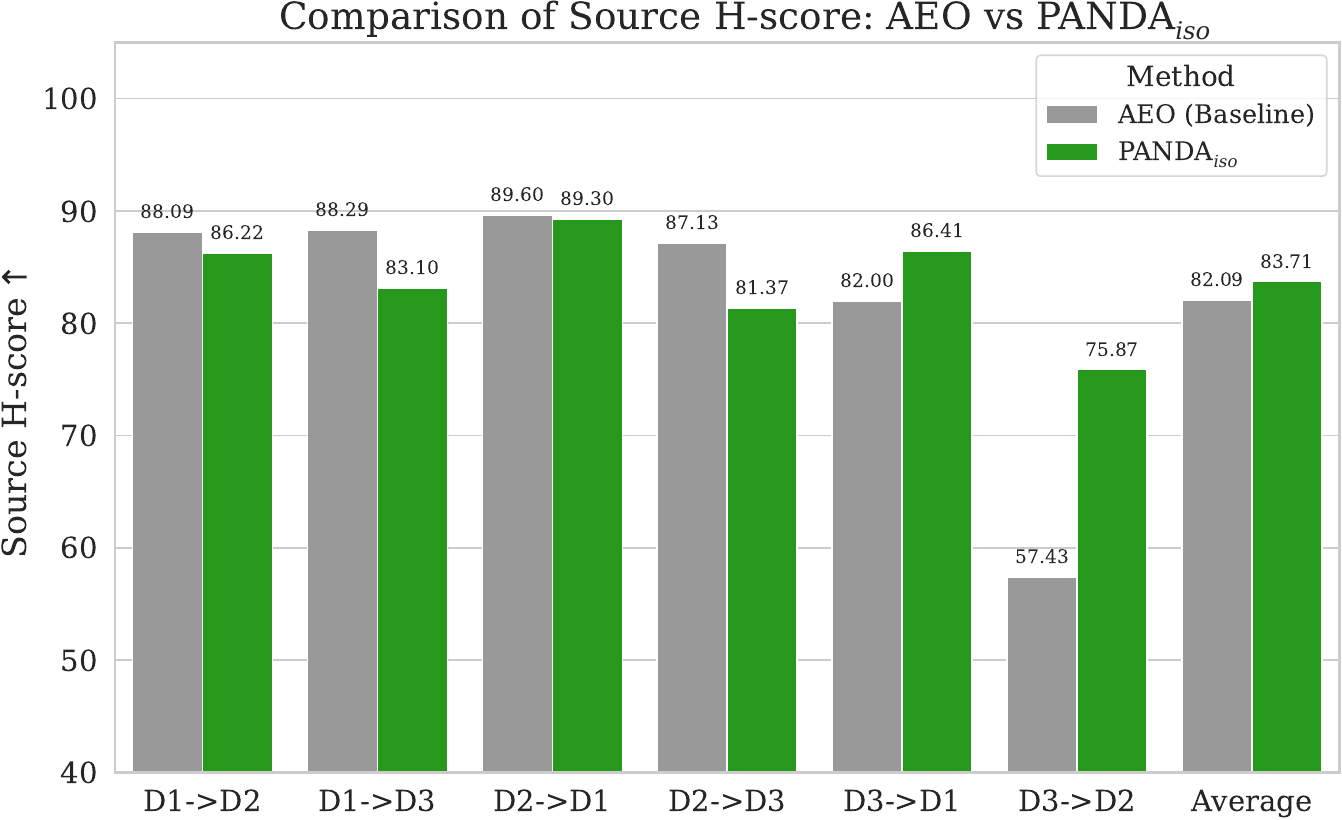}
    \caption{Comparison of source domain H-score between AEO and \ensuremath{\text{PANDA}_{\mathit{iso}}} across different domain shifts on EPIC-Kitchens dataset.}
    \label{fig:epics_source_retent}
\end{figure}

These isotropic comparisons use the dataset- and shift-specific settings above. The main source-scaled and isotropic comparisons share the fixed target-objective settings in Section~\ref{ssec:protocols}. For a new benchmark, our sweep in Table~\ref{tab:alpha_sensitivity} suggests starting in the $\alpha \in [0.8,0.9]$ range.

\section{Additional Experimental Results}\label{app:addexp}

\subsection{Full Long-Term Results by Shift}
\label{app:longterm_shifts}
Tables~\ref{tab:longterm_shifts_epic}--\ref{tab:longterm_shifts_hac_vaf} expand Table~\ref{tab:longterm} into its six evaluation shifts, reporting accuracy, FPR95, AUROC, and H-score after ten adaptation rounds. Each result is a mean over two random seeds, with its sample standard deviation directly below. For Mean Performance, shifts are averaged within each seed before computing the mean and standard deviation across seeds. H-score is averaged from the per-run H-scores, rather than recomputed from the averaged component metrics. All metrics are percentages. H, A, and C denote human, animal, and cartoon; V, A, and F in modality configurations denote video, audio, and flow. The adaptation and source-precision conventions follow Table~\ref{tab:longterm} and Appendix~\ref{app:current_modality_pairs}.

\begin{table}[!htbp]
\centering
\caption{Long-term results on EPIC-Kitchens (V+A) at round ten, corresponding to Table~\ref{tab:longterm}. For each metric, the first line gives the mean and the line below gives $\pm$ sample standard deviation over two random seeds. Mean Performance averages the six shifts within each seed.}
\label{tab:longterm_shifts_epic}
\fontsize{7}{8.4}\selectfont
\setlength{\tabcolsep}{0.9pt}
\begin{tabular}{@{}c@{}}
\begin{tabular}{l|>{\centering\arraybackslash}p{25pt}>{\centering\arraybackslash}p{25pt}>{\centering\arraybackslash}p{25pt}>{\columncolor{gray!10}\centering\arraybackslash}p{25pt}|>{\centering\arraybackslash}p{25pt}>{\centering\arraybackslash}p{25pt}>{\centering\arraybackslash}p{25pt}>{\columncolor{gray!10}\centering\arraybackslash}p{25pt}|>{\centering\arraybackslash}p{25pt}>{\centering\arraybackslash}p{25pt}>{\centering\arraybackslash}p{25pt}>{\columncolor{gray!10}\centering\arraybackslash}p{25pt}|>{\centering\arraybackslash}p{25pt}>{\centering\arraybackslash}p{25pt}>{\centering\arraybackslash}p{25pt}>{\columncolor{gray!10}\centering\arraybackslash}p{25pt}}
\toprule
\multirow{2}{*}{\textbf{Method}} & \multicolumn{4}{c|}{\textbf{D1 $\to$ D2}} & \multicolumn{4}{c|}{\textbf{D1 $\to$ D3}} & \multicolumn{4}{c|}{\textbf{D2 $\to$ D1}} & \multicolumn{4}{c}{\textbf{D2 $\to$ D3}} \\
 & {\fontsize{6}{7}\selectfont Acc$\uparrow$} & {\fontsize{6}{7}\selectfont FPR95$\downarrow$} & {\fontsize{6}{7}\selectfont AUROC$\uparrow$} & {\fontsize{6}{7}\selectfont H-score$\uparrow$} & {\fontsize{6}{7}\selectfont Acc$\uparrow$} & {\fontsize{6}{7}\selectfont FPR95$\downarrow$} & {\fontsize{6}{7}\selectfont AUROC$\uparrow$} & {\fontsize{6}{7}\selectfont H-score$\uparrow$} & {\fontsize{6}{7}\selectfont Acc$\uparrow$} & {\fontsize{6}{7}\selectfont FPR95$\downarrow$} & {\fontsize{6}{7}\selectfont AUROC$\uparrow$} & {\fontsize{6}{7}\selectfont H-score$\uparrow$} & {\fontsize{6}{7}\selectfont Acc$\uparrow$} & {\fontsize{6}{7}\selectfont FPR95$\downarrow$} & {\fontsize{6}{7}\selectfont AUROC$\uparrow$} & {\fontsize{6}{7}\selectfont H-score$\uparrow$} \\
\midrule
\multirow{2}{*}{No anchor} & 13.47 & 96.35 & 46.93 & 8.05 & 13.03 & 93.31 & 53.45 & 12.25 & 16.33 & 85.04 & 60.63 & 20.70 & 13.68 & 88.91 & 59.85 & 16.58 \\[-2pt]
 & {\fontsize{6}{7}\selectfont$\pm$1.05} & {\fontsize{6}{7}\selectfont$\pm$0.85} & {\fontsize{6}{7}\selectfont$\pm$1.23} & {\fontsize{6}{7}\selectfont$\pm$1.29} & {\fontsize{6}{7}\selectfont$\pm$0.13} & {\fontsize{6}{7}\selectfont$\pm$0.03} & {\fontsize{6}{7}\selectfont$\pm$0.09} & {\fontsize{6}{7}\selectfont$\pm$0.07} & {\fontsize{6}{7}\selectfont$\pm$0.21} & {\fontsize{6}{7}\selectfont$\pm$1.93} & {\fontsize{6}{7}\selectfont$\pm$0.00} & {\fontsize{6}{7}\selectfont$\pm$1.13} & {\fontsize{6}{7}\selectfont$\pm$0.16} & {\fontsize{6}{7}\selectfont$\pm$2.47} & {\fontsize{6}{7}\selectfont$\pm$2.93} & {\fontsize{6}{7}\selectfont$\pm$2.02} \\[1pt]
\multirow{2}{*}{PANDA} & 21.34 & 84.58 & 57.40 & 23.22 & 20.69 & 91.29 & 53.14 & 16.24 & 23.71 & 83.65 & 58.40 & 24.90 & 23.63 & 82.81 & 58.82 & 25.53 \\[-2pt]
 & {\fontsize{6}{7}\selectfont$\pm$1.85} & {\fontsize{6}{7}\selectfont$\pm$1.98} & {\fontsize{6}{7}\selectfont$\pm$1.03} & {\fontsize{6}{7}\selectfont$\pm$2.29} & {\fontsize{6}{7}\selectfont$\pm$0.41} & {\fontsize{6}{7}\selectfont$\pm$3.12} & {\fontsize{6}{7}\selectfont$\pm$2.27} & {\fontsize{6}{7}\selectfont$\pm$3.75} & {\fontsize{6}{7}\selectfont$\pm$0.07} & {\fontsize{6}{7}\selectfont$\pm$0.82} & {\fontsize{6}{7}\selectfont$\pm$1.34} & {\fontsize{6}{7}\selectfont$\pm$0.69} & {\fontsize{6}{7}\selectfont$\pm$0.99} & {\fontsize{6}{7}\selectfont$\pm$0.04} & {\fontsize{6}{7}\selectfont$\pm$1.04} & {\fontsize{6}{7}\selectfont$\pm$0.48} \\[1pt]
\multirow{2}{*}{\ensuremath{\text{PANDA}_{\mathit{iso}}}} & 29.31 & 85.10 & 62.54 & 25.56 & 29.47 & 75.03 & 69.48 & 33.95 & 30.56 & 84.35 & 63.20 & 26.67 & 31.44 & 68.00 & 77.73 & 39.50 \\[-2pt]
 & {\fontsize{6}{7}\selectfont$\pm$0.92} & {\fontsize{6}{7}\selectfont$\pm$1.15} & {\fontsize{6}{7}\selectfont$\pm$0.61} & {\fontsize{6}{7}\selectfont$\pm$0.94} & {\fontsize{6}{7}\selectfont$\pm$0.80} & {\fontsize{6}{7}\selectfont$\pm$0.94} & {\fontsize{6}{7}\selectfont$\pm$0.12} & {\fontsize{6}{7}\selectfont$\pm$0.94} & {\fontsize{6}{7}\selectfont$\pm$0.18} & {\fontsize{6}{7}\selectfont$\pm$1.04} & {\fontsize{6}{7}\selectfont$\pm$0.20} & {\fontsize{6}{7}\selectfont$\pm$1.06} & {\fontsize{6}{7}\selectfont$\pm$0.30} & {\fontsize{6}{7}\selectfont$\pm$1.61} & {\fontsize{6}{7}\selectfont$\pm$0.37} & {\fontsize{6}{7}\selectfont$\pm$1.01} \\
\bottomrule
\end{tabular}\\\noalign{\vskip 3pt}
\begin{tabular}{l|>{\centering\arraybackslash}p{25pt}>{\centering\arraybackslash}p{25pt}>{\centering\arraybackslash}p{25pt}>{\columncolor{gray!10}\centering\arraybackslash}p{25pt}|>{\centering\arraybackslash}p{25pt}>{\centering\arraybackslash}p{25pt}>{\centering\arraybackslash}p{25pt}>{\columncolor{gray!10}\centering\arraybackslash}p{25pt}|>{\centering\arraybackslash}p{25pt}>{\centering\arraybackslash}p{25pt}>{\centering\arraybackslash}p{25pt}>{\columncolor{gray!10}\centering\arraybackslash}p{25pt}}
\toprule
\multirow{2}{*}{\textbf{Method}} & \multicolumn{4}{c|}{\textbf{D3 $\to$ D1}} & \multicolumn{4}{c|}{\textbf{D3 $\to$ D2}} & \multicolumn{4}{c}{\textbf{Mean Performance}} \\
 & {\fontsize{6}{7}\selectfont Acc$\uparrow$} & {\fontsize{6}{7}\selectfont FPR95$\downarrow$} & {\fontsize{6}{7}\selectfont AUROC$\uparrow$} & {\fontsize{6}{7}\selectfont H-score$\uparrow$} & {\fontsize{6}{7}\selectfont Acc$\uparrow$} & {\fontsize{6}{7}\selectfont FPR95$\downarrow$} & {\fontsize{6}{7}\selectfont AUROC$\uparrow$} & {\fontsize{6}{7}\selectfont H-score$\uparrow$} & {\fontsize{6}{7}\selectfont Acc$\uparrow$} & {\fontsize{6}{7}\selectfont FPR95$\downarrow$} & {\fontsize{6}{7}\selectfont AUROC$\uparrow$} & {\fontsize{6}{7}\selectfont H-score$\uparrow$} \\
\midrule
\multirow{2}{*}{No anchor} & 22.37 & 86.43 & 55.94 & 21.99 & 19.65 & 88.09 & 57.58 & 19.65 & 16.42 & 89.69 & 55.73 & 16.54 \\[-2pt]
 & {\fontsize{6}{7}\selectfont$\pm$0.54} & {\fontsize{6}{7}\selectfont$\pm$1.25} & {\fontsize{6}{7}\selectfont$\pm$1.81} & {\fontsize{6}{7}\selectfont$\pm$1.02} & {\fontsize{6}{7}\selectfont$\pm$0.11} & {\fontsize{6}{7}\selectfont$\pm$1.94} & {\fontsize{6}{7}\selectfont$\pm$1.73} & {\fontsize{6}{7}\selectfont$\pm$1.88} & {\fontsize{6}{7}\selectfont$\pm$0.28} & {\fontsize{6}{7}\selectfont$\pm$1.40} & {\fontsize{6}{7}\selectfont$\pm$1.27} & {\fontsize{6}{7}\selectfont$\pm$1.21} \\[1pt]
\multirow{2}{*}{PANDA} & 23.84 & 84.78 & 54.61 & 23.81 & 25.25 & 85.02 & 56.80 & 24.18 & 23.08 & 85.35 & 56.53 & 22.98 \\[-2pt]
 & {\fontsize{6}{7}\selectfont$\pm$0.89} & {\fontsize{6}{7}\selectfont$\pm$0.36} & {\fontsize{6}{7}\selectfont$\pm$0.16} & {\fontsize{6}{7}\selectfont$\pm$0.00} & {\fontsize{6}{7}\selectfont$\pm$1.98} & {\fontsize{6}{7}\selectfont$\pm$0.09} & {\fontsize{6}{7}\selectfont$\pm$0.97} & {\fontsize{6}{7}\selectfont$\pm$0.62} & {\fontsize{6}{7}\selectfont$\pm$0.38} & {\fontsize{6}{7}\selectfont$\pm$0.01} & {\fontsize{6}{7}\selectfont$\pm$0.29} & {\fontsize{6}{7}\selectfont$\pm$0.10} \\[1pt]
\multirow{2}{*}{\ensuremath{\text{PANDA}_{\mathit{iso}}}} & 31.02 & 84.28 & 54.22 & 26.25 & 29.37 & 88.44 & 55.16 & 21.63 & 30.19 & 80.87 & 63.72 & 28.93 \\[-2pt]
 & {\fontsize{6}{7}\selectfont$\pm$0.54} & {\fontsize{6}{7}\selectfont$\pm$0.14} & {\fontsize{6}{7}\selectfont$\pm$0.81} & {\fontsize{6}{7}\selectfont$\pm$0.07} & {\fontsize{6}{7}\selectfont$\pm$1.26} & {\fontsize{6}{7}\selectfont$\pm$0.17} & {\fontsize{6}{7}\selectfont$\pm$0.53} & {\fontsize{6}{7}\selectfont$\pm$0.46} & {\fontsize{6}{7}\selectfont$\pm$0.56} & {\fontsize{6}{7}\selectfont$\pm$0.13} & {\fontsize{6}{7}\selectfont$\pm$0.16} & {\fontsize{6}{7}\selectfont$\pm$0.07} \\
\bottomrule
\end{tabular}
\end{tabular}
\end{table}

\begin{table}[!htbp]
\centering
\caption{Long-term results on Kinetics-100-C (V+A) at round ten, corresponding to Table~\ref{tab:longterm}. The six groups identify paired video/audio corruptions applied to the clean-source model; they are not directed domain transfers. For each metric, the first line gives the mean and the line below gives $\pm$ sample standard deviation over two random seeds. Mean Performance averages the six shifts within each seed.}
\label{tab:longterm_shifts_kinetics}
\fontsize{7}{8.4}\selectfont
\setlength{\tabcolsep}{0.9pt}
\begin{tabular}{@{}c@{}}
\begin{tabular}{l|>{\centering\arraybackslash}p{25pt}>{\centering\arraybackslash}p{25pt}>{\centering\arraybackslash}p{25pt}>{\columncolor{gray!10}\centering\arraybackslash}p{25pt}|>{\centering\arraybackslash}p{25pt}>{\centering\arraybackslash}p{25pt}>{\centering\arraybackslash}p{25pt}>{\columncolor{gray!10}\centering\arraybackslash}p{25pt}|>{\centering\arraybackslash}p{25pt}>{\centering\arraybackslash}p{25pt}>{\centering\arraybackslash}p{25pt}>{\columncolor{gray!10}\centering\arraybackslash}p{25pt}|>{\centering\arraybackslash}p{25pt}>{\centering\arraybackslash}p{25pt}>{\centering\arraybackslash}p{25pt}>{\columncolor{gray!10}\centering\arraybackslash}p{25pt}}
\toprule
\multirow{2}{*}{\textbf{Method}} & \multicolumn{4}{c|}{\textbf{Defocus blur / Wind}} & \multicolumn{4}{c|}{\textbf{Gaussian noise / Gaussian noise}} & \multicolumn{4}{c|}{\textbf{Frost / Traffic}} & \multicolumn{4}{c}{\textbf{Brightness / Thunder}} \\
 & {\fontsize{6}{7}\selectfont Acc$\uparrow$} & {\fontsize{6}{7}\selectfont FPR95$\downarrow$} & {\fontsize{6}{7}\selectfont AUROC$\uparrow$} & {\fontsize{6}{7}\selectfont H-score$\uparrow$} & {\fontsize{6}{7}\selectfont Acc$\uparrow$} & {\fontsize{6}{7}\selectfont FPR95$\downarrow$} & {\fontsize{6}{7}\selectfont AUROC$\uparrow$} & {\fontsize{6}{7}\selectfont H-score$\uparrow$} & {\fontsize{6}{7}\selectfont Acc$\uparrow$} & {\fontsize{6}{7}\selectfont FPR95$\downarrow$} & {\fontsize{6}{7}\selectfont AUROC$\uparrow$} & {\fontsize{6}{7}\selectfont H-score$\uparrow$} & {\fontsize{6}{7}\selectfont Acc$\uparrow$} & {\fontsize{6}{7}\selectfont FPR95$\downarrow$} & {\fontsize{6}{7}\selectfont AUROC$\uparrow$} & {\fontsize{6}{7}\selectfont H-score$\uparrow$} \\
\midrule
\multirow{2}{*}{No anchor} & 15.89 & 91.73 & 54.02 & 14.82 & 6.66 & 95.44 & 46.79 & 7.66 & 11.23 & 92.70 & 50.02 & 12.18 & 23.70 & 89.82 & 56.34 & 18.94 \\[-2pt]
 & {\fontsize{6}{7}\selectfont$\pm$0.78} & {\fontsize{6}{7}\selectfont$\pm$0.08} & {\fontsize{6}{7}\selectfont$\pm$0.50} & {\fontsize{6}{7}\selectfont$\pm$0.32} & {\fontsize{6}{7}\selectfont$\pm$0.41} & {\fontsize{6}{7}\selectfont$\pm$0.46} & {\fontsize{6}{7}\selectfont$\pm$0.41} & {\fontsize{6}{7}\selectfont$\pm$0.26} & {\fontsize{6}{7}\selectfont$\pm$0.50} & {\fontsize{6}{7}\selectfont$\pm$0.54} & {\fontsize{6}{7}\selectfont$\pm$0.53} & {\fontsize{6}{7}\selectfont$\pm$0.32} & {\fontsize{6}{7}\selectfont$\pm$0.91} & {\fontsize{6}{7}\selectfont$\pm$0.62} & {\fontsize{6}{7}\selectfont$\pm$0.13} & {\fontsize{6}{7}\selectfont$\pm$0.51} \\[1pt]
\multirow{2}{*}{PANDA} & 29.87 & 80.68 & 64.85 & 29.81 & 11.11 & 90.25 & 56.20 & 14.25 & 19.23 & 86.87 & 55.70 & 20.52 & 35.20 & 77.96 & 67.85 & 33.88 \\[-2pt]
 & {\fontsize{6}{7}\selectfont$\pm$0.59} & {\fontsize{6}{7}\selectfont$\pm$0.50} & {\fontsize{6}{7}\selectfont$\pm$0.37} & {\fontsize{6}{7}\selectfont$\pm$0.62} & {\fontsize{6}{7}\selectfont$\pm$0.45} & {\fontsize{6}{7}\selectfont$\pm$0.65} & {\fontsize{6}{7}\selectfont$\pm$0.25} & {\fontsize{6}{7}\selectfont$\pm$0.70} & {\fontsize{6}{7}\selectfont$\pm$0.45} & {\fontsize{6}{7}\selectfont$\pm$0.56} & {\fontsize{6}{7}\selectfont$\pm$0.04} & {\fontsize{6}{7}\selectfont$\pm$0.29} & {\fontsize{6}{7}\selectfont$\pm$0.43} & {\fontsize{6}{7}\selectfont$\pm$0.35} & {\fontsize{6}{7}\selectfont$\pm$0.19} & {\fontsize{6}{7}\selectfont$\pm$0.13} \\[1pt]
\multirow{2}{*}{\ensuremath{\text{PANDA}_{\mathit{iso}}}} & 28.27 & 82.30 & 63.18 & 27.85 & 13.05 & 88.50 & 57.94 & 16.59 & 21.50 & 85.15 & 55.84 & 22.77 & 38.45 & 63.13 & 78.04 & 45.49 \\[-2pt]
 & {\fontsize{6}{7}\selectfont$\pm$0.33} & {\fontsize{6}{7}\selectfont$\pm$0.06} & {\fontsize{6}{7}\selectfont$\pm$0.57} & {\fontsize{6}{7}\selectfont$\pm$0.19} & {\fontsize{6}{7}\selectfont$\pm$0.26} & {\fontsize{6}{7}\selectfont$\pm$0.18} & {\fontsize{6}{7}\selectfont$\pm$0.49} & {\fontsize{6}{7}\selectfont$\pm$0.28} & {\fontsize{6}{7}\selectfont$\pm$0.30} & {\fontsize{6}{7}\selectfont$\pm$0.57} & {\fontsize{6}{7}\selectfont$\pm$0.28} & {\fontsize{6}{7}\selectfont$\pm$0.33} & {\fontsize{6}{7}\selectfont$\pm$1.04} & {\fontsize{6}{7}\selectfont$\pm$0.18} & {\fontsize{6}{7}\selectfont$\pm$0.03} & {\fontsize{6}{7}\selectfont$\pm$0.40} \\
\bottomrule
\end{tabular}\\\noalign{\vskip 3pt}
\begin{tabular}{l|>{\centering\arraybackslash}p{25pt}>{\centering\arraybackslash}p{25pt}>{\centering\arraybackslash}p{25pt}>{\columncolor{gray!10}\centering\arraybackslash}p{25pt}|>{\centering\arraybackslash}p{25pt}>{\centering\arraybackslash}p{25pt}>{\centering\arraybackslash}p{25pt}>{\columncolor{gray!10}\centering\arraybackslash}p{25pt}|>{\centering\arraybackslash}p{25pt}>{\centering\arraybackslash}p{25pt}>{\centering\arraybackslash}p{25pt}>{\columncolor{gray!10}\centering\arraybackslash}p{25pt}}
\toprule
\multirow{2}{*}{\textbf{Method}} & \multicolumn{4}{c|}{\textbf{Pixelate / Rain}} & \multicolumn{4}{c|}{\textbf{JPEG compression / Crowd}} & \multicolumn{4}{c}{\textbf{Mean Performance}} \\
 & {\fontsize{6}{7}\selectfont Acc$\uparrow$} & {\fontsize{6}{7}\selectfont FPR95$\downarrow$} & {\fontsize{6}{7}\selectfont AUROC$\uparrow$} & {\fontsize{6}{7}\selectfont H-score$\uparrow$} & {\fontsize{6}{7}\selectfont Acc$\uparrow$} & {\fontsize{6}{7}\selectfont FPR95$\downarrow$} & {\fontsize{6}{7}\selectfont AUROC$\uparrow$} & {\fontsize{6}{7}\selectfont H-score$\uparrow$} & {\fontsize{6}{7}\selectfont Acc$\uparrow$} & {\fontsize{6}{7}\selectfont FPR95$\downarrow$} & {\fontsize{6}{7}\selectfont AUROC$\uparrow$} & {\fontsize{6}{7}\selectfont H-score$\uparrow$} \\
\midrule
\multirow{2}{*}{No anchor} & 21.41 & 90.96 & 55.24 & 17.08 & 16.74 & 92.20 & 51.88 & 14.48 & 15.94 & 92.14 & 52.38 & 14.19 \\[-2pt]
 & {\fontsize{6}{7}\selectfont$\pm$0.47} & {\fontsize{6}{7}\selectfont$\pm$0.81} & {\fontsize{6}{7}\selectfont$\pm$0.23} & {\fontsize{6}{7}\selectfont$\pm$0.85} & {\fontsize{6}{7}\selectfont$\pm$0.52} & {\fontsize{6}{7}\selectfont$\pm$0.65} & {\fontsize{6}{7}\selectfont$\pm$0.22} & {\fontsize{6}{7}\selectfont$\pm$0.88} & {\fontsize{6}{7}\selectfont$\pm$0.34} & {\fontsize{6}{7}\selectfont$\pm$0.31} & {\fontsize{6}{7}\selectfont$\pm$0.14} & {\fontsize{6}{7}\selectfont$\pm$0.23} \\[1pt]
\multirow{2}{*}{PANDA} & 32.76 & 80.91 & 65.16 & 30.53 & 27.08 & 83.41 & 59.97 & 26.33 & 25.87 & 83.34 & 61.62 & 25.89 \\[-2pt]
 & {\fontsize{6}{7}\selectfont$\pm$0.11} & {\fontsize{6}{7}\selectfont$\pm$0.42} & {\fontsize{6}{7}\selectfont$\pm$0.16} & {\fontsize{6}{7}\selectfont$\pm$0.40} & {\fontsize{6}{7}\selectfont$\pm$0.48} & {\fontsize{6}{7}\selectfont$\pm$0.80} & {\fontsize{6}{7}\selectfont$\pm$0.47} & {\fontsize{6}{7}\selectfont$\pm$0.55} & {\fontsize{6}{7}\selectfont$\pm$0.09} & {\fontsize{6}{7}\selectfont$\pm$0.14} & {\fontsize{6}{7}\selectfont$\pm$0.11} & {\fontsize{6}{7}\selectfont$\pm$0.13} \\[1pt]
\multirow{2}{*}{\ensuremath{\text{PANDA}_{\mathit{iso}}}} & 35.80 & 69.66 & 73.25 & 40.23 & 26.96 & 83.34 & 58.74 & 26.28 & 27.34 & 78.68 & 64.50 & 29.87 \\[-2pt]
 & {\fontsize{6}{7}\selectfont$\pm$0.54} & {\fontsize{6}{7}\selectfont$\pm$1.71} & {\fontsize{6}{7}\selectfont$\pm$0.01} & {\fontsize{6}{7}\selectfont$\pm$0.77} & {\fontsize{6}{7}\selectfont$\pm$0.17} & {\fontsize{6}{7}\selectfont$\pm$0.30} & {\fontsize{6}{7}\selectfont$\pm$0.23} & {\fontsize{6}{7}\selectfont$\pm$0.31} & {\fontsize{6}{7}\selectfont$\pm$0.09} & {\fontsize{6}{7}\selectfont$\pm$0.31} & {\fontsize{6}{7}\selectfont$\pm$0.26} & {\fontsize{6}{7}\selectfont$\pm$0.14} \\
\bottomrule
\end{tabular}
\end{tabular}
\end{table}

\begin{table}[!htbp]
\centering
\caption{Long-term results on HAC (V+A) at round ten, corresponding to Table~\ref{tab:longterm}. For each metric, the first line gives the mean and the line below gives $\pm$ sample standard deviation over two random seeds. Mean Performance averages the six shifts within each seed.}
\label{tab:longterm_shifts_hac_va}
\fontsize{7}{8.4}\selectfont
\setlength{\tabcolsep}{0.9pt}
\begin{tabular}{@{}c@{}}
\begin{tabular}{l|>{\centering\arraybackslash}p{25pt}>{\centering\arraybackslash}p{25pt}>{\centering\arraybackslash}p{25pt}>{\columncolor{gray!10}\centering\arraybackslash}p{25pt}|>{\centering\arraybackslash}p{25pt}>{\centering\arraybackslash}p{25pt}>{\centering\arraybackslash}p{25pt}>{\columncolor{gray!10}\centering\arraybackslash}p{25pt}|>{\centering\arraybackslash}p{25pt}>{\centering\arraybackslash}p{25pt}>{\centering\arraybackslash}p{25pt}>{\columncolor{gray!10}\centering\arraybackslash}p{25pt}|>{\centering\arraybackslash}p{25pt}>{\centering\arraybackslash}p{25pt}>{\centering\arraybackslash}p{25pt}>{\columncolor{gray!10}\centering\arraybackslash}p{25pt}}
\toprule
\multirow{2}{*}{\textbf{Method}} & \multicolumn{4}{c|}{\textbf{H $\to$ A}} & \multicolumn{4}{c|}{\textbf{H $\to$ C}} & \multicolumn{4}{c|}{\textbf{A $\to$ H}} & \multicolumn{4}{c}{\textbf{A $\to$ C}} \\
 & {\fontsize{6}{7}\selectfont Acc$\uparrow$} & {\fontsize{6}{7}\selectfont FPR95$\downarrow$} & {\fontsize{6}{7}\selectfont AUROC$\uparrow$} & {\fontsize{6}{7}\selectfont H-score$\uparrow$} & {\fontsize{6}{7}\selectfont Acc$\uparrow$} & {\fontsize{6}{7}\selectfont FPR95$\downarrow$} & {\fontsize{6}{7}\selectfont AUROC$\uparrow$} & {\fontsize{6}{7}\selectfont H-score$\uparrow$} & {\fontsize{6}{7}\selectfont Acc$\uparrow$} & {\fontsize{6}{7}\selectfont FPR95$\downarrow$} & {\fontsize{6}{7}\selectfont AUROC$\uparrow$} & {\fontsize{6}{7}\selectfont H-score$\uparrow$} & {\fontsize{6}{7}\selectfont Acc$\uparrow$} & {\fontsize{6}{7}\selectfont FPR95$\downarrow$} & {\fontsize{6}{7}\selectfont AUROC$\uparrow$} & {\fontsize{6}{7}\selectfont H-score$\uparrow$} \\
\midrule
\multirow{2}{*}{No anchor} & 37.36 & 55.13 & 80.92 & 48.71 & 22.61 & 100.00 & 53.72 & 0.00 & 27.87 & 67.81 & 70.75 & 36.99 & 16.87 & 80.56 & 66.56 & 23.84 \\[-2pt]
 & {\fontsize{6}{7}\selectfont$\pm$8.51} & {\fontsize{6}{7}\selectfont$\pm$6.79} & {\fontsize{6}{7}\selectfont$\pm$2.17} & {\fontsize{6}{7}\selectfont$\pm$7.81} & {\fontsize{6}{7}\selectfont$\pm$1.04} & {\fontsize{6}{7}\selectfont$\pm$0.00} & {\fontsize{6}{7}\selectfont$\pm$2.50} & {\fontsize{6}{7}\selectfont$\pm$0.00} & {\fontsize{6}{7}\selectfont$\pm$0.87} & {\fontsize{6}{7}\selectfont$\pm$0.15} & {\fontsize{6}{7}\selectfont$\pm$0.92} & {\fontsize{6}{7}\selectfont$\pm$0.49} & {\fontsize{6}{7}\selectfont$\pm$2.27} & {\fontsize{6}{7}\selectfont$\pm$2.92} & {\fontsize{6}{7}\selectfont$\pm$3.27} & {\fontsize{6}{7}\selectfont$\pm$3.13} \\[1pt]
\multirow{2}{*}{PANDA} & 43.76 & 53.75 & 80.95 & 52.79 & 23.76 & 99.91 & 54.59 & 0.27 & 32.91 & 66.47 & 72.66 & 40.54 & 18.80 & 81.16 & 67.08 & 24.71 \\[-2pt]
 & {\fontsize{6}{7}\selectfont$\pm$1.01} & {\fontsize{6}{7}\selectfont$\pm$0.47} & {\fontsize{6}{7}\selectfont$\pm$0.91} & {\fontsize{6}{7}\selectfont$\pm$0.82} & {\fontsize{6}{7}\selectfont$\pm$0.19} & {\fontsize{6}{7}\selectfont$\pm$0.13} & {\fontsize{6}{7}\selectfont$\pm$3.03} & {\fontsize{6}{7}\selectfont$\pm$0.39} & {\fontsize{6}{7}\selectfont$\pm$1.58} & {\fontsize{6}{7}\selectfont$\pm$2.04} & {\fontsize{6}{7}\selectfont$\pm$0.97} & {\fontsize{6}{7}\selectfont$\pm$1.69} & {\fontsize{6}{7}\selectfont$\pm$1.75} & {\fontsize{6}{7}\selectfont$\pm$3.77} & {\fontsize{6}{7}\selectfont$\pm$3.45} & {\fontsize{6}{7}\selectfont$\pm$3.35} \\[1pt]
\multirow{2}{*}{\ensuremath{\text{PANDA}_{\mathit{iso}}}} & 47.30 & 56.40 & 77.91 & 52.71 & 29.23 & 100.00 & 46.72 & 0.00 & 50.65 & 64.64 & 74.88 & 48.88 & 38.60 & 79.41 & 65.53 & 32.87 \\[-2pt]
 & {\fontsize{6}{7}\selectfont$\pm$0.39} & {\fontsize{6}{7}\selectfont$\pm$0.62} & {\fontsize{6}{7}\selectfont$\pm$0.78} & {\fontsize{6}{7}\selectfont$\pm$0.35} & {\fontsize{6}{7}\selectfont$\pm$0.65} & {\fontsize{6}{7}\selectfont$\pm$0.00} & {\fontsize{6}{7}\selectfont$\pm$0.18} & {\fontsize{6}{7}\selectfont$\pm$0.00} & {\fontsize{6}{7}\selectfont$\pm$0.66} & {\fontsize{6}{7}\selectfont$\pm$0.87} & {\fontsize{6}{7}\selectfont$\pm$0.15} & {\fontsize{6}{7}\selectfont$\pm$0.78} & {\fontsize{6}{7}\selectfont$\pm$2.34} & {\fontsize{6}{7}\selectfont$\pm$8.71} & {\fontsize{6}{7}\selectfont$\pm$4.09} & {\fontsize{6}{7}\selectfont$\pm$8.72} \\
\bottomrule
\end{tabular}\\\noalign{\vskip 3pt}
\begin{tabular}{l|>{\centering\arraybackslash}p{25pt}>{\centering\arraybackslash}p{25pt}>{\centering\arraybackslash}p{25pt}>{\columncolor{gray!10}\centering\arraybackslash}p{25pt}|>{\centering\arraybackslash}p{25pt}>{\centering\arraybackslash}p{25pt}>{\centering\arraybackslash}p{25pt}>{\columncolor{gray!10}\centering\arraybackslash}p{25pt}|>{\centering\arraybackslash}p{25pt}>{\centering\arraybackslash}p{25pt}>{\centering\arraybackslash}p{25pt}>{\columncolor{gray!10}\centering\arraybackslash}p{25pt}}
\toprule
\multirow{2}{*}{\textbf{Method}} & \multicolumn{4}{c|}{\textbf{C $\to$ H}} & \multicolumn{4}{c|}{\textbf{C $\to$ A}} & \multicolumn{4}{c}{\textbf{Mean Performance}} \\
 & {\fontsize{6}{7}\selectfont Acc$\uparrow$} & {\fontsize{6}{7}\selectfont FPR95$\downarrow$} & {\fontsize{6}{7}\selectfont AUROC$\uparrow$} & {\fontsize{6}{7}\selectfont H-score$\uparrow$} & {\fontsize{6}{7}\selectfont Acc$\uparrow$} & {\fontsize{6}{7}\selectfont FPR95$\downarrow$} & {\fontsize{6}{7}\selectfont AUROC$\uparrow$} & {\fontsize{6}{7}\selectfont H-score$\uparrow$} & {\fontsize{6}{7}\selectfont Acc$\uparrow$} & {\fontsize{6}{7}\selectfont FPR95$\downarrow$} & {\fontsize{6}{7}\selectfont AUROC$\uparrow$} & {\fontsize{6}{7}\selectfont H-score$\uparrow$} \\
\midrule
\multirow{2}{*}{No anchor} & 37.89 & 54.97 & 81.48 & 49.28 & 40.95 & 52.59 & 82.79 & 52.05 & 30.59 & 68.51 & 72.70 & 35.15 \\[-2pt]
 & {\fontsize{6}{7}\selectfont$\pm$1.48} & {\fontsize{6}{7}\selectfont$\pm$0.87} & {\fontsize{6}{7}\selectfont$\pm$0.30} & {\fontsize{6}{7}\selectfont$\pm$1.22} & {\fontsize{6}{7}\selectfont$\pm$0.94} & {\fontsize{6}{7}\selectfont$\pm$3.04} & {\fontsize{6}{7}\selectfont$\pm$1.34} & {\fontsize{6}{7}\selectfont$\pm$0.90} & {\fontsize{6}{7}\selectfont$\pm$1.45} & {\fontsize{6}{7}\selectfont$\pm$1.32} & {\fontsize{6}{7}\selectfont$\pm$0.48} & {\fontsize{6}{7}\selectfont$\pm$1.21} \\[1pt]
\multirow{2}{*}{PANDA} & 39.80 & 56.99 & 80.46 & 49.34 & 42.99 & 50.06 & 83.01 & 54.21 & 33.67 & 68.06 & 73.12 & 36.98 \\[-2pt]
 & {\fontsize{6}{7}\selectfont$\pm$0.31} & {\fontsize{6}{7}\selectfont$\pm$0.25} & {\fontsize{6}{7}\selectfont$\pm$0.08} & {\fontsize{6}{7}\selectfont$\pm$0.28} & {\fontsize{6}{7}\selectfont$\pm$0.39} & {\fontsize{6}{7}\selectfont$\pm$2.11} & {\fontsize{6}{7}\selectfont$\pm$1.47} & {\fontsize{6}{7}\selectfont$\pm$1.24} & {\fontsize{6}{7}\selectfont$\pm$0.29} & {\fontsize{6}{7}\selectfont$\pm$0.16} & {\fontsize{6}{7}\selectfont$\pm$0.83} & {\fontsize{6}{7}\selectfont$\pm$0.05} \\[1pt]
\multirow{2}{*}{\ensuremath{\text{PANDA}_{\mathit{iso}}}} & 46.32 & 61.61 & 76.09 & 49.36 & 49.45 & 50.61 & 81.47 & 56.71 & 43.59 & 68.78 & 70.43 & 40.09 \\[-2pt]
 & {\fontsize{6}{7}\selectfont$\pm$1.17} & {\fontsize{6}{7}\selectfont$\pm$0.15} & {\fontsize{6}{7}\selectfont$\pm$0.46} & {\fontsize{6}{7}\selectfont$\pm$0.59} & {\fontsize{6}{7}\selectfont$\pm$5.78} & {\fontsize{6}{7}\selectfont$\pm$12.10} & {\fontsize{6}{7}\selectfont$\pm$4.41} & {\fontsize{6}{7}\selectfont$\pm$8.64} & {\fontsize{6}{7}\selectfont$\pm$0.92} & {\fontsize{6}{7}\selectfont$\pm$0.63} & {\fontsize{6}{7}\selectfont$\pm$0.25} & {\fontsize{6}{7}\selectfont$\pm$0.16} \\
\bottomrule
\end{tabular}
\end{tabular}
\end{table}

\begin{table}[!htbp]
\centering
\caption{Long-term results on HAC (V+F) at round ten, corresponding to Table~\ref{tab:longterm}. For each metric, the first line gives the mean and the line below gives $\pm$ sample standard deviation over two random seeds. Mean Performance averages the six shifts within each seed.}
\label{tab:longterm_shifts_hac_vf}
\fontsize{7}{8.4}\selectfont
\setlength{\tabcolsep}{0.9pt}
\begin{tabular}{@{}c@{}}
\begin{tabular}{l|>{\centering\arraybackslash}p{25pt}>{\centering\arraybackslash}p{25pt}>{\centering\arraybackslash}p{25pt}>{\columncolor{gray!10}\centering\arraybackslash}p{25pt}|>{\centering\arraybackslash}p{25pt}>{\centering\arraybackslash}p{25pt}>{\centering\arraybackslash}p{25pt}>{\columncolor{gray!10}\centering\arraybackslash}p{25pt}|>{\centering\arraybackslash}p{25pt}>{\centering\arraybackslash}p{25pt}>{\centering\arraybackslash}p{25pt}>{\columncolor{gray!10}\centering\arraybackslash}p{25pt}|>{\centering\arraybackslash}p{25pt}>{\centering\arraybackslash}p{25pt}>{\centering\arraybackslash}p{25pt}>{\columncolor{gray!10}\centering\arraybackslash}p{25pt}}
\toprule
\multirow{2}{*}{\textbf{Method}} & \multicolumn{4}{c|}{\textbf{H $\to$ A}} & \multicolumn{4}{c|}{\textbf{H $\to$ C}} & \multicolumn{4}{c|}{\textbf{A $\to$ H}} & \multicolumn{4}{c}{\textbf{A $\to$ C}} \\
 & {\fontsize{6}{7}\selectfont Acc$\uparrow$} & {\fontsize{6}{7}\selectfont FPR95$\downarrow$} & {\fontsize{6}{7}\selectfont AUROC$\uparrow$} & {\fontsize{6}{7}\selectfont H-score$\uparrow$} & {\fontsize{6}{7}\selectfont Acc$\uparrow$} & {\fontsize{6}{7}\selectfont FPR95$\downarrow$} & {\fontsize{6}{7}\selectfont AUROC$\uparrow$} & {\fontsize{6}{7}\selectfont H-score$\uparrow$} & {\fontsize{6}{7}\selectfont Acc$\uparrow$} & {\fontsize{6}{7}\selectfont FPR95$\downarrow$} & {\fontsize{6}{7}\selectfont AUROC$\uparrow$} & {\fontsize{6}{7}\selectfont H-score$\uparrow$} & {\fontsize{6}{7}\selectfont Acc$\uparrow$} & {\fontsize{6}{7}\selectfont FPR95$\downarrow$} & {\fontsize{6}{7}\selectfont AUROC$\uparrow$} & {\fontsize{6}{7}\selectfont H-score$\uparrow$} \\
\midrule
\multirow{2}{*}{No anchor} & 70.09 & 0.99 & 99.74 & 87.22 & 42.14 & 69.49 & 86.25 & 35.20 & 53.28 & 30.61 & 88.63 & 66.77 & 36.03 & 97.33 & 62.64 & 6.82 \\[-2pt]
 & {\fontsize{6}{7}\selectfont$\pm$1.56} & {\fontsize{6}{7}\selectfont$\pm$0.00} & {\fontsize{6}{7}\selectfont$\pm$0.02} & {\fontsize{6}{7}\selectfont$\pm$0.81} & {\fontsize{6}{7}\selectfont$\pm$0.19} & {\fontsize{6}{7}\selectfont$\pm$35.10} & {\fontsize{6}{7}\selectfont$\pm$0.78} & {\fontsize{6}{7}\selectfont$\pm$29.66} & {\fontsize{6}{7}\selectfont$\pm$20.80} & {\fontsize{6}{7}\selectfont$\pm$37.27} & {\fontsize{6}{7}\selectfont$\pm$14.78} & {\fontsize{6}{7}\selectfont$\pm$25.94} & {\fontsize{6}{7}\selectfont$\pm$20.02} & {\fontsize{6}{7}\selectfont$\pm$3.77} & {\fontsize{6}{7}\selectfont$\pm$26.21} & {\fontsize{6}{7}\selectfont$\pm$9.65} \\[1pt]
\multirow{2}{*}{PANDA} & 70.58 & 1.38 & 99.72 & 87.37 & 42.42 & 57.35 & 88.89 & 42.88 & 53.79 & 29.02 & 89.44 & 67.80 & 36.44 & 98.12 & 61.17 & 5.03 \\[-2pt]
 & {\fontsize{6}{7}\selectfont$\pm$2.11} & {\fontsize{6}{7}\selectfont$\pm$0.39} & {\fontsize{6}{7}\selectfont$\pm$0.06} & {\fontsize{6}{7}\selectfont$\pm$1.19} & {\fontsize{6}{7}\selectfont$\pm$5.13} & {\fontsize{6}{7}\selectfont$\pm$47.96} & {\fontsize{6}{7}\selectfont$\pm$7.25} & {\fontsize{6}{7}\selectfont$\pm$32.78} & {\fontsize{6}{7}\selectfont$\pm$20.49} & {\fontsize{6}{7}\selectfont$\pm$34.82} & {\fontsize{6}{7}\selectfont$\pm$13.63} & {\fontsize{6}{7}\selectfont$\pm$24.64} & {\fontsize{6}{7}\selectfont$\pm$19.04} & {\fontsize{6}{7}\selectfont$\pm$2.66} & {\fontsize{6}{7}\selectfont$\pm$22.86} & {\fontsize{6}{7}\selectfont$\pm$7.11} \\[1pt]
\multirow{2}{*}{\ensuremath{\text{PANDA}_{\mathit{iso}}}} & 69.98 & 2.26 & 99.54 & 86.78 & 42.56 & 95.68 & 67.99 & 10.05 & 56.81 & 60.31 & 78.84 & 54.05 & 49.54 & 90.12 & 79.31 & 19.00 \\[-2pt]
 & {\fontsize{6}{7}\selectfont$\pm$0.78} & {\fontsize{6}{7}\selectfont$\pm$0.23} & {\fontsize{6}{7}\selectfont$\pm$0.19} & {\fontsize{6}{7}\selectfont$\pm$0.51} & {\fontsize{6}{7}\selectfont$\pm$4.03} & {\fontsize{6}{7}\selectfont$\pm$5.85} & {\fontsize{6}{7}\selectfont$\pm$12.04} & {\fontsize{6}{7}\selectfont$\pm$13.45} & {\fontsize{6}{7}\selectfont$\pm$2.45} & {\fontsize{6}{7}\selectfont$\pm$3.62} & {\fontsize{6}{7}\selectfont$\pm$1.17} & {\fontsize{6}{7}\selectfont$\pm$3.16} & {\fontsize{6}{7}\selectfont$\pm$0.65} & {\fontsize{6}{7}\selectfont$\pm$12.54} & {\fontsize{6}{7}\selectfont$\pm$3.54} & {\fontsize{6}{7}\selectfont$\pm$22.72} \\
\bottomrule
\end{tabular}\\\noalign{\vskip 3pt}
\begin{tabular}{l|>{\centering\arraybackslash}p{25pt}>{\centering\arraybackslash}p{25pt}>{\centering\arraybackslash}p{25pt}>{\columncolor{gray!10}\centering\arraybackslash}p{25pt}|>{\centering\arraybackslash}p{25pt}>{\centering\arraybackslash}p{25pt}>{\centering\arraybackslash}p{25pt}>{\columncolor{gray!10}\centering\arraybackslash}p{25pt}|>{\centering\arraybackslash}p{25pt}>{\centering\arraybackslash}p{25pt}>{\centering\arraybackslash}p{25pt}>{\columncolor{gray!10}\centering\arraybackslash}p{25pt}}
\toprule
\multirow{2}{*}{\textbf{Method}} & \multicolumn{4}{c|}{\textbf{C $\to$ H}} & \multicolumn{4}{c|}{\textbf{C $\to$ A}} & \multicolumn{4}{c}{\textbf{Mean Performance}} \\
 & {\fontsize{6}{7}\selectfont Acc$\uparrow$} & {\fontsize{6}{7}\selectfont FPR95$\downarrow$} & {\fontsize{6}{7}\selectfont AUROC$\uparrow$} & {\fontsize{6}{7}\selectfont H-score$\uparrow$} & {\fontsize{6}{7}\selectfont Acc$\uparrow$} & {\fontsize{6}{7}\selectfont FPR95$\downarrow$} & {\fontsize{6}{7}\selectfont AUROC$\uparrow$} & {\fontsize{6}{7}\selectfont H-score$\uparrow$} & {\fontsize{6}{7}\selectfont Acc$\uparrow$} & {\fontsize{6}{7}\selectfont FPR95$\downarrow$} & {\fontsize{6}{7}\selectfont AUROC$\uparrow$} & {\fontsize{6}{7}\selectfont H-score$\uparrow$} \\
\midrule
\multirow{2}{*}{No anchor} & 38.75 & 57.79 & 74.16 & 47.57 & 51.99 & 50.17 & 79.40 & 57.79 & 48.71 & 51.06 & 81.80 & 50.23 \\[-2pt]
 & {\fontsize{6}{7}\selectfont$\pm$0.66} & {\fontsize{6}{7}\selectfont$\pm$4.23} & {\fontsize{6}{7}\selectfont$\pm$2.61} & {\fontsize{6}{7}\selectfont$\pm$1.82} & {\fontsize{6}{7}\selectfont$\pm$2.34} & {\fontsize{6}{7}\selectfont$\pm$3.67} & {\fontsize{6}{7}\selectfont$\pm$0.22} & {\fontsize{6}{7}\selectfont$\pm$2.65} & {\fontsize{6}{7}\selectfont$\pm$0.34} & {\fontsize{6}{7}\selectfont$\pm$11.34} & {\fontsize{6}{7}\selectfont$\pm$2.18} & {\fontsize{6}{7}\selectfont$\pm$7.66} \\[1pt]
\multirow{2}{*}{PANDA} & 40.84 & 57.43 & 74.91 & 48.89 & 52.98 & 48.29 & 80.80 & 59.29 & 49.51 & 48.60 & 82.49 & 51.88 \\[-2pt]
 & {\fontsize{6}{7}\selectfont$\pm$0.15} & {\fontsize{6}{7}\selectfont$\pm$3.21} & {\fontsize{6}{7}\selectfont$\pm$2.51} & {\fontsize{6}{7}\selectfont$\pm$1.70} & {\fontsize{6}{7}\selectfont$\pm$2.34} & {\fontsize{6}{7}\selectfont$\pm$2.89} & {\fontsize{6}{7}\selectfont$\pm$0.02} & {\fontsize{6}{7}\selectfont$\pm$2.25} & {\fontsize{6}{7}\selectfont$\pm$1.16} & {\fontsize{6}{7}\selectfont$\pm$13.23} & {\fontsize{6}{7}\selectfont$\pm$0.75} & {\fontsize{6}{7}\selectfont$\pm$8.28} \\[1pt]
\multirow{2}{*}{\ensuremath{\text{PANDA}_{\mathit{iso}}}} & 60.71 & 48.20 & 81.38 & 62.41 & 57.84 & 46.25 & 81.20 & 62.23 & 56.24 & 57.14 & 81.38 & 49.09 \\[-2pt]
 & {\fontsize{6}{7}\selectfont$\pm$1.33} & {\fontsize{6}{7}\selectfont$\pm$0.66} & {\fontsize{6}{7}\selectfont$\pm$0.77} & {\fontsize{6}{7}\selectfont$\pm$0.94} & {\fontsize{6}{7}\selectfont$\pm$0.78} & {\fontsize{6}{7}\selectfont$\pm$0.78} & {\fontsize{6}{7}\selectfont$\pm$0.26} & {\fontsize{6}{7}\selectfont$\pm$0.60} & {\fontsize{6}{7}\selectfont$\pm$0.07} & {\fontsize{6}{7}\selectfont$\pm$1.74} & {\fontsize{6}{7}\selectfont$\pm$1.02} & {\fontsize{6}{7}\selectfont$\pm$2.21} \\
\bottomrule
\end{tabular}
\end{tabular}
\end{table}

\begin{table}[!htbp]
\centering
\caption{Long-term results on HAC (F+A) at round ten, corresponding to Table~\ref{tab:longterm}. For each metric, the first line gives the mean and the line below gives $\pm$ sample standard deviation over two random seeds. Mean Performance averages the six shifts within each seed.}
\label{tab:longterm_shifts_hac_fa}
\fontsize{7}{8.4}\selectfont
\setlength{\tabcolsep}{0.9pt}
\begin{tabular}{@{}c@{}}
\begin{tabular}{l|>{\centering\arraybackslash}p{25pt}>{\centering\arraybackslash}p{25pt}>{\centering\arraybackslash}p{25pt}>{\columncolor{gray!10}\centering\arraybackslash}p{25pt}|>{\centering\arraybackslash}p{25pt}>{\centering\arraybackslash}p{25pt}>{\centering\arraybackslash}p{25pt}>{\columncolor{gray!10}\centering\arraybackslash}p{25pt}|>{\centering\arraybackslash}p{25pt}>{\centering\arraybackslash}p{25pt}>{\centering\arraybackslash}p{25pt}>{\columncolor{gray!10}\centering\arraybackslash}p{25pt}|>{\centering\arraybackslash}p{25pt}>{\centering\arraybackslash}p{25pt}>{\centering\arraybackslash}p{25pt}>{\columncolor{gray!10}\centering\arraybackslash}p{25pt}}
\toprule
\multirow{2}{*}{\textbf{Method}} & \multicolumn{4}{c|}{\textbf{H $\to$ A}} & \multicolumn{4}{c|}{\textbf{H $\to$ C}} & \multicolumn{4}{c|}{\textbf{A $\to$ H}} & \multicolumn{4}{c}{\textbf{A $\to$ C}} \\
 & {\fontsize{6}{7}\selectfont Acc$\uparrow$} & {\fontsize{6}{7}\selectfont FPR95$\downarrow$} & {\fontsize{6}{7}\selectfont AUROC$\uparrow$} & {\fontsize{6}{7}\selectfont H-score$\uparrow$} & {\fontsize{6}{7}\selectfont Acc$\uparrow$} & {\fontsize{6}{7}\selectfont FPR95$\downarrow$} & {\fontsize{6}{7}\selectfont AUROC$\uparrow$} & {\fontsize{6}{7}\selectfont H-score$\uparrow$} & {\fontsize{6}{7}\selectfont Acc$\uparrow$} & {\fontsize{6}{7}\selectfont FPR95$\downarrow$} & {\fontsize{6}{7}\selectfont AUROC$\uparrow$} & {\fontsize{6}{7}\selectfont H-score$\uparrow$} & {\fontsize{6}{7}\selectfont Acc$\uparrow$} & {\fontsize{6}{7}\selectfont FPR95$\downarrow$} & {\fontsize{6}{7}\selectfont AUROC$\uparrow$} & {\fontsize{6}{7}\selectfont H-score$\uparrow$} \\
\midrule
\multirow{2}{*}{No anchor} & 36.92 & 30.24 & 91.64 & 57.24 & 15.44 & 78.31 & 71.29 & 23.99 & 17.77 & 85.08 & 62.90 & 21.51 & 16.87 & 88.88 & 59.37 & 17.95 \\[-2pt]
 & {\fontsize{6}{7}\selectfont$\pm$4.92} & {\fontsize{6}{7}\selectfont$\pm$2.97} & {\fontsize{6}{7}\selectfont$\pm$0.90} & {\fontsize{6}{7}\selectfont$\pm$4.74} & {\fontsize{6}{7}\selectfont$\pm$0.39} & {\fontsize{6}{7}\selectfont$\pm$1.69} & {\fontsize{6}{7}\selectfont$\pm$0.80} & {\fontsize{6}{7}\selectfont$\pm$0.35} & {\fontsize{6}{7}\selectfont$\pm$1.07} & {\fontsize{6}{7}\selectfont$\pm$2.96} & {\fontsize{6}{7}\selectfont$\pm$4.30} & {\fontsize{6}{7}\selectfont$\pm$2.76} & {\fontsize{6}{7}\selectfont$\pm$0.32} & {\fontsize{6}{7}\selectfont$\pm$2.86} & {\fontsize{6}{7}\selectfont$\pm$5.13} & {\fontsize{6}{7}\selectfont$\pm$2.81} \\[1pt]
\multirow{2}{*}{PANDA} & 46.47 & 23.12 & 93.49 & 66.33 & 18.15 & 80.24 & 70.97 & 25.04 & 21.12 & 82.16 & 65.29 & 25.19 & 18.84 & 86.21 & 61.64 & 21.12 \\[-2pt]
 & {\fontsize{6}{7}\selectfont$\pm$1.09} & {\fontsize{6}{7}\selectfont$\pm$1.01} & {\fontsize{6}{7}\selectfont$\pm$0.64} & {\fontsize{6}{7}\selectfont$\pm$1.10} & {\fontsize{6}{7}\selectfont$\pm$0.58} & {\fontsize{6}{7}\selectfont$\pm$0.78} & {\fontsize{6}{7}\selectfont$\pm$0.38} & {\fontsize{6}{7}\selectfont$\pm$0.80} & {\fontsize{6}{7}\selectfont$\pm$1.33} & {\fontsize{6}{7}\selectfont$\pm$3.93} & {\fontsize{6}{7}\selectfont$\pm$3.52} & {\fontsize{6}{7}\selectfont$\pm$3.45} & {\fontsize{6}{7}\selectfont$\pm$0.39} & {\fontsize{6}{7}\selectfont$\pm$1.95} & {\fontsize{6}{7}\selectfont$\pm$3.90} & {\fontsize{6}{7}\selectfont$\pm$1.85} \\[1pt]
\multirow{2}{*}{\ensuremath{\text{PANDA}_{\mathit{iso}}}} & 55.79 & 15.56 & 96.12 & 74.68 & 19.35 & 77.71 & 70.93 & 27.07 & 27.29 & 76.17 & 72.85 & 32.47 & 23.16 & 87.04 & 61.74 & 21.95 \\[-2pt]
 & {\fontsize{6}{7}\selectfont$\pm$1.33} & {\fontsize{6}{7}\selectfont$\pm$2.19} & {\fontsize{6}{7}\selectfont$\pm$1.27} & {\fontsize{6}{7}\selectfont$\pm$1.62} & {\fontsize{6}{7}\selectfont$\pm$0.32} & {\fontsize{6}{7}\selectfont$\pm$2.92} & {\fontsize{6}{7}\selectfont$\pm$0.88} & {\fontsize{6}{7}\selectfont$\pm$1.70} & {\fontsize{6}{7}\selectfont$\pm$0.05} & {\fontsize{6}{7}\selectfont$\pm$1.48} & {\fontsize{6}{7}\selectfont$\pm$0.03} & {\fontsize{6}{7}\selectfont$\pm$0.94} & {\fontsize{6}{7}\selectfont$\pm$0.65} & {\fontsize{6}{7}\selectfont$\pm$0.78} & {\fontsize{6}{7}\selectfont$\pm$0.35} & {\fontsize{6}{7}\selectfont$\pm$0.57} \\
\bottomrule
\end{tabular}\\\noalign{\vskip 3pt}
\begin{tabular}{l|>{\centering\arraybackslash}p{25pt}>{\centering\arraybackslash}p{25pt}>{\centering\arraybackslash}p{25pt}>{\columncolor{gray!10}\centering\arraybackslash}p{25pt}|>{\centering\arraybackslash}p{25pt}>{\centering\arraybackslash}p{25pt}>{\centering\arraybackslash}p{25pt}>{\columncolor{gray!10}\centering\arraybackslash}p{25pt}|>{\centering\arraybackslash}p{25pt}>{\centering\arraybackslash}p{25pt}>{\centering\arraybackslash}p{25pt}>{\columncolor{gray!10}\centering\arraybackslash}p{25pt}}
\toprule
\multirow{2}{*}{\textbf{Method}} & \multicolumn{4}{c|}{\textbf{C $\to$ H}} & \multicolumn{4}{c|}{\textbf{C $\to$ A}} & \multicolumn{4}{c}{\textbf{Mean Performance}} \\
 & {\fontsize{6}{7}\selectfont Acc$\uparrow$} & {\fontsize{6}{7}\selectfont FPR95$\downarrow$} & {\fontsize{6}{7}\selectfont AUROC$\uparrow$} & {\fontsize{6}{7}\selectfont H-score$\uparrow$} & {\fontsize{6}{7}\selectfont Acc$\uparrow$} & {\fontsize{6}{7}\selectfont FPR95$\downarrow$} & {\fontsize{6}{7}\selectfont AUROC$\uparrow$} & {\fontsize{6}{7}\selectfont H-score$\uparrow$} & {\fontsize{6}{7}\selectfont Acc$\uparrow$} & {\fontsize{6}{7}\selectfont FPR95$\downarrow$} & {\fontsize{6}{7}\selectfont AUROC$\uparrow$} & {\fontsize{6}{7}\selectfont H-score$\uparrow$} \\
\midrule
\multirow{2}{*}{No anchor} & 15.75 & 87.09 & 63.29 & 19.01 & 17.11 & 79.42 & 69.05 & 24.60 & 19.98 & 74.84 & 69.59 & 27.38 \\[-2pt]
 & {\fontsize{6}{7}\selectfont$\pm$1.58} & {\fontsize{6}{7}\selectfont$\pm$1.84} & {\fontsize{6}{7}\selectfont$\pm$0.48} & {\fontsize{6}{7}\selectfont$\pm$0.58} & {\fontsize{6}{7}\selectfont$\pm$0.47} & {\fontsize{6}{7}\selectfont$\pm$3.98} & {\fontsize{6}{7}\selectfont$\pm$1.23} & {\fontsize{6}{7}\selectfont$\pm$2.30} & {\fontsize{6}{7}\selectfont$\pm$0.29} & {\fontsize{6}{7}\selectfont$\pm$0.40} & {\fontsize{6}{7}\selectfont$\pm$0.03} & {\fontsize{6}{7}\selectfont$\pm$0.57} \\[1pt]
\multirow{2}{*}{PANDA} & 18.28 & 82.23 & 69.20 & 23.91 & 20.75 & 76.21 & 72.50 & 28.72 & 23.94 & 71.70 & 72.18 & 31.72 \\[-2pt]
 & {\fontsize{6}{7}\selectfont$\pm$0.46} & {\fontsize{6}{7}\selectfont$\pm$0.87} & {\fontsize{6}{7}\selectfont$\pm$0.63} & {\fontsize{6}{7}\selectfont$\pm$0.81} & {\fontsize{6}{7}\selectfont$\pm$0.94} & {\fontsize{6}{7}\selectfont$\pm$3.51} & {\fontsize{6}{7}\selectfont$\pm$0.32} & {\fontsize{6}{7}\selectfont$\pm$1.14} & {\fontsize{6}{7}\selectfont$\pm$0.01} & {\fontsize{6}{7}\selectfont$\pm$0.81} & {\fontsize{6}{7}\selectfont$\pm$0.07} & {\fontsize{6}{7}\selectfont$\pm$0.37} \\[1pt]
\multirow{2}{*}{\ensuremath{\text{PANDA}_{\mathit{iso}}}} & 23.86 & 78.26 & 71.73 & 29.42 & 25.22 & 75.77 & 72.83 & 31.68 & 29.11 & 68.42 & 74.37 & 36.21 \\[-2pt]
 & {\fontsize{6}{7}\selectfont$\pm$0.41} & {\fontsize{6}{7}\selectfont$\pm$1.68} & {\fontsize{6}{7}\selectfont$\pm$0.89} & {\fontsize{6}{7}\selectfont$\pm$0.77} & {\fontsize{6}{7}\selectfont$\pm$0.55} & {\fontsize{6}{7}\selectfont$\pm$1.64} & {\fontsize{6}{7}\selectfont$\pm$0.14} & {\fontsize{6}{7}\selectfont$\pm$1.21} & {\fontsize{6}{7}\selectfont$\pm$0.29} & {\fontsize{6}{7}\selectfont$\pm$0.05} & {\fontsize{6}{7}\selectfont$\pm$0.17} & {\fontsize{6}{7}\selectfont$\pm$0.07} \\
\bottomrule
\end{tabular}
\end{tabular}
\end{table}

\begin{table}[!htbp]
\centering
\caption{Long-term results on HAC (V+A+F) at round ten, corresponding to Table~\ref{tab:longterm}. For each metric, the first line gives the mean and the line below gives $\pm$ sample standard deviation over two random seeds. Mean Performance averages the six shifts within each seed.}
\label{tab:longterm_shifts_hac_vaf}
\fontsize{7}{8.4}\selectfont
\setlength{\tabcolsep}{0.9pt}
\begin{tabular}{@{}c@{}}
\begin{tabular}{l|>{\centering\arraybackslash}p{25pt}>{\centering\arraybackslash}p{25pt}>{\centering\arraybackslash}p{25pt}>{\columncolor{gray!10}\centering\arraybackslash}p{25pt}|>{\centering\arraybackslash}p{25pt}>{\centering\arraybackslash}p{25pt}>{\centering\arraybackslash}p{25pt}>{\columncolor{gray!10}\centering\arraybackslash}p{25pt}|>{\centering\arraybackslash}p{25pt}>{\centering\arraybackslash}p{25pt}>{\centering\arraybackslash}p{25pt}>{\columncolor{gray!10}\centering\arraybackslash}p{25pt}|>{\centering\arraybackslash}p{25pt}>{\centering\arraybackslash}p{25pt}>{\centering\arraybackslash}p{25pt}>{\columncolor{gray!10}\centering\arraybackslash}p{25pt}}
\toprule
\multirow{2}{*}{\textbf{Method}} & \multicolumn{4}{c|}{\textbf{H $\to$ A}} & \multicolumn{4}{c|}{\textbf{H $\to$ C}} & \multicolumn{4}{c|}{\textbf{A $\to$ H}} & \multicolumn{4}{c}{\textbf{A $\to$ C}} \\
 & {\fontsize{6}{7}\selectfont Acc$\uparrow$} & {\fontsize{6}{7}\selectfont FPR95$\downarrow$} & {\fontsize{6}{7}\selectfont AUROC$\uparrow$} & {\fontsize{6}{7}\selectfont H-score$\uparrow$} & {\fontsize{6}{7}\selectfont Acc$\uparrow$} & {\fontsize{6}{7}\selectfont FPR95$\downarrow$} & {\fontsize{6}{7}\selectfont AUROC$\uparrow$} & {\fontsize{6}{7}\selectfont H-score$\uparrow$} & {\fontsize{6}{7}\selectfont Acc$\uparrow$} & {\fontsize{6}{7}\selectfont FPR95$\downarrow$} & {\fontsize{6}{7}\selectfont AUROC$\uparrow$} & {\fontsize{6}{7}\selectfont H-score$\uparrow$} & {\fontsize{6}{7}\selectfont Acc$\uparrow$} & {\fontsize{6}{7}\selectfont FPR95$\downarrow$} & {\fontsize{6}{7}\selectfont AUROC$\uparrow$} & {\fontsize{6}{7}\selectfont H-score$\uparrow$} \\
\midrule
\multirow{2}{*}{No anchor} & 38.30 & 54.42 & 79.50 & 49.12 & 20.59 & 86.35 & 63.72 & 21.47 & 34.68 & 63.45 & 71.77 & 42.74 & 20.68 & 95.08 & 59.62 & 9.55 \\[-2pt]
 & {\fontsize{6}{7}\selectfont$\pm$8.90} & {\fontsize{6}{7}\selectfont$\pm$19.04} & {\fontsize{6}{7}\selectfont$\pm$8.59} & {\fontsize{6}{7}\selectfont$\pm$13.64} & {\fontsize{6}{7}\selectfont$\pm$1.95} & {\fontsize{6}{7}\selectfont$\pm$5.91} & {\fontsize{6}{7}\selectfont$\pm$3.51} & {\fontsize{6}{7}\selectfont$\pm$5.99} & {\fontsize{6}{7}\selectfont$\pm$2.04} & {\fontsize{6}{7}\selectfont$\pm$1.33} & {\fontsize{6}{7}\selectfont$\pm$0.60} & {\fontsize{6}{7}\selectfont$\pm$0.36} & {\fontsize{6}{7}\selectfont$\pm$0.13} & {\fontsize{6}{7}\selectfont$\pm$6.17} & {\fontsize{6}{7}\selectfont$\pm$7.14} & {\fontsize{6}{7}\selectfont$\pm$11.25} \\[1pt]
\multirow{2}{*}{PANDA} & 38.08 & 56.62 & 79.35 & 48.09 & 24.54 & 86.35 & 63.67 & 22.93 & 36.16 & 62.51 & 73.01 & 44.09 & 20.82 & 96.51 & 58.01 & 7.28 \\[-2pt]
 & {\fontsize{6}{7}\selectfont$\pm$5.31} & {\fontsize{6}{7}\selectfont$\pm$15.77} & {\fontsize{6}{7}\selectfont$\pm$6.28} & {\fontsize{6}{7}\selectfont$\pm$10.30} & {\fontsize{6}{7}\selectfont$\pm$1.82} & {\fontsize{6}{7}\selectfont$\pm$4.48} & {\fontsize{6}{7}\selectfont$\pm$3.98} & {\fontsize{6}{7}\selectfont$\pm$5.04} & {\fontsize{6}{7}\selectfont$\pm$0.15} & {\fontsize{6}{7}\selectfont$\pm$1.12} & {\fontsize{6}{7}\selectfont$\pm$0.65} & {\fontsize{6}{7}\selectfont$\pm$0.52} & {\fontsize{6}{7}\selectfont$\pm$0.45} & {\fontsize{6}{7}\selectfont$\pm$4.94} & {\fontsize{6}{7}\selectfont$\pm$8.34} & {\fontsize{6}{7}\selectfont$\pm$10.29} \\[1pt]
\multirow{2}{*}{\ensuremath{\text{PANDA}_{\mathit{iso}}}} & 48.68 & 66.67 & 75.26 & 46.96 & 33.32 & 88.88 & 58.48 & 21.89 & 46.57 & 59.59 & 76.16 & 50.55 & 30.15 & 90.21 & 57.98 & 19.07 \\[-2pt]
 & {\fontsize{6}{7}\selectfont$\pm$1.72} & {\fontsize{6}{7}\selectfont$\pm$3.59} & {\fontsize{6}{7}\selectfont$\pm$1.34} & {\fontsize{6}{7}\selectfont$\pm$3.09} & {\fontsize{6}{7}\selectfont$\pm$0.97} & {\fontsize{6}{7}\selectfont$\pm$0.26} & {\fontsize{6}{7}\selectfont$\pm$1.51} & {\fontsize{6}{7}\selectfont$\pm$0.13} & {\fontsize{6}{7}\selectfont$\pm$1.02} & {\fontsize{6}{7}\selectfont$\pm$0.36} & {\fontsize{6}{7}\selectfont$\pm$0.89} & {\fontsize{6}{7}\selectfont$\pm$0.72} & {\fontsize{6}{7}\selectfont$\pm$1.56} & {\fontsize{6}{7}\selectfont$\pm$5.00} & {\fontsize{6}{7}\selectfont$\pm$6.16} & {\fontsize{6}{7}\selectfont$\pm$6.83} \\
\bottomrule
\end{tabular}\\\noalign{\vskip 3pt}
\begin{tabular}{l|>{\centering\arraybackslash}p{25pt}>{\centering\arraybackslash}p{25pt}>{\centering\arraybackslash}p{25pt}>{\columncolor{gray!10}\centering\arraybackslash}p{25pt}|>{\centering\arraybackslash}p{25pt}>{\centering\arraybackslash}p{25pt}>{\centering\arraybackslash}p{25pt}>{\columncolor{gray!10}\centering\arraybackslash}p{25pt}|>{\centering\arraybackslash}p{25pt}>{\centering\arraybackslash}p{25pt}>{\centering\arraybackslash}p{25pt}>{\columncolor{gray!10}\centering\arraybackslash}p{25pt}}
\toprule
\multirow{2}{*}{\textbf{Method}} & \multicolumn{4}{c|}{\textbf{C $\to$ H}} & \multicolumn{4}{c|}{\textbf{C $\to$ A}} & \multicolumn{4}{c}{\textbf{Mean Performance}} \\
 & {\fontsize{6}{7}\selectfont Acc$\uparrow$} & {\fontsize{6}{7}\selectfont FPR95$\downarrow$} & {\fontsize{6}{7}\selectfont AUROC$\uparrow$} & {\fontsize{6}{7}\selectfont H-score$\uparrow$} & {\fontsize{6}{7}\selectfont Acc$\uparrow$} & {\fontsize{6}{7}\selectfont FPR95$\downarrow$} & {\fontsize{6}{7}\selectfont AUROC$\uparrow$} & {\fontsize{6}{7}\selectfont H-score$\uparrow$} & {\fontsize{6}{7}\selectfont Acc$\uparrow$} & {\fontsize{6}{7}\selectfont FPR95$\downarrow$} & {\fontsize{6}{7}\selectfont AUROC$\uparrow$} & {\fontsize{6}{7}\selectfont H-score$\uparrow$} \\
\midrule
\multirow{2}{*}{No anchor} & 34.79 & 59.12 & 76.95 & 45.31 & 39.02 & 52.15 & 81.74 & 51.03 & 31.34 & 68.43 & 72.22 & 36.54 \\[-2pt]
 & {\fontsize{6}{7}\selectfont$\pm$1.78} & {\fontsize{6}{7}\selectfont$\pm$2.04} & {\fontsize{6}{7}\selectfont$\pm$1.94} & {\fontsize{6}{7}\selectfont$\pm$2.07} & {\fontsize{6}{7}\selectfont$\pm$2.26} & {\fontsize{6}{7}\selectfont$\pm$4.76} & {\fontsize{6}{7}\selectfont$\pm$1.36} & {\fontsize{6}{7}\selectfont$\pm$3.28} & {\fontsize{6}{7}\selectfont$\pm$2.80} & {\fontsize{6}{7}\selectfont$\pm$4.04} & {\fontsize{6}{7}\selectfont$\pm$1.28} & {\fontsize{6}{7}\selectfont$\pm$2.35} \\[1pt]
\multirow{2}{*}{PANDA} & 34.53 & 59.77 & 77.56 & 44.97 & 40.62 & 52.81 & 81.86 & 51.69 & 32.46 & 69.10 & 72.24 & 36.51 \\[-2pt]
 & {\fontsize{6}{7}\selectfont$\pm$0.10} & {\fontsize{6}{7}\selectfont$\pm$0.61} & {\fontsize{6}{7}\selectfont$\pm$1.90} & {\fontsize{6}{7}\selectfont$\pm$0.02} & {\fontsize{6}{7}\selectfont$\pm$2.81} & {\fontsize{6}{7}\selectfont$\pm$3.36} & {\fontsize{6}{7}\selectfont$\pm$1.44} & {\fontsize{6}{7}\selectfont$\pm$3.05} & {\fontsize{6}{7}\selectfont$\pm$1.62} & {\fontsize{6}{7}\selectfont$\pm$2.82} & {\fontsize{6}{7}\selectfont$\pm$0.77} & {\fontsize{6}{7}\selectfont$\pm$1.27} \\[1pt]
\multirow{2}{*}{\ensuremath{\text{PANDA}_{\mathit{iso}}}} & 46.54 & 60.96 & 75.98 & 49.78 & 50.33 & 49.72 & 80.92 & 57.56 & 42.60 & 69.34 & 70.80 & 40.97 \\[-2pt]
 & {\fontsize{6}{7}\selectfont$\pm$0.36} & {\fontsize{6}{7}\selectfont$\pm$0.36} & {\fontsize{6}{7}\selectfont$\pm$0.24} & {\fontsize{6}{7}\selectfont$\pm$0.02} & {\fontsize{6}{7}\selectfont$\pm$1.25} & {\fontsize{6}{7}\selectfont$\pm$0.86} & {\fontsize{6}{7}\selectfont$\pm$0.36} & {\fontsize{6}{7}\selectfont$\pm$0.86} & {\fontsize{6}{7}\selectfont$\pm$0.73} & {\fontsize{6}{7}\selectfont$\pm$0.42} & {\fontsize{6}{7}\selectfont$\pm$0.30} & {\fontsize{6}{7}\selectfont$\pm$0.67} \\
\bottomrule
\end{tabular}
\end{tabular}
\end{table}

\subsection{Additional Modality Configurations and Predictive Probability Quality}
\label{app:current_modality_pairs}
We complete the HAC evaluation with video+flow (V+F) and flow+audio (F+A). Each configuration uses all six directed shifts and two random seeds, with ten target rounds followed by source evaluation without further adaptation. All three arms share the released modality-specific checkpoint, target objective, optimizer, stream, and adapted parameters. The source-scaled PANDA uses the precision in Appendix~\ref{app:precision_floor} directly, including its fixed relative floor; \ensuremath{\text{PANDA}_{\mathit{iso}}} uses $\Lambda=0.1\mathbf I$.
For all four HAC modality configurations, source precision is estimated from per-example gradients with labels sampled from the model predictive distribution. The model remains in evaluation mode, and each unique source training clip contributes once: $N_S=1111$, $730$, and $870$ for human, animal, and cartoon, respectively. Warm-up leaves the checkpoint parameters and buffers unchanged, and target adaptation never accesses source examples. All configurations use this same estimation procedure with their modality-specific checkpoints.

\begin{table}[!htbp]
\centering
\caption{Additional HAC modality configurations after ten rounds. Metrics are percentages except relative parameter drift $\|\theta-\theta_0\|/\|\theta_0\|$. Means first average the six shifts within each seed; $\pm$ denotes sample standard deviation across the two seed means. Source H-score is evaluated after target adaptation without parameter or buffer updates.}
\label{tab:current_modality_pairs}
\footnotesize
\setlength{\tabcolsep}{3pt}
\begin{tabular}{llcccccc}
\toprule
Configuration & Method & Acc$\uparrow$ & AUROC$\uparrow$ & FPR95$\downarrow$ & Target H$\uparrow$ & Source H$\uparrow$ & Drift \\
\midrule
HAC, V+F & No anchor & 48.71\,{\scriptsize$\pm$0.34} & 81.80\,{\scriptsize$\pm$2.18} & 51.06\,{\scriptsize$\pm$11.34} & 50.23\,{\scriptsize$\pm$7.66} & 74.30\,{\scriptsize$\pm$4.25} & 0.0447\,{\scriptsize$\pm$0.0006} \\
HAC, V+F & PANDA & 49.51\,{\scriptsize$\pm$1.16} & 82.49\,{\scriptsize$\pm$0.75} & 48.60\,{\scriptsize$\pm$13.23} & 51.88\,{\scriptsize$\pm$8.28} & 76.74\,{\scriptsize$\pm$3.04} & 0.0669\,{\scriptsize$\pm$0.0003} \\
HAC, V+F & \ensuremath{\text{PANDA}_{\mathit{iso}}} & 56.24\,{\scriptsize$\pm$0.07} & 81.38\,{\scriptsize$\pm$1.02} & 57.14\,{\scriptsize$\pm$1.74} & 49.09\,{\scriptsize$\pm$2.21} & 73.26\,{\scriptsize$\pm$9.09} & 0.0126\,{\scriptsize$\pm$0.0002} \\
\midrule
HAC, F+A & No anchor & 19.98\,{\scriptsize$\pm$0.29} & 69.59\,{\scriptsize$\pm$0.03} & 74.84\,{\scriptsize$\pm$0.40} & 27.38\,{\scriptsize$\pm$0.57} & 83.02\,{\scriptsize$\pm$0.16} & 0.0424\,{\scriptsize$\pm$0.0001} \\
HAC, F+A & PANDA & 23.94\,{\scriptsize$\pm$0.01} & 72.18\,{\scriptsize$\pm$0.07} & 71.70\,{\scriptsize$\pm$0.81} & 31.72\,{\scriptsize$\pm$0.37} & 87.41\,{\scriptsize$\pm$0.32} & 0.0401\,{\scriptsize$\pm$0.0002} \\
HAC, F+A & \ensuremath{\text{PANDA}_{\mathit{iso}}} & 29.11\,{\scriptsize$\pm$0.29} & 74.37\,{\scriptsize$\pm$0.17} & 68.42\,{\scriptsize$\pm$0.05} & 36.21\,{\scriptsize$\pm$0.07} & 89.55\,{\scriptsize$\pm$0.15} & 0.0126\,{\scriptsize$\pm$0.0001} \\
\bottomrule
\end{tabular}
\end{table}

On V+F (Table~\ref{tab:current_modality_pairs}), PANDA improves mean target H-score and source retention over both controls, but the target ranking against the isotropic variant reverses between seeds. All three arms improve V+F H-score from round one to round ten, so this setting demonstrates an adaptation benefit rather than prevention of a collapse. On F+A, PANDA improves target H-score and source retention over no anchor, while the isotropic variant attains higher means. On V+F, PANDA also has the largest mean parameter drift. Table~\ref{tab:current_modality_shifts} collects the per-transfer H-scores from Tables~\ref{tab:longterm_shifts_hac_vf} and~\ref{tab:longterm_shifts_hac_fa}. On F+A, PANDA improves H-score over no anchor on each of the six transfers.

\begin{table}[!htbp]
\centering
\caption{Predictive probability diagnostics for all six long-term benchmark/modality configurations. ECE is in percent; Brier and NLL are unscaled. All metrics use known-class target examples at round ten and are lower-is-better. Each mean and standard deviation uses the same six-shift, two-seed aggregation as Table~\ref{tab:longterm}. These metrics do not evaluate unknown-class detection or the accuracy of the source covariance estimate.}
\label{tab:current_probability_quality}
\small
\setlength{\tabcolsep}{5pt}
\begin{tabular}{llccc}
\toprule
Configuration & Method & ECE$\downarrow$ & Brier$\downarrow$ & NLL$\downarrow$ \\
\midrule
HAC, V+A & No anchor & 3.93\,{\scriptsize$\pm$0.40} & 0.7447\,{\scriptsize$\pm$0.0126} & 1.7001\,{\scriptsize$\pm$0.0307} \\
HAC, V+A & PANDA & 5.56\,{\scriptsize$\pm$0.03} & 0.7348\,{\scriptsize$\pm$0.0025} & 1.6746\,{\scriptsize$\pm$0.0080} \\
HAC, V+A & \ensuremath{\text{PANDA}_{\mathit{iso}}} & 8.19\,{\scriptsize$\pm$0.72} & 0.6801\,{\scriptsize$\pm$0.0018} & 1.5402\,{\scriptsize$\pm$0.0065} \\
\midrule
EPIC-Kitchens, V+A & No anchor & 3.11\,{\scriptsize$\pm$0.28} & 0.8741\,{\scriptsize$\pm$0.0008} & 2.0764\,{\scriptsize$\pm$0.0022} \\
EPIC-Kitchens, V+A & PANDA & 12.54\,{\scriptsize$\pm$0.11} & 0.9097\,{\scriptsize$\pm$0.0024} & 2.5274\,{\scriptsize$\pm$0.0194} \\
EPIC-Kitchens, V+A & \ensuremath{\text{PANDA}_{\mathit{iso}}} & 10.48\,{\scriptsize$\pm$0.62} & 0.8398\,{\scriptsize$\pm$0.0010} & 1.9709\,{\scriptsize$\pm$0.0044} \\
\midrule
Kinetics-100-C, V+A & No anchor & 14.34\,{\scriptsize$\pm$0.34} & 0.9855\,{\scriptsize$\pm$0.0001} & 4.4198\,{\scriptsize$\pm$0.0035} \\
Kinetics-100-C, V+A & PANDA & 22.98\,{\scriptsize$\pm$0.09} & 0.9688\,{\scriptsize$\pm$0.0001} & 4.0358\,{\scriptsize$\pm$0.0043} \\
Kinetics-100-C, V+A & \ensuremath{\text{PANDA}_{\mathit{iso}}} & 21.83\,{\scriptsize$\pm$0.03} & 0.9442\,{\scriptsize$\pm$0.0015} & 3.8525\,{\scriptsize$\pm$0.0092} \\
\midrule
HAC, V+A+F & No anchor & 3.25\,{\scriptsize$\pm$0.62} & 0.7365\,{\scriptsize$\pm$0.0251} & 1.6810\,{\scriptsize$\pm$0.0547} \\
HAC, V+A+F & PANDA & 3.88\,{\scriptsize$\pm$0.09} & 0.7335\,{\scriptsize$\pm$0.0204} & 1.6728\,{\scriptsize$\pm$0.0445} \\
HAC, V+A+F & \ensuremath{\text{PANDA}_{\mathit{iso}}} & 7.90\,{\scriptsize$\pm$0.12} & 0.6879\,{\scriptsize$\pm$0.0048} & 1.5401\,{\scriptsize$\pm$0.0093} \\
\midrule
HAC, V+F & No anchor & 12.53\,{\scriptsize$\pm$0.67} & 0.6503\,{\scriptsize$\pm$0.0111} & 1.7645\,{\scriptsize$\pm$0.0876} \\
HAC, V+F & PANDA & 13.03\,{\scriptsize$\pm$0.36} & 0.6467\,{\scriptsize$\pm$0.0137} & 1.7336\,{\scriptsize$\pm$0.0836} \\
HAC, V+F & \ensuremath{\text{PANDA}_{\mathit{iso}}} & 17.79\,{\scriptsize$\pm$1.48} & 0.6220\,{\scriptsize$\pm$0.0105} & 1.5835\,{\scriptsize$\pm$0.0534} \\
\midrule
HAC, F+A & No anchor & 2.02\,{\scriptsize$\pm$0.10} & 0.8338\,{\scriptsize$\pm$0.0035} & 1.8979\,{\scriptsize$\pm$0.0084} \\
HAC, F+A & PANDA & 2.63\,{\scriptsize$\pm$0.06} & 0.8163\,{\scriptsize$\pm$0.0017} & 1.8596\,{\scriptsize$\pm$0.0057} \\
HAC, F+A & \ensuremath{\text{PANDA}_{\mathit{iso}}} & 5.29\,{\scriptsize$\pm$0.37} & 0.8005\,{\scriptsize$\pm$0.0023} & 1.8268\,{\scriptsize$\pm$0.0191} \\
\bottomrule
\end{tabular}
\end{table}

In Table~\ref{tab:current_probability_quality}, PANDA has lower Brier and NLL than no anchor on V+F and F+A, while ECE is higher on both. Across all six configurations, it lowers Brier and NLL in five, while ECE is higher in all six. The isotropic variant attains lower Brier and NLL than the source-scaled variant in all six means. These comparisons support reporting probability quality as a diagnostic rather than claiming uniform calibration or predictive-uncertainty improvement.

\begin{table}[!htbp]
\centering
\caption{Round-ten H-scores from Tables~\ref{tab:longterm_shifts_hac_vf} and~\ref{tab:longterm_shifts_hac_fa}, grouped by HAC transfer. Values are mean $\pm$ sample standard deviation across two random seeds. These per-transfer deviations are distinct from the deviations of six-shift seed means reported in Tables~\ref{tab:longterm} and~\ref{tab:current_modality_pairs}.}
\label{tab:current_modality_shifts}
\small
\setlength{\tabcolsep}{5pt}
\begin{tabular}{llccc}
\toprule
Configuration & Shift & No anchor & PANDA & \ensuremath{\text{PANDA}_{\mathit{iso}}} \\
\midrule
HAC, V+F & Human$\to$Animal & 87.22\,{\scriptsize$\pm$0.81} & 87.37\,{\scriptsize$\pm$1.19} & 86.78\,{\scriptsize$\pm$0.51} \\
HAC, V+F & Human$\to$Cartoon & 35.20\,{\scriptsize$\pm$29.66} & 42.88\,{\scriptsize$\pm$32.78} & 10.05\,{\scriptsize$\pm$13.45} \\
HAC, V+F & Animal$\to$Human & 66.77\,{\scriptsize$\pm$25.94} & 67.80\,{\scriptsize$\pm$24.64} & 54.05\,{\scriptsize$\pm$3.16} \\
HAC, V+F & Animal$\to$Cartoon & 6.82\,{\scriptsize$\pm$9.65} & 5.03\,{\scriptsize$\pm$7.11} & 19.00\,{\scriptsize$\pm$22.72} \\
HAC, V+F & Cartoon$\to$Human & 47.57\,{\scriptsize$\pm$1.82} & 48.89\,{\scriptsize$\pm$1.70} & 62.41\,{\scriptsize$\pm$0.94} \\
HAC, V+F & Cartoon$\to$Animal & 57.79\,{\scriptsize$\pm$2.65} & 59.29\,{\scriptsize$\pm$2.25} & 62.23\,{\scriptsize$\pm$0.60} \\
\midrule
HAC, F+A & Human$\to$Animal & 57.24\,{\scriptsize$\pm$4.74} & 66.33\,{\scriptsize$\pm$1.10} & 74.68\,{\scriptsize$\pm$1.62} \\
HAC, F+A & Human$\to$Cartoon & 23.99\,{\scriptsize$\pm$0.35} & 25.04\,{\scriptsize$\pm$0.80} & 27.07\,{\scriptsize$\pm$1.70} \\
HAC, F+A & Animal$\to$Human & 21.51\,{\scriptsize$\pm$2.76} & 25.19\,{\scriptsize$\pm$3.45} & 32.47\,{\scriptsize$\pm$0.94} \\
HAC, F+A & Animal$\to$Cartoon & 17.95\,{\scriptsize$\pm$2.81} & 21.12\,{\scriptsize$\pm$1.85} & 21.95\,{\scriptsize$\pm$0.57} \\
HAC, F+A & Cartoon$\to$Human & 19.01\,{\scriptsize$\pm$0.58} & 23.91\,{\scriptsize$\pm$0.81} & 29.42\,{\scriptsize$\pm$0.77} \\
HAC, F+A & Cartoon$\to$Animal & 24.60\,{\scriptsize$\pm$2.30} & 28.72\,{\scriptsize$\pm$1.14} & 31.68\,{\scriptsize$\pm$1.21} \\
\bottomrule
\end{tabular}
\end{table}

\newpage
\subsection{Calibration, Source Retention, and Continual Dynamics}
\label{app:current_diagnostics}
\paragraph{Source-retention protocol.}\label{app:source_retention_protocol}
After target adaptation, we evaluate all methods on the same source collection with fixed model parameters and buffers. For HAC and EPIC-Kitchens, this collection combines the source training and test clips, with the same unknown-clip pairings across methods. These scores measure preservation of performance on this collection. Source examples are used only for this evaluation and provider-side posterior estimation; they are not used for target-adaptation updates.

\begin{figure}[!htbp]
\centering
\includegraphics[width=\textwidth]{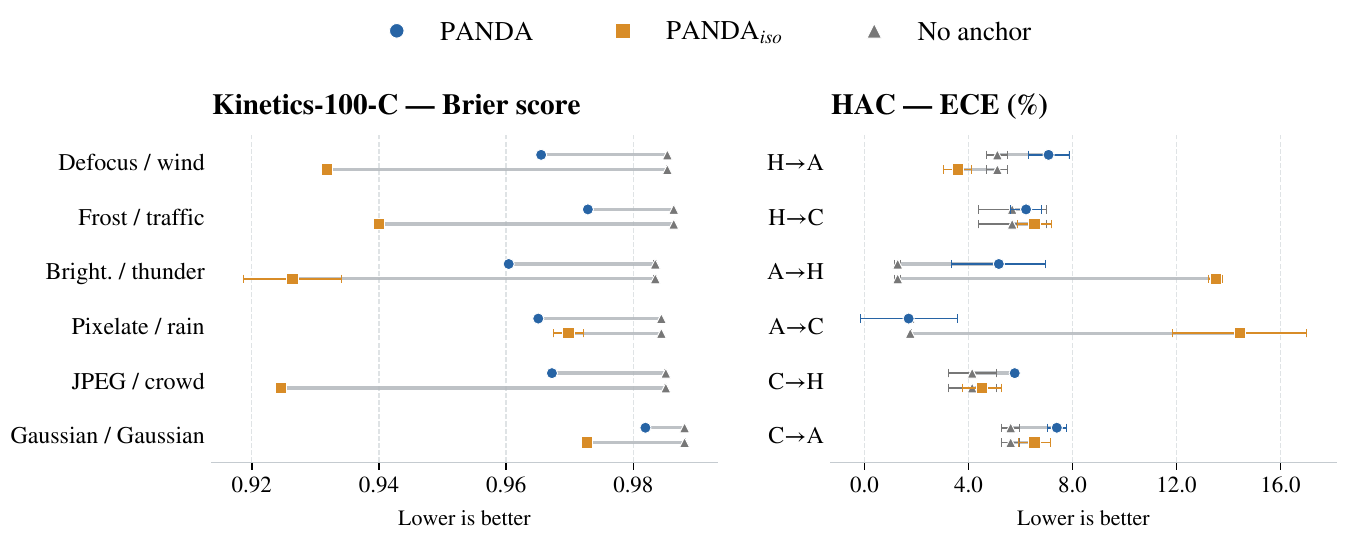}
\caption{Predictive probability quality and calibration after ten adaptation rounds: Kinetics-100-C Brier score (left) and HAC video+audio ECE (right). Both metrics use known-class target examples for six shifts and two random seeds; lower is better. Each shift has two dumbbells connecting the unanchored control to PANDA and \ensuremath{\text{PANDA}_{\mathit{iso}}}. Points show seed means and whiskers show sample standard deviation. All three arms share the objective, optimizer, and stream. HAC Brier appears in Figure~\ref{fig:current_diagnostics}(a); Table~\ref{tab:current_probability_quality} reports ECE, Brier, and NLL for all six benchmark/modality configurations.}
\label{fig:current_calibration}
\end{figure}

\begin{figure}[!htbp]
\centering
\includegraphics[width=\textwidth]{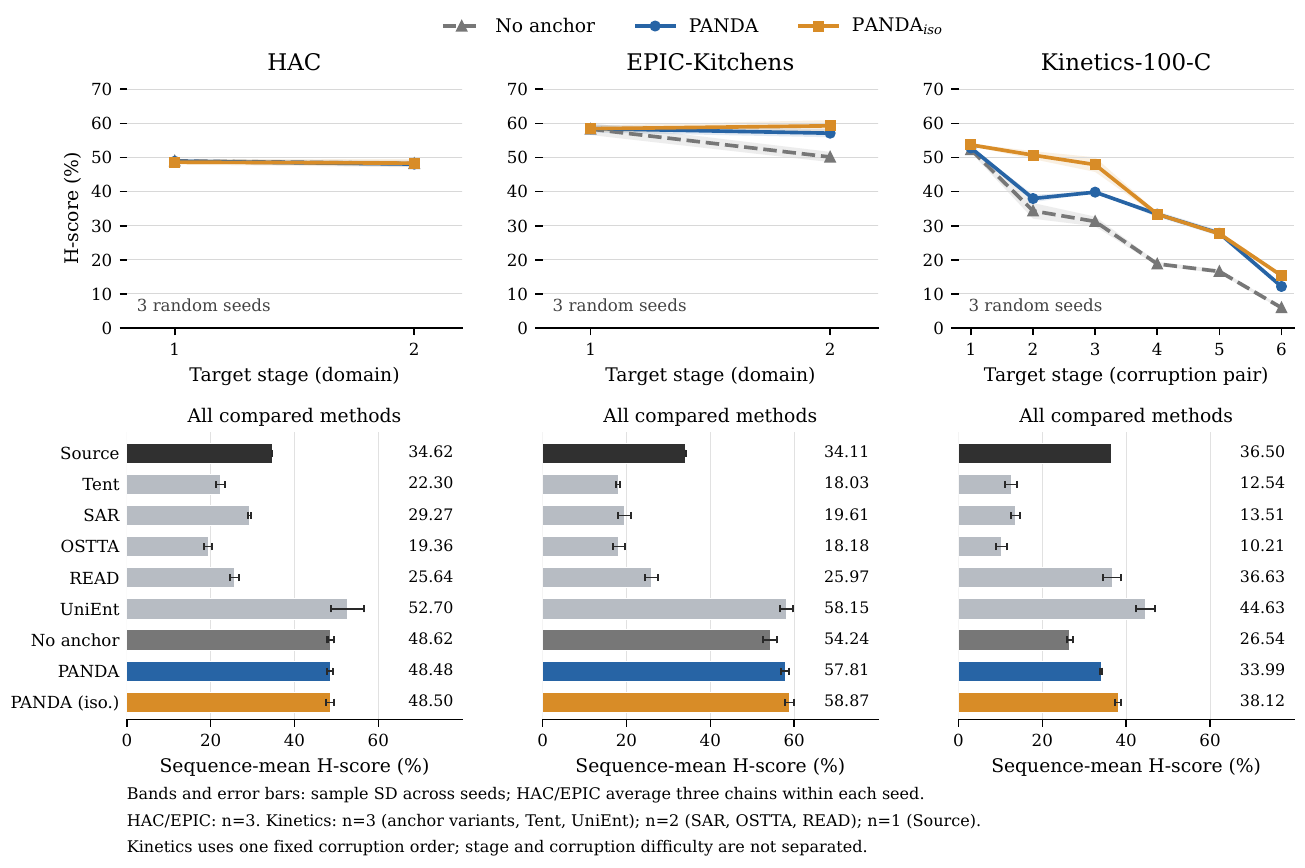}
\caption{Continual adaptation on all three benchmarks. Each target stage is one domain (HAC/EPIC) or video--audio corruption pair (Kinetics), processed once without resetting the model between stages. Upper panels show online H-score within each stage for the three anchor arms over three random seeds. HAC/EPIC average three cyclic chains within each seed. Kinetics uses a fixed corruption order, so differences between stages also reflect corruption difficulty. Lower panels compare H-score averaged over all stages for every measured method, with seed counts indicated. The HAC lower panel reports the same H-score means and deviations as Figure~\ref{fig:current_hac_continual}. Shading and error bars show sample standard deviation across seeds; a single-seed result has no estimated standard deviation. PANDA variants and the unanchored control share their target objective; other rows compare complete adaptation methods.}
\label{fig:current_continual}
\end{figure}

\begin{figure}[!htbp]
\centering
\includegraphics[width=\textwidth]{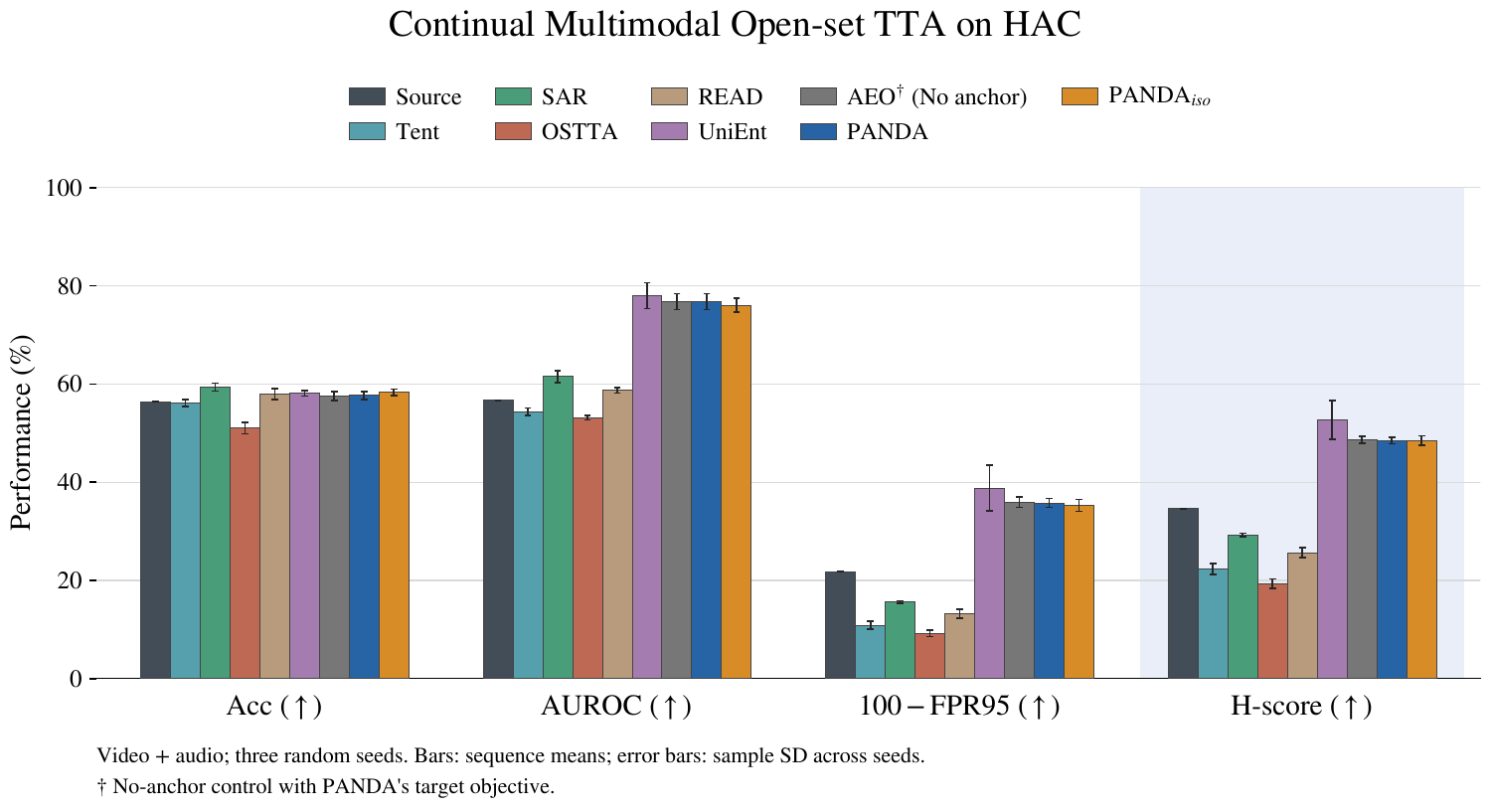}
\caption{Comparison of continual multimodal open-set TTA on HAC with video and audio. Bars show accuracy, AUROC, $100-\mathrm{FPR95}$, and H-score, so higher is better for all four groups. Each chain visits two target domains in sequence without resetting. Metrics are averaged over these two stages and three cyclic chains within each seed, then over three random seeds; error bars show sample standard deviation across seeds. H-score is computed from online predictions within each stage before averaging. The H-score group is identical to the HAC lower panel of Figure~\ref{fig:current_continual}; the other groups show its component metrics. AEO$^\dagger$ is the same as the unanchored control with PANDA's target objective, as in Table~\ref{tab:continual}. PANDA uses the source-scaled posterior and \ensuremath{\text{PANDA}_{\mathit{iso}}} the checkpoint-only anchor.}
\label{fig:current_hac_continual}
\end{figure}

We complement the aggregate comparisons with plots from the source-scaled experiments. The long-term plots use two random seeds and six shifts, as in Table~\ref{tab:longterm}. The continual plots use the seed counts reported in Table~\ref{tab:continual}. Figure~\ref{fig:current_calibration} breaks down the Kinetics-100-C Brier and HAC video+audio ECE results by transfer. Figures~\ref{fig:current_continual} and~\ref{fig:current_hac_continual} give the stage trajectories and the HAC metric breakdown. On HAC, both anchor variants have slightly higher mean accuracy and FPR95 than the unanchored control. Appendix~\ref{app:isotropic_settings} reports the isotropic variant with the settings in Appendix~\ref{app:modality_settings}.

\begin{figure}[!htbp]
\centering
\includegraphics[width=\textwidth]{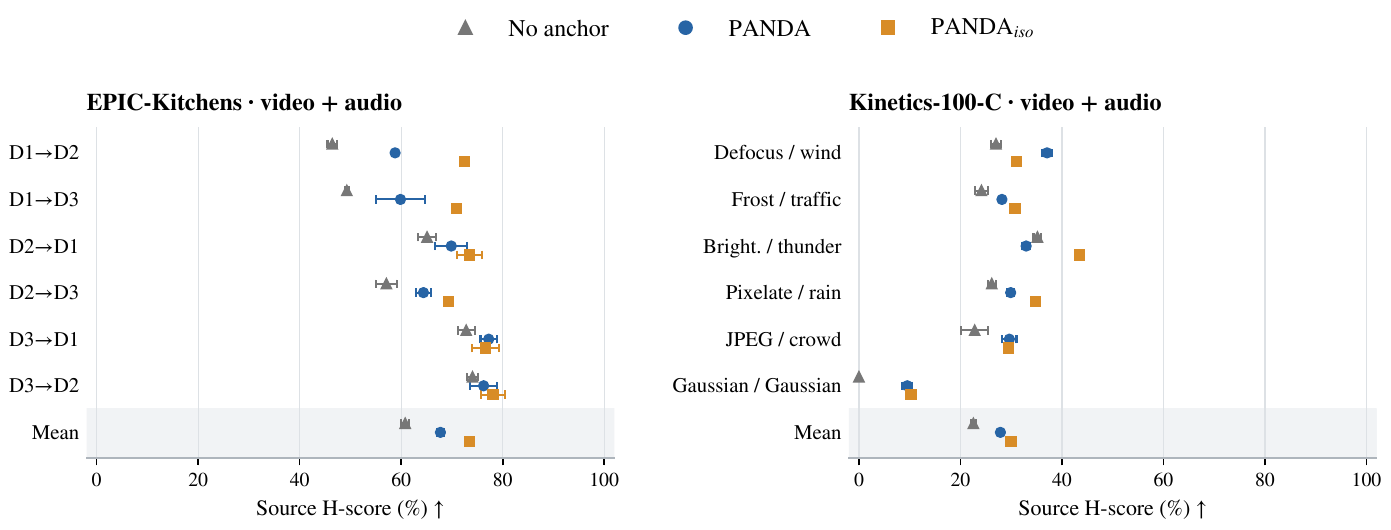}
\caption{Source-domain H-score on EPIC-Kitchens (left) and Kinetics-100-C (right) after ten target-adaptation rounds, evaluated without further parameter updates. Higher is better. Every shift uses two random seeds for the unanchored control, PANDA, and \ensuremath{\text{PANDA}_{\mathit{iso}}}; error bars show sample standard deviation. These runs retain the source-data precision scale; Appendix~\ref{app:strongapprox} separately compares posterior shapes with unit-mean precision.}
\label{fig:current_source_retention}
\end{figure}

Figure~\ref{fig:current_source_retention} shows per-transfer source retention on EPIC-Kitchens and Kinetics-100-C. The source-scaled anchor improves mean source H-score on both benchmarks, with differences across transfers. HAC retention depends on the modality configuration: its three-modality mean favors the isotropic variant, while the video+audio mean improves over no anchor (Section~\ref{app:current_modality_pairs}).

\clearpage

\clearpage

\subsection{Full Long-Term and Continual Results}\label{app:ltcontfull}
\noindent\textbf{Isotropic anchor strength.} We use $\lambda_{\mathrm{anc}}=0.1$ as a common empirical setting across the long-term, continual, and plug-in comparisons. In the multimodal long-term sweep (Table~\ref{tab:longterm_full}), it gives higher round-ten H-score than the smaller tested strengths on all three benchmarks. Tables~\ref{tab:continual_full_hac}--\ref{tab:continual_full_kinetics} show that its effect varies across continual stages. These comparisons illustrate sensitivity to regularization strength; they do not establish $0.1$ as optimal for Tent or UniEnt.

Tables~\ref{tab:longterm_full}--\ref{tab:continual_full_kinetics} give the complete
per-round H-scores and per-stage accuracy, FPR95, AUROC, and H-score for continual adaptation. The video+audio long-term trajectories use the same two random seeds as Table~\ref{tab:longterm}, so their final-round means agree. The continual comparisons use the same seed coverage as Table~\ref{tab:continual}, with additional isotropic strengths shown for comparison. Each continual metric reports its mean and sample standard deviation across random seeds.

\begin{table}[t]\centering
\caption{Long-term MM-OSTTA, all ten adaptation rounds. H-score averaged over all six shifts of each benchmark and two random seeds, matching Table~\ref{tab:longterm}. Table~\ref{tab:median_floor} separately reports the median-floor ablation. $r1$--$r10$ denote successive passes over the same target stream; $\Delta$ is round-ten minus round-one H-score. No anchor denotes the zero-anchor control with the PANDA diversity convention.}
\label{tab:longterm_full}\scriptsize
\begin{tabular}{lccccccccccc}
\toprule
Anchor & r1 & r2 & r3 & r4 & r5 & r6 & r7 & r8 & r9 & r10 & $\Delta$ \\
\midrule
\multicolumn{12}{c}{\textit{HAC} (6 shifts)}\\
No anchor & 46.97 & 49.70 & 47.91 & 44.28 & 42.95 & 40.24 & 39.40 & 38.02 & 36.14 & 35.15 & $-11.8$ \\
\ensuremath{\text{PANDA}_{\mathit{iso}}} $\lambda=10^{-4}$ & 46.97 & 49.70 & 47.91 & 44.31 & 42.99 & 40.29 & 39.42 & 38.07 & 36.40 & 35.14 & $-11.8$ \\
\ensuremath{\text{PANDA}_{\mathit{iso}}} $\lambda=10^{-3}$ & 46.97 & 49.72 & 47.95 & 44.38 & 43.07 & 40.54 & 39.59 & 38.46 & 36.90 & 36.26 & $-10.7$ \\
\ensuremath{\text{PANDA}_{\mathit{iso}}} $\lambda=10^{-2}$ & 46.97 & 49.79 & 48.06 & 44.97 & 43.29 & 41.72 & 40.32 & 39.50 & 37.81 & 37.41 & $-9.6$ \\
\ensuremath{\text{PANDA}_{\mathit{iso}}} $\lambda=10^{-1}$ & 46.98 & 50.47 & 48.56 & 47.06 & 45.48 & 43.50 & 42.51 & 41.94 & 40.82 & 40.09 & $-6.9$ \\
PANDA & 46.92 & 49.64 & 48.02 & 44.32 & 42.89 & 40.70 & 39.63 & 39.19 & 37.38 & 36.98 & $-9.9$ \\
\midrule
\multicolumn{12}{c}{\textit{EPIC-Kitchens} (6 shifts)}\\
No anchor & 57.75 & 54.69 & 38.65 & 25.75 & 20.89 & 18.59 & 18.32 & 18.11 & 17.34 & 16.54 & $-41.2$ \\
\ensuremath{\text{PANDA}_{\mathit{iso}}} $\lambda=10^{-2}$ & 57.98 & 56.20 & 41.92 & 32.88 & 28.82 & 26.20 & 24.81 & 23.32 & 22.52 & 21.38 & $-36.6$ \\
\ensuremath{\text{PANDA}_{\mathit{iso}}} $\lambda=10^{-1}$ & 57.89 & 58.84 & 46.76 & 35.66 & 30.50 & 28.97 & 28.67 & 28.62 & 29.31 & 28.93 & $-29.0$ \\
PANDA & 57.44 & 59.91 & 49.50 & 40.79 & 33.24 & 28.41 & 26.29 & 24.67 & 23.77 & 22.98 & $-34.5$ \\
\midrule
\multicolumn{12}{c}{\textit{Kinetics-100-C} (6 shifts)}\\
No anchor & 53.61 & 43.22 & 26.35 & 17.42 & 16.59 & 15.53 & 15.45 & 15.46 & 14.87 & 14.19 & $-39.4$ \\
\ensuremath{\text{PANDA}_{\mathit{iso}}} $\lambda=10^{-3}$ & 53.64 & 43.36 & 27.39 & 18.90 & 18.54 & 18.12 & 18.77 & 19.68 & 19.88 & 19.43 & $-34.2$ \\
\ensuremath{\text{PANDA}_{\mathit{iso}}} $\lambda=10^{-2}$ & 53.85 & 45.53 & 32.90 & 26.02 & 25.51 & 24.93 & 24.90 & 24.84 & 24.50 & 23.54 & $-30.3$ \\
\ensuremath{\text{PANDA}_{\mathit{iso}}} $\lambda=10^{-1}$ & 54.76 & 53.47 & 49.57 & 44.54 & 41.30 & 37.57 & 34.23 & 31.69 & 31.07 & 29.87 & $-24.9$ \\
PANDA & 53.62 & 46.57 & 36.71 & 29.82 & 29.26 & 28.00 & 27.46 & 27.32 & 27.41 & 25.89 & $-27.7$ \\
\bottomrule\end{tabular}\end{table}
\begin{table}[p]
\centering
\caption{Continual MM-OSTTA on HAC. Each panel names the source checkpoint and two ordered target stages; the model and optimizer carry forward without resetting. All four metrics are percentages, with the mean and sample standard deviation (line below) over three random seeds. Chain mean averages the two stages within each seed. Isotropic rows specify $\lambda_{\mathrm{anc}}$.}
\label{tab:continual_full_hac}
\fontsize{7}{8.4}\selectfont
\renewcommand{\arraystretch}{0.9}
\setlength{\tabcolsep}{0.9pt}
\begin{tabular}{@{}c@{}}
\begin{tabular}{>{\raggedright\arraybackslash}p{62pt}|>{\centering\arraybackslash}p{25pt}>{\centering\arraybackslash}p{25pt}>{\centering\arraybackslash}p{25pt}>{\columncolor{gray!10}\centering\arraybackslash}p{25pt}|>{\centering\arraybackslash}p{25pt}>{\centering\arraybackslash}p{25pt}>{\centering\arraybackslash}p{25pt}>{\columncolor{gray!10}\centering\arraybackslash}p{25pt}|>{\centering\arraybackslash}p{25pt}>{\centering\arraybackslash}p{25pt}>{\centering\arraybackslash}p{25pt}>{\columncolor{gray!10}\centering\arraybackslash}p{25pt}}
\multicolumn{13}{c}{\textbf{Animal (source) $\to$ Cartoon $\to$ Human}}\\[1pt]
\toprule
\multirow{2}{62pt}{\textbf{Method}} & \multicolumn{4}{c|}{\shortstack{Stage 1: Cartoon}} & \multicolumn{4}{c|}{\shortstack{Stage 2: Human}} & \multicolumn{4}{c}{\shortstack{Chain mean}} \\
 & {\fontsize{6}{7}\selectfont Acc$\uparrow$} & {\fontsize{6}{7}\selectfont FPR95$\downarrow$} & {\fontsize{6}{7}\selectfont AUROC$\uparrow$} & {\fontsize{6}{7}\selectfont H-score$\uparrow$} & {\fontsize{6}{7}\selectfont Acc$\uparrow$} & {\fontsize{6}{7}\selectfont FPR95$\downarrow$} & {\fontsize{6}{7}\selectfont AUROC$\uparrow$} & {\fontsize{6}{7}\selectfont H-score$\uparrow$} & {\fontsize{6}{7}\selectfont Acc$\uparrow$} & {\fontsize{6}{7}\selectfont FPR95$\downarrow$} & {\fontsize{6}{7}\selectfont AUROC$\uparrow$} & {\fontsize{6}{7}\selectfont H-score$\uparrow$} \\
\midrule
\multirow{2}{62pt}{Source} & 44.85 & 87.78 & 58.24 & 24.74 & 67.99 & 58.18 & 74.93 & 57.73 & 56.42 & 72.98 & 66.59 & 41.23 \\[-2pt]
 & {\fontsize{6}{7}\selectfont $\pm$0.00} & {\fontsize{6}{7}\selectfont $\pm$0.00} & {\fontsize{6}{7}\selectfont $\pm$0.00} & {\fontsize{6}{7}\selectfont $\pm$0.00} & {\fontsize{6}{7}\selectfont $\pm$0.00} & {\fontsize{6}{7}\selectfont $\pm$0.00} & {\fontsize{6}{7}\selectfont $\pm$0.00} & {\fontsize{6}{7}\selectfont $\pm$0.00} & {\fontsize{6}{7}\selectfont $\pm$0.00} & {\fontsize{6}{7}\selectfont $\pm$0.00} & {\fontsize{6}{7}\selectfont $\pm$0.00} & {\fontsize{6}{7}\selectfont $\pm$0.00} \\[0.5pt]
\multirow{2}{62pt}{Tent} & 52.94 & 91.30 & 54.35 & 19.70 & 66.04 & 91.11 & 52.36 & 20.45 & 59.49 & 91.20 & 53.36 & 20.07 \\[-2pt]
 & {\fontsize{6}{7}\selectfont $\pm$1.81} & {\fontsize{6}{7}\selectfont $\pm$0.70} & {\fontsize{6}{7}\selectfont $\pm$0.85} & {\fontsize{6}{7}\selectfont $\pm$1.28} & {\fontsize{6}{7}\selectfont $\pm$2.04} & {\fontsize{6}{7}\selectfont $\pm$0.36} & {\fontsize{6}{7}\selectfont $\pm$1.13} & {\fontsize{6}{7}\selectfont $\pm$0.68} & {\fontsize{6}{7}\selectfont $\pm$1.77} & {\fontsize{6}{7}\selectfont $\pm$0.47} & {\fontsize{6}{7}\selectfont $\pm$0.95} & {\fontsize{6}{7}\selectfont $\pm$0.88} \\[0.5pt]
\multirow{2}{62pt}{SAR} & 54.81 & 91.67 & 58.58 & 19.29 & 70.34 & 85.10 & 66.42 & 31.11 & 62.58 & 88.38 & 62.50 & 25.20 \\[-2pt]
 & {\fontsize{6}{7}\selectfont $\pm$0.88} & {\fontsize{6}{7}\selectfont $\pm$0.89} & {\fontsize{6}{7}\selectfont $\pm$1.04} & {\fontsize{6}{7}\selectfont $\pm$1.59} & {\fontsize{6}{7}\selectfont $\pm$0.46} & {\fontsize{6}{7}\selectfont $\pm$0.79} & {\fontsize{6}{7}\selectfont $\pm$0.24} & {\fontsize{6}{7}\selectfont $\pm$1.18} & {\fontsize{6}{7}\selectfont $\pm$0.64} & {\fontsize{6}{7}\selectfont $\pm$0.75} & {\fontsize{6}{7}\selectfont $\pm$0.62} & {\fontsize{6}{7}\selectfont $\pm$1.24} \\[0.5pt]
\multirow{2}{62pt}{OSTTA} & 52.42 & 91.91 & 53.99 & 18.55 & 57.25 & 93.75 & 45.14 & 15.02 & 54.84 & 92.83 & 49.56 & 16.79 \\[-2pt]
 & {\fontsize{6}{7}\selectfont $\pm$1.89} & {\fontsize{6}{7}\selectfont $\pm$1.54} & {\fontsize{6}{7}\selectfont $\pm$2.64} & {\fontsize{6}{7}\selectfont $\pm$2.86} & {\fontsize{6}{7}\selectfont $\pm$2.25} & {\fontsize{6}{7}\selectfont $\pm$0.08} & {\fontsize{6}{7}\selectfont $\pm$1.20} & {\fontsize{6}{7}\selectfont $\pm$0.08} & {\fontsize{6}{7}\selectfont $\pm$1.68} & {\fontsize{6}{7}\selectfont $\pm$0.76} & {\fontsize{6}{7}\selectfont $\pm$1.84} & {\fontsize{6}{7}\selectfont $\pm$1.40} \\[0.5pt]
\multirow{2}{62pt}{READ} & 54.05 & 92.31 & 55.91 & 17.98 & 68.71 & 90.03 & 57.38 & 22.67 & 61.38 & 91.17 & 56.64 & 20.33 \\[-2pt]
 & {\fontsize{6}{7}\selectfont $\pm$1.63} & {\fontsize{6}{7}\selectfont $\pm$1.32} & {\fontsize{6}{7}\selectfont $\pm$1.79} & {\fontsize{6}{7}\selectfont $\pm$2.47} & {\fontsize{6}{7}\selectfont $\pm$1.77} & {\fontsize{6}{7}\selectfont $\pm$0.84} & {\fontsize{6}{7}\selectfont $\pm$1.21} & {\fontsize{6}{7}\selectfont $\pm$1.56} & {\fontsize{6}{7}\selectfont $\pm$1.50} & {\fontsize{6}{7}\selectfont $\pm$0.88} & {\fontsize{6}{7}\selectfont $\pm$1.30} & {\fontsize{6}{7}\selectfont $\pm$1.64} \\[0.5pt]
\multirow{2}{62pt}{UniEnt} & 54.32 & 77.67 & 64.93 & 37.70 & 64.48 & 65.15 & 78.70 & 52.03 & 59.40 & 71.41 & 71.81 & 44.86 \\[-2pt]
 & {\fontsize{6}{7}\selectfont $\pm$1.30} & {\fontsize{6}{7}\selectfont $\pm$6.83} & {\fontsize{6}{7}\selectfont $\pm$5.65} & {\fontsize{6}{7}\selectfont $\pm$7.11} & {\fontsize{6}{7}\selectfont $\pm$1.28} & {\fontsize{6}{7}\selectfont $\pm$11.32} & {\fontsize{6}{7}\selectfont $\pm$7.56} & {\fontsize{6}{7}\selectfont $\pm$9.73} & {\fontsize{6}{7}\selectfont $\pm$0.04} & {\fontsize{6}{7}\selectfont $\pm$9.08} & {\fontsize{6}{7}\selectfont $\pm$6.56} & {\fontsize{6}{7}\selectfont $\pm$8.42} \\[0.5pt]
\midrule
\multirow{2}{62pt}{No anchor} & 53.06 & 75.49 & 66.66 & 40.06 & 58.69 & 50.54 & 82.56 & 60.74 & 55.88 & 63.01 & 74.61 & 50.40 \\[-2pt]
 & {\fontsize{6}{7}\selectfont $\pm$0.32} & {\fontsize{6}{7}\selectfont $\pm$4.04} & {\fontsize{6}{7}\selectfont $\pm$5.11} & {\fontsize{6}{7}\selectfont $\pm$4.27} & {\fontsize{6}{7}\selectfont $\pm$0.54} & {\fontsize{6}{7}\selectfont $\pm$2.90} & {\fontsize{6}{7}\selectfont $\pm$2.37} & {\fontsize{6}{7}\selectfont $\pm$1.92} & {\fontsize{6}{7}\selectfont $\pm$0.43} & {\fontsize{6}{7}\selectfont $\pm$3.41} & {\fontsize{6}{7}\selectfont $\pm$3.72} & {\fontsize{6}{7}\selectfont $\pm$3.07} \\[0.5pt]
\multirow{2}{62pt}{PANDA} & 53.22 & 75.58 & 66.61 & 40.01 & 59.00 & 50.81 & 82.75 & 60.76 & 56.11 & 63.19 & 74.68 & 50.38 \\[-2pt]
 & {\fontsize{6}{7}\selectfont $\pm$0.24} & {\fontsize{6}{7}\selectfont $\pm$3.91} & {\fontsize{6}{7}\selectfont $\pm$5.10} & {\fontsize{6}{7}\selectfont $\pm$4.15} & {\fontsize{6}{7}\selectfont $\pm$0.46} & {\fontsize{6}{7}\selectfont $\pm$2.69} & {\fontsize{6}{7}\selectfont $\pm$2.37} & {\fontsize{6}{7}\selectfont $\pm$1.86} & {\fontsize{6}{7}\selectfont $\pm$0.33} & {\fontsize{6}{7}\selectfont $\pm$3.24} & {\fontsize{6}{7}\selectfont $\pm$3.72} & {\fontsize{6}{7}\selectfont $\pm$2.97} \\[0.5pt]
\midrule
\multirow{2}{62pt}{\mbox{\ensuremath{\text{PANDA}_{\mathit{iso}}} ($10^{-3}$)}} & 53.06 & 75.52 & 66.66 & 40.03 & 58.69 & 50.54 & 82.57 & 60.74 & 55.88 & 63.03 & 74.61 & 50.39 \\[-2pt]
 & {\fontsize{6}{7}\selectfont $\pm$0.32} & {\fontsize{6}{7}\selectfont $\pm$4.00} & {\fontsize{6}{7}\selectfont $\pm$5.11} & {\fontsize{6}{7}\selectfont $\pm$4.23} & {\fontsize{6}{7}\selectfont $\pm$0.54} & {\fontsize{6}{7}\selectfont $\pm$2.90} & {\fontsize{6}{7}\selectfont $\pm$2.36} & {\fontsize{6}{7}\selectfont $\pm$1.92} & {\fontsize{6}{7}\selectfont $\pm$0.43} & {\fontsize{6}{7}\selectfont $\pm$3.38} & {\fontsize{6}{7}\selectfont $\pm$3.72} & {\fontsize{6}{7}\selectfont $\pm$3.05} \\[0.5pt]
\multirow{2}{62pt}{\mbox{\ensuremath{\text{PANDA}_{\mathit{iso}}} ($10^{-2}$)}} & 53.25 & 75.55 & 66.65 & 40.04 & 58.93 & 50.49 & 82.65 & 60.86 & 56.09 & 63.02 & 74.65 & 50.45 \\[-2pt]
 & {\fontsize{6}{7}\selectfont $\pm$0.19} & {\fontsize{6}{7}\selectfont $\pm$4.00} & {\fontsize{6}{7}\selectfont $\pm$5.10} & {\fontsize{6}{7}\selectfont $\pm$4.25} & {\fontsize{6}{7}\selectfont $\pm$0.44} & {\fontsize{6}{7}\selectfont $\pm$2.84} & {\fontsize{6}{7}\selectfont $\pm$2.30} & {\fontsize{6}{7}\selectfont $\pm$1.82} & {\fontsize{6}{7}\selectfont $\pm$0.31} & {\fontsize{6}{7}\selectfont $\pm$3.33} & {\fontsize{6}{7}\selectfont $\pm$3.68} & {\fontsize{6}{7}\selectfont $\pm$2.99} \\[0.5pt]
\multirow{2}{62pt}{\mbox{\ensuremath{\text{PANDA}_{\mathit{iso}}} ($10^{-1}$)}} & 53.64 & 75.71 & 66.53 & 39.98 & 60.90 & 51.14 & 82.79 & 61.23 & 57.27 & 63.42 & 74.66 & 50.61 \\[-2pt]
 & {\fontsize{6}{7}\selectfont $\pm$0.35} & {\fontsize{6}{7}\selectfont $\pm$3.72} & {\fontsize{6}{7}\selectfont $\pm$4.97} & {\fontsize{6}{7}\selectfont $\pm$3.99} & {\fontsize{6}{7}\selectfont $\pm$0.33} & {\fontsize{6}{7}\selectfont $\pm$3.02} & {\fontsize{6}{7}\selectfont $\pm$2.00} & {\fontsize{6}{7}\selectfont $\pm$1.86} & {\fontsize{6}{7}\selectfont $\pm$0.15} & {\fontsize{6}{7}\selectfont $\pm$3.26} & {\fontsize{6}{7}\selectfont $\pm$3.47} & {\fontsize{6}{7}\selectfont $\pm$2.83} \\
\bottomrule
\end{tabular}\\\noalign{\vskip 3pt}
\begin{tabular}{>{\raggedright\arraybackslash}p{62pt}|>{\centering\arraybackslash}p{25pt}>{\centering\arraybackslash}p{25pt}>{\centering\arraybackslash}p{25pt}>{\columncolor{gray!10}\centering\arraybackslash}p{25pt}|>{\centering\arraybackslash}p{25pt}>{\centering\arraybackslash}p{25pt}>{\centering\arraybackslash}p{25pt}>{\columncolor{gray!10}\centering\arraybackslash}p{25pt}|>{\centering\arraybackslash}p{25pt}>{\centering\arraybackslash}p{25pt}>{\centering\arraybackslash}p{25pt}>{\columncolor{gray!10}\centering\arraybackslash}p{25pt}}
\multicolumn{13}{c}{\textbf{Cartoon (source) $\to$ Human $\to$ Animal}}\\[1pt]
\toprule
\multirow{2}{62pt}{\textbf{Method}} & \multicolumn{4}{c|}{\shortstack{Stage 1: Human}} & \multicolumn{4}{c|}{\shortstack{Stage 2: Animal}} & \multicolumn{4}{c}{\shortstack{Chain mean}} \\
 & {\fontsize{6}{7}\selectfont Acc$\uparrow$} & {\fontsize{6}{7}\selectfont FPR95$\downarrow$} & {\fontsize{6}{7}\selectfont AUROC$\uparrow$} & {\fontsize{6}{7}\selectfont H-score$\uparrow$} & {\fontsize{6}{7}\selectfont Acc$\uparrow$} & {\fontsize{6}{7}\selectfont FPR95$\downarrow$} & {\fontsize{6}{7}\selectfont AUROC$\uparrow$} & {\fontsize{6}{7}\selectfont H-score$\uparrow$} & {\fontsize{6}{7}\selectfont Acc$\uparrow$} & {\fontsize{6}{7}\selectfont FPR95$\downarrow$} & {\fontsize{6}{7}\selectfont AUROC$\uparrow$} & {\fontsize{6}{7}\selectfont H-score$\uparrow$} \\
\midrule
\multirow{2}{62pt}{Source} & 61.36 & 71.67 & 67.71 & 45.21 & 67.88 & 65.23 & 70.80 & 52.07 & 64.62 & 68.45 & 69.25 & 48.64 \\[-2pt]
 & {\fontsize{6}{7}\selectfont $\pm$0.00} & {\fontsize{6}{7}\selectfont $\pm$0.00} & {\fontsize{6}{7}\selectfont $\pm$0.00} & {\fontsize{6}{7}\selectfont $\pm$0.00} & {\fontsize{6}{7}\selectfont $\pm$0.00} & {\fontsize{6}{7}\selectfont $\pm$0.00} & {\fontsize{6}{7}\selectfont $\pm$0.00} & {\fontsize{6}{7}\selectfont $\pm$0.00} & {\fontsize{6}{7}\selectfont $\pm$0.00} & {\fontsize{6}{7}\selectfont $\pm$0.00} & {\fontsize{6}{7}\selectfont $\pm$0.00} & {\fontsize{6}{7}\selectfont $\pm$0.00} \\[0.5pt]
\multirow{2}{62pt}{Tent} & 64.74 & 79.48 & 65.95 & 37.74 & 62.43 & 93.89 & 48.87 & 14.95 & 63.59 & 86.69 & 57.41 & 26.35 \\[-2pt]
 & {\fontsize{6}{7}\selectfont $\pm$1.68} & {\fontsize{6}{7}\selectfont $\pm$2.34} & {\fontsize{6}{7}\selectfont $\pm$1.05} & {\fontsize{6}{7}\selectfont $\pm$2.79} & {\fontsize{6}{7}\selectfont $\pm$2.65} & {\fontsize{6}{7}\selectfont $\pm$0.92} & {\fontsize{6}{7}\selectfont $\pm$1.03} & {\fontsize{6}{7}\selectfont $\pm$1.88} & {\fontsize{6}{7}\selectfont $\pm$2.12} & {\fontsize{6}{7}\selectfont $\pm$1.55} & {\fontsize{6}{7}\selectfont $\pm$0.60} & {\fontsize{6}{7}\selectfont $\pm$2.18} \\[0.5pt]
\multirow{2}{62pt}{SAR} & 65.87 & 70.37 & 70.90 & 47.52 & 65.42 & 82.41 & 63.31 & 33.91 & 65.64 & 76.39 & 67.11 & 40.71 \\[-2pt]
 & {\fontsize{6}{7}\selectfont $\pm$1.06} & {\fontsize{6}{7}\selectfont $\pm$3.12} & {\fontsize{6}{7}\selectfont $\pm$3.40} & {\fontsize{6}{7}\selectfont $\pm$3.11} & {\fontsize{6}{7}\selectfont $\pm$2.25} & {\fontsize{6}{7}\selectfont $\pm$3.85} & {\fontsize{6}{7}\selectfont $\pm$3.65} & {\fontsize{6}{7}\selectfont $\pm$5.04} & {\fontsize{6}{7}\selectfont $\pm$1.37} & {\fontsize{6}{7}\selectfont $\pm$0.56} & {\fontsize{6}{7}\selectfont $\pm$0.86} & {\fontsize{6}{7}\selectfont $\pm$1.18} \\[0.5pt]
\multirow{2}{62pt}{OSTTA} & 58.57 & 88.82 & 60.67 & 24.28 & 51.29 & 97.02 & 41.20 & 7.89 & 54.93 & 92.92 & 50.93 & 16.09 \\[-2pt]
 & {\fontsize{6}{7}\selectfont $\pm$2.71} & {\fontsize{6}{7}\selectfont $\pm$2.30} & {\fontsize{6}{7}\selectfont $\pm$1.82} & {\fontsize{6}{7}\selectfont $\pm$3.89} & {\fontsize{6}{7}\selectfont $\pm$6.12} & {\fontsize{6}{7}\selectfont $\pm$0.29} & {\fontsize{6}{7}\selectfont $\pm$2.40} & {\fontsize{6}{7}\selectfont $\pm$0.64} & {\fontsize{6}{7}\selectfont $\pm$4.41} & {\fontsize{6}{7}\selectfont $\pm$1.02} & {\fontsize{6}{7}\selectfont $\pm$1.47} & {\fontsize{6}{7}\selectfont $\pm$1.65} \\[0.5pt]
\multirow{2}{62pt}{READ} & 65.35 & 74.19 & 68.59 & 43.32 & 63.21 & 91.94 & 55.39 & 18.95 & 64.28 & 83.07 & 61.99 & 31.13 \\[-2pt]
 & {\fontsize{6}{7}\selectfont $\pm$0.51} & {\fontsize{6}{7}\selectfont $\pm$6.34} & {\fontsize{6}{7}\selectfont $\pm$2.65} & {\fontsize{6}{7}\selectfont $\pm$6.78} & {\fontsize{6}{7}\selectfont $\pm$1.22} & {\fontsize{6}{7}\selectfont $\pm$1.09} & {\fontsize{6}{7}\selectfont $\pm$1.15} & {\fontsize{6}{7}\selectfont $\pm$1.98} & {\fontsize{6}{7}\selectfont $\pm$0.84} & {\fontsize{6}{7}\selectfont $\pm$3.51} & {\fontsize{6}{7}\selectfont $\pm$1.90} & {\fontsize{6}{7}\selectfont $\pm$4.07} \\[0.5pt]
\multirow{2}{62pt}{UniEnt} & 65.25 & 53.74 & 81.37 & 60.90 & 62.69 & 43.49 & 87.56 & 66.55 & 63.97 & 48.61 & 84.46 & 63.72 \\[-2pt]
 & {\fontsize{6}{7}\selectfont $\pm$0.71} & {\fontsize{6}{7}\selectfont $\pm$3.18} & {\fontsize{6}{7}\selectfont $\pm$1.00} & {\fontsize{6}{7}\selectfont $\pm$2.11} & {\fontsize{6}{7}\selectfont $\pm$2.60} & {\fontsize{6}{7}\selectfont $\pm$0.19} & {\fontsize{6}{7}\selectfont $\pm$0.63} & {\fontsize{6}{7}\selectfont $\pm$0.99} & {\fontsize{6}{7}\selectfont $\pm$1.44} & {\fontsize{6}{7}\selectfont $\pm$1.53} & {\fontsize{6}{7}\selectfont $\pm$0.60} & {\fontsize{6}{7}\selectfont $\pm$0.82} \\[0.5pt]
\midrule
\multirow{2}{62pt}{No anchor} & 65.18 & 54.41 & 82.34 & 60.66 & 62.81 & 39.37 & 89.91 & 68.88 & 63.99 & 46.89 & 86.12 & 64.77 \\[-2pt]
 & {\fontsize{6}{7}\selectfont $\pm$0.75} & {\fontsize{6}{7}\selectfont $\pm$3.11} & {\fontsize{6}{7}\selectfont $\pm$1.90} & {\fontsize{6}{7}\selectfont $\pm$1.99} & {\fontsize{6}{7}\selectfont $\pm$3.82} & {\fontsize{6}{7}\selectfont $\pm$3.05} & {\fontsize{6}{7}\selectfont $\pm$1.13} & {\fontsize{6}{7}\selectfont $\pm$2.84} & {\fontsize{6}{7}\selectfont $\pm$2.16} & {\fontsize{6}{7}\selectfont $\pm$2.77} & {\fontsize{6}{7}\selectfont $\pm$1.40} & {\fontsize{6}{7}\selectfont $\pm$2.01} \\[0.5pt]
\multirow{2}{62pt}{PANDA} & 65.18 & 54.51 & 82.32 & 60.59 & 62.99 & 39.33 & 89.94 & 68.97 & 64.08 & 46.92 & 86.13 & 64.78 \\[-2pt]
 & {\fontsize{6}{7}\selectfont $\pm$0.82} & {\fontsize{6}{7}\selectfont $\pm$3.11} & {\fontsize{6}{7}\selectfont $\pm$1.90} & {\fontsize{6}{7}\selectfont $\pm$1.98} & {\fontsize{6}{7}\selectfont $\pm$3.68} & {\fontsize{6}{7}\selectfont $\pm$2.70} & {\fontsize{6}{7}\selectfont $\pm$1.08} & {\fontsize{6}{7}\selectfont $\pm$2.61} & {\fontsize{6}{7}\selectfont $\pm$2.15} & {\fontsize{6}{7}\selectfont $\pm$2.59} & {\fontsize{6}{7}\selectfont $\pm$1.37} & {\fontsize{6}{7}\selectfont $\pm$1.87} \\[0.5pt]
\midrule
\multirow{2}{62pt}{\mbox{\ensuremath{\text{PANDA}_{\mathit{iso}}} ($10^{-3}$)}} & 65.18 & 54.41 & 82.33 & 60.65 & 62.84 & 39.44 & 89.90 & 68.86 & 64.01 & 46.93 & 86.11 & 64.75 \\[-2pt]
 & {\fontsize{6}{7}\selectfont $\pm$0.75} & {\fontsize{6}{7}\selectfont $\pm$3.11} & {\fontsize{6}{7}\selectfont $\pm$1.90} & {\fontsize{6}{7}\selectfont $\pm$1.99} & {\fontsize{6}{7}\selectfont $\pm$3.79} & {\fontsize{6}{7}\selectfont $\pm$2.99} & {\fontsize{6}{7}\selectfont $\pm$1.13} & {\fontsize{6}{7}\selectfont $\pm$2.80} & {\fontsize{6}{7}\selectfont $\pm$2.15} & {\fontsize{6}{7}\selectfont $\pm$2.74} & {\fontsize{6}{7}\selectfont $\pm$1.40} & {\fontsize{6}{7}\selectfont $\pm$1.99} \\[0.5pt]
\multirow{2}{62pt}{\mbox{\ensuremath{\text{PANDA}_{\mathit{iso}}} ($10^{-2}$)}} & 65.18 & 54.50 & 82.29 & 60.59 & 62.81 & 39.63 & 89.78 & 68.74 & 63.99 & 47.07 & 86.04 & 64.66 \\[-2pt]
 & {\fontsize{6}{7}\selectfont $\pm$0.81} & {\fontsize{6}{7}\selectfont $\pm$3.18} & {\fontsize{6}{7}\selectfont $\pm$1.89} & {\fontsize{6}{7}\selectfont $\pm$2.02} & {\fontsize{6}{7}\selectfont $\pm$3.83} & {\fontsize{6}{7}\selectfont $\pm$3.00} & {\fontsize{6}{7}\selectfont $\pm$1.15} & {\fontsize{6}{7}\selectfont $\pm$2.80} & {\fontsize{6}{7}\selectfont $\pm$2.18} & {\fontsize{6}{7}\selectfont $\pm$2.78} & {\fontsize{6}{7}\selectfont $\pm$1.41} & {\fontsize{6}{7}\selectfont $\pm$1.99} \\[0.5pt]
\multirow{2}{62pt}{\mbox{\ensuremath{\text{PANDA}_{\mathit{iso}}} ($10^{-1}$)}} & 65.30 & 55.76 & 81.81 & 59.79 & 63.91 & 41.43 & 88.54 & 68.13 & 64.60 & 48.59 & 85.17 & 63.96 \\[-2pt]
 & {\fontsize{6}{7}\selectfont $\pm$0.86} & {\fontsize{6}{7}\selectfont $\pm$2.96} & {\fontsize{6}{7}\selectfont $\pm$1.79} & {\fontsize{6}{7}\selectfont $\pm$1.94} & {\fontsize{6}{7}\selectfont $\pm$3.48} & {\fontsize{6}{7}\selectfont $\pm$2.98} & {\fontsize{6}{7}\selectfont $\pm$1.06} & {\fontsize{6}{7}\selectfont $\pm$2.51} & {\fontsize{6}{7}\selectfont $\pm$2.03} & {\fontsize{6}{7}\selectfont $\pm$2.82} & {\fontsize{6}{7}\selectfont $\pm$1.33} & {\fontsize{6}{7}\selectfont $\pm$1.94} \\
\bottomrule
\end{tabular}\\\noalign{\vskip 3pt}
\begin{tabular}{>{\raggedright\arraybackslash}p{62pt}|>{\centering\arraybackslash}p{25pt}>{\centering\arraybackslash}p{25pt}>{\centering\arraybackslash}p{25pt}>{\columncolor{gray!10}\centering\arraybackslash}p{25pt}|>{\centering\arraybackslash}p{25pt}>{\centering\arraybackslash}p{25pt}>{\centering\arraybackslash}p{25pt}>{\columncolor{gray!10}\centering\arraybackslash}p{25pt}|>{\centering\arraybackslash}p{25pt}>{\centering\arraybackslash}p{25pt}>{\centering\arraybackslash}p{25pt}>{\columncolor{gray!10}\centering\arraybackslash}p{25pt}}
\multicolumn{13}{c}{\textbf{Human (source) $\to$ Animal $\to$ Cartoon}}\\[1pt]
\toprule
\multirow{2}{62pt}{\textbf{Method}} & \multicolumn{4}{c|}{\shortstack{Stage 1: Animal}} & \multicolumn{4}{c|}{\shortstack{Stage 2: Cartoon}} & \multicolumn{4}{c}{\shortstack{Chain mean}} \\
 & {\fontsize{6}{7}\selectfont Acc$\uparrow$} & {\fontsize{6}{7}\selectfont FPR95$\downarrow$} & {\fontsize{6}{7}\selectfont AUROC$\uparrow$} & {\fontsize{6}{7}\selectfont H-score$\uparrow$} & {\fontsize{6}{7}\selectfont Acc$\uparrow$} & {\fontsize{6}{7}\selectfont FPR95$\downarrow$} & {\fontsize{6}{7}\selectfont AUROC$\uparrow$} & {\fontsize{6}{7}\selectfont H-score$\uparrow$} & {\fontsize{6}{7}\selectfont Acc$\uparrow$} & {\fontsize{6}{7}\selectfont FPR95$\downarrow$} & {\fontsize{6}{7}\selectfont AUROC$\uparrow$} & {\fontsize{6}{7}\selectfont H-score$\uparrow$} \\
\midrule
\multirow{2}{62pt}{Source} & 57.40 & 87.53 & 45.90 & 25.13 & 38.79 & 98.99 & 22.49 & 2.83 & 48.09 & 93.26 & 34.20 & 13.98 \\[-2pt]
 & {\fontsize{6}{7}\selectfont $\pm$0.00} & {\fontsize{6}{7}\selectfont $\pm$0.00} & {\fontsize{6}{7}\selectfont $\pm$0.00} & {\fontsize{6}{7}\selectfont $\pm$0.00} & {\fontsize{6}{7}\selectfont $\pm$0.00} & {\fontsize{6}{7}\selectfont $\pm$0.00} & {\fontsize{6}{7}\selectfont $\pm$0.00} & {\fontsize{6}{7}\selectfont $\pm$0.00} & {\fontsize{6}{7}\selectfont $\pm$0.00} & {\fontsize{6}{7}\selectfont $\pm$0.00} & {\fontsize{6}{7}\selectfont $\pm$0.00} & {\fontsize{6}{7}\selectfont $\pm$0.00} \\[0.5pt]
\multirow{2}{62pt}{Tent} & 58.83 & 81.61 & 65.45 & 34.51 & 31.59 & 97.52 & 39.01 & 6.44 & 45.21 & 89.56 & 52.23 & 20.47 \\[-2pt]
 & {\fontsize{6}{7}\selectfont $\pm$1.30} & {\fontsize{6}{7}\selectfont $\pm$2.58} & {\fontsize{6}{7}\selectfont $\pm$0.95} & {\fontsize{6}{7}\selectfont $\pm$2.91} & {\fontsize{6}{7}\selectfont $\pm$0.97} & {\fontsize{6}{7}\selectfont $\pm$1.05} & {\fontsize{6}{7}\selectfont $\pm$1.88} & {\fontsize{6}{7}\selectfont $\pm$2.34} & {\fontsize{6}{7}\selectfont $\pm$0.75} & {\fontsize{6}{7}\selectfont $\pm$1.37} & {\fontsize{6}{7}\selectfont $\pm$1.38} & {\fontsize{6}{7}\selectfont $\pm$1.92} \\[0.5pt]
\multirow{2}{62pt}{SAR} & 59.64 & 79.54 & 67.21 & 37.24 & 40.10 & 97.55 & 42.70 & 6.57 & 49.87 & 88.55 & 54.96 & 21.91 \\[-2pt]
 & {\fontsize{6}{7}\selectfont $\pm$1.23} & {\fontsize{6}{7}\selectfont $\pm$1.30} & {\fontsize{6}{7}\selectfont $\pm$1.92} & {\fontsize{6}{7}\selectfont $\pm$1.72} & {\fontsize{6}{7}\selectfont $\pm$2.14} & {\fontsize{6}{7}\selectfont $\pm$0.05} & {\fontsize{6}{7}\selectfont $\pm$4.41} & {\fontsize{6}{7}\selectfont $\pm$0.11} & {\fontsize{6}{7}\selectfont $\pm$1.64} & {\fontsize{6}{7}\selectfont $\pm$0.67} & {\fontsize{6}{7}\selectfont $\pm$3.04} & {\fontsize{6}{7}\selectfont $\pm$0.90} \\[0.5pt]
\multirow{2}{62pt}{OSTTA} & 57.84 & 78.62 & 68.83 & 38.16 & 28.83 & 94.73 & 48.94 & 12.24 & 43.33 & 86.68 & 58.89 & 25.20 \\[-2pt]
 & {\fontsize{6}{7}\selectfont $\pm$1.38} & {\fontsize{6}{7}\selectfont $\pm$0.89} & {\fontsize{6}{7}\selectfont $\pm$1.06} & {\fontsize{6}{7}\selectfont $\pm$1.10} & {\fontsize{6}{7}\selectfont $\pm$0.59} & {\fontsize{6}{7}\selectfont $\pm$0.43} & {\fontsize{6}{7}\selectfont $\pm$1.36} & {\fontsize{6}{7}\selectfont $\pm$0.81} & {\fontsize{6}{7}\selectfont $\pm$0.86} & {\fontsize{6}{7}\selectfont $\pm$0.51} & {\fontsize{6}{7}\selectfont $\pm$1.12} & {\fontsize{6}{7}\selectfont $\pm$0.77} \\[0.5pt]
\multirow{2}{62pt}{READ} & 58.94 & 76.08 & 68.76 & 40.90 & 37.41 & 96.02 & 46.35 & 10.02 & 48.17 & 86.05 & 57.55 & 25.46 \\[-2pt]
 & {\fontsize{6}{7}\selectfont $\pm$2.00} & {\fontsize{6}{7}\selectfont $\pm$1.28} & {\fontsize{6}{7}\selectfont $\pm$1.00} & {\fontsize{6}{7}\selectfont $\pm$1.63} & {\fontsize{6}{7}\selectfont $\pm$1.66} & {\fontsize{6}{7}\selectfont $\pm$0.19} & {\fontsize{6}{7}\selectfont $\pm$0.57} & {\fontsize{6}{7}\selectfont $\pm$0.39} & {\fontsize{6}{7}\selectfont $\pm$1.04} & {\fontsize{6}{7}\selectfont $\pm$0.72} & {\fontsize{6}{7}\selectfont $\pm$0.78} & {\fontsize{6}{7}\selectfont $\pm$0.98} \\[0.5pt]
\multirow{2}{62pt}{UniEnt} & 59.56 & 61.66 & 76.17 & 53.41 & 42.40 & 65.44 & 79.25 & 45.60 & 50.98 & 63.55 & 77.71 & 49.51 \\[-2pt]
 & {\fontsize{6}{7}\selectfont $\pm$0.73} & {\fontsize{6}{7}\selectfont $\pm$5.92} & {\fontsize{6}{7}\selectfont $\pm$2.89} & {\fontsize{6}{7}\selectfont $\pm$4.45} & {\fontsize{6}{7}\selectfont $\pm$0.19} & {\fontsize{6}{7}\selectfont $\pm$8.51} & {\fontsize{6}{7}\selectfont $\pm$2.31} & {\fontsize{6}{7}\selectfont $\pm$5.23} & {\fontsize{6}{7}\selectfont $\pm$0.35} & {\fontsize{6}{7}\selectfont $\pm$6.54} & {\fontsize{6}{7}\selectfont $\pm$2.59} & {\fontsize{6}{7}\selectfont $\pm$4.26} \\[0.5pt]
\midrule
\multirow{2}{62pt}{No anchor} & 60.08 & 70.86 & 72.29 & 46.27 & 45.50 & 93.78 & 66.89 & 15.12 & 52.79 & 82.32 & 69.59 & 30.69 \\[-2pt]
 & {\fontsize{6}{7}\selectfont $\pm$0.83} & {\fontsize{6}{7}\selectfont $\pm$2.01} & {\fontsize{6}{7}\selectfont $\pm$0.29} & {\fontsize{6}{7}\selectfont $\pm$1.80} & {\fontsize{6}{7}\selectfont $\pm$0.81} & {\fontsize{6}{7}\selectfont $\pm$1.00} & {\fontsize{6}{7}\selectfont $\pm$1.80} & {\fontsize{6}{7}\selectfont $\pm$1.98} & {\fontsize{6}{7}\selectfont $\pm$0.37} & {\fontsize{6}{7}\selectfont $\pm$1.51} & {\fontsize{6}{7}\selectfont $\pm$0.87} & {\fontsize{6}{7}\selectfont $\pm$1.89} \\[0.5pt]
\multirow{2}{62pt}{PANDA} & 60.08 & 71.08 & 72.24 & 46.07 & 45.53 & 94.09 & 66.56 & 14.50 & 52.80 & 82.58 & 69.40 & 30.28 \\[-2pt]
 & {\fontsize{6}{7}\selectfont $\pm$0.83} & {\fontsize{6}{7}\selectfont $\pm$2.11} & {\fontsize{6}{7}\selectfont $\pm$0.26} & {\fontsize{6}{7}\selectfont $\pm$1.90} & {\fontsize{6}{7}\selectfont $\pm$0.71} & {\fontsize{6}{7}\selectfont $\pm$1.07} & {\fontsize{6}{7}\selectfont $\pm$1.71} & {\fontsize{6}{7}\selectfont $\pm$2.15} & {\fontsize{6}{7}\selectfont $\pm$0.30} & {\fontsize{6}{7}\selectfont $\pm$1.59} & {\fontsize{6}{7}\selectfont $\pm$0.81} & {\fontsize{6}{7}\selectfont $\pm$2.02} \\[0.5pt]
\midrule
\multirow{2}{62pt}{\mbox{\ensuremath{\text{PANDA}_{\mathit{iso}}} ($10^{-3}$)}} & 60.08 & 70.86 & 72.29 & 46.27 & 45.49 & 93.81 & 66.86 & 15.06 & 52.79 & 82.34 & 69.58 & 30.67 \\[-2pt]
 & {\fontsize{6}{7}\selectfont $\pm$0.83} & {\fontsize{6}{7}\selectfont $\pm$2.01} & {\fontsize{6}{7}\selectfont $\pm$0.29} & {\fontsize{6}{7}\selectfont $\pm$1.80} & {\fontsize{6}{7}\selectfont $\pm$0.73} & {\fontsize{6}{7}\selectfont $\pm$0.98} & {\fontsize{6}{7}\selectfont $\pm$1.80} & {\fontsize{6}{7}\selectfont $\pm$1.95} & {\fontsize{6}{7}\selectfont $\pm$0.33} & {\fontsize{6}{7}\selectfont $\pm$1.50} & {\fontsize{6}{7}\selectfont $\pm$0.87} & {\fontsize{6}{7}\selectfont $\pm$1.87} \\[0.5pt]
\multirow{2}{62pt}{\mbox{\ensuremath{\text{PANDA}_{\mathit{iso}}} ($10^{-2}$)}} & 60.04 & 70.90 & 72.27 & 46.23 & 45.49 & 93.69 & 66.61 & 15.31 & 52.77 & 82.30 & 69.44 & 30.77 \\[-2pt]
 & {\fontsize{6}{7}\selectfont $\pm$0.86} & {\fontsize{6}{7}\selectfont $\pm$1.90} & {\fontsize{6}{7}\selectfont $\pm$0.27} & {\fontsize{6}{7}\selectfont $\pm$1.70} & {\fontsize{6}{7}\selectfont $\pm$0.66} & {\fontsize{6}{7}\selectfont $\pm$0.85} & {\fontsize{6}{7}\selectfont $\pm$1.78} & {\fontsize{6}{7}\selectfont $\pm$1.67} & {\fontsize{6}{7}\selectfont $\pm$0.28} & {\fontsize{6}{7}\selectfont $\pm$1.38} & {\fontsize{6}{7}\selectfont $\pm$0.85} & {\fontsize{6}{7}\selectfont $\pm$1.68} \\[0.5pt]
\multirow{2}{62pt}{\mbox{\ensuremath{\text{PANDA}_{\mathit{iso}}} ($10^{-1}$)}} & 60.01 & 70.94 & 72.08 & 46.17 & 45.93 & 93.50 & 64.63 & 15.68 & 52.97 & 82.22 & 68.36 & 30.93 \\[-2pt]
 & {\fontsize{6}{7}\selectfont $\pm$0.82} & {\fontsize{6}{7}\selectfont $\pm$1.66} & {\fontsize{6}{7}\selectfont $\pm$0.18} & {\fontsize{6}{7}\selectfont $\pm$1.52} & {\fontsize{6}{7}\selectfont $\pm$0.52} & {\fontsize{6}{7}\selectfont $\pm$0.51} & {\fontsize{6}{7}\selectfont $\pm$1.45} & {\fontsize{6}{7}\selectfont $\pm$0.95} & {\fontsize{6}{7}\selectfont $\pm$0.37} & {\fontsize{6}{7}\selectfont $\pm$1.07} & {\fontsize{6}{7}\selectfont $\pm$0.69} & {\fontsize{6}{7}\selectfont $\pm$1.19} \\
\bottomrule
\end{tabular}
\end{tabular}
\end{table}

\begin{table}[p]
\centering
\caption{Continual MM-OSTTA on EPIC-Kitchens. Each panel names the source checkpoint and two ordered target stages; the model and optimizer carry forward without resetting. All four metrics are percentages, with the mean and sample standard deviation (line below) over three random seeds. Chain mean averages the two stages within each seed. Isotropic rows specify $\lambda_{\mathrm{anc}}$.}
\label{tab:continual_full_epic}
\fontsize{7}{8.4}\selectfont
\renewcommand{\arraystretch}{0.9}
\setlength{\tabcolsep}{0.9pt}
\begin{tabular}{@{}c@{}}
\begin{tabular}{>{\raggedright\arraybackslash}p{62pt}|>{\centering\arraybackslash}p{25pt}>{\centering\arraybackslash}p{25pt}>{\centering\arraybackslash}p{25pt}>{\columncolor{gray!10}\centering\arraybackslash}p{25pt}|>{\centering\arraybackslash}p{25pt}>{\centering\arraybackslash}p{25pt}>{\centering\arraybackslash}p{25pt}>{\columncolor{gray!10}\centering\arraybackslash}p{25pt}|>{\centering\arraybackslash}p{25pt}>{\centering\arraybackslash}p{25pt}>{\centering\arraybackslash}p{25pt}>{\columncolor{gray!10}\centering\arraybackslash}p{25pt}}
\multicolumn{13}{c}{\textbf{D1 (source) $\to$ D2 $\to$ D3}}\\[1pt]
\toprule
\multirow{2}{62pt}{\textbf{Method}} & \multicolumn{4}{c|}{\shortstack{Stage 1: D2}} & \multicolumn{4}{c|}{\shortstack{Stage 2: D3}} & \multicolumn{4}{c}{\shortstack{Chain mean}} \\
 & {\fontsize{6}{7}\selectfont Acc$\uparrow$} & {\fontsize{6}{7}\selectfont FPR95$\downarrow$} & {\fontsize{6}{7}\selectfont AUROC$\uparrow$} & {\fontsize{6}{7}\selectfont H-score$\uparrow$} & {\fontsize{6}{7}\selectfont Acc$\uparrow$} & {\fontsize{6}{7}\selectfont FPR95$\downarrow$} & {\fontsize{6}{7}\selectfont AUROC$\uparrow$} & {\fontsize{6}{7}\selectfont H-score$\uparrow$} & {\fontsize{6}{7}\selectfont Acc$\uparrow$} & {\fontsize{6}{7}\selectfont FPR95$\downarrow$} & {\fontsize{6}{7}\selectfont AUROC$\uparrow$} & {\fontsize{6}{7}\selectfont H-score$\uparrow$} \\
\midrule
\multirow{2}{62pt}{Source} & 48.54 & 85.79 & 58.31 & 27.74 & 48.31 & 80.80 & 63.09 & 33.84 & 48.42 & 83.30 & 60.70 & 30.79 \\[-2pt]
 & {\fontsize{6}{7}\selectfont $\pm$0.00} & {\fontsize{6}{7}\selectfont $\pm$0.00} & {\fontsize{6}{7}\selectfont $\pm$0.00} & {\fontsize{6}{7}\selectfont $\pm$0.00} & {\fontsize{6}{7}\selectfont $\pm$0.00} & {\fontsize{6}{7}\selectfont $\pm$0.00} & {\fontsize{6}{7}\selectfont $\pm$0.00} & {\fontsize{6}{7}\selectfont $\pm$0.00} & {\fontsize{6}{7}\selectfont $\pm$0.00} & {\fontsize{6}{7}\selectfont $\pm$0.00} & {\fontsize{6}{7}\selectfont $\pm$0.00} & {\fontsize{6}{7}\selectfont $\pm$0.00} \\[0.5pt]
\multirow{2}{62pt}{Tent} & 43.28 & 93.00 & 44.05 & 15.90 & 31.65 & 83.60 & 54.22 & 26.94 & 37.46 & 88.30 & 49.14 & 21.42 \\[-2pt]
 & {\fontsize{6}{7}\selectfont $\pm$1.22} & {\fontsize{6}{7}\selectfont $\pm$0.28} & {\fontsize{6}{7}\selectfont $\pm$1.03} & {\fontsize{6}{7}\selectfont $\pm$0.46} & {\fontsize{6}{7}\selectfont $\pm$1.91} & {\fontsize{6}{7}\selectfont $\pm$1.70} & {\fontsize{6}{7}\selectfont $\pm$4.52} & {\fontsize{6}{7}\selectfont $\pm$1.57} & {\fontsize{6}{7}\selectfont $\pm$1.56} & {\fontsize{6}{7}\selectfont $\pm$0.75} & {\fontsize{6}{7}\selectfont $\pm$2.61} & {\fontsize{6}{7}\selectfont $\pm$0.60} \\[0.5pt]
\multirow{2}{62pt}{SAR} & 49.70 & 92.72 & 58.52 & 16.86 & 48.29 & 95.47 & 54.92 & 11.39 & 48.99 & 94.09 & 56.72 & 14.13 \\[-2pt]
 & {\fontsize{6}{7}\selectfont $\pm$1.71} & {\fontsize{6}{7}\selectfont $\pm$3.33} & {\fontsize{6}{7}\selectfont $\pm$4.91} & {\fontsize{6}{7}\selectfont $\pm$6.10} & {\fontsize{6}{7}\selectfont $\pm$0.61} & {\fontsize{6}{7}\selectfont $\pm$1.90} & {\fontsize{6}{7}\selectfont $\pm$4.23} & {\fontsize{6}{7}\selectfont $\pm$4.26} & {\fontsize{6}{7}\selectfont $\pm$1.08} & {\fontsize{6}{7}\selectfont $\pm$2.50} & {\fontsize{6}{7}\selectfont $\pm$4.10} & {\fontsize{6}{7}\selectfont $\pm$4.94} \\[0.5pt]
\multirow{2}{62pt}{OSTTA} & 37.34 & 93.54 & 52.05 & 14.81 & 30.23 & 89.19 & 48.72 & 19.94 & 33.79 & 91.36 & 50.38 & 17.38 \\[-2pt]
 & {\fontsize{6}{7}\selectfont $\pm$0.69} & {\fontsize{6}{7}\selectfont $\pm$1.65} & {\fontsize{6}{7}\selectfont $\pm$5.01} & {\fontsize{6}{7}\selectfont $\pm$3.03} & {\fontsize{6}{7}\selectfont $\pm$0.96} & {\fontsize{6}{7}\selectfont $\pm$4.94} & {\fontsize{6}{7}\selectfont $\pm$0.54} & {\fontsize{6}{7}\selectfont $\pm$5.70} & {\fontsize{6}{7}\selectfont $\pm$0.42} & {\fontsize{6}{7}\selectfont $\pm$3.05} & {\fontsize{6}{7}\selectfont $\pm$2.25} & {\fontsize{6}{7}\selectfont $\pm$3.93} \\[0.5pt]
\multirow{2}{62pt}{READ} & 51.40 & 69.46 & 77.45 & 46.00 & 46.96 & 91.80 & 62.93 & 18.78 & 49.18 & 80.63 & 70.19 & 32.39 \\[-2pt]
 & {\fontsize{6}{7}\selectfont $\pm$1.10} & {\fontsize{6}{7}\selectfont $\pm$3.45} & {\fontsize{6}{7}\selectfont $\pm$2.67} & {\fontsize{6}{7}\selectfont $\pm$3.14} & {\fontsize{6}{7}\selectfont $\pm$0.41} & {\fontsize{6}{7}\selectfont $\pm$1.52} & {\fontsize{6}{7}\selectfont $\pm$1.27} & {\fontsize{6}{7}\selectfont $\pm$2.65} & {\fontsize{6}{7}\selectfont $\pm$0.43} & {\fontsize{6}{7}\selectfont $\pm$2.21} & {\fontsize{6}{7}\selectfont $\pm$1.96} & {\fontsize{6}{7}\selectfont $\pm$2.50} \\[0.5pt]
\multirow{2}{62pt}{UniEnt} & 51.44 & 37.74 & 91.01 & 64.52 & 39.70 & 23.31 & 93.31 & 61.26 & 45.57 & 30.52 & 92.16 & 62.89 \\[-2pt]
 & {\fontsize{6}{7}\selectfont $\pm$1.03} & {\fontsize{6}{7}\selectfont $\pm$2.28} & {\fontsize{6}{7}\selectfont $\pm$0.72} & {\fontsize{6}{7}\selectfont $\pm$1.39} & {\fontsize{6}{7}\selectfont $\pm$3.31} & {\fontsize{6}{7}\selectfont $\pm$3.96} & {\fontsize{6}{7}\selectfont $\pm$1.40} & {\fontsize{6}{7}\selectfont $\pm$3.63} & {\fontsize{6}{7}\selectfont $\pm$1.66} & {\fontsize{6}{7}\selectfont $\pm$2.94} & {\fontsize{6}{7}\selectfont $\pm$1.03} & {\fontsize{6}{7}\selectfont $\pm$2.18} \\[0.5pt]
\midrule
\multirow{2}{62pt}{No anchor} & 51.23 & 39.68 & 90.79 & 63.68 & 23.77 & 58.23 & 75.84 & 37.87 & 37.50 & 48.96 & 83.31 & 50.77 \\[-2pt]
 & {\fontsize{6}{7}\selectfont $\pm$0.45} & {\fontsize{6}{7}\selectfont $\pm$0.49} & {\fontsize{6}{7}\selectfont $\pm$0.22} & {\fontsize{6}{7}\selectfont $\pm$0.08} & {\fontsize{6}{7}\selectfont $\pm$1.61} & {\fontsize{6}{7}\selectfont $\pm$3.76} & {\fontsize{6}{7}\selectfont $\pm$2.20} & {\fontsize{6}{7}\selectfont $\pm$2.57} & {\fontsize{6}{7}\selectfont $\pm$0.94} & {\fontsize{6}{7}\selectfont $\pm$1.67} & {\fontsize{6}{7}\selectfont $\pm$1.20} & {\fontsize{6}{7}\selectfont $\pm$1.29} \\[0.5pt]
\multirow{2}{62pt}{PANDA} & 51.55 & 38.86 & 91.64 & 64.28 & 32.07 & 48.30 & 78.04 & 47.36 & 41.81 & 43.58 & 84.84 & 55.82 \\[-2pt]
 & {\fontsize{6}{7}\selectfont $\pm$0.10} & {\fontsize{6}{7}\selectfont $\pm$1.33} & {\fontsize{6}{7}\selectfont $\pm$0.19} & {\fontsize{6}{7}\selectfont $\pm$0.50} & {\fontsize{6}{7}\selectfont $\pm$1.27} & {\fontsize{6}{7}\selectfont $\pm$3.01} & {\fontsize{6}{7}\selectfont $\pm$1.61} & {\fontsize{6}{7}\selectfont $\pm$1.96} & {\fontsize{6}{7}\selectfont $\pm$0.62} & {\fontsize{6}{7}\selectfont $\pm$1.06} & {\fontsize{6}{7}\selectfont $\pm$0.81} & {\fontsize{6}{7}\selectfont $\pm$0.77} \\[0.5pt]
\midrule
\multirow{2}{62pt}{\mbox{\ensuremath{\text{PANDA}_{\mathit{iso}}} ($10^{-3}$)}} & 51.24 & 39.69 & 90.81 & 63.68 & 24.06 & 57.89 & 76.11 & 38.23 & 37.65 & 48.79 & 83.46 & 50.95 \\[-2pt]
 & {\fontsize{6}{7}\selectfont $\pm$0.44} & {\fontsize{6}{7}\selectfont $\pm$0.54} & {\fontsize{6}{7}\selectfont $\pm$0.21} & {\fontsize{6}{7}\selectfont $\pm$0.08} & {\fontsize{6}{7}\selectfont $\pm$1.71} & {\fontsize{6}{7}\selectfont $\pm$3.87} & {\fontsize{6}{7}\selectfont $\pm$2.14} & {\fontsize{6}{7}\selectfont $\pm$2.67} & {\fontsize{6}{7}\selectfont $\pm$0.97} & {\fontsize{6}{7}\selectfont $\pm$1.69} & {\fontsize{6}{7}\selectfont $\pm$1.17} & {\fontsize{6}{7}\selectfont $\pm$1.33} \\[0.5pt]
\multirow{2}{62pt}{\mbox{\ensuremath{\text{PANDA}_{\mathit{iso}}} ($10^{-2}$)}} & 51.52 & 39.79 & 90.96 & 63.81 & 25.69 & 56.12 & 77.20 & 40.17 & 38.60 & 47.95 & 84.08 & 51.99 \\[-2pt]
 & {\fontsize{6}{7}\selectfont $\pm$0.47} & {\fontsize{6}{7}\selectfont $\pm$0.76} & {\fontsize{6}{7}\selectfont $\pm$0.13} & {\fontsize{6}{7}\selectfont $\pm$0.18} & {\fontsize{6}{7}\selectfont $\pm$1.46} & {\fontsize{6}{7}\selectfont $\pm$3.10} & {\fontsize{6}{7}\selectfont $\pm$2.04} & {\fontsize{6}{7}\selectfont $\pm$2.24} & {\fontsize{6}{7}\selectfont $\pm$0.88} & {\fontsize{6}{7}\selectfont $\pm$1.19} & {\fontsize{6}{7}\selectfont $\pm$1.08} & {\fontsize{6}{7}\selectfont $\pm$1.05} \\[0.5pt]
\multirow{2}{62pt}{\mbox{\ensuremath{\text{PANDA}_{\mathit{iso}}} ($10^{-1}$)}} & 52.39 & 41.63 & 91.04 & 63.54 & 38.18 & 41.07 & 85.08 & 54.63 & 45.28 & 41.35 & 88.06 & 59.09 \\[-2pt]
 & {\fontsize{6}{7}\selectfont $\pm$0.27} & {\fontsize{6}{7}\selectfont $\pm$2.18} & {\fontsize{6}{7}\selectfont $\pm$0.37} & {\fontsize{6}{7}\selectfont $\pm$0.90} & {\fontsize{6}{7}\selectfont $\pm$0.19} & {\fontsize{6}{7}\selectfont $\pm$0.93} & {\fontsize{6}{7}\selectfont $\pm$1.12} & {\fontsize{6}{7}\selectfont $\pm$0.53} & {\fontsize{6}{7}\selectfont $\pm$0.23} & {\fontsize{6}{7}\selectfont $\pm$1.32} & {\fontsize{6}{7}\selectfont $\pm$0.53} & {\fontsize{6}{7}\selectfont $\pm$0.57} \\
\bottomrule
\end{tabular}\\\noalign{\vskip 3pt}
\begin{tabular}{>{\raggedright\arraybackslash}p{62pt}|>{\centering\arraybackslash}p{25pt}>{\centering\arraybackslash}p{25pt}>{\centering\arraybackslash}p{25pt}>{\columncolor{gray!10}\centering\arraybackslash}p{25pt}|>{\centering\arraybackslash}p{25pt}>{\centering\arraybackslash}p{25pt}>{\centering\arraybackslash}p{25pt}>{\columncolor{gray!10}\centering\arraybackslash}p{25pt}|>{\centering\arraybackslash}p{25pt}>{\centering\arraybackslash}p{25pt}>{\centering\arraybackslash}p{25pt}>{\columncolor{gray!10}\centering\arraybackslash}p{25pt}}
\multicolumn{13}{c}{\textbf{D2 (source) $\to$ D3 $\to$ D1}}\\[1pt]
\toprule
\multirow{2}{62pt}{\textbf{Method}} & \multicolumn{4}{c|}{\shortstack{Stage 1: D3}} & \multicolumn{4}{c|}{\shortstack{Stage 2: D1}} & \multicolumn{4}{c}{\shortstack{Chain mean}} \\
 & {\fontsize{6}{7}\selectfont Acc$\uparrow$} & {\fontsize{6}{7}\selectfont FPR95$\downarrow$} & {\fontsize{6}{7}\selectfont AUROC$\uparrow$} & {\fontsize{6}{7}\selectfont H-score$\uparrow$} & {\fontsize{6}{7}\selectfont Acc$\uparrow$} & {\fontsize{6}{7}\selectfont FPR95$\downarrow$} & {\fontsize{6}{7}\selectfont AUROC$\uparrow$} & {\fontsize{6}{7}\selectfont H-score$\uparrow$} & {\fontsize{6}{7}\selectfont Acc$\uparrow$} & {\fontsize{6}{7}\selectfont FPR95$\downarrow$} & {\fontsize{6}{7}\selectfont AUROC$\uparrow$} & {\fontsize{6}{7}\selectfont H-score$\uparrow$} \\
\midrule
\multirow{2}{62pt}{Source} & 51.57 & 66.66 & 77.19 & 48.12 & 46.92 & 62.29 & 80.06 & 49.73 & 49.25 & 64.47 & 78.62 & 48.93 \\[-2pt]
 & {\fontsize{6}{7}\selectfont $\pm$0.00} & {\fontsize{6}{7}\selectfont $\pm$0.00} & {\fontsize{6}{7}\selectfont $\pm$0.00} & {\fontsize{6}{7}\selectfont $\pm$0.00} & {\fontsize{6}{7}\selectfont $\pm$0.00} & {\fontsize{6}{7}\selectfont $\pm$0.00} & {\fontsize{6}{7}\selectfont $\pm$0.00} & {\fontsize{6}{7}\selectfont $\pm$0.00} & {\fontsize{6}{7}\selectfont $\pm$0.00} & {\fontsize{6}{7}\selectfont $\pm$0.00} & {\fontsize{6}{7}\selectfont $\pm$0.00} & {\fontsize{6}{7}\selectfont $\pm$0.00} \\[0.5pt]
\multirow{2}{62pt}{Tent} & 44.03 & 95.30 & 55.66 & 11.80 & 31.46 & 94.98 & 54.71 & 12.02 & 37.75 & 95.14 & 55.19 & 11.91 \\[-2pt]
 & {\fontsize{6}{7}\selectfont $\pm$1.36} & {\fontsize{6}{7}\selectfont $\pm$0.73} & {\fontsize{6}{7}\selectfont $\pm$0.83} & {\fontsize{6}{7}\selectfont $\pm$1.54} & {\fontsize{6}{7}\selectfont $\pm$1.31} & {\fontsize{6}{7}\selectfont $\pm$0.73} & {\fontsize{6}{7}\selectfont $\pm$1.64} & {\fontsize{6}{7}\selectfont $\pm$1.44} & {\fontsize{6}{7}\selectfont $\pm$1.28} & {\fontsize{6}{7}\selectfont $\pm$0.73} & {\fontsize{6}{7}\selectfont $\pm$1.17} & {\fontsize{6}{7}\selectfont $\pm$1.48} \\[0.5pt]
\multirow{2}{62pt}{SAR} & 49.29 & 90.32 & 71.34 & 21.59 & 42.26 & 94.71 & 64.73 & 13.02 & 45.78 & 92.52 & 68.04 & 17.30 \\[-2pt]
 & {\fontsize{6}{7}\selectfont $\pm$1.21} & {\fontsize{6}{7}\selectfont $\pm$2.51} & {\fontsize{6}{7}\selectfont $\pm$0.86} & {\fontsize{6}{7}\selectfont $\pm$4.30} & {\fontsize{6}{7}\selectfont $\pm$0.94} & {\fontsize{6}{7}\selectfont $\pm$1.70} & {\fontsize{6}{7}\selectfont $\pm$0.61} & {\fontsize{6}{7}\selectfont $\pm$3.45} & {\fontsize{6}{7}\selectfont $\pm$0.15} & {\fontsize{6}{7}\selectfont $\pm$0.87} & {\fontsize{6}{7}\selectfont $\pm$0.73} & {\fontsize{6}{7}\selectfont $\pm$1.52} \\[0.5pt]
\multirow{2}{62pt}{OSTTA} & 52.93 & 94.87 & 45.41 & 12.69 & 39.31 & 92.96 & 36.52 & 15.39 & 46.12 & 93.91 & 40.96 & 14.04 \\[-2pt]
 & {\fontsize{6}{7}\selectfont $\pm$0.61} & {\fontsize{6}{7}\selectfont $\pm$0.66} & {\fontsize{6}{7}\selectfont $\pm$1.69} & {\fontsize{6}{7}\selectfont $\pm$1.39} & {\fontsize{6}{7}\selectfont $\pm$1.62} & {\fontsize{6}{7}\selectfont $\pm$0.42} & {\fontsize{6}{7}\selectfont $\pm$0.40} & {\fontsize{6}{7}\selectfont $\pm$0.62} & {\fontsize{6}{7}\selectfont $\pm$1.11} & {\fontsize{6}{7}\selectfont $\pm$0.50} & {\fontsize{6}{7}\selectfont $\pm$0.91} & {\fontsize{6}{7}\selectfont $\pm$0.91} \\[0.5pt]
\multirow{2}{62pt}{READ} & 52.81 & 87.37 & 70.79 & 26.73 & 43.65 & 94.32 & 46.79 & 13.61 & 48.23 & 90.85 & 58.79 & 20.17 \\[-2pt]
 & {\fontsize{6}{7}\selectfont $\pm$1.46} & {\fontsize{6}{7}\selectfont $\pm$0.25} & {\fontsize{6}{7}\selectfont $\pm$0.68} & {\fontsize{6}{7}\selectfont $\pm$0.24} & {\fontsize{6}{7}\selectfont $\pm$0.29} & {\fontsize{6}{7}\selectfont $\pm$0.18} & {\fontsize{6}{7}\selectfont $\pm$0.35} & {\fontsize{6}{7}\selectfont $\pm$0.34} & {\fontsize{6}{7}\selectfont $\pm$0.79} & {\fontsize{6}{7}\selectfont $\pm$0.20} & {\fontsize{6}{7}\selectfont $\pm$0.41} & {\fontsize{6}{7}\selectfont $\pm$0.28} \\[0.5pt]
\multirow{2}{62pt}{UniEnt} & 44.39 & 24.60 & 94.19 & 64.55 & 35.36 & 26.91 & 93.14 & 56.79 & 39.87 & 25.76 & 93.66 & 60.67 \\[-2pt]
 & {\fontsize{6}{7}\selectfont $\pm$4.18} & {\fontsize{6}{7}\selectfont $\pm$4.43} & {\fontsize{6}{7}\selectfont $\pm$1.43} & {\fontsize{6}{7}\selectfont $\pm$3.67} & {\fontsize{6}{7}\selectfont $\pm$3.63} & {\fontsize{6}{7}\selectfont $\pm$3.55} & {\fontsize{6}{7}\selectfont $\pm$1.46} & {\fontsize{6}{7}\selectfont $\pm$2.97} & {\fontsize{6}{7}\selectfont $\pm$3.09} & {\fontsize{6}{7}\selectfont $\pm$3.77} & {\fontsize{6}{7}\selectfont $\pm$1.39} & {\fontsize{6}{7}\selectfont $\pm$2.64} \\[0.5pt]
\midrule
\multirow{2}{62pt}{No anchor} & 49.08 & 31.47 & 91.68 & 65.34 & 28.98 & 45.53 & 86.25 & 46.48 & 39.03 & 38.50 & 88.97 & 55.91 \\[-2pt]
 & {\fontsize{6}{7}\selectfont $\pm$3.61} & {\fontsize{6}{7}\selectfont $\pm$7.54} & {\fontsize{6}{7}\selectfont $\pm$3.13} & {\fontsize{6}{7}\selectfont $\pm$4.85} & {\fontsize{6}{7}\selectfont $\pm$3.11} & {\fontsize{6}{7}\selectfont $\pm$9.17} & {\fontsize{6}{7}\selectfont $\pm$3.54} & {\fontsize{6}{7}\selectfont $\pm$5.27} & {\fontsize{6}{7}\selectfont $\pm$3.36} & {\fontsize{6}{7}\selectfont $\pm$8.28} & {\fontsize{6}{7}\selectfont $\pm$3.30} & {\fontsize{6}{7}\selectfont $\pm$5.04} \\[0.5pt]
\multirow{2}{62pt}{PANDA} & 49.79 & 27.55 & 93.61 & 67.29 & 37.92 & 32.91 & 88.99 & 57.08 & 43.85 & 30.23 & 91.30 & 62.19 \\[-2pt]
 & {\fontsize{6}{7}\selectfont $\pm$3.09} & {\fontsize{6}{7}\selectfont $\pm$5.61} & {\fontsize{6}{7}\selectfont $\pm$2.21} & {\fontsize{6}{7}\selectfont $\pm$3.84} & {\fontsize{6}{7}\selectfont $\pm$1.84} & {\fontsize{6}{7}\selectfont $\pm$7.97} & {\fontsize{6}{7}\selectfont $\pm$4.00} & {\fontsize{6}{7}\selectfont $\pm$3.87} & {\fontsize{6}{7}\selectfont $\pm$2.41} & {\fontsize{6}{7}\selectfont $\pm$6.78} & {\fontsize{6}{7}\selectfont $\pm$3.10} & {\fontsize{6}{7}\selectfont $\pm$3.85} \\[0.5pt]
\midrule
\multirow{2}{62pt}{\mbox{\ensuremath{\text{PANDA}_{\mathit{iso}}} ($10^{-3}$)}} & 49.19 & 31.49 & 91.74 & 65.41 & 29.30 & 45.16 & 86.35 & 46.86 & 39.24 & 38.33 & 89.04 & 56.14 \\[-2pt]
 & {\fontsize{6}{7}\selectfont $\pm$3.56} & {\fontsize{6}{7}\selectfont $\pm$7.54} & {\fontsize{6}{7}\selectfont $\pm$3.12} & {\fontsize{6}{7}\selectfont $\pm$4.81} & {\fontsize{6}{7}\selectfont $\pm$3.21} & {\fontsize{6}{7}\selectfont $\pm$9.26} & {\fontsize{6}{7}\selectfont $\pm$3.63} & {\fontsize{6}{7}\selectfont $\pm$5.39} & {\fontsize{6}{7}\selectfont $\pm$3.37} & {\fontsize{6}{7}\selectfont $\pm$8.36} & {\fontsize{6}{7}\selectfont $\pm$3.36} & {\fontsize{6}{7}\selectfont $\pm$5.10} \\[0.5pt]
\multirow{2}{62pt}{\mbox{\ensuremath{\text{PANDA}_{\mathit{iso}}} ($10^{-2}$)}} & 49.64 & 30.64 & 92.21 & 66.02 & 31.77 & 44.83 & 85.79 & 48.90 & 40.70 & 37.73 & 89.00 & 57.46 \\[-2pt]
 & {\fontsize{6}{7}\selectfont $\pm$3.46} & {\fontsize{6}{7}\selectfont $\pm$7.70} & {\fontsize{6}{7}\selectfont $\pm$3.08} & {\fontsize{6}{7}\selectfont $\pm$4.81} & {\fontsize{6}{7}\selectfont $\pm$4.19} & {\fontsize{6}{7}\selectfont $\pm$10.13} & {\fontsize{6}{7}\selectfont $\pm$4.62} & {\fontsize{6}{7}\selectfont $\pm$6.52} & {\fontsize{6}{7}\selectfont $\pm$3.80} & {\fontsize{6}{7}\selectfont $\pm$8.91} & {\fontsize{6}{7}\selectfont $\pm$3.85} & {\fontsize{6}{7}\selectfont $\pm$5.67} \\[0.5pt]
\multirow{2}{62pt}{\mbox{\ensuremath{\text{PANDA}_{\mathit{iso}}} ($10^{-1}$)}} & 52.04 & 29.20 & 93.84 & 68.16 & 41.73 & 36.33 & 87.59 & 58.69 & 46.88 & 32.77 & 90.72 & 63.43 \\[-2pt]
 & {\fontsize{6}{7}\selectfont $\pm$1.92} & {\fontsize{6}{7}\selectfont $\pm$4.38} & {\fontsize{6}{7}\selectfont $\pm$1.30} & {\fontsize{6}{7}\selectfont $\pm$2.57} & {\fontsize{6}{7}\selectfont $\pm$2.91} & {\fontsize{6}{7}\selectfont $\pm$6.94} & {\fontsize{6}{7}\selectfont $\pm$3.21} & {\fontsize{6}{7}\selectfont $\pm$4.35} & {\fontsize{6}{7}\selectfont $\pm$2.29} & {\fontsize{6}{7}\selectfont $\pm$5.60} & {\fontsize{6}{7}\selectfont $\pm$2.25} & {\fontsize{6}{7}\selectfont $\pm$3.38} \\
\bottomrule
\end{tabular}\\\noalign{\vskip 3pt}
\begin{tabular}{>{\raggedright\arraybackslash}p{62pt}|>{\centering\arraybackslash}p{25pt}>{\centering\arraybackslash}p{25pt}>{\centering\arraybackslash}p{25pt}>{\columncolor{gray!10}\centering\arraybackslash}p{25pt}|>{\centering\arraybackslash}p{25pt}>{\centering\arraybackslash}p{25pt}>{\centering\arraybackslash}p{25pt}>{\columncolor{gray!10}\centering\arraybackslash}p{25pt}|>{\centering\arraybackslash}p{25pt}>{\centering\arraybackslash}p{25pt}>{\centering\arraybackslash}p{25pt}>{\columncolor{gray!10}\centering\arraybackslash}p{25pt}}
\multicolumn{13}{c}{\textbf{D3 (source) $\to$ D1 $\to$ D2}}\\[1pt]
\toprule
\multirow{2}{62pt}{\textbf{Method}} & \multicolumn{4}{c|}{\shortstack{Stage 1: D1}} & \multicolumn{4}{c|}{\shortstack{Stage 2: D2}} & \multicolumn{4}{c}{\shortstack{Chain mean}} \\
 & {\fontsize{6}{7}\selectfont Acc$\uparrow$} & {\fontsize{6}{7}\selectfont FPR95$\downarrow$} & {\fontsize{6}{7}\selectfont AUROC$\uparrow$} & {\fontsize{6}{7}\selectfont H-score$\uparrow$} & {\fontsize{6}{7}\selectfont Acc$\uparrow$} & {\fontsize{6}{7}\selectfont FPR95$\downarrow$} & {\fontsize{6}{7}\selectfont AUROC$\uparrow$} & {\fontsize{6}{7}\selectfont H-score$\uparrow$} & {\fontsize{6}{7}\selectfont Acc$\uparrow$} & {\fontsize{6}{7}\selectfont FPR95$\downarrow$} & {\fontsize{6}{7}\selectfont AUROC$\uparrow$} & {\fontsize{6}{7}\selectfont H-score$\uparrow$} \\
\midrule
\multirow{2}{62pt}{Source} & 46.31 & 90.19 & 59.67 & 21.38 & 58.46 & 89.03 & 57.28 & 23.86 & 52.39 & 89.61 & 58.48 & 22.62 \\[-2pt]
 & {\fontsize{6}{7}\selectfont $\pm$0.00} & {\fontsize{6}{7}\selectfont $\pm$0.00} & {\fontsize{6}{7}\selectfont $\pm$0.00} & {\fontsize{6}{7}\selectfont $\pm$0.00} & {\fontsize{6}{7}\selectfont $\pm$0.00} & {\fontsize{6}{7}\selectfont $\pm$0.00} & {\fontsize{6}{7}\selectfont $\pm$0.00} & {\fontsize{6}{7}\selectfont $\pm$0.00} & {\fontsize{6}{7}\selectfont $\pm$0.00} & {\fontsize{6}{7}\selectfont $\pm$0.00} & {\fontsize{6}{7}\selectfont $\pm$0.00} & {\fontsize{6}{7}\selectfont $\pm$0.00} \\[0.5pt]
\multirow{2}{62pt}{Tent} & 46.88 & 89.72 & 59.22 & 22.07 & 44.15 & 91.16 & 54.49 & 19.45 & 45.52 & 90.44 & 56.85 & 20.76 \\[-2pt]
 & {\fontsize{6}{7}\selectfont $\pm$1.33} & {\fontsize{6}{7}\selectfont $\pm$1.69} & {\fontsize{6}{7}\selectfont $\pm$1.98} & {\fontsize{6}{7}\selectfont $\pm$2.66} & {\fontsize{6}{7}\selectfont $\pm$4.72} & {\fontsize{6}{7}\selectfont $\pm$0.47} & {\fontsize{6}{7}\selectfont $\pm$1.45} & {\fontsize{6}{7}\selectfont $\pm$0.98} & {\fontsize{6}{7}\selectfont $\pm$2.85} & {\fontsize{6}{7}\selectfont $\pm$1.05} & {\fontsize{6}{7}\selectfont $\pm$1.71} & {\fontsize{6}{7}\selectfont $\pm$1.81} \\[0.5pt]
\multirow{2}{62pt}{SAR} & 47.91 & 80.92 & 66.31 & 33.88 & 50.61 & 90.46 & 55.03 & 20.89 & 49.26 & 85.69 & 60.67 & 27.39 \\[-2pt]
 & {\fontsize{6}{7}\selectfont $\pm$1.27} & {\fontsize{6}{7}\selectfont $\pm$2.53} & {\fontsize{6}{7}\selectfont $\pm$1.61} & {\fontsize{6}{7}\selectfont $\pm$3.08} & {\fontsize{6}{7}\selectfont $\pm$1.20} & {\fontsize{6}{7}\selectfont $\pm$2.23} & {\fontsize{6}{7}\selectfont $\pm$2.93} & {\fontsize{6}{7}\selectfont $\pm$3.63} & {\fontsize{6}{7}\selectfont $\pm$0.28} & {\fontsize{6}{7}\selectfont $\pm$2.12} & {\fontsize{6}{7}\selectfont $\pm$1.69} & {\fontsize{6}{7}\selectfont $\pm$2.99} \\[0.5pt]
\multirow{2}{62pt}{OSTTA} & 46.71 & 85.64 & 61.89 & 27.90 & 42.60 & 91.62 & 51.59 & 18.37 & 44.66 & 88.63 & 56.74 & 23.14 \\[-2pt]
 & {\fontsize{6}{7}\selectfont $\pm$1.52} & {\fontsize{6}{7}\selectfont $\pm$1.85} & {\fontsize{6}{7}\selectfont $\pm$1.69} & {\fontsize{6}{7}\selectfont $\pm$2.34} & {\fontsize{6}{7}\selectfont $\pm$1.25} & {\fontsize{6}{7}\selectfont $\pm$2.06} & {\fontsize{6}{7}\selectfont $\pm$2.24} & {\fontsize{6}{7}\selectfont $\pm$3.31} & {\fontsize{6}{7}\selectfont $\pm$1.33} & {\fontsize{6}{7}\selectfont $\pm$0.18} & {\fontsize{6}{7}\selectfont $\pm$1.04} & {\fontsize{6}{7}\selectfont $\pm$0.49} \\[0.5pt]
\multirow{2}{62pt}{READ} & 50.34 & 84.78 & 66.80 & 29.69 & 53.53 & 90.65 & 59.31 & 21.02 & 51.93 & 87.72 & 63.05 & 25.35 \\[-2pt]
 & {\fontsize{6}{7}\selectfont $\pm$1.17} & {\fontsize{6}{7}\selectfont $\pm$2.54} & {\fontsize{6}{7}\selectfont $\pm$1.09} & {\fontsize{6}{7}\selectfont $\pm$3.10} & {\fontsize{6}{7}\selectfont $\pm$4.94} & {\fontsize{6}{7}\selectfont $\pm$1.27} & {\fontsize{6}{7}\selectfont $\pm$1.27} & {\fontsize{6}{7}\selectfont $\pm$2.38} & {\fontsize{6}{7}\selectfont $\pm$2.84} & {\fontsize{6}{7}\selectfont $\pm$1.53} & {\fontsize{6}{7}\selectfont $\pm$1.15} & {\fontsize{6}{7}\selectfont $\pm$2.15} \\[0.5pt]
\multirow{2}{62pt}{UniEnt} & 48.75 & 72.97 & 72.42 & 41.93 & 48.37 & 43.86 & 87.04 & 59.83 & 48.56 & 58.42 & 79.73 & 50.88 \\[-2pt]
 & {\fontsize{6}{7}\selectfont $\pm$1.61} & {\fontsize{6}{7}\selectfont $\pm$3.58} & {\fontsize{6}{7}\selectfont $\pm$2.20} & {\fontsize{6}{7}\selectfont $\pm$2.99} & {\fontsize{6}{7}\selectfont $\pm$4.97} & {\fontsize{6}{7}\selectfont $\pm$8.17} & {\fontsize{6}{7}\selectfont $\pm$3.55} & {\fontsize{6}{7}\selectfont $\pm$5.38} & {\fontsize{6}{7}\selectfont $\pm$3.06} & {\fontsize{6}{7}\selectfont $\pm$5.83} & {\fontsize{6}{7}\selectfont $\pm$2.73} & {\fontsize{6}{7}\selectfont $\pm$3.96} \\[0.5pt]
\midrule
\multirow{2}{62pt}{No anchor} & 49.58 & 68.60 & 75.71 & 45.99 & 53.39 & 35.91 & 90.46 & 66.09 & 51.48 & 52.26 & 83.08 & 56.04 \\[-2pt]
 & {\fontsize{6}{7}\selectfont $\pm$0.77} & {\fontsize{6}{7}\selectfont $\pm$0.95} & {\fontsize{6}{7}\selectfont $\pm$0.31} & {\fontsize{6}{7}\selectfont $\pm$0.76} & {\fontsize{6}{7}\selectfont $\pm$1.20} & {\fontsize{6}{7}\selectfont $\pm$0.31} & {\fontsize{6}{7}\selectfont $\pm$0.27} & {\fontsize{6}{7}\selectfont $\pm$0.72} & {\fontsize{6}{7}\selectfont $\pm$0.96} & {\fontsize{6}{7}\selectfont $\pm$0.62} & {\fontsize{6}{7}\selectfont $\pm$0.14} & {\fontsize{6}{7}\selectfont $\pm$0.73} \\[0.5pt]
\multirow{2}{62pt}{PANDA} & 49.56 & 71.27 & 74.59 & 43.86 & 57.72 & 39.43 & 91.18 & 66.95 & 53.64 & 55.35 & 82.88 & 55.41 \\[-2pt]
 & {\fontsize{6}{7}\selectfont $\pm$0.44} & {\fontsize{6}{7}\selectfont $\pm$0.97} & {\fontsize{6}{7}\selectfont $\pm$0.58} & {\fontsize{6}{7}\selectfont $\pm$0.87} & {\fontsize{6}{7}\selectfont $\pm$0.39} & {\fontsize{6}{7}\selectfont $\pm$1.48} & {\fontsize{6}{7}\selectfont $\pm$0.46} & {\fontsize{6}{7}\selectfont $\pm$0.51} & {\fontsize{6}{7}\selectfont $\pm$0.41} & {\fontsize{6}{7}\selectfont $\pm$0.27} & {\fontsize{6}{7}\selectfont $\pm$0.45} & {\fontsize{6}{7}\selectfont $\pm$0.20} \\[0.5pt]
\midrule
\multirow{2}{62pt}{\mbox{\ensuremath{\text{PANDA}_{\mathit{iso}}} ($10^{-3}$)}} & 49.60 & 68.62 & 75.69 & 45.97 & 53.42 & 36.05 & 90.49 & 66.06 & 51.51 & 52.33 & 83.09 & 56.02 \\[-2pt]
 & {\fontsize{6}{7}\selectfont $\pm$0.78} & {\fontsize{6}{7}\selectfont $\pm$0.92} & {\fontsize{6}{7}\selectfont $\pm$0.32} & {\fontsize{6}{7}\selectfont $\pm$0.75} & {\fontsize{6}{7}\selectfont $\pm$1.26} & {\fontsize{6}{7}\selectfont $\pm$0.49} & {\fontsize{6}{7}\selectfont $\pm$0.30} & {\fontsize{6}{7}\selectfont $\pm$0.79} & {\fontsize{6}{7}\selectfont $\pm$0.99} & {\fontsize{6}{7}\selectfont $\pm$0.69} & {\fontsize{6}{7}\selectfont $\pm$0.15} & {\fontsize{6}{7}\selectfont $\pm$0.77} \\[0.5pt]
\multirow{2}{62pt}{\mbox{\ensuremath{\text{PANDA}_{\mathit{iso}}} ($10^{-2}$)}} & 49.61 & 69.06 & 75.53 & 45.64 & 53.84 & 36.34 & 90.75 & 66.22 & 51.72 & 52.70 & 83.14 & 55.93 \\[-2pt]
 & {\fontsize{6}{7}\selectfont $\pm$0.76} & {\fontsize{6}{7}\selectfont $\pm$0.66} & {\fontsize{6}{7}\selectfont $\pm$0.31} & {\fontsize{6}{7}\selectfont $\pm$0.51} & {\fontsize{6}{7}\selectfont $\pm$1.21} & {\fontsize{6}{7}\selectfont $\pm$0.85} & {\fontsize{6}{7}\selectfont $\pm$0.47} & {\fontsize{6}{7}\selectfont $\pm$0.86} & {\fontsize{6}{7}\selectfont $\pm$0.91} & {\fontsize{6}{7}\selectfont $\pm$0.73} & {\fontsize{6}{7}\selectfont $\pm$0.23} & {\fontsize{6}{7}\selectfont $\pm$0.68} \\[0.5pt]
\multirow{2}{62pt}{\mbox{\ensuremath{\text{PANDA}_{\mathit{iso}}} ($10^{-1}$)}} & 49.85 & 71.54 & 73.92 & 43.65 & 56.84 & 43.33 & 89.06 & 64.56 & 53.34 & 57.43 & 81.49 & 54.10 \\[-2pt]
 & {\fontsize{6}{7}\selectfont $\pm$0.41} & {\fontsize{6}{7}\selectfont $\pm$0.74} & {\fontsize{6}{7}\selectfont $\pm$0.28} & {\fontsize{6}{7}\selectfont $\pm$0.69} & {\fontsize{6}{7}\selectfont $\pm$0.70} & {\fontsize{6}{7}\selectfont $\pm$0.99} & {\fontsize{6}{7}\selectfont $\pm$0.34} & {\fontsize{6}{7}\selectfont $\pm$0.48} & {\fontsize{6}{7}\selectfont $\pm$0.47} & {\fontsize{6}{7}\selectfont $\pm$0.16} & {\fontsize{6}{7}\selectfont $\pm$0.25} & {\fontsize{6}{7}\selectfont $\pm$0.27} \\
\bottomrule
\end{tabular}
\end{tabular}
\end{table}

\begin{table}[p]
\centering
\caption{Continual MM-OSTTA on Kinetics-100-C: accuracy, FPR95, AUROC, and H-score ($\%$) across the six video+audio corruption stages. The model and optimizer state carry forward without a reset. Means and sample standard deviations (line below) use three random seeds for Tent, UniEnt, No anchor, and both PANDA variants; two for SAR, OSTTA, and READ. Source uses one run, so its standard deviation is unavailable (---). All-stage mean averages the six stage scores within each seed before summarizing across seeds. Isotropic rows specify $\lambda_{\mathrm{anc}}$. The fixed order also reflects differences in corruption difficulty.}
\label{tab:continual_full_kinetics}
\fontsize{7}{8.4}\selectfont
\renewcommand{\arraystretch}{0.9}
\setlength{\tabcolsep}{0.9pt}
\begin{tabular}{@{}c@{}}
\begin{tabular}{>{\raggedright\arraybackslash}p{62pt}|>{\centering\arraybackslash}p{25pt}>{\centering\arraybackslash}p{25pt}>{\centering\arraybackslash}p{25pt}>{\columncolor{gray!10}\centering\arraybackslash}p{25pt}|>{\centering\arraybackslash}p{25pt}>{\centering\arraybackslash}p{25pt}>{\centering\arraybackslash}p{25pt}>{\columncolor{gray!10}\centering\arraybackslash}p{25pt}|>{\centering\arraybackslash}p{25pt}>{\centering\arraybackslash}p{25pt}>{\centering\arraybackslash}p{25pt}>{\columncolor{gray!10}\centering\arraybackslash}p{25pt}|>{\centering\arraybackslash}p{25pt}>{\centering\arraybackslash}p{25pt}>{\centering\arraybackslash}p{25pt}>{\columncolor{gray!10}\centering\arraybackslash}p{25pt}}
\toprule
\multirow{2}{62pt}{\textbf{Method}} & \multicolumn{4}{c|}{\shortstack{Stage 1:\\Defocus blur + Wind}} & \multicolumn{4}{c|}{\shortstack{Stage 2:\\Frost + Traffic}} & \multicolumn{4}{c|}{\shortstack{Stage 3:\\Brightness + Thunder}} & \multicolumn{4}{c}{\shortstack{Stage 4:\\Pixelate + Rain}} \\
 & {\fontsize{6}{7}\selectfont Acc$\uparrow$} & {\fontsize{6}{7}\selectfont FPR95$\downarrow$} & {\fontsize{6}{7}\selectfont AUROC$\uparrow$} & {\fontsize{6}{7}\selectfont H-score$\uparrow$} & {\fontsize{6}{7}\selectfont Acc$\uparrow$} & {\fontsize{6}{7}\selectfont FPR95$\downarrow$} & {\fontsize{6}{7}\selectfont AUROC$\uparrow$} & {\fontsize{6}{7}\selectfont H-score$\uparrow$} & {\fontsize{6}{7}\selectfont Acc$\uparrow$} & {\fontsize{6}{7}\selectfont FPR95$\downarrow$} & {\fontsize{6}{7}\selectfont AUROC$\uparrow$} & {\fontsize{6}{7}\selectfont H-score$\uparrow$} & {\fontsize{6}{7}\selectfont Acc$\uparrow$} & {\fontsize{6}{7}\selectfont FPR95$\downarrow$} & {\fontsize{6}{7}\selectfont AUROC$\uparrow$} & {\fontsize{6}{7}\selectfont H-score$\uparrow$} \\
\midrule
\multirow{2}{62pt}{Source} & 60.79 & 74.61 & 70.25 & 42.82 & 33.39 & 89.58 & 52.96 & 20.72 & 79.00 & 60.55 & 78.76 & 59.17 & 70.63 & 72.08 & 69.24 & 46.57 \\[-2pt]
 & {\fontsize{6}{7}\selectfont ---} & {\fontsize{6}{7}\selectfont ---} & {\fontsize{6}{7}\selectfont ---} & {\fontsize{6}{7}\selectfont ---} & {\fontsize{6}{7}\selectfont ---} & {\fontsize{6}{7}\selectfont ---} & {\fontsize{6}{7}\selectfont ---} & {\fontsize{6}{7}\selectfont ---} & {\fontsize{6}{7}\selectfont ---} & {\fontsize{6}{7}\selectfont ---} & {\fontsize{6}{7}\selectfont ---} & {\fontsize{6}{7}\selectfont ---} & {\fontsize{6}{7}\selectfont ---} & {\fontsize{6}{7}\selectfont ---} & {\fontsize{6}{7}\selectfont ---} & {\fontsize{6}{7}\selectfont ---} \\[0.5pt]
\multirow{2}{62pt}{Tent} & 61.02 & 87.63 & 60.05 & 26.30 & 40.73 & 96.77 & 39.95 & 8.36 & 59.73 & 94.49 & 40.08 & 13.41 & 52.99 & 95.73 & 35.67 & 10.50 \\[-2pt]
 & {\fontsize{6}{7}\selectfont $\pm$0.18} & {\fontsize{6}{7}\selectfont $\pm$1.32} & {\fontsize{6}{7}\selectfont $\pm$0.62} & {\fontsize{6}{7}\selectfont $\pm$2.05} & {\fontsize{6}{7}\selectfont $\pm$0.68} & {\fontsize{6}{7}\selectfont $\pm$0.42} & {\fontsize{6}{7}\selectfont $\pm$3.41} & {\fontsize{6}{7}\selectfont $\pm$0.98} & {\fontsize{6}{7}\selectfont $\pm$1.55} & {\fontsize{6}{7}\selectfont $\pm$0.71} & {\fontsize{6}{7}\selectfont $\pm$2.64} & {\fontsize{6}{7}\selectfont $\pm$1.39} & {\fontsize{6}{7}\selectfont $\pm$1.59} & {\fontsize{6}{7}\selectfont $\pm$1.70} & {\fontsize{6}{7}\selectfont $\pm$2.45} & {\fontsize{6}{7}\selectfont $\pm$3.67} \\[0.5pt]
\multirow{2}{62pt}{SAR} & 63.75 & 86.59 & 65.58 & 28.38 & 47.98 & 97.16 & 39.50 & 7.54 & 67.78 & 93.27 & 40.01 & 15.93 & 62.44 & 94.75 & 32.47 & 12.63 \\[-2pt]
 & {\fontsize{6}{7}\selectfont $\pm$0.20} & {\fontsize{6}{7}\selectfont $\pm$1.84} & {\fontsize{6}{7}\selectfont $\pm$1.15} & {\fontsize{6}{7}\selectfont $\pm$2.85} & {\fontsize{6}{7}\selectfont $\pm$0.37} & {\fontsize{6}{7}\selectfont $\pm$0.15} & {\fontsize{6}{7}\selectfont $\pm$2.60} & {\fontsize{6}{7}\selectfont $\pm$0.37} & {\fontsize{6}{7}\selectfont $\pm$0.56} & {\fontsize{6}{7}\selectfont $\pm$0.15} & {\fontsize{6}{7}\selectfont $\pm$3.06} & {\fontsize{6}{7}\selectfont $\pm$0.13} & {\fontsize{6}{7}\selectfont $\pm$1.03} & {\fontsize{6}{7}\selectfont $\pm$0.28} & {\fontsize{6}{7}\selectfont $\pm$2.42} & {\fontsize{6}{7}\selectfont $\pm$0.40} \\[0.5pt]
\multirow{2}{62pt}{OSTTA} & 60.81 & 84.65 & 62.55 & 30.73 & 38.08 & 97.16 & 39.98 & 7.43 & 51.32 & 96.10 & 37.11 & 9.88 & 39.44 & 97.31 & 31.31 & 6.91 \\[-2pt]
 & {\fontsize{6}{7}\selectfont $\pm$0.37} & {\fontsize{6}{7}\selectfont $\pm$0.98} & {\fontsize{6}{7}\selectfont $\pm$0.28} & {\fontsize{6}{7}\selectfont $\pm$1.31} & {\fontsize{6}{7}\selectfont $\pm$1.15} & {\fontsize{6}{7}\selectfont $\pm$0.45} & {\fontsize{6}{7}\selectfont $\pm$1.17} & {\fontsize{6}{7}\selectfont $\pm$1.02} & {\fontsize{6}{7}\selectfont $\pm$1.63} & {\fontsize{6}{7}\selectfont $\pm$0.26} & {\fontsize{6}{7}\selectfont $\pm$3.14} & {\fontsize{6}{7}\selectfont $\pm$0.50} & {\fontsize{6}{7}\selectfont $\pm$2.03} & {\fontsize{6}{7}\selectfont $\pm$1.08} & {\fontsize{6}{7}\selectfont $\pm$2.12} & {\fontsize{6}{7}\selectfont $\pm$2.42} \\[0.5pt]
\multirow{2}{62pt}{READ} & 64.69 & 76.85 & 72.31 & 41.38 & 57.71 & 85.59 & 63.50 & 29.24 & 76.81 & 70.40 & 75.30 & 49.92 & 75.20 & 76.63 & 71.31 & 42.69 \\[-2pt]
 & {\fontsize{6}{7}\selectfont $\pm$0.37} & {\fontsize{6}{7}\selectfont $\pm$0.28} & {\fontsize{6}{7}\selectfont $\pm$0.03} & {\fontsize{6}{7}\selectfont $\pm$0.25} & {\fontsize{6}{7}\selectfont $\pm$0.48} & {\fontsize{6}{7}\selectfont $\pm$1.51} & {\fontsize{6}{7}\selectfont $\pm$0.70} & {\fontsize{6}{7}\selectfont $\pm$2.08} & {\fontsize{6}{7}\selectfont $\pm$0.04} & {\fontsize{6}{7}\selectfont $\pm$1.52} & {\fontsize{6}{7}\selectfont $\pm$0.55} & {\fontsize{6}{7}\selectfont $\pm$1.52} & {\fontsize{6}{7}\selectfont $\pm$0.17} & {\fontsize{6}{7}\selectfont $\pm$3.46} & {\fontsize{6}{7}\selectfont $\pm$1.08} & {\fontsize{6}{7}\selectfont $\pm$4.02} \\[0.5pt]
\multirow{2}{62pt}{UniEnt} & 63.04 & 65.65 & 80.06 & 52.17 & 50.16 & 72.34 & 75.72 & 43.17 & 64.99 & 51.29 & 86.43 & 63.06 & 55.91 & 57.05 & 81.95 & 56.14 \\[-2pt]
 & {\fontsize{6}{7}\selectfont $\pm$0.07} & {\fontsize{6}{7}\selectfont $\pm$2.25} & {\fontsize{6}{7}\selectfont $\pm$0.45} & {\fontsize{6}{7}\selectfont $\pm$1.82} & {\fontsize{6}{7}\selectfont $\pm$0.26} & {\fontsize{6}{7}\selectfont $\pm$3.81} & {\fontsize{6}{7}\selectfont $\pm$1.36} & {\fontsize{6}{7}\selectfont $\pm$3.33} & {\fontsize{6}{7}\selectfont $\pm$0.58} & {\fontsize{6}{7}\selectfont $\pm$5.46} & {\fontsize{6}{7}\selectfont $\pm$1.39} & {\fontsize{6}{7}\selectfont $\pm$3.50} & {\fontsize{6}{7}\selectfont $\pm$1.92} & {\fontsize{6}{7}\selectfont $\pm$4.63} & {\fontsize{6}{7}\selectfont $\pm$1.93} & {\fontsize{6}{7}\selectfont $\pm$3.52} \\[0.5pt]
\midrule
\multirow{2}{62pt}{No anchor} & 63.39 & 65.66 & 80.45 & 52.33 & 34.41 & 76.54 & 64.34 & 34.35 & 28.96 & 78.29 & 65.16 & 31.24 & 18.50 & 88.64 & 56.97 & 18.79 \\[-2pt]
 & {\fontsize{6}{7}\selectfont $\pm$0.23} & {\fontsize{6}{7}\selectfont $\pm$1.02} & {\fontsize{6}{7}\selectfont $\pm$0.24} & {\fontsize{6}{7}\selectfont $\pm$0.84} & {\fontsize{6}{7}\selectfont $\pm$1.05} & {\fontsize{6}{7}\selectfont $\pm$2.60} & {\fontsize{6}{7}\selectfont $\pm$1.54} & {\fontsize{6}{7}\selectfont $\pm$2.30} & {\fontsize{6}{7}\selectfont $\pm$0.33} & {\fontsize{6}{7}\selectfont $\pm$1.94} & {\fontsize{6}{7}\selectfont $\pm$0.30} & {\fontsize{6}{7}\selectfont $\pm$1.42} & {\fontsize{6}{7}\selectfont $\pm$0.57} & {\fontsize{6}{7}\selectfont $\pm$0.41} & {\fontsize{6}{7}\selectfont $\pm$0.68} & {\fontsize{6}{7}\selectfont $\pm$0.57} \\[0.5pt]
\multirow{2}{62pt}{PANDA} & 63.74 & 65.09 & 80.11 & 52.80 & 40.67 & 74.63 & 66.95 & 37.97 & 39.31 & 72.15 & 71.72 & 39.84 & 33.41 & 77.76 & 67.00 & 33.38 \\[-2pt]
 & {\fontsize{6}{7}\selectfont $\pm$0.20} & {\fontsize{6}{7}\selectfont $\pm$0.24} & {\fontsize{6}{7}\selectfont $\pm$0.18} & {\fontsize{6}{7}\selectfont $\pm$0.23} & {\fontsize{6}{7}\selectfont $\pm$1.62} & {\fontsize{6}{7}\selectfont $\pm$1.49} & {\fontsize{6}{7}\selectfont $\pm$1.19} & {\fontsize{6}{7}\selectfont $\pm$1.10} & {\fontsize{6}{7}\selectfont $\pm$1.01} & {\fontsize{6}{7}\selectfont $\pm$0.27} & {\fontsize{6}{7}\selectfont $\pm$0.38} & {\fontsize{6}{7}\selectfont $\pm$0.21} & {\fontsize{6}{7}\selectfont $\pm$1.30} & {\fontsize{6}{7}\selectfont $\pm$0.78} & {\fontsize{6}{7}\selectfont $\pm$1.02} & {\fontsize{6}{7}\selectfont $\pm$0.84} \\[0.5pt]
\midrule
\multirow{2}{62pt}{\mbox{\ensuremath{\text{PANDA}_{\mathit{iso}}} ($10^{-2}$)}} & 63.54 & 65.30 & 80.53 & 52.66 & 36.83 & 75.06 & 66.15 & 36.37 & 32.51 & 76.16 & 67.65 & 34.29 & 25.46 & 83.13 & 62.17 & 26.15 \\[-2pt]
 & {\fontsize{6}{7}\selectfont $\pm$0.20} & {\fontsize{6}{7}\selectfont $\pm$0.62} & {\fontsize{6}{7}\selectfont $\pm$0.21} & {\fontsize{6}{7}\selectfont $\pm$0.53} & {\fontsize{6}{7}\selectfont $\pm$0.73} & {\fontsize{6}{7}\selectfont $\pm$2.78} & {\fontsize{6}{7}\selectfont $\pm$1.50} & {\fontsize{6}{7}\selectfont $\pm$2.26} & {\fontsize{6}{7}\selectfont $\pm$0.54} & {\fontsize{6}{7}\selectfont $\pm$0.77} & {\fontsize{6}{7}\selectfont $\pm$0.45} & {\fontsize{6}{7}\selectfont $\pm$0.62} & {\fontsize{6}{7}\selectfont $\pm$0.92} & {\fontsize{6}{7}\selectfont $\pm$0.77} & {\fontsize{6}{7}\selectfont $\pm$0.90} & {\fontsize{6}{7}\selectfont $\pm$0.64} \\[0.5pt]
\multirow{2}{62pt}{\mbox{\ensuremath{\text{PANDA}_{\mathit{iso}}} ($10^{-1}$)}} & 63.94 & 63.92 & 79.98 & 53.70 & 51.58 & 63.02 & 78.56 & 50.70 & 46.97 & 64.40 & 75.68 & 47.91 & 34.71 & 78.31 & 67.11 & 33.40 \\[-2pt]
 & {\fontsize{6}{7}\selectfont $\pm$0.44} & {\fontsize{6}{7}\selectfont $\pm$0.48} & {\fontsize{6}{7}\selectfont $\pm$0.24} & {\fontsize{6}{7}\selectfont $\pm$0.37} & {\fontsize{6}{7}\selectfont $\pm$0.25} & {\fontsize{6}{7}\selectfont $\pm$1.62} & {\fontsize{6}{7}\selectfont $\pm$0.70} & {\fontsize{6}{7}\selectfont $\pm$1.17} & {\fontsize{6}{7}\selectfont $\pm$1.68} & {\fontsize{6}{7}\selectfont $\pm$2.47} & {\fontsize{6}{7}\selectfont $\pm$0.87} & {\fontsize{6}{7}\selectfont $\pm$2.15} & {\fontsize{6}{7}\selectfont $\pm$0.60} & {\fontsize{6}{7}\selectfont $\pm$0.53} & {\fontsize{6}{7}\selectfont $\pm$0.59} & {\fontsize{6}{7}\selectfont $\pm$0.54} \\
\bottomrule
\end{tabular}\\\noalign{\vskip 3pt}
\begin{tabular}{>{\raggedright\arraybackslash}p{62pt}|>{\centering\arraybackslash}p{25pt}>{\centering\arraybackslash}p{25pt}>{\centering\arraybackslash}p{25pt}>{\columncolor{gray!10}\centering\arraybackslash}p{25pt}|>{\centering\arraybackslash}p{25pt}>{\centering\arraybackslash}p{25pt}>{\centering\arraybackslash}p{25pt}>{\columncolor{gray!10}\centering\arraybackslash}p{25pt}|>{\centering\arraybackslash}p{25pt}>{\centering\arraybackslash}p{25pt}>{\centering\arraybackslash}p{25pt}>{\columncolor{gray!10}\centering\arraybackslash}p{25pt}}
\toprule
\multirow{2}{62pt}{\textbf{Method}} & \multicolumn{4}{c|}{\shortstack{Stage 5:\\JPEG + Crowd}} & \multicolumn{4}{c|}{\shortstack{Stage 6:\\Gaussian + Gaussian}} & \multicolumn{4}{c}{\shortstack{All-stage mean}} \\
 & {\fontsize{6}{7}\selectfont Acc$\uparrow$} & {\fontsize{6}{7}\selectfont FPR95$\downarrow$} & {\fontsize{6}{7}\selectfont AUROC$\uparrow$} & {\fontsize{6}{7}\selectfont H-score$\uparrow$} & {\fontsize{6}{7}\selectfont Acc$\uparrow$} & {\fontsize{6}{7}\selectfont FPR95$\downarrow$} & {\fontsize{6}{7}\selectfont AUROC$\uparrow$} & {\fontsize{6}{7}\selectfont H-score$\uparrow$} & {\fontsize{6}{7}\selectfont Acc$\uparrow$} & {\fontsize{6}{7}\selectfont FPR95$\downarrow$} & {\fontsize{6}{7}\selectfont AUROC$\uparrow$} & {\fontsize{6}{7}\selectfont H-score$\uparrow$} \\
\midrule
\multirow{2}{62pt}{Source} & 61.13 & 71.21 & 68.57 & 45.68 & 13.50 & 98.45 & 43.36 & 4.05 & 53.07 & 77.75 & 63.86 & 36.50 \\[-2pt]
 & {\fontsize{6}{7}\selectfont ---} & {\fontsize{6}{7}\selectfont ---} & {\fontsize{6}{7}\selectfont ---} & {\fontsize{6}{7}\selectfont ---} & {\fontsize{6}{7}\selectfont ---} & {\fontsize{6}{7}\selectfont ---} & {\fontsize{6}{7}\selectfont ---} & {\fontsize{6}{7}\selectfont ---} & {\fontsize{6}{7}\selectfont ---} & {\fontsize{6}{7}\selectfont ---} & {\fontsize{6}{7}\selectfont ---} & {\fontsize{6}{7}\selectfont ---} \\[0.5pt]
\multirow{2}{62pt}{Tent} & 42.60 & 96.41 & 33.72 & 8.94 & 14.45 & 96.48 & 37.10 & 7.73 & 45.25 & 94.58 & 41.10 & 12.54 \\[-2pt]
 & {\fontsize{6}{7}\selectfont $\pm$1.71} & {\fontsize{6}{7}\selectfont $\pm$1.18} & {\fontsize{6}{7}\selectfont $\pm$2.88} & {\fontsize{6}{7}\selectfont $\pm$2.56} & {\fontsize{6}{7}\selectfont $\pm$1.03} & {\fontsize{6}{7}\selectfont $\pm$1.32} & {\fontsize{6}{7}\selectfont $\pm$4.60} & {\fontsize{6}{7}\selectfont $\pm$2.23} & {\fontsize{6}{7}\selectfont $\pm$1.02} & {\fontsize{6}{7}\selectfont $\pm$0.70} & {\fontsize{6}{7}\selectfont $\pm$2.67} & {\fontsize{6}{7}\selectfont $\pm$1.41} \\[0.5pt]
\multirow{2}{62pt}{SAR} & 49.98 & 96.17 & 30.52 & 9.55 & 28.34 & 97.22 & 44.02 & 7.02 & 53.38 & 94.19 & 42.02 & 13.51 \\[-2pt]
 & {\fontsize{6}{7}\selectfont $\pm$1.55} & {\fontsize{6}{7}\selectfont $\pm$0.40} & {\fontsize{6}{7}\selectfont $\pm$1.78} & {\fontsize{6}{7}\selectfont $\pm$0.88} & {\fontsize{6}{7}\selectfont $\pm$5.59} & {\fontsize{6}{7}\selectfont $\pm$1.28} & {\fontsize{6}{7}\selectfont $\pm$1.07} & {\fontsize{6}{7}\selectfont $\pm$2.72} & {\fontsize{6}{7}\selectfont $\pm$0.62} & {\fontsize{6}{7}\selectfont $\pm$0.54} & {\fontsize{6}{7}\selectfont $\pm$1.65} & {\fontsize{6}{7}\selectfont $\pm$1.05} \\[0.5pt]
\multirow{2}{62pt}{OSTTA} & 25.94 & 98.22 & 32.73 & 4.75 & 7.97 & 99.40 & 39.06 & 1.54 & 37.26 & 95.47 & 40.46 & 10.21 \\[-2pt]
 & {\fontsize{6}{7}\selectfont $\pm$1.28} & {\fontsize{6}{7}\selectfont $\pm$0.06} & {\fontsize{6}{7}\selectfont $\pm$1.61} & {\fontsize{6}{7}\selectfont $\pm$0.13} & {\fontsize{6}{7}\selectfont $\pm$0.30} & {\fontsize{6}{7}\selectfont $\pm$0.86} & {\fontsize{6}{7}\selectfont $\pm$1.60} & {\fontsize{6}{7}\selectfont $\pm$2.18} & {\fontsize{6}{7}\selectfont $\pm$1.00} & {\fontsize{6}{7}\selectfont $\pm$0.61} & {\fontsize{6}{7}\selectfont $\pm$1.56} & {\fontsize{6}{7}\selectfont $\pm$1.26} \\[0.5pt]
\multirow{2}{62pt}{READ} & 71.75 & 79.16 & 68.55 & 39.13 & 47.58 & 92.45 & 52.78 & 17.39 & 65.62 & 80.18 & 67.29 & 36.62 \\[-2pt]
 & {\fontsize{6}{7}\selectfont $\pm$0.10} & {\fontsize{6}{7}\selectfont $\pm$2.86} & {\fontsize{6}{7}\selectfont $\pm$0.48} & {\fontsize{6}{7}\selectfont $\pm$3.45} & {\fontsize{6}{7}\selectfont $\pm$0.26} & {\fontsize{6}{7}\selectfont $\pm$0.82} & {\fontsize{6}{7}\selectfont $\pm$1.55} & {\fontsize{6}{7}\selectfont $\pm$1.51} & {\fontsize{6}{7}\selectfont $\pm$0.06} & {\fontsize{6}{7}\selectfont $\pm$1.65} & {\fontsize{6}{7}\selectfont $\pm$0.72} & {\fontsize{6}{7}\selectfont $\pm$2.06} \\[0.5pt]
\multirow{2}{62pt}{UniEnt} & 44.22 & 72.65 & 71.72 & 40.71 & 10.51 & 91.90 & 57.40 & 12.51 & 48.14 & 68.48 & 75.55 & 44.63 \\[-2pt]
 & {\fontsize{6}{7}\selectfont $\pm$5.61} & {\fontsize{6}{7}\selectfont $\pm$8.17} & {\fontsize{6}{7}\selectfont $\pm$4.19} & {\fontsize{6}{7}\selectfont $\pm$8.42} & {\fontsize{6}{7}\selectfont $\pm$3.29} & {\fontsize{6}{7}\selectfont $\pm$1.04} & {\fontsize{6}{7}\selectfont $\pm$0.89} & {\fontsize{6}{7}\selectfont $\pm$2.05} & {\fontsize{6}{7}\selectfont $\pm$1.89} & {\fontsize{6}{7}\selectfont $\pm$2.19} & {\fontsize{6}{7}\selectfont $\pm$0.91} & {\fontsize{6}{7}\selectfont $\pm$2.26} \\[0.5pt]
\midrule
\multirow{2}{62pt}{No anchor} & 17.09 & 90.34 & 53.23 & 16.59 & 3.58 & 95.13 & 49.06 & 5.94 & 27.65 & 82.43 & 61.54 & 26.54 \\[-2pt]
 & {\fontsize{6}{7}\selectfont $\pm$0.89} & {\fontsize{6}{7}\selectfont $\pm$0.30} & {\fontsize{6}{7}\selectfont $\pm$0.20} & {\fontsize{6}{7}\selectfont $\pm$0.58} & {\fontsize{6}{7}\selectfont $\pm$0.34} & {\fontsize{6}{7}\selectfont $\pm$0.23} & {\fontsize{6}{7}\selectfont $\pm$0.42} & {\fontsize{6}{7}\selectfont $\pm$0.42} & {\fontsize{6}{7}\selectfont $\pm$0.17} & {\fontsize{6}{7}\selectfont $\pm$0.83} & {\fontsize{6}{7}\selectfont $\pm$0.23} & {\fontsize{6}{7}\selectfont $\pm$0.69} \\[0.5pt]
\multirow{2}{62pt}{PANDA} & 28.52 & 82.29 & 61.03 & 27.79 & 9.18 & 91.64 & 56.95 & 12.17 & 35.80 & 77.26 & 67.30 & 33.99 \\[-2pt]
 & {\fontsize{6}{7}\selectfont $\pm$0.20} & {\fontsize{6}{7}\selectfont $\pm$0.94} & {\fontsize{6}{7}\selectfont $\pm$0.32} & {\fontsize{6}{7}\selectfont $\pm$0.85} & {\fontsize{6}{7}\selectfont $\pm$0.33} & {\fontsize{6}{7}\selectfont $\pm$0.74} & {\fontsize{6}{7}\selectfont $\pm$0.35} & {\fontsize{6}{7}\selectfont $\pm$0.67} & {\fontsize{6}{7}\selectfont $\pm$0.19} & {\fontsize{6}{7}\selectfont $\pm$0.32} & {\fontsize{6}{7}\selectfont $\pm$0.22} & {\fontsize{6}{7}\selectfont $\pm$0.29} \\[0.5pt]
\midrule
\multirow{2}{62pt}{\mbox{\ensuremath{\text{PANDA}_{\mathit{iso}}} ($10^{-2}$)}} & 24.39 & 84.86 & 58.08 & 24.13 & 6.74 & 92.52 & 53.54 & 9.97 & 31.58 & 79.50 & 64.69 & 30.60 \\[-2pt]
 & {\fontsize{6}{7}\selectfont $\pm$0.61} & {\fontsize{6}{7}\selectfont $\pm$0.91} & {\fontsize{6}{7}\selectfont $\pm$0.39} & {\fontsize{6}{7}\selectfont $\pm$0.92} & {\fontsize{6}{7}\selectfont $\pm$0.60} & {\fontsize{6}{7}\selectfont $\pm$0.45} & {\fontsize{6}{7}\selectfont $\pm$0.44} & {\fontsize{6}{7}\selectfont $\pm$0.70} & {\fontsize{6}{7}\selectfont $\pm$0.21} & {\fontsize{6}{7}\selectfont $\pm$0.61} & {\fontsize{6}{7}\selectfont $\pm$0.17} & {\fontsize{6}{7}\selectfont $\pm$0.51} \\[0.5pt]
\multirow{2}{62pt}{\mbox{\ensuremath{\text{PANDA}_{\mathit{iso}}} ($10^{-1}$)}} & 28.92 & 82.60 & 60.66 & 27.64 & 12.44 & 89.74 & 57.36 & 15.36 & 39.76 & 73.66 & 69.89 & 38.12 \\[-2pt]
 & {\fontsize{6}{7}\selectfont $\pm$0.15} & {\fontsize{6}{7}\selectfont $\pm$0.23} & {\fontsize{6}{7}\selectfont $\pm$0.26} & {\fontsize{6}{7}\selectfont $\pm$0.23} & {\fontsize{6}{7}\selectfont $\pm$0.41} & {\fontsize{6}{7}\selectfont $\pm$0.56} & {\fontsize{6}{7}\selectfont $\pm$0.42} & {\fontsize{6}{7}\selectfont $\pm$0.63} & {\fontsize{6}{7}\selectfont $\pm$0.34} & {\fontsize{6}{7}\selectfont $\pm$0.81} & {\fontsize{6}{7}\selectfont $\pm$0.29} & {\fontsize{6}{7}\selectfont $\pm$0.68} \\
\bottomrule
\end{tabular}
\end{tabular}
\end{table}

\subsection{Continual Adaptation with Chain-Specific Settings}\label{app:continualfull}
The following HAC comparison uses an isotropic anchor with $\lambda_{\mathrm{anc}}=10^{-5}$ and target-objective hyperparameters that vary across the three chains (Appendix~\ref{app:modality_settings}); baseline values are reported by AEO~\citep{Dong2025AEO}. Table~\ref{tab:continual} instead holds the target-objective settings fixed across chains and uses $\lambda_{\mathrm{anc}}=0.1$ for the isotropic variant, where the anchor has little effect on HAC.
Table~\ref{tab:hac_continual_updated} reports continual multimodal OSTTA on HAC across three adaptation paths: $H\to A\to C$, $A\to C\to H$, and $C\to H\to A$. With the chain-specific settings in Appendix~\ref{app:modality_settings}, \ensuremath{\text{PANDA}_{\mathit{iso}}} achieves a mean H-score of \textbf{56.08\%}, compared with 53.84\% for AEO, a difference of \textbf{2.24 H-score points}. Its mean AUROC is 80.37\%, compared with 78.89\% for AEO. These results show improved performance over the two target stages under the reported settings.

\subsection{Isotropic-Variant Robustness to Long Streams and Unknown Ratios}\label{app:ratio_stability}
Under AEO's ten-round HAC benchmark (Table~\ref{tab:aux_stability}, left), mean H-score is $37.73$ for \ensuremath{\text{PANDA}_{\mathit{iso}}} and $32.25$ for our AEO run. The remaining baselines in this panel are from AEO~\citep{Dong2025AEO}. Table~\ref{tab:longterm_full} reports the separate anchor comparison under the fixed target objective. In a separate single-pass experiment on HAC Cartoon$\to$Human (Table~\ref{tab:aux_stability}, right), \ensuremath{\text{PANDA}_{\mathit{iso}}} exceeds AEO at unknown-sample fractions from $0.2$ to $0.6$. AEO has the higher H-score at $0.8$.

\begin{table}[t]
\centering
\caption{Isotropic-anchor robustness comparisons. Left: mean H-score (\%) on HAC under AEO's ten-round benchmark; baseline results other than AEO are from~\citep{Dong2025AEO}. Right: H-score (\%) for one pass on HAC Cartoon$\to$Human with video and audio and one random seed. The column headings specify the requested fraction of unknown clips from EPIC-Kitchens D3 in each target batch. AEO and \ensuremath{\text{PANDA}_{\mathit{iso}}} use batches of 64 clips. The Source entry at $0.4$ uses batches of 32.}
\label{tab:aux_stability}
\begin{minipage}{0.31\linewidth}
\centering
\small
\begin{tabular}{lc}
\toprule
\textbf{Method} & \textbf{H-score $\uparrow$} \\
\midrule
Source & 34.61 \\
Tent & 7.68 \\
SAR & 6.87 \\
OSTTA & 23.37 \\
UniEnt & 30.07 \\
READ & 36.97 \\
AEO & 32.25 \\
\textbf{\ensuremath{\text{PANDA}_{\mathit{iso}}}} & \textbf{37.73} \\
\bottomrule
\end{tabular}
\end{minipage}\hfill
\begin{minipage}{0.64\linewidth}
\centering
\small
\begin{tabular}{lccccc}
\toprule
\textbf{Method} & \textbf{0.2} & \textbf{0.4} & \textbf{0.5} & \textbf{0.6} & \textbf{0.8} \\
\midrule
Source & 48.33 & 45.79 & 45.57 & 45.21 & 45.23 \\
AEO & 53.23 & 54.67 & 55.92 & 59.71 & \textbf{58.86} \\
\textbf{\ensuremath{\text{PANDA}_{\mathit{iso}}}} & \textbf{58.36} & \textbf{60.88} & \textbf{63.78} & \textbf{63.95} & 55.27 \\
\bottomrule
\end{tabular}
\end{minipage}
\end{table}

\begin{table}[t]
\centering
\caption{Runtime and memory overhead on HAC dataset with corrupted video and audio modalities across all six source-target shifts.}
\label{tab:runtime_overhead_table}
\small
\begin{tabular}{lccc}
\toprule
\textbf{Method} & \textbf{Time (s)} & \textbf{Peak VRAM (MB)} & \textbf{Overhead vs. AEO} \\
\midrule
AEO & 822.01 & 9454.04 & -- \\
\textbf{\ensuremath{\text{PANDA}_{\mathit{iso}}}} & \textbf{837.95} & \textbf{9583.71} & \textbf{+1.94\% time, +1.37\% VRAM} \\
\bottomrule
\end{tabular}
\end{table}

\subsection{Runtime and Memory Overhead}\label{app:runtime_overhead}
This runtime benchmark measures \ensuremath{\text{PANDA}_{\mathit{iso}}}, which requires no source-side warm-up. The isotropic source anchor adds a parameter-wise $L_2$ computation, i.e., $O(|\theta|)$ extra work on top of the same forward/backward passes used by AEO. We measure both costs on a single NVIDIA H200 GPU.
Across the six HAC shifts (Table~\ref{tab:runtime_overhead_table}), \ensuremath{\text{PANDA}_{\mathit{iso}}} increases total adaptation time by $1.94\%$ and peak GPU memory by $1.37\%$ relative to AEO.

\subsection{Sensitivity to the Entropy Threshold \texorpdfstring{$\alpha$}{alpha}}
Although $\alpha$ is inherited from AEO rather than introduced by \ensuremath{\text{PANDA}_{\mathit{iso}}}, we evaluated its effect on HAC by sweeping the mean H-score across all shifts. Table~\ref{tab:alpha_sensitivity} shows stable performance across a broad range, with the best values at $\alpha=0.9$.

\begin{table}[t]
\centering
\caption{Mean H-score (\%) of \ensuremath{\text{PANDA}_{\mathit{iso}}} on HAC dataset with corrupted video and audio modalities under different entropy thresholds $\alpha$.}
\label{tab:alpha_sensitivity}
\small
\begin{tabular}{lccccc}
\toprule
\textbf{$\alpha$} & 0.6 & 0.7 & 0.8 & 0.9 & 1.0 \\
\midrule
\textbf{H-score} & 46.67 & 47.57 & 47.71 & \textbf{48.24} & 45.64 \\
\bottomrule
\end{tabular}
\end{table}

\subsection{Source Domain Retention} \label{app:sourceepics}
Figure~\ref{fig:epics_source_retent} illustrates the source domain retention performance on the EPIC-Kitchens dataset, measured by the H-score on the original source domain test set after adaptation.
We combine source-domain known examples with target-domain unknown examples when computing source AUROC and FPR95, using unknown examples as the positive class.
Figure~\ref{fig:epics_source_retent} compares \ensuremath{\text{PANDA}_{\mathit{iso}}} and AEO initialized from the same checkpoint, with the dataset-specific settings in Appendix~\ref{app:modality_settings}. The objective conventions are described in Appendix~\ref{app:objective_protocol}.
With these settings, \ensuremath{\text{PANDA}_{\mathit{iso}}} retains a higher mean source H-score than AEO.

\subsection{Detailed Results on HAC with Modality Corruptions} \label{app:hacfulltables}
Tables~\ref{tab:hac_video_audio}--\ref{tab:hac_video_audio_optical} report the six transfers for each HAC modality configuration using the settings in Appendix~\ref{app:modality_settings} and include baselines from AEO~\citep{Dong2025AEO}. The largest mean H-score gain over AEO is on video+audio+flow ($51.14$ versus $48.50$), followed by flow+audio ($43.62$ versus $42.62$).

\begin{table}[t]
\centering
\caption{Continual adaptation with the chain-specific settings in Appendix~\ref{app:modality_settings}. Comparison of Continual Multimodal Open-set TTA performance on HAC dataset, with corrupted video and audio modalities. Results for all other methods are taken from~\cite{Dong2025AEO}.}
\label{tab:hac_continual_updated}
\setlength{\tabcolsep}{1.4pt}

\resizebox{\textwidth}{!}{
\begin{tabular}{l|ccc>{\columncolor{gray!10}}c|ccc>{\columncolor{gray!10}}c|ccc>{\columncolor{gray!10}}c|ccc>{\columncolor{gray!10}}c}
\multicolumn{1}{c}{} & \multicolumn{8}{l}{$t \xrightarrow{\hspace*{10cm}}$} & \multicolumn{8}{l}{$t \xrightarrow{\hspace*{10cm}}$} \\
\toprule
\multirow{2}{*}{\textbf{Method}} & \multicolumn{4}{c|}{\textbf{H $\to$ A}} & \multicolumn{4}{c|}{\textbf{A $\to$ C}} & \multicolumn{4}{c|}{\textbf{A $\to$ C}} & \multicolumn{4}{c}{\textbf{C $\to$ H}} \\
 & Acc $\uparrow$ & FPR95 $\downarrow$ & AUROC $\uparrow$ & H-score $\uparrow$ & Acc $\uparrow$ & FPR95 $\downarrow$ & AUROC $\uparrow$ & H-score $\uparrow$ & Acc $\uparrow$ & FPR95 $\downarrow$ & AUROC $\uparrow$ & H-score $\uparrow$ & Acc $\uparrow$ & FPR95 $\downarrow$ & AUROC $\uparrow$ & H-score $\uparrow$ \\ \midrule
Source & 57.28 & 87.53 & 45.90 & 25.12 & 38.79 & 98.99 & 22.49 & 2.83 & 44.85 & 87.78 & 58.24 & 24.73 & 67.99 & 58.26 & 74.93 & 57.68 \\
Tent & 57.51 & 78.59 & 65.63 & 37.82 & 31.25 & 98.16 & 39.60 & 4.99 & 54.87 & 91.27 & 55.23 & 19.88 & 66.62 & 92.00 & 52.79 & 18.87 \\
SAR & 58.50 & 77.70 & 68.39 & 39.19 & 41.82 & 97.06 & 48.43 & 7.80 & 55.33 & 90.26 & 60.35 & 21.85 & 67.48 & 92.65 & 59.20 & 17.88 \\
OSTTA & 55.63 & 76.82 & 72.14 & 40.01 & 31.53 & 88.97 & 63.08 & 21.70 & 52.76 & 89.34 & 57.61 & 23.06 & 67.74 & 89.83 & 55.83 & 22.90 \\
UniEnt & 60.15 & 78.04 & 64.02 & 38.57 & 39.71 & 99.63 & 29.20 & 1.09 & 52.21 & 93.75 & 55.99 & 15.23 & 65.25 & 85.94 & 68.75 & 29.70 \\
READ & 57.84 & 68.87 & 69.58 & 47.03 & 42.65 & 87.78 & 54.99 & 24.30 & 54.14 & 84.10 & 58.05 & 30.43 & 68.93 & 61.21 & 71.49 & 55.27 \\
AEO & 58.39 & 65.78 & 73.30 & 50.01 & 47.24 & 82.08 & 70.49 & 32.91 & 53.86 & 72.33 & 70.31 & 43.52 & 70.01 & 37.20 & 90.76 & \textbf{72.77} \\
\textbf{\ensuremath{\text{PANDA}_{\mathit{iso}}}} & 60.15 & 64.90 & 74.04 & \textbf{51.18} & 43.66 & 78.86 & 71.65 & \textbf{35.64} & 53.95 & 71.88 & 72.31 & \textbf{44.17} & 66.55 & 35.40 & 90.78 & 72.25 \\
\bottomrule
\end{tabular}
}

\vspace{1.3mm}

\resizebox{0.78\textwidth}{!}{
\begin{tabular}{l|ccc>{\columncolor{gray!10}}c|ccc>{\columncolor{gray!10}}c|ccc>{\columncolor{gray!20}}c}
\multicolumn{1}{c}{} & \multicolumn{8}{l}{$t \xrightarrow{\hspace*{10cm}}$} \\
\toprule
\multirow{2}{*}{\textbf{Method}} & \multicolumn{4}{c|}{\textbf{C $\to$ H}} & \multicolumn{4}{c|}{\textbf{H $\to$ A}} & \multicolumn{4}{c}{\textbf{Mean Performance}} \\
 & Acc $\uparrow$ & FPR95 $\downarrow$ & AUROC $\uparrow$ & H-score $\uparrow$ & Acc $\uparrow$ & FPR95 $\downarrow$ & AUROC $\uparrow$ & H-score $\uparrow$ & Acc $\uparrow$ & FPR95 $\downarrow$ & AUROC $\uparrow$ & H-score $\uparrow$ \\ \midrule
Source & 61.36 & 71.67 & 67.72 & 45.21 & 67.88 & 65.23 & 70.81 & 52.07 & 56.36 & 78.24 & 56.68 & 34.61 \\
Tent & 62.94 & 78.73 & 65.22 & 38.35 & 59.71 & 91.83 & 50.29 & 18.86 & 55.48 & 88.43 & 54.79 & 23.13 \\
SAR & 66.91 & 74.41 & 66.88 & 43.49 & 62.80 & 94.81 & 50.27 & 13.13 & 58.81 & 87.81 & 58.92 & 23.89 \\
OSTTA & 63.52 & 78.30 & 64.44 & 38.79 & 62.14 & 82.89 & 53.24 & 32.15 & 55.55 & 84.36 & 61.06 & 29.77 \\
UniEnt & 66.26 & 64.38 & 76.11 & 53.28 & 67.77 & 62.36 & 81.07 & 55.90 & 58.56 & 80.68 & 62.52 & 32.30 \\
READ & 61.07 & 69.79 & 69.55 & 46.98 & 61.92 & 69.21 & 66.31 & 47.09 & 57.76 & 73.49 & 65.00 & 41.85 \\
AEO & 64.10 & 61.28 & 79.70 & 55.58 & 66.89 & 43.60 & 88.80 & 68.27 & 60.08 & 60.38 & 78.89 & 53.84 \\
\textbf{\ensuremath{\text{PANDA}_{\mathit{iso}}}} & 65.83 & 54.65 & 82.45 & \textbf{60.76} & 67.33 & 35.76 & 90.99 & \textbf{72.45} & 59.58 & 56.91 & 80.37 & \textbf{56.08} \\
\bottomrule
\end{tabular}
}
\end{table}

\begin{table}[t]
\centering
\caption{Single-pass adaptation with the dataset- and shift-specific settings in Appendix~\ref{app:modality_settings}. Comparison of Multimodal Open-set TTA performance on HAC dataset, with corrupted video and audio modalities. Results for all other methods are taken from~\cite{Dong2025AEO}.}
\label{tab:hac_video_audio}
\setlength{\tabcolsep}{1.4pt}

\resizebox{\textwidth}{!}{
\begin{tabular}{l|ccc>{\columncolor{gray!10}}c|ccc>{\columncolor{gray!10}}c|ccc>{\columncolor{gray!10}}c|ccc>{\columncolor{gray!10}}c}
\toprule
\multirow{2}{*}{\textbf{Method}} & \multicolumn{4}{c|}{\textbf{H $\to$ A}} & \multicolumn{4}{c|}{\textbf{H $\to$ C}} & \multicolumn{4}{c|}{\textbf{A $\to$ H}} & \multicolumn{4}{c}{\textbf{A $\to$ C}} \\
 & Acc $\uparrow$ & FPR95 $\downarrow$ & AUROC $\uparrow$ & H-score $\uparrow$ & Acc $\uparrow$ & FPR95 $\downarrow$ & AUROC $\uparrow$ & H-score $\uparrow$ & Acc $\uparrow$ & FPR95 $\downarrow$ & AUROC $\uparrow$ & H-score $\uparrow$ & Acc $\uparrow$ & FPR95 $\downarrow$ & AUROC $\uparrow$ & H-score $\uparrow$ \\ \midrule
Source & 57.28 & 87.53 & 45.90 & 25.12 & 38.79 & 98.99 & 22.49 & 2.83 & 67.99 & 58.26 & 74.93 & 57.68 & 44.85 & 87.78 & 58.24 & 24.73 \\
Tent & 57.51 & 78.59 & 65.63 & 37.82 & 41.64 & 94.03 & 47.25 & 14.11 & 70.58 & 87.82 & 61.63 & 26.67 & 54.87 & 91.27 & 55.23 & 19.88 \\
SAR & 58.50 & 77.70 & 68.39 & 39.19 & 46.32 & 95.04 & 48.67 & 12.31 & 70.22 & 72.39 & 68.88 & 46.17 & 55.33 & 90.26 & 60.35 & 21.85 \\
OSTTA & 55.63 & 76.82 & 72.14 & 40.01 & 44.49 & 89.98 & 58.36 & 21.52 & 71.09 & 86.59 & 61.74 & 28.62 & 52.76 & 89.34 & 57.61 & 23.06 \\
UniEnt & 60.15 & 78.04 & 64.02 & 38.57 & 40.99 & 98.71 & 31.86 & 3.61 & 68.85 & 64.10 & 72.81 & 53.46 & 52.21 & 93.75 & 55.99 & 15.23 \\
READ & 57.84 & 68.87 & 69.58 & 47.03 & 45.40 & 86.95 & 56.73 & \textbf{25.80} & 70.51 & 58.62 & 73.60 & 57.76 & 54.14 & 84.10 & 58.05 & 30.43 \\
AEO & 57.84 & 67.11 & 72.16 & \textbf{48.74} & 45.59 & 89.71 & 57.02 & 21.95 & 70.44 & 47.95 & 81.33 & \textbf{65.64} & 53.86 & 72.33 & 70.31 & 43.52 \\
\ensuremath{\text{PANDA}_{\mathit{iso}}} & 59.82 & 68.21 & 73.76 & 48.60 & 46.32 & 94.03 & 54.05 & 14.46 & 69.14 & 49.60 & 82.82 & 64.68 & 53.40 & 70.13 & 72.75 & \textbf{45.49} \\
\bottomrule
\end{tabular}
}

\vspace{1.3mm}

\resizebox{0.78\textwidth}{!}{
\begin{tabular}{l|ccc>{\columncolor{gray!10}}c|ccc>{\columncolor{gray!10}}c|ccc>{\columncolor{gray!20}}c}
\toprule
\multirow{2}{*}{\textbf{Method}} & \multicolumn{4}{c|}{\textbf{C $\to$ H}} & \multicolumn{4}{c|}{\textbf{C $\to$ A}} & \multicolumn{4}{c}{\textbf{Mean Performance}} \\
 & Acc $\uparrow$ & FPR95 $\downarrow$ & AUROC $\uparrow$ & H-score $\uparrow$ & Acc $\uparrow$ & FPR95 $\downarrow$ & AUROC $\uparrow$ & H-score $\uparrow$ & Acc $\uparrow$ & FPR95 $\downarrow$ & AUROC $\uparrow$ & H-score $\uparrow$ \\ \midrule
Source & 61.36 & 71.67 & 67.72 & 45.21 & 67.88 & 65.23 & 70.81 & 52.07 & 56.36 & 78.24 & 56.68 & 34.61 \\
Tent & 62.94 & 78.73 & 65.22 & 38.35 & 66.78 & 80.68 & 63.56 & 36.38 & 59.05 & 85.19 & 59.75 & 28.87 \\
SAR & 66.91 & 74.41 & 66.88 & 43.49 & 66.67 & 63.91 & 70.11 & 52.66 & 60.66 & 78.95 & 63.88 & 35.94 \\
OSTTA & 63.52 & 78.30 & 64.44 & 38.79 & 65.56 & 73.73 & 64.03 & 43.52 & 58.84 & 82.46 & 63.05 & 32.58 \\
UniEnt & 66.26 & 64.38 & 76.11 & 53.28 & 67.55 & 54.53 & 79.28 & \textbf{60.72} & 59.34 & 75.59 & 63.35 & 37.48 \\
READ & 61.07 & 69.79 & 69.55 & 46.98 & 63.69 & 68.65 & 68.72 & 48.27 & 58.78 & 72.83 & 66.04 & 42.71 \\
AEO & 64.10 & 61.28 & 79.70 & 55.58 & 65.34 & 62.14 & 74.46 & 54.40 & 59.53 & 66.75 & 72.50 & 48.31 \\
\ensuremath{\text{PANDA}_{\mathit{iso}}} & 65.03 & 54.58 & 82.34 & \textbf{60.56} & 64.57 & 59.60 & 77.83 & 56.51 & 59.72 & 66.03 & 73.92 & \textbf{48.38} \\
\bottomrule
\end{tabular}
}
\end{table}

\begin{table}[t]
\centering
\caption{Comparison of Multimodal Open-set TTA performance on HAC dataset, with corrupted video and optical flow modalities. Results for all other methods are taken from~\cite{Dong2025AEO}.}
\label{tab:hac_optical_flow}
\setlength{\tabcolsep}{1.4pt}

\resizebox{\textwidth}{!}{
\begin{tabular}{l|ccc>{\columncolor{gray!10}}c|ccc>{\columncolor{gray!10}}c|ccc>{\columncolor{gray!10}}c|ccc>{\columncolor{gray!10}}c}
\toprule
\multirow{2}{*}{\textbf{Method}} & \multicolumn{4}{c|}{\textbf{H $\to$ A}} & \multicolumn{4}{c|}{\textbf{H $\to$ C}} & \multicolumn{4}{c|}{\textbf{A $\to$ H}} & \multicolumn{4}{c}{\textbf{A $\to$ C}} \\
 & Acc $\uparrow$ & FPR95 $\downarrow$ & AUROC $\uparrow$ & H-score $\uparrow$ & Acc $\uparrow$ & FPR95 $\downarrow$ & AUROC $\uparrow$ & H-score $\uparrow$ & Acc $\uparrow$ & FPR95 $\downarrow$ & AUROC $\uparrow$ & H-score $\uparrow$ & Acc $\uparrow$ & FPR95 $\downarrow$ & AUROC $\uparrow$ & H-score $\uparrow$ \\ \midrule
Source & 63.13 & 85.43 & 50.36 & 28.75 & 44.03 & 98.90 & 25.55 & 3.09 & 72.39 & 52.70 & 77.53 & 62.69 & 48.44 & 84.19 & 52.72 & 29.16 \\
Tent & 62.69 & 78.37 & 65.36 & 38.72 & 42.19 & 96.05 & 46.36 & 10.05 & 69.14 & 85.94 & 60.09 & 29.35 & 49.72 & 94.03 & 46.67 & 14.35 \\
SAR & 63.58 & 75.06 & 69.16 & 42.68 & 46.78 & 95.40 & 50.39 & 11.60 & 70.87 & 87.53 & 62.11 & 27.17 & 52.02 & 96.69 & 44.88 & 8.73 \\
OSTTA & 62.25 & 65.56 & 75.25 & 51.38 & 44.03 & 91.36 & 58.60 & 19.29 & 66.76 & 90.99 & 59.61 & 21.02 & 50.92 & 96.69 & 44.97 & 8.72 \\
UniEnt & 64.24 & 84.33 & 62.54 & 31.46 & 45.40 & 99.08 & 33.38 & 2.63 & 70.66 & 38.57 & 88.95 & \textbf{71.99} & 53.22 & 77.57 & 62.07 & \textbf{37.74} \\
READ & 63.69 & 62.03 & 77.71 & 54.64 & 41.54 & 93.29 & 54.26 & 15.66 & 70.37 & 67.34 & 69.70 & 50.70 & 53.31 & 88.33 & 51.81 & 24.24 \\
AEO  & 64.02 & 56.95 & 81.81 & 58.74 & 46.32 & 85.57 & 64.39 & 28.19 & 68.93 & 48.67 & 86.21 & 65.81 & 52.30 & 83.55 & 62.14 & 31.25 \\
\ensuremath{\text{PANDA}_{\mathit{iso}}} & 64.35 & 56.40 & 82.06 & \textbf{59.21} & 46.51 & 85.02 & 65.33 & \textbf{28.97} & 68.13 & 49.60 & 86.88 & 65.18 & 52.48 & 82.08 & 63.76 & 33.14 \\
\bottomrule
\end{tabular}
}

\vspace{1.3mm}

\resizebox{0.78\textwidth}{!}{
\begin{tabular}{l|ccc>{\columncolor{gray!10}}c|ccc>{\columncolor{gray!10}}c|ccc>{\columncolor{gray!20}}c}
\toprule
\multirow{2}{*}{\textbf{Method}} & \multicolumn{4}{c|}{\textbf{C $\to$ H}} & \multicolumn{4}{c|}{\textbf{C $\to$ A}} & \multicolumn{4}{c}{\textbf{Mean Performance}} \\
 & Acc $\uparrow$ & FPR95 $\downarrow$ & AUROC $\uparrow$ & H-score $\uparrow$ & Acc $\uparrow$ & FPR95 $\downarrow$ & AUROC $\uparrow$ & H-score $\uparrow$ & Acc $\uparrow$ & FPR95 $\downarrow$ & AUROC $\uparrow$ & H-score $\uparrow$ \\ \midrule
Source & 57.82 & 67.56 & 70.46 & 48.14 & 61.04 & 65.34 & 72.28 & 50.79 & 57.80 & 75.69 & 58.15 & 37.11 \\
Tent & 66.33 & 82.84 & 64.21 & 33.74 & 61.59 & 83.00 & 63.97 & 33.08 & 58.61 & 86.71 & 57.78 & 26.55 \\
SAR & 64.96 & 82.91 & 65.34 & 33.63 & 62.80 & 77.92 & 66.34 & 39.33 & 60.17 & 85.92 & 59.70 & 27.19 \\
OSTTA & 66.11 & 89.55 & 63.13 & 23.69 & 60.60 & 84.55 & 64.16 & 30.99 & 58.45 & 86.45 & 60.95 & 25.85 \\
UniEnt & 61.36 & 66.83 & 75.03 & 50.19 & 65.67 & 62.69 & 74.15 & 54.04 & 60.09 & 71.51 & 66.02 & 41.34 \\
READ & 62.58 & 70.44 & 71.20 & 46.98 & 62.69 & 68.32 & 71.60 & 48.79 & 59.03 & 74.96 & 66.05 & 40.17 \\
AEO & 61.93 & 58.04 & 80.45 & \textbf{57.24} & 62.80 & 61.70 & 74.73 & \textbf{54.14} & 59.38 & 65.75 & 74.96 & 49.23 \\
\ensuremath{\text{PANDA}_{\mathit{iso}}} & 61.57 & 60.35 & 80.45 & 55.67 & 64.02 & 62.80 & 74.23 & 53.59 & 59.51 & 66.04 & 75.45 & \textbf{49.29} \\
\bottomrule
\end{tabular}
}
\end{table}

\begin{table}[t]
\centering
\caption{Comparison of Multimodal Open-set TTA performance on HAC dataset, with corrupted optical flow and audio modalities. Results for all other methods are taken from~\cite{Dong2025AEO}.}
\label{tab:hac_optical_flow_audio}
\setlength{\tabcolsep}{1.4pt}

\resizebox{\textwidth}{!}{
\begin{tabular}{l|ccc>{\columncolor{gray!10}}c|ccc>{\columncolor{gray!10}}c|ccc>{\columncolor{gray!10}}c|ccc>{\columncolor{gray!10}}c}
\toprule
\multirow{2}{*}{\textbf{Method}} & \multicolumn{4}{c|}{\textbf{H $\to$ A}} & \multicolumn{4}{c|}{\textbf{H $\to$ C}} & \multicolumn{4}{c|}{\textbf{A $\to$ H}} & \multicolumn{4}{c}{\textbf{A $\to$ C}} \\
 & Acc $\uparrow$ & FPR95 $\downarrow$ & AUROC $\uparrow$ & H-score $\uparrow$ & Acc $\uparrow$ & FPR95 $\downarrow$ & AUROC $\uparrow$ & H-score $\uparrow$ & Acc $\uparrow$ & FPR95 $\downarrow$ & AUROC $\uparrow$ & H-score $\uparrow$ & Acc $\uparrow$ & FPR95 $\downarrow$ & AUROC $\uparrow$ & H-score $\uparrow$ \\ \midrule
Source & 57.40 & 65.34 & 71.75 & 49.83 & 29.60 & 92.83 & 45.70 & 15.37 & 54.72 & 78.73 & 69.16 & 37.62 & 40.26 & 89.34 & 57.20 & 22.04 \\
Tent & 54.75 & 71.96 & 70.43 & 44.04 & 29.78 & 98.35 & 40.91 & 4.52 & 55.37 & 88.18 & 57.74 & 25.00 & 35.85 & 96.60 & 47.36 & 8.74 \\
SAR & 55.74 & 54.75 & 79.80 & 57.07 & 29.50 & 96.42 & 50.35 & 9.01 & 54.87 & 93.73 & 58.80 & 15.41 & 35.66 & 96.97 & 45.59 & 7.89 \\
OSTTA & 52.76 & 70.20 & 73.31 & 45.35 & 29.04 & 97.70 & 42.94 & 6.09 & 52.05 & 83.20 & 59.64 & 31.41 & 35.39 & 97.52 & 43.84 & 6.60 \\
UniEnt & 57.84 & 48.12 & 84.59 & 62.00 & 29.22 & 88.79 & 60.47 & 21.43 & 53.79 & 71.38 & 73.36 & 44.67 & 37.50 & 88.14 & 54.84 & 23.22 \\
READ & 54.53 & 61.15 & 77.81 & 52.70 & 29.96 & 88.97 & 61.09 & 21.37 & 53.42 & 72.53 & 71.41 & 43.40 & 36.86 & 86.58 & 52.07 & 24.82 \\
AEO & 54.42 & 52.21 & 83.62 & 58.53 & 31.99 & 83.64 & 66.76 & 27.94 & 54.72 & 64.10 & 77.39 & \textbf{50.80} & 36.76 & 86.31 & 53.01 & 25.19 \\
\ensuremath{\text{PANDA}_{\mathit{iso}}} & 56.51 & 46.91 & 86.06 & \textbf{62.30} & 31.80 & 81.99 & 69.16 & \textbf{29.58} & 54.51 & 65.03 & 79.43 & 50.39 & 36.40 & 85.11 & 57.48 & \textbf{26.78} \\
\bottomrule
\end{tabular}
}

\vspace{1.3mm}

\resizebox{0.78\textwidth}{!}{
\begin{tabular}{l|ccc>{\columncolor{gray!10}}c|ccc>{\columncolor{gray!10}}c|ccc>{\columncolor{gray!20}}c}
\toprule
\multirow{2}{*}{\textbf{Method}} & \multicolumn{4}{c|}{\textbf{C $\to$ H}} & \multicolumn{4}{c|}{\textbf{C $\to$ A}} & \multicolumn{4}{c}{\textbf{Mean Performance}} \\
 & Acc $\uparrow$ & FPR95 $\downarrow$ & AUROC $\uparrow$ & H-score $\uparrow$ & Acc $\uparrow$ & FPR95 $\downarrow$ & AUROC $\uparrow$ & H-score $\uparrow$ & Acc $\uparrow$ & FPR95 $\downarrow$ & AUROC $\uparrow$ & H-score $\uparrow$ \\ \midrule
Source & 39.01 & 79.24 & 65.85 & 33.71 & 44.92 & 71.19 & 72.72 & 42.42 & 44.32 & 79.45 & 63.73 & 33.50 \\
Tent & 41.38 & 90.56 & 56.27 & 20.29 & 48.79 & 88.41 & 57.51 & 24.16 & 44.32 & 89.01 & 55.04 & 21.12 \\
SAR & 43.33 & 75.78 & 66.57 & 37.79 & 43.38 & 76.27 & 66.61 & 37.40 & 43.75 & 82.32 & 61.29 & 27.43 \\
OSTTA & 39.29 & 92.72 & 54.98 & 16.57 & 41.83 & 88.19 & 56.34 & 23.75 & 41.73 & 88.26 & 55.17 & 21.63 \\
UniEnt & 43.69 & 79.09 & 69.89 & 35.29 & 45.70 & 75.50 & 70.28 & 39.00 & 44.62 & 75.17 & 68.90 & 37.60 \\
READ & 39.37 & 76.42 & 67.89 & 36.35 & 46.91 & 75.28 & 66.55 & 39.06 & 43.51 & 76.82 & 66.14 & 36.28 \\
AEO & 42.03 & 66.47 & 79.03 & 45.27 & 45.81 & 63.91 & 77.24 & \textbf{48.01} & 44.29 & 69.44 & 72.84 & 42.62 \\
\ensuremath{\text{PANDA}_{\mathit{iso}}} & 40.88 & 65.25 & 80.27 & \textbf{45.66} & 42.83 & 64.02 & 78.68 & 46.98 & 43.82 & 68.05 & 75.18 & \textbf{43.62} \\
\bottomrule
\end{tabular}
}
\end{table}

\begin{table}[t]
\centering
\caption{Single-pass adaptation with the dataset- and shift-specific settings in Appendix~\ref{app:modality_settings}. Comparison of Multimodal Open-set TTA performance on HAC dataset, with corrupted video, audio, and optical flow modalities. Results for all other methods are taken from~\cite{Dong2025AEO}.}
\label{tab:hac_video_audio_optical}
\setlength{\tabcolsep}{1.4pt}

\resizebox{\textwidth}{!}{
\begin{tabular}{l|ccc>{\columncolor{gray!10}}c|ccc>{\columncolor{gray!10}}c|ccc>{\columncolor{gray!10}}c|ccc>{\columncolor{gray!10}}c}
\toprule
\multirow{2}{*}{\textbf{Method}} & \multicolumn{4}{c|}{\textbf{H $\to$ A}} & \multicolumn{4}{c|}{\textbf{H $\to$ C}} & \multicolumn{4}{c|}{\textbf{A $\to$ H}} & \multicolumn{4}{c}{\textbf{A $\to$ C}} \\
 & Acc $\uparrow$ & FPR95 $\downarrow$ & AUROC $\uparrow$ & H-score $\uparrow$ & Acc $\uparrow$ & FPR95 $\downarrow$ & AUROC $\uparrow$ & H-score $\uparrow$ & Acc $\uparrow$ & FPR95 $\downarrow$ & AUROC $\uparrow$ & H-score $\uparrow$ & Acc $\uparrow$ & FPR95 $\downarrow$ & AUROC $\uparrow$ & H-score $\uparrow$ \\ \midrule
Source & 64.57 & 80.79 & 55.25 & 35.03 & 36.86 & 96.32 & 36.79 & 9.20 & 68.85 & 50.76 & 80.07 & 63.40 & 47.24 & 75.37 & 68.33 & 39.26 \\
Tent & 63.25 & 74.28 & 64.27 & 42.70 & 38.42 & 93.01 & 48.26 & 15.81 & 69.57 & 91.28 & 53.05 & 20.28 & 53.86 & 96.88 & 38.63 & 8.22 \\
SAR & 64.02 & 70.42 & 69.26 & 46.97 & 41.36 & 95.77 & 47.92 & 10.66 & 70.15 & 77.72 & 67.02 & 40.51 & 55.33 & 97.15 & 42.49 & 7.64 \\
OSTTA & 64.02 & 68.21 & 69.56 & 48.82 & 40.53 & 91.08 & 53.52 & 19.30 & 66.83 & 87.67 & 56.27 & 26.35 & 57.08 & 94.39 & 44.78 & 13.75 \\
UniEnt & 63.91 & 74.28 & 68.10 & 43.35 & 38.88 & 95.96 & 44.73 & 10.15 & 68.71 & 43.40 & 85.23 & \textbf{68.25} & 50.92 & 68.20 & 71.56 & \textbf{46.11} \\
READ & 63.91 & 61.26 & 76.13 & 54.95 & 42.74 & 87.22 & 59.05 & 25.30 & 66.33 & 60.99 & 73.51 & 55.23 & 51.38 & 83.92 & 60.28 & 30.54 \\
AEO & 64.90 & 57.62 & 79.36 & 58.13 & 43.84 & 86.76 & 60.72 & 26.13 & 67.27 & 48.74 & 82.69 & 64.56 & 54.23 & 76.47 & 65.08 & 39.32 \\
\ensuremath{\text{PANDA}_{\mathit{iso}}} & 64.13 & 52.32 & 81.06 & \textbf{61.35} & 45.13 & 85.48 & 61.95 & \textbf{27.99} & 69.29 & 44.85 & 84.40 & 67.55 & 53.31 & 75.83 & 65.96 & 39.85 \\
\bottomrule
\end{tabular}
}

\vspace{1.3mm}

\resizebox{0.78\textwidth}{!}{
\begin{tabular}{l|ccc>{\columncolor{gray!10}}c|ccc>{\columncolor{gray!10}}c|ccc>{\columncolor{gray!20}}c}
\toprule
\multirow{2}{*}{\textbf{Method}} & \multicolumn{4}{c|}{\textbf{C $\to$ H}} & \multicolumn{4}{c|}{\textbf{C $\to$ A}} & \multicolumn{4}{c}{\textbf{Mean Performance}} \\
 & Acc $\uparrow$ & FPR95 $\downarrow$ & AUROC $\uparrow$ & H-score $\uparrow$ & Acc $\uparrow$ & FPR95 $\downarrow$ & AUROC $\uparrow$ & H-score $\uparrow$ & Acc $\uparrow$ & FPR95 $\downarrow$ & AUROC $\uparrow$ & H-score $\uparrow$ \\ \midrule
Source & 58.76 & 78.01 & 64.88 & 38.51 & 63.69 & 76.60 & 65.52 & 40.71 & 56.66 & 76.31 & 61.81 & 37.68 \\
Tent & 64.02 & 81.69 & 60.43 & 34.57 & 64.02 & 84.33 & 56.97 & 30.93 & 58.86 & 86.91 & 53.60 & 25.42 \\
SAR & 67.84 & 74.62 & 66.86 & 43.42 & 64.68 & 78.37 & 64.89 & 38.91 & 60.56 & 82.34 & 59.74 & 31.35 \\
OSTTA & 57.97 & 83.27 & 59.30 & 31.95 & 64.68 & 81.68 & 60.29 & 34.63 & 58.52 & 84.38 & 57.29 & 29.13 \\
UniEnt & 60.85 & 79.52 & 69.03 & 37.62 & 66.11 & 71.41 & 70.85 & 46.72 & 58.23 & 72.13 & 68.25 & 42.03 \\
READ & 60.85 & 76.86 & 68.50 & 40.41 & 59.60 & 75.28 & 66.21 & 41.47 & 57.47 & 74.26 & 67.28 & 41.32 \\
AEO & 64.31 & 63.23 & 78.41 & \textbf{54.05} & 64.02 & 68.43 & 70.63 & 48.82 & 59.76 & 66.88 & 72.82 & 48.50 \\
\ensuremath{\text{PANDA}_{\mathit{iso}}} & 63.80 & 66.00 & 73.37 & 51.09 & 67.77 & 57.97 & 81.30 & \textbf{59.00} & 60.57 & 63.74 & 74.67 & \textbf{51.14} \\
\bottomrule
\end{tabular}
}
\end{table}

\newpage
\section{Isotropic-Variant Results with Dataset- and Shift-Specific Settings}\label{app:isotropic_settings}
We evaluate \ensuremath{\text{PANDA}_{\mathit{iso}}} with the dataset- and shift-specific settings in Appendix~\ref{app:modality_settings}. The table captions identify the baselines reported by AEO~\citep{Dong2025AEO}. The main comparisons use fixed target-objective settings across shifts.

On EPIC-Kitchens (Table~\ref{tab:epicmain}), \ensuremath{\text{PANDA}_{\mathit{iso}}} reaches a mean single-pass H-score of $57.74$, compared with $55.76$ for AEO. The two largest gains are on transfers from D3. Table~\ref{tab:hac_modalities} summarizes the HAC modality comparisons in Tables~\ref{tab:hac_video_audio}--\ref{tab:hac_video_audio_optical}. The mean H-scores of AEO and \ensuremath{\text{PANDA}_{\mathit{iso}}} differ by less than $0.1$ point on video+audio and video+flow, with larger gains for \ensuremath{\text{PANDA}_{\mathit{iso}}} on flow+audio and video+audio+flow.

\begin{figure}[t]
    \centering

    \includegraphics[width=0.75\linewidth]{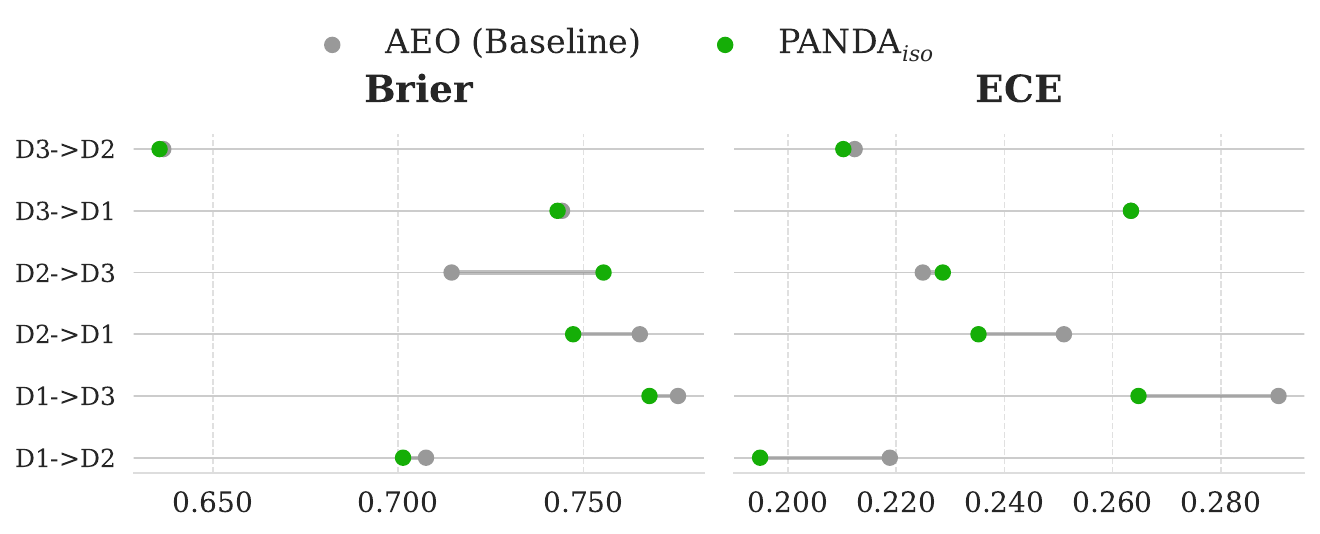}

    \caption{Single-pass adaptation with the isotropic settings in Appendix~\ref{app:modality_settings}. Comparison of predictive probability quality (Brier) and calibration (ECE) between AEO and \ensuremath{\text{PANDA}_{\mathit{iso}}} across different domain shifts on EPIC-Kitchens dataset. Lower values indicate better probability quality and lower calibration error, respectively.}
    \label{fig:epics_calib}

\end{figure}

\begin{figure}[t]
    \centering

    \includegraphics[width=0.68\linewidth]{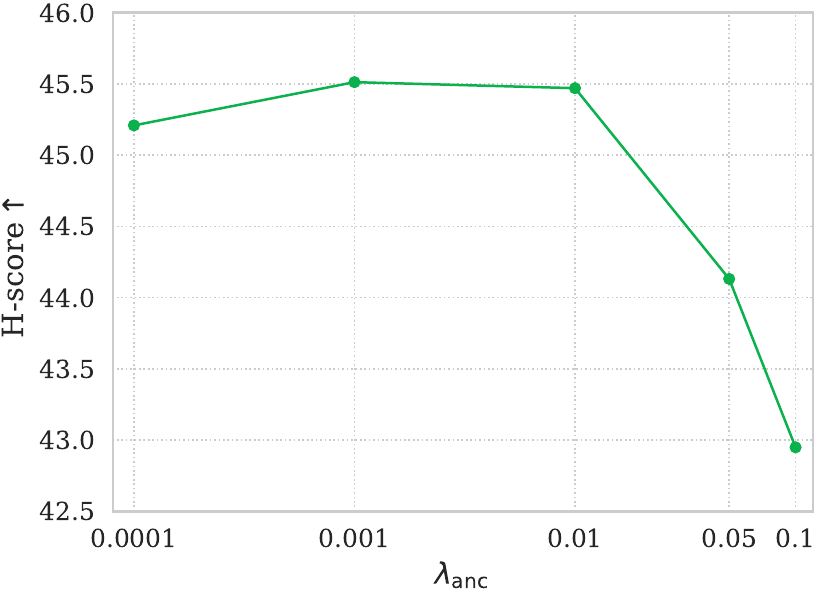}

    \caption{Isotropic-anchor strength sweep with the EPIC-Kitchens settings in Appendix~\ref{app:modality_settings}. $\lambda_{\mathrm{anc}}$ hyperparameter sensitivity analysis using D3$\rightarrow$D1 in EPIC-Kitchens dataset.}
    \label{fig:hyp_abla}

\end{figure}

Figure~\ref{fig:epics_calib} shows how predictive quality varies across the six EPIC-Kitchens transfers. Compared with AEO, \ensuremath{\text{PANDA}_{\mathit{iso}}} has a lower Brier score on five transfers and lower ECE on four. Both scores increase on D2$\to$D3. In the single-seed anchor-strength sweep on D3$\to$D1 (Figure~\ref{fig:hyp_abla}), H-score ranges from $45.21$ to $45.51$ for $\lambda_{\mathrm{anc}}$ between $10^{-4}$ and $10^{-2}$, then falls to $42.95$ at $0.1$.

\begin{figure}[t]
    \centering

    \includegraphics[width=0.75\linewidth]{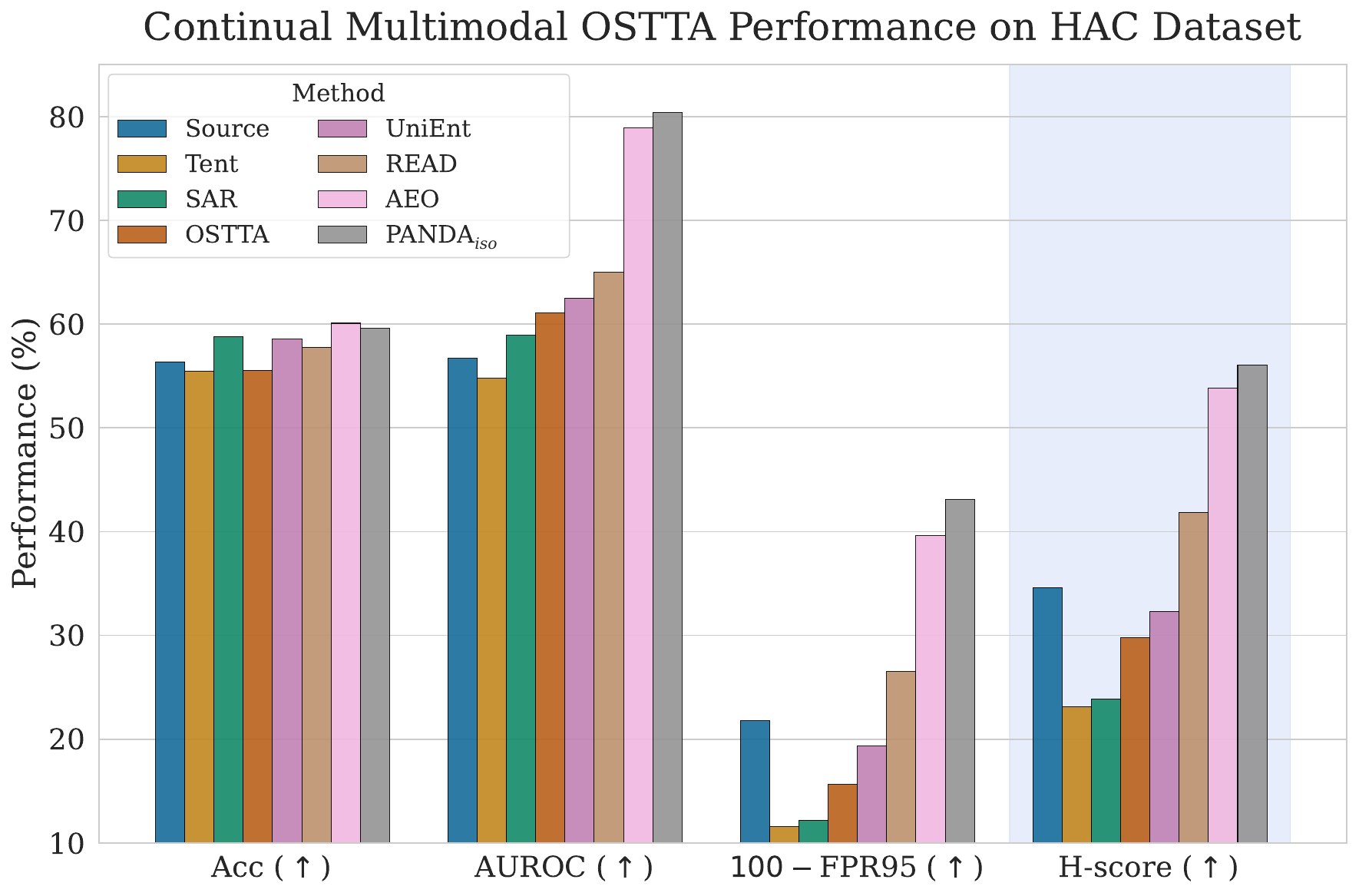}

    \caption{Continual adaptation on HAC with the chain-specific isotropic settings in Appendix~\ref{app:modality_settings}. The first domain names the source checkpoint; the next two are the target domains visited in sequence without resetting the model.
    }
    \label{fig:hac_cont_mean}

\end{figure}

\begin{figure}[t]
    \centering

    \includegraphics[width=0.75\linewidth]{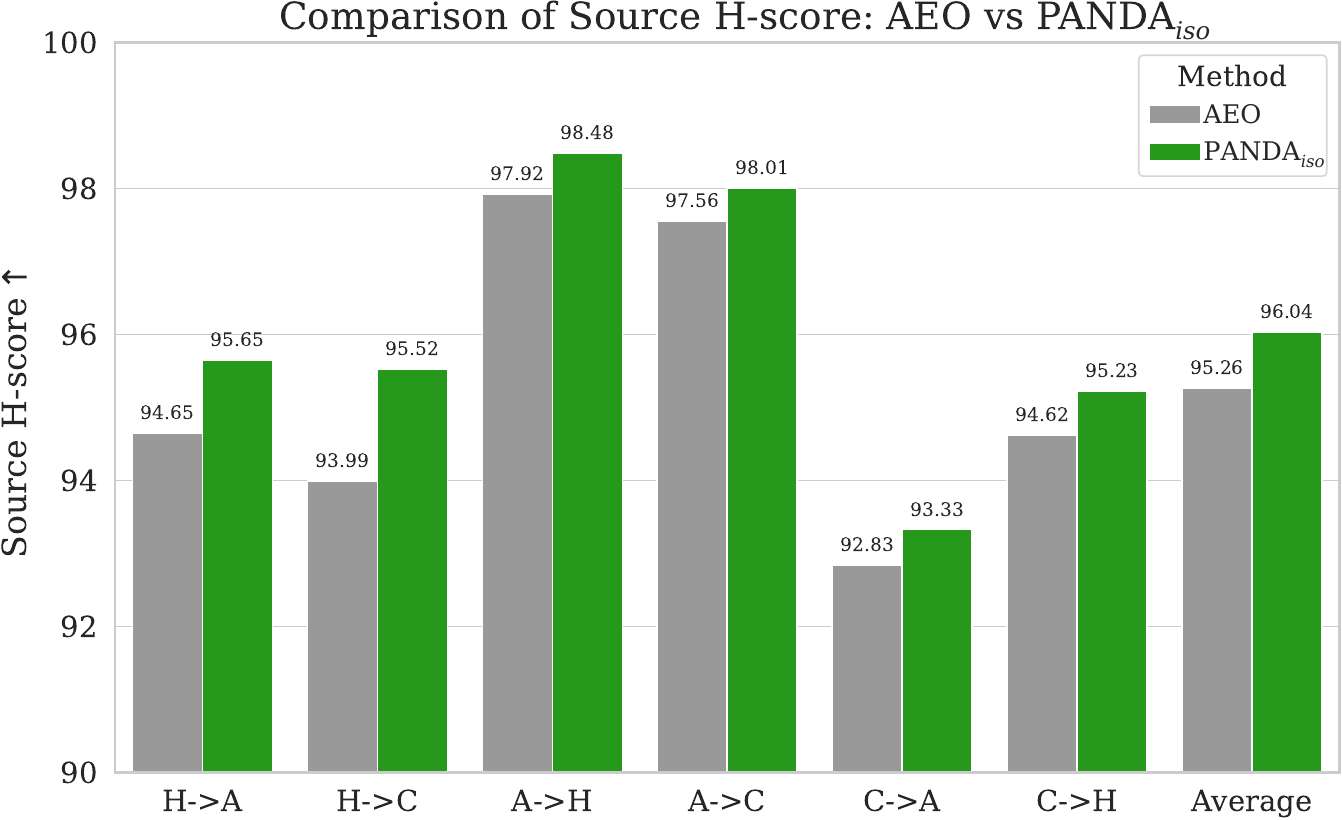}

    \caption{Single-pass adaptation with the isotropic settings in Appendix~\ref{app:modality_settings}. Comparison of source domain H-score between AEO and \ensuremath{\text{PANDA}_{\mathit{iso}}} across different domain shifts on HAC.}
    \label{fig:hac_source_retent}
\end{figure}

For continual HAC adaptation, Figure~\ref{fig:hac_cont_mean} plots the means in Table~\ref{tab:hac_continual_updated} across three chains. Compared with AEO, \ensuremath{\text{PANDA}_{\mathit{iso}}} reduces FPR95 from $60.38$ to $56.91$ and improves H-score from $53.84$ to $56.08$, with a slight decrease in known-class accuracy ($60.08$ to $59.58$). In the separate single-pass comparison (Figure~\ref{fig:hac_source_retent}), \ensuremath{\text{PANDA}_{\mathit{iso}}} retains a higher source H-score on all six HAC transfers, with a mean of $96.04$ versus $95.26$ for AEO.

\begin{table}[t]
\centering
\caption{Single-pass adaptation with the dataset- and shift-specific settings in Appendix~\ref{app:modality_settings}. Comparison of MM-OSTTA performance on EPIC-Kitchens dataset under different domain shifts. We report accuracy (Acc), false positive rate at \(95\%\) true positive rate (FPR95), AUROC, and H-score; the best results are highlighted in \textbf{bold}.
For AEO and \ensuremath{\text{PANDA}_{\mathit{iso}}}, we report mean \( \pm \) standard deviation over 5 runs, while results for all other methods are taken from~\cite{Dong2025AEO}.}
\label{tab:epicmain}
\setlength{\tabcolsep}{1.4pt}

\resizebox{\textwidth}{!}{
\begin{tabular}{l|ccc>{\columncolor{gray!10}}c|ccc>{\columncolor{gray!10}}c|ccc>{\columncolor{gray!10}}c|ccc>{\columncolor{gray!10}}c}
\toprule
\multirow{2}{*}{\textbf{Method}} & \multicolumn{4}{c|}{\textbf{D1 $\to$ D2}} & \multicolumn{4}{c|}{\textbf{D1 $\to$ D3}} & \multicolumn{4}{c|}{\textbf{D2 $\to$ D1}} & \multicolumn{4}{c}{\textbf{D2 $\to$ D3}} \\
 & Acc $\uparrow$ & FPR95 $\downarrow$ & AUROC $\uparrow$ & H-score $\uparrow$ & Acc $\uparrow$ & FPR95 $\downarrow$ & AUROC $\uparrow$ & H-score $\uparrow$ & Acc $\uparrow$ & FPR95 $\downarrow$ & AUROC $\uparrow$ & H-score $\uparrow$ & Acc $\uparrow$ & FPR95 $\downarrow$ & AUROC $\uparrow$ & H-score $\uparrow$ \\ \midrule
Source & 48.54 & 85.79 & 58.31 & 27.75 & 48.31 & 80.83 & 63.09 & 33.82 & 46.92 & 62.13 & 80.06 & 49.83 & 51.57 & 66.72 & 77.20 & 48.08 \\
Tent & 44.04 & 93.47 & 43.45 & 15.09 & 48.96 & 91.05 & 44.55 & 19.40 & 46.06 & 94.24 & 62.63 & 14.20 & 46.03 & 94.72 & 54.86 & 13.08 \\
SAR & 49.12 & 88.94 & 63.50 & 23.71 & 50.30 & 93.84 & 57.58 & 15.03 & 46.63 & 80.89 & 74.38 & 34.40 & 46.11 & 94.48 & 64.96 & 13.75 \\
OSTTA & 47.09 & 97.04 & 33.94 & 7.72 & 50.15 & 95.57 & 39.10 & 11.06 & 48.79 & 90.29 & 64.45 & 21.58 & 44.39 & 89.82 & 67.34 & 22.12 \\
UniEnt & 47.46 & 73.10 & 76.67 & 42.08 & 45.58 & 62.90 & 85.36 & 49.50 & 47.37 & 45.65 & 87.98 & 58.97 & 51.94 & 41.82 & 90.71 & 63.20 \\
READ & 47.73 & 79.63 & 68.48 & 35.44 & 48.72 & 78.46 & 68.69 & 36.81 & 49.90 & 73.36 & 75.94 & 42.41 & \textbf{54.20} & 67.67 & 77.87 & 48.21 \\ \midrule
AEO & 51.01\scriptsize{$\pm$0.4} & \textbf{38.72}\scriptsize{$\pm$2.4} & \textbf{91.83}\scriptsize{$\pm$0.7} & \textbf{64.07}\scriptsize{$\pm$1.0} & \textbf{49.18}\scriptsize{$\pm$0.4} & \textbf{23.94}\scriptsize{$\pm$2.3} & \textbf{95.97}\scriptsize{$\pm$0.5} & \textbf{68.32}\scriptsize{$\pm$0.5} & 47.23\scriptsize{$\pm$0.6} & 45.88\scriptsize{$\pm$1.1} & 89.74\scriptsize{$\pm$0.4} & 59.06\scriptsize{$\pm$0.7} & 51.68\scriptsize{$\pm$2.1} & \textbf{27.21}\scriptsize{$\pm$2.7} & \textbf{94.52}\scriptsize{$\pm$0.8} & \textbf{68.69}\scriptsize{$\pm$2.2} \\
\textbf{\ensuremath{\text{PANDA}_{\mathit{iso}}}} & \textbf{51.53}\scriptsize{$\pm$0.8} & 39.43\scriptsize{$\pm$0.6} & 91.01\scriptsize{$\pm$0.5} & 63.95\scriptsize{$\pm$0.5} & 49.15\scriptsize{$\pm$0.3} & 25.24\scriptsize{$\pm$3.4} & 94.96\scriptsize{$\pm$0.9} & 67.77\scriptsize{$\pm$1.2} & \textbf{48.75}\scriptsize{$\pm$0.8} & \textbf{42.22}\scriptsize{$\pm$0.6} & \textbf{90.36}\scriptsize{$\pm$0.4} & \textbf{61.36}\scriptsize{$\pm$0.3} & \textbf{49.05}\scriptsize{$\pm$2.5} & 29.44\scriptsize{$\pm$2.4} & 92.58\scriptsize{$\pm$1.2} & 66.12\scriptsize{$\pm$2.2} \\
\bottomrule
\end{tabular}
}

\vspace{1.3mm}

\resizebox{0.78\textwidth}{!}{
\begin{tabular}{l|ccc>{\columncolor{gray!10}}c|ccc>{\columncolor{gray!10}}c|ccc>{\columncolor{gray!20}}c}
\toprule
\multirow{2}{*}{\textbf{Method}} & \multicolumn{4}{c|}{\textbf{D3 $\to$ D1}} & \multicolumn{4}{c|}{\textbf{D3 $\to$ D2}} & \multicolumn{4}{c}{\textbf{Mean Performance}} \\
 & Acc $\uparrow$ & FPR95 $\downarrow$ & AUROC $\uparrow$ & H-score $\uparrow$ & Acc $\uparrow$ & FPR95 $\downarrow$ & AUROC $\uparrow$ & H-score $\uparrow$ & Acc $\uparrow$ & FPR95 $\downarrow$ & AUROC $\uparrow$ & H-score $\uparrow$ \\ \midrule
Source & 46.31 & 90.19 & 59.67 & 21.38 & \textbf{58.43} & 89.06 & 57.28 & 23.81 & 50.01 & 79.12 & 65.94 & 34.11 \\
Tent & 46.01 & 91.05 & 57.45 & 19.88 & 51.53 & 92.39 & 48.17 & 17.49 & 47.11 & 92.82 & 51.85 & 16.52 \\
SAR & 45.75 & 85.79 & 62.17 & 27.70 & 50.97 & 90.88 & 54.16 & 20.31 & 48.15 & 89.14 & 62.79 & 22.48 \\
OSTTA & 45.35 & 85.54 & 60.41 & 27.84 & 50.88 & 88.75 & 54.31 & 23.63 & 47.78 & 91.17 & 53.26 & 18.99 \\
UniEnt & 49.14 & 85.39 & 65.90 & 28.85 & 58.12 & 87.55 & 63.21 & 26.47 & 49.94 & 66.07 & 78.30 & 44.85 \\
READ & 49.65 & 83.72 & 66.19 & 31.03 & 57.50 & 83.36 & 61.97 & 32.04 & 51.28 & 77.70 & 69.86 & 37.66 \\ \midrule
AEO & \textbf{49.72}\scriptsize{$\pm$1.1} & 76.33\scriptsize{$\pm$1.9} & 71.50\scriptsize{$\pm$1.4} & 39.25\scriptsize{$\pm$2.0} & 55.95\scriptsize{$\pm$1.3} & 80.80\scriptsize{$\pm$3.7} & 67.33\scriptsize{$\pm$1.9} & 35.17\scriptsize{$\pm$4.3} & \textbf{50.79}\scriptsize{$\pm$1.0} & 48.81\scriptsize{$\pm$2.4} & 85.15\scriptsize{$\pm$1.0} & 55.76\scriptsize{$\pm$1.8} \\
\textbf{\ensuremath{\text{PANDA}_{\mathit{iso}}}} & 49.61\scriptsize{$\pm$0.6} & \textbf{69.83}\scriptsize{$\pm$2.1} & \textbf{75.36}\scriptsize{$\pm$1.7} & \textbf{45.03\scriptsize{$\pm$1.8}} & \textbf{56.18}\scriptsize{$\pm$0.5} & \textbf{74.46}\scriptsize{$\pm$4.1} & \textbf{72.53}\scriptsize{$\pm$2.9} & \textbf{42.23}\scriptsize{$\pm$4.1} & 50.71\scriptsize{$\pm$0.9} & \textbf{46.77}\scriptsize{$\pm$2.2} & \textbf{86.13}\scriptsize{$\pm$1.3} & \textbf{57.74}\scriptsize{$\pm$1.7} \\
\bottomrule
\end{tabular}
}
\vspace{-1em}
\end{table}

\begin{table}[t]
\centering
\caption{Single-pass adaptation with the dataset- and shift-specific settings in Appendix~\ref{app:modality_settings}. Comparison of MM-OSTTA performance with different combinations of video, audio, and optical flow modalities on HAC dataset. Results for all other methods are taken from~\cite{Dong2025AEO}.}
\label{tab:hac_modalities}
\setlength{\tabcolsep}{1.4pt}

\resizebox{\textwidth}{!}{
\begin{tabular}{l|ccc>{\columncolor{gray!10}}c|ccc>{\columncolor{gray!10}}c|ccc>{\columncolor{gray!10}}c|ccc>{\columncolor{gray!10}}c}
\toprule
\multirow{2}{*}{\textbf{Method}} & \multicolumn{4}{c|}{\textbf{Mean (video+audio)}} & \multicolumn{4}{c|}{\textbf{Mean (video+flow)}} & \multicolumn{4}{c|}{\textbf{Mean (flow+audio)}} & \multicolumn{4}{c}{\textbf{Mean (video+audio+flow)}} \\
 & Acc $\uparrow$ & FPR95 $\downarrow$ & AUROC $\uparrow$ & H-score $\uparrow$ & Acc $\uparrow$ & FPR95 $\downarrow$ & AUROC $\uparrow$ & H-score $\uparrow$ & Acc $\uparrow$ & FPR95 $\downarrow$ & AUROC $\uparrow$ & H-score $\uparrow$ & Acc $\uparrow$ & FPR95 $\downarrow$ & AUROC $\uparrow$ & H-score $\uparrow$ \\ \midrule
Source & 56.36 & 78.24 & 56.68 & 34.61 & 57.81 & 75.69 & 58.15 & 37.11 & 44.32 & 79.45 & 63.73 & 33.50 & 56.66 & 76.31 & 61.81 & 37.68 \\
Tent & 59.05 & 85.19 & 59.75 & 28.87 & 58.61 & 86.71 & 57.78 & 26.55 & 44.32 & 89.01 & 55.04 & 21.12 & 58.86 & 86.91 & 53.60 & 25.42 \\
SAR & 60.66 & 78.95 & 63.88 & 35.94 & 60.17 & 85.92 & 59.70 & 27.19 & 43.75 & 82.32 & 61.29 & 27.43 & 60.56 & 82.34 & 59.74 & 31.35 \\
OSTTA & 58.84 & 82.46 & 63.05 & 32.58 & 58.45 & 86.45 & 60.95 & 25.85 & 41.73 & 88.26 & 55.17 & 21.63 & 58.52 & 84.38 & 57.29 & 29.13 \\
UniEnt & 59.34 & 75.59 & 63.35 & 37.48 & 60.09 & 71.51 & 66.02 & 41.34 & 44.62 & 75.17 & 68.90 & 37.60 & 58.23 & 72.13 & 68.25 & 42.03 \\
READ & 58.78 & 72.83 & 66.04 & 42.71 & 59.03 & 74.96 & 66.05 & 40.17 & 43.51 & 76.82 & 66.14 & 36.28 & 57.47 & 74.26 & 67.28 & 41.32 \\
AEO & 59.53 & \textbf{66.75} & 72.50 & 48.31 & 59.38 & \textbf{65.75} & 74.96 & 49.23 & \textbf{44.29} & 69.44 & 72.84 & 42.62 & 59.76 & 66.88 & 72.82 & 48.50 \\
\textbf{\ensuremath{\text{PANDA}_{\mathit{iso}}}} & \textbf{59.72} & 66.03 & \textbf{73.92} & \textbf{48.38} & \textbf{59.51} & 66.04 & \textbf{75.45} & \textbf{49.29} & 43.82 & \textbf{68.05} & \textbf{75.18} & \textbf{43.62} & \textbf{60.57} & \textbf{63.74} & \textbf{74.67} & \textbf{51.14} \\
\bottomrule
\end{tabular}
}
\vspace{-1em}
\end{table}

\section{Broader Societal Impact}
This work studies the reliability of multimodal systems under distribution shift, including open-set detection, calibration, and source retention. The observed reductions in adaptation-induced degradation may support more reliable deployments, but the method provides no safety guarantee and can still lose performance relative to the source model. Like other test-time adaptation methods, it remains susceptible to changes or manipulation of the test stream.

\end{document}